%% file: main_arxiv.tex
\documentclass[11pt]{article}
\usepackage[T1]{fontenc}
\usepackage{lmodern}
\usepackage[letterpaper,margin=1in]{geometry}
\usepackage[protrusion=false]{microtype}
\usepackage{graphicx}
\usepackage{booktabs}
\usepackage{xcolor}
\usepackage{url}
\usepackage{natbib}
\setcitestyle{authoryear,round,citesep={;},aysep={,},yysep={;}}
\usepackage{caption}
\usepackage{hyperref}
\definecolor{linkblue}{rgb}{0,0.08,0.45}
\hypersetup{colorlinks=true,linkcolor=linkblue,citecolor=linkblue,filecolor=linkblue,urlcolor=linkblue,
  pdftitle={Coordinated Concept Erasure for Multimodal Similarity Models},
  pdfauthor={Saar Cohen and Michael J. Wooldridge},pdfsubject={},pdfkeywords={concept erasure, linear guardedness, multimodal models, retrieval}}
\input{preamble}

\newcommand{\ImpactBreak}{}% page break before the impact statement
\newcommand{\AppendixLayout}{}% one-column appendix
\newcommand{\ByLayout}[2]{#2}% second form in this layout, first in the other
\newcommand{\HeadPair}[2]{\twoline{#1}{#2}}% two-part column header on two lines
\newcommand{\ValueCI}[2]{\stackci{#1}{#2}}% interval set below its value
\newcolumntype{F}{>{\raggedright\arraybackslash\hangindent=0.8em}p{1.75in}}% first column of wide tables
\newcommand{\PaperBibliography}{\setlength{\bibsep}{7pt plus 2pt minus 1pt}\bibliographystyle{plainnat}\bibliography{references}}

\title{Coordinated Concept Erasure for Multimodal Similarity Models}
\author{%
  Saar Cohen and Michael J.~Wooldridge\\[0.45em]
  \small Department of Computer Science, University of Oxford, UK\\[0.3em]
  \small\href{mailto:saar.cohen@cs.ox.ac.uk}{\texttt{saar.cohen@cs.ox.ac.uk}}\qquad
  \small\href{mailto:michael.wooldridge@cs.ox.ac.uk}{\texttt{michael.wooldridge@cs.ox.ac.uk}}}
\date{}

\begin{document}
\maketitle

\input{body}

\end{document}

%% file: preamble.tex
\usepackage{amsmath,amssymb,amsthm,mathtools}
\usepackage{booktabs,multirow}
\usepackage{graphicx}
\usepackage{xcolor}
\usepackage{enumitem}
\usepackage{tikz}
\usetikzlibrary{arrows.meta,positioning,calc,fit,shapes.geometric}
\usepackage{xspace}
\usepackage{microtype}
\usepackage{hyphenat}
\usepackage{etoolbox}
\ifdefined\newcounteralias
  \theoremstyle{plain}
  \newtheorem{theorem}{Theorem}[section]
  \newtheorem{proposition}[theorem]{Proposition}
  \newtheorem{corollary}[theorem]{Corollary}
  \newtheorem{lemma}[theorem]{Lemma}
  \newtheorem{conjecture}[theorem]{Conjecture}
  \theoremstyle{definition}
  \newtheorem{definition}[theorem]{Definition}
  \newtheorem{remark}[theorem]{Remark}
  \newtheorem{example}[theorem]{Example}
  \theoremstyle{plain}
  \usepackage{thmtools}
  \usepackage{thm-restate}
\else
  \usepackage{thmtools}
  \usepackage{thm-restate}
  \declaretheorem[name=Theorem,numberwithin=section]{theorem}
  \declaretheorem[name=Proposition,sibling=theorem]{proposition}
  \declaretheorem[name=Corollary,sibling=theorem]{corollary}
  \declaretheorem[name=Lemma,sibling=theorem]{lemma}
  
  \declaretheorem[name=Definition,sibling=theorem,style=definition]{definition}
  
  \declaretheorem[name=Example,sibling=theorem,style=definition]{example}
\fi
\newcommand{\R}{\mathbb{R}}
\newcommand{\E}{\mathbb{E}}
\newcommand{\Cov}{\operatorname{Cov}}
\newcommand{\tr}{\operatorname{tr}}
\newcommand{\rank}{\operatorname{rank}}
\newcommand{\col}{\operatorname{col}}
\newcommand{\vecop}{\operatorname{vec}}
\newcommand{\diag}{\operatorname{diag}}
\newcommand{\pinv}{^{+}}
\newcommand{\T}{^{\top}}
\newcommand{\fro}[1]{\lVert #1\rVert_F}
\newcommand{\norm}[1]{\lVert #1\rVert}
\newcommand{\ip}[2]{\langle #1,#2\rangle}
\newcommand{\Nset}{\mathcal{N}}        %
\newcommand{\Aset}{\mathcal{A}}        %
\newcommand{\G}{\mathcal{G}}           %
\newcommand{\Dep}{\mathfrak{D}}         %

\newcommand{\Dcal}{\mathcal{D}}
\newcommand{\Ht}{\widetilde H}

\newcommand{\Gm}{\mathsf{G}}
\newcommand{\Var}{\operatorname{Var}}

\newcommand{\level}[1]{}
\usepackage{longtable}
\definecolor{cvprblue}{rgb}{0.21,0.49,0.74}
\usepackage{colortbl}
\definecolor{oursgray}{gray}{0.94}

\usepackage[capitalize,nameinlink]{cleveref}
\makeatletter
\@for\thmanchor@env:=theorem,proposition,corollary,lemma,conjecture,definition,remark,example\do{%
  \expandafter\def\csname theH\thmanchor@env\endcsname{\thesection.\arabic{theorem}}}
\makeatother
\crefname{app}{Appendix}{Appendices}
\crefname{conjecture}{Conjecture}{Conjectures}

\newcommand{\stackci}[2]{\begin{tabular}[t]{@{}c@{}}#1\\{\scriptsize#2}\end{tabular}}
\newcommand{\twoline}[2]{\begin{tabular}[b]{@{}c@{}}#1\\#2\end{tabular}}
\newcommand{\twolinet}[2]{\begin{tabular}[t]{@{}c@{}}#1\\#2\end{tabular}}
\newcommand{\twolinel}[2]{\begin{tabular}[t]{@{}l@{}}#1\\#2\end{tabular}}

%% file: body.tex
\begin{abstract}
Removing correlations with an unwanted attribute from image and text embeddings can alter the similarities used for retrieval. Minimizing changes to each embedding separately need not preserve their similarity. We therefore choose the edits jointly while requiring zero covariance with the attribute labels in each modality. For bilinear similarities such as dot products, we characterize the score matrices attainable under these constraints, allowing convex score-based objectives to be optimized directly in common dot-product models. We show that separate minimum-change erasure minimizes squared score change on independent pairs, derive when dependence permits improvement on matched pairs, and give conditions for attaining the separate score optima with shared edits across several modalities. In cosine retrieval on the COCO image--text dataset, we jointly erase associations with twelve groups of object categories. We measure recall at rank one, the fraction of queries with a correct match ranked first. Our edit penalizes changes in relative candidate scores and recovers $17$--$70\%$ of the recall lost to separate erasure, with comparable residual concept covariance on new images. In an audio--video--text model, shared edits nearly halve the total mean squared score change of separate erasure.
\end{abstract}

\section{Introduction}\label{sec:intro}
Two-tower vision--language models such as CLIP \citep{radford2021clip}, ALIGN \citep{jia2021align} and SigLIP \citep{zhai2023siglip} encode images and text separately and compare their embeddings through a similarity function. In image retrieval, the candidate images form a gallery that is embedded and indexed once, before a text query arrives. The embeddings may, however, encode attributes that the retrieval system should not use. A search for ``a photo of a doctor'' may be influenced by perceived gender even when the query does not specify it. We seek to reduce such associations without needlessly altering the similarities.

Rather than retrain the encoders, we edit their embeddings to remove correlations with labels encoding the attribute. We call the attribute of interest the concept. For a binary label with both groups present, erasure makes the mean edited embedding equal across groups. Requiring zero covariance with every indicator encoding the concept is known as \emph{linear guardedness} \citep{belrose2023leace}. LEAst-squares Concept Erasure (LEACE) \citep{belrose2023leace} achieves it while minimizing the expected squared change to the embeddings, which we call \emph{distortion}; Simultaneous Projection for LINear concept removal and Covariance prEservation (SPLINCE) \citep{holstege2025splince} additionally keeps covariance with task labels unchanged when feasible.

These methods can be applied to each modality separately, but a small change to each embedding need not imply a small change in their similarity. An edit to the text embedding could compensate for changes to the image embedding without violating either covariance constraint. We therefore choose the edits from paired data but apply each to its own modality, so the gallery can still be indexed separately.

\noindent\textbf{Our contributions.} Choosing the two edits jointly is generally nonconvex. For a bilinear similarity, such as a dot product, the two edits and the original similarity matrix combine into a single matrix that determines every edited score. We call this the effective score matrix and characterize which such matrices can be realized under the two covariance constraints (\Cref{thm:lifting}). Its rank cannot exceed that of the original similarity matrix. For the dot products of CLIP and SigLIP, this is no further restriction, so we can optimize convex objectives directly over the attainable matrices. Under the conditions of \Cref{thm:onesided}, using LEACE for the image edit leaves the set of attainable scores unchanged and does not restrict objectives that depend only on scores.

The benefit of coordination depends on how embeddings are paired. Separate LEACE edits minimize squared score change on independent pairs, but dependence between matched pairs can permit improvement; we derive a necessary and sufficient condition and quantify the gain when the rank restriction is inactive (\Cref{thm:pairing,thm:gain}). Since retrieval orders candidates by score, we develop two guarded edits: the \emph{score-preserving} edit penalizes squared score changes, and the \emph{ranking-preserving} edit penalizes changes in the softmax distribution of candidate scores, obtained by exponentiating and normalizing scaled scores (\Cref{sec:ranking,sec:method}). When a modality is scored against several others, its edit must serve all of them. We show when shared edits attain the separate score optima on interaction graphs in which one central modality is compared with the others, and give a lower bound and an algorithm that updates one modality at a time for general graphs (\Cref{sec:graph}).

On Flickr30k \citep{young2014flickr,plummer2017entities}, we erase perceived gender, animal presence and the types of phrases annotated in the captions from CLIP and SigLIP embeddings. We measure Recall@1, the fraction of queries with a correct match ranked first. When edited embeddings are compared by their dot products, both edits recover part of the recall lost to LEACE, gaining $0.41$--$5.48$ percentage points in both directions (all 24 gains significant after Holm's correction for multiple comparisons; \Cref{sec:flickr}).

Retrieval commonly uses cosine similarity, which compares embeddings normalized to unit length after editing. On new COCO images \citep{lin2014coco}, our ranking-preserving edit recovers $17$--$70\%$ of the Recall@1 lost to LEACE when jointly erasing indicators for twelve groups of object categories, gaining $0.8$--$8.2$ percentage points while meeting the prespecified leakage limits. For person and animal presence, whose erasure costs little accuracy, no gain is significant. On SigLIP embeddings of Open Images \citep{kuznetsova2020openimages}, the same edit recovers $27$ and $35\%$ of LEACE's loss for the vegetation and person-with-vegetation concepts, gaining $0.8$ and $2.1$ points (\Cref{sec:cosine-cap}). On the MSR-VTT video--text dataset \citep{xu2016msrvtt}, shared edits for the audio--video--text model PE-AV \citep{vyas2025peav} nearly halve the summed mean squared score changes on matched and independent pairs relative to LEACE, but averaging edits fitted separately for each pair is similarly effective.

\section{Related Work}\label{sec:related}
\noindent\textbf{Linear concept erasure.}
Iterative nullspace projection (INLP) \citep{ravfogel2020inlp}, relaxed linear adversarial concept erasure (RLACE)
\citep{ravfogel2022rlace} and cross-covariance projection methods
\citep{shao2023sal,haghighatkhah2022mp} aim to reduce linear concept information. Like LEACE, we retain linear
guardedness in each modality but optimize changes in the scores or ranking distributions computed by a fixed multimodal model.
Linear guardedness need not prevent nonlinear recovery \citep{ravfogel2022kernel,ravfogel2023loglinear}.
Higher-moment and distributional methods target stronger guarantees
\citep{quirke2025qleace,akbari2025obliviator,simai2026principled}. Soft debiasing of word
embeddings \citep{bolukbasi2016man} also preserves inner products through a product matrix, but in one embedding space and without exact cross-covariance erasure.

\noindent\textbf{Multimodal debiasing.}
Several methods already edit both modalities. FairerCLIP \citep{dehdashtian2024fairerclip} learns kernel maps that also encourage dependence between the edited embeddings. \citet{zhang2025joint} train a debiasing map jointly on images and text and keep the text-to-image similarity distributions close to the original ones. \citet{lian2026closed} derive closed-form edits and bound the change in similarity by the changes of individual embeddings. We instead require zero concept covariance in each modality, characterize the attainable scores and establish when shared edits attain the separate score optima. Other approaches target attribute directions or group-level similarities \citep{chuang2023debiasing,luo2024fairclip}.

\noindent\textbf{Optimization.}
Our proofs use restricted least squares \citep{raomitra1971ginverse} and projections under Kronecker-structured metrics \citep{potthoff1964growth}.
Our optimization problems couple the edits across modalities (see also Appendix~\ref{app:related}).

\section{Preliminaries}\label{sec:prelim}\label{sec:twotower}

\noindent\textbf{Representations, concepts and guarded edits.}
A representation is a random vector $X\in\R^d$ with mean $\mu$ and covariance $\Sigma$, such as an image or caption embedding. The concept is a random vector $Z\in\R^p$: a binary indicator, a one-hot encoding of a
categorical attribute, or several indicators. We measure association with the concept by the cross-covariance $C=\Cov(X,Z)\in\R^{d\times p}$. For a binary indicator with both groups present, $C$ is proportional to the difference between the two group means. The concept subspace $\col(C)$ is the span of the columns of $C$. We assume $\Sigma\succ0$; singular covariances are handled on their support (Appendix~\ref{app:prelim}). An affine edit multiplies the centred embedding by a matrix and adds an offset: $x\mapsto A(x-\mu)+\mu+b$. The edit is guarded exactly when $A$ maps the concept subspace to zero, i.e., $\Cov(AX,Z)=AC=0$. The offset does not affect this constraint. For a binary or one-hot concept, no affine predictor then attains lower expected convex prediction loss
than the best constant predictor \citep{belrose2023leace}. This concerns the expected loss,
not classification accuracy, and for several indicators, it does not cover their joint configuration
(Appendix~\ref{app:prelim}). For modality $i\in\{1,2\}$, write $X_i$ for its embedding, $\mu_i$ for its mean, $\Sigma_{ii}=\Cov(X_i,X_i)$ and $C_i=\Cov(X_i,Z)$. Let $\Pi_i$ denote its LEACE map (Figure~\ref{fig:concept}).

\noindent\textbf{The minimum-distortion eraser.}
For mean-preserving guarded edits ($b=0$), distortion $\Dcal(A)=\E\norm{(A-I)(X-\mu)}_M^2$, with
$\norm{v}_M^2=v\T Mv$ and $M\succeq0$, is minimized by
\begin{equation}\label{eq:leace}
\Pi \;=\; I-C\,(C\T\Sigma^{-1}C)\pinv C\T\Sigma^{-1},
\end{equation}
the LEACE projector \citep{belrose2023leace}, where $+$ denotes the Moore--Penrose pseudoinverse. LEACE is the unique minimizer for $M\succ0$ and remains a minimizer for $M\succeq0$. An offset $b$ adds $\norm b_M^2$ to the distortion.
Whitening, i.e., transforming the representation to $\Sigma^{-1/2}(X-\mu)$, gives identity covariance. In these coordinates, LEACE projects orthogonally away from $\col(\Sigma^{-1/2}C)$, the whitened concept subspace. SPLINCE
\citep{holstege2025splince}, a per-modality baseline below, adds the constraint $AS=S$ for the cross-covariance $S$
with a task label, when $\col(C)\cap\col(S)=\{0\}$.

\noindent\textbf{Scope of the guarantee.}
Linear guardedness holds on the distribution used to compute $C$. We measure residual concept covariance on
new data as \emph{held-out leakage}. Guardedness in each modality separately, which we call marginal guardedness, also gives zero concept covariance for their concatenation, but implies neither
independence nor protection against nonlinear predictors of the pair (\Cref{sec:method}).

\noindent\textbf{Two-tower models.}
A two-tower model has a separate encoder for each modality and combines their outputs only through a similarity function. Let $x_1\in\R^{d_1}$ be a text embedding and $x_2\in\R^{d_2}$ an image embedding. We consider a fixed bilinear similarity $s(x_1,x_2)=x_1\T Hx_2$, where $H\in\R^{d_1\times d_2}$. CLIP and SigLIP use dot products of unit-length encoder outputs, so $H=I$; a common positive scale and additive bias do not change the ranking.

To erase the concept $Z$ from both modalities, we apply a linear edit $x_i\mapsto P_ix_i$ to each embedding, with $P_i\in\R^{d_i\times d_i}$ and $P_iC_i=0$. The edited similarity is therefore $x_1\T P_1\T HP_2x_2$. Although we choose the edits jointly, each acts on its own modality, allowing images to be indexed before a query arrives (Appendix~\ref{app:ext-twotower}). A map acting on the concatenated embeddings can reduce distortion but generally requires both embeddings at once (\Cref{prop:locality}). For the linear analysis, we centre the embeddings; affine edits below also account for their means.

A retrieval system compares a query with its match and with other candidates. To specify which scores to preserve, we use a
\emph{pairing distribution} $\pi$ over $(X_1,X_2)$, such as matched pairs, independent draws from the two marginals, or a mixture. Write $K=P_1\T HP_2-H$ for the change in the matrix defining the similarity. The expected squared change in scores, which we call the \emph{score loss}, is
\begin{equation}\label{eq:scoreloss}
q_\pi(K)=\E_\pi[(X_1\T KX_2)^2].
\end{equation}
Let $\vecop$ stack matrix columns and $\otimes$ denote the Kronecker product. The loss is a quadratic form in the entries of $K$, namely $\vecop(K)\T\G_\pi\vecop(K)$. The \emph{pairing operator} $\G_\pi=\E_\pi[X_2X_2\T\otimes X_1X_1\T]$, assumed finite, captures the mixed fourth moments of the two embeddings. For centred independent pairs, it is the Kronecker product of the marginal covariances.

\section{Coordinated Erasure for Two-Tower Models}\label{sec:bilinear}

We characterize attainable scores (\Cref{sec:lifting}), then use the pairing distribution to determine when separate erasure is optimal (\Cref{sec:pairing,sec:gain}). We also study ranking objectives (\Cref{sec:ranking}).

\subsection{Reachable score matrices}\label{sec:lifting}

The score loss \eqref{eq:scoreloss} is generally nonconvex in the pair $(P_1,P_2)$, but depends on the edits only through the
\emph{effective score matrix} $N=P_1\T HP_2$. Both edits are guarded, so every reachable $N$ satisfies $C_1\T N=0$ and $NC_2=0$ and lies in the \emph{guarded score subspace}
\[
\Nset=\{N\in\R^{d_1\times d_2}:\ C_1\T N=0,\ NC_2=0\}.
\]
Every product $P_1\T HP_2$ has rank at most $\rank H$. The next theorem shows that these conditions are sufficient.
\begin{restatable}[Reachable score matrices\level{A}]{theorem}{rthmlifting}\label{thm:lifting}
Let $H\in\R^{d_1\times d_2}$ have rank $r$. Then
\ByLayout{\[
\begin{aligned}
\Aset_H&=\{P_1\T HP_2:P_iC_i=0\}\\
&=\{N\in\Nset:\rank N\le r\}.
\end{aligned}
\]}{\[
\Aset_H=\{P_1\T HP_2:P_iC_i=0\}=\{N\in\Nset:\rank N\le r\}.
\]}
For any pairing distribution with finite $q_\pi$, the infimum over guarded edit pairs equals the infimum of
$q_\pi(N-H)$ over $\Aset_H$. If $r\ge\min(d_1-\rank C_1,d_2-\rank C_2)$, the rank constraint is vacuous and
the resulting convex quadratic program over $\Nset$ attains its minimum. If $d_1=d_2$ and $H$ is invertible, every $N\in\Nset$ is realized by
$P_2=\Pi_2$ and $P_1=(NH^{-1})\T$.
\end{restatable}
\noindent\textit{Proof sketch.} Guardedness and $\rank H=r$ give the stated constraints on every reachable
$N$. Conversely, factor any such $N$ into at most $r$ rank-one terms with left and right factors in
$\ker C_1\T$ and $\ker C_2\T$. Factoring $H$ lets us construct guarded edits realizing $N$ (Appendix~\ref{app:proof-thm-lifting}).\hfill\qed

For CLIP and SigLIP ($H=I$), we can optimize the score loss over $\Nset$. Dropping an active rank constraint gives a convex relaxation whose minimum is a lower bound; its minimizer need not be realizable. This covers convex score objectives but generally not distortion penalties (\Cref{thm:convexlift}).

\subsection{Independent pairs}\label{sec:pairing}

We first consider independent pairs, such as a query and a random image. After centring, $\G_\pi=\Sigma_{22}\otimes\Sigma_{11}$, so the score loss is $\fro{\Sigma_{11}^{1/2}(N-H)\Sigma_{22}^{1/2}}^2$. In whitened coordinates, this is the squared Frobenius distance between the transformed score matrices, the sum of squared entrywise differences. Separate LEACE edits minimize it by projecting out the whitened concept directions on both sides. 
\begin{restatable}[Independent pairs: separate LEACE edits are globally optimal\level{A}]{theorem}{rthmpairing}\label{thm:pairing}
Let $\pi$ be the product of the two data marginals (independent pairs), with
$\Sigma_{ii}\succ0$. Consider affine guarded edits $\widetilde X_i=A_i(X_i-\mu_i)+\mu_i+b_i$ with $A_iC_i=0$,
score $x_1\T Hx_2$ on the uncentred vectors (any $H$), and the objective
\ByLayout{\begin{align*}
J={}&\E_\pi\big[(\widetilde X_1\T H\widetilde X_2-X_1\T HX_2)^2\big]\\
&+\sum_{i=1}^2\lambda_i\E\norm{\widetilde X_i-X_i}_{M_i}^2,
\end{align*}}{\[
J=\E_\pi\big[(\widetilde X_1\T H\widetilde X_2-X_1\T HX_2)^2\big]+\sum_{i=1}^2\lambda_i\E\norm{\widetilde X_i-X_i}_{M_i}^2,
\]}
where $\lambda_i\ge0$ and $M_i\succeq0$. Then per-modality affine LEACE ($A_i=\Pi_i$, $b_i=0$) is a
global minimizer of this nonconvex problem. The optimal effective score matrix, with a constant coordinate appended to each embedding, is unique; for $\lambda_i=0$, the pair of edits realizing it need not be. The pair is the unique global minimizer if
$\lambda_i>0$ and $M_i\succ0$. The theorem makes no claim about retrieval accuracy, candidate score differences or matched pairs.
\end{restatable}
\noindent\textit{Proof sketch.} By the projection argument above, separate LEACE edits attain the minimum score loss for linear edits. The same argument applies to
affine edits after appending a constant coordinate; each LEACE map also minimizes its own distortion. See Appendix~\ref{app:proof-thm-pairing}.\hfill\qed

The minimum score loss has a closed form. For fixed subspace dimensions and an orthogonal similarity matrix in whitened coordinates, it grows as the concept subspaces become less aligned after mapping one through the similarity matrix (\Cref{thm:price}).

\subsection{Matched pairs}\label{sec:gain}

Matched pairs can be dependent, so LEACE need not minimize their score loss. Let $\pi$ have the centred data marginals and finite mixed fourth moments, and define
$\Dep_\pi=\G_\pi-\Sigma_{22}\otimes\Sigma_{11}$ and $K_L=\Pi_1\T H\Pi_2-H$. Here $\Dep_\pi$ measures the effect of dependence on the score-loss operator, and $K_L$ is the change in the score matrix under LEACE. For $\dim\Nset>0$, let $V$ have orthonormal columns spanning $\vecop(\Nset)$ and set
\[
A_\Nset=V\T\G_\pi V,\qquad g=V\T\Dep_\pi\vecop(K_L).
\]
In coordinates on $\Nset$, $A_\Nset$ is half the Hessian and $g$ is half the gradient at the score matrix $\Pi_1\T H\Pi_2$, ignoring the rank constraint. Let $E_i=I-C_iC_i\pinv$ project orthogonally onto $\ker C_i\T$, and let $\mathrm{mat}$ invert $\vecop$. The next theorem gives the improvement $\Delta=q_\pi(K_L)-\min_{N\in\Nset}q_\pi(N-H)$.
\begin{restatable}[Improvement over separate LEACE edits\level{A}]{theorem}{rthmgain}\label{thm:gain}
Under the preceding setup, suppose $A_\Nset$ is positive definite. Then $g=V\T\G_\pi\vecop(K_L)$ and $\Delta=g\T A_\Nset^{-1}g$, with lower bound $\norm g^2/\lambda_{\max}(A_\Nset)$ and upper bound $\norm g^2/\lambda_{\min}(A_\Nset)$. Thus $\Delta>0$ if and only if $g\ne0$, or equivalently $E_1\,\mathrm{mat}(\Dep_\pi\vecop K_L)\,E_2\ne0$. When the rank constraint in \Cref{thm:lifting} is vacuous, $\Delta$ is also the improvement over LEACE among all guarded edit pairs.
\end{restatable}
\noindent\textit{Proof sketch.} Write the guarded score correction as $\mathrm{mat}(Vu)$. By \Cref{thm:pairing}, the independent-pair gradient projected onto $\Nset$ vanishes at $N=\Pi_1\T H\Pi_2$. Thus the loss change is $2g\T u+u\T A_\Nset u$. Positive definiteness gives the minimizer $u=-A_\Nset^{-1}g$ and the gain (Appendix~\ref{app:proof-thm-gain}).\hfill\qed

Dependence alone does not ensure improvement: the projected gradient $g$ must be nonzero. If the rank constraint is vacuous, some guarded score change then reduces the loss. For jointly Gaussian embeddings, their cross-covariance determines $\Dep_\pi$ given the marginals (\Cref{cor:gaussian-gain}).

\subsection{Ranking distributions}\label{sec:ranking}

Squared score loss penalizes a common shift of all candidate scores, even though their ranking is unchanged.
For $m$ candidate scores $s\in\R^m$ and their edited values $s'$ and inverse temperature $\tau>0$, we compare the softmax distributions
$p=\mathrm{softmax}(\tau s)$ and $p'=\mathrm{softmax}(\tau s')$. Their Kullback--Leibler divergence
$\mathrm{KL}(p\|p')$ is convex in $s'$ and invariant to common shifts. For small score changes, its quadratic approximation,
$\frac{\tau^2}{2}\mathrm{Var}_{j\sim p}(s'_j-s_j)$, measures changes relative to their weighted mean, giving most weight to candidates the original model ranks highly
(\Cref{prop:klbregman}). Neither loss directly measures retrieval success; Appendix~\ref{app:proof-prop-stability} relates score and probability changes to ranking stability.

When the rank constraint of \Cref{thm:lifting} is vacuous, minimizing this divergence over reachable score matrices is convex. Suppose candidates are drawn independently from their marginal, independently of the query. If we divide the expected divergence by $\tau^2$ and add fixed positive-weight quadratic distortion penalties with positive-definite metrics, the optimal affine edits converge to LEACE as $\tau\to0$. For centred linear edits under the same rank bound, LEACE minimizes the score-only ranking objective at finite $\tau$ exactly when its projected gradient vanishes (\Cref{thm:temperature,prop:rank-departure}). These results do not cover batches constructed to contain matched items.
We use CLIP's learned score multiplier for $\tau$; for SigLIP, the softmax is a ranking surrogate (Appendix~\ref{app:hyperparams}).

\section{Computing the Coordinated Edits}\label{sec:method}

For the score- and ranking-preserving edits, we hold the image's LEACE map fixed and optimize only the text edit. Here, gallery and query refer to the fixed and optimized sides, not necessarily to retrieval roles. The next theorem states when this retains all attainable score matrices. Squared score loss and ranking divergence are convex in the query parameters with the gallery fixed. A positive weight on a positive-definite distortion metric makes the minimizer unique under the assumptions of \Cref{prop:onesided-regularized,prop:rankconvex}.

\noindent\textbf{Erasing the gallery once.}
For affine edits, we append a constant coordinate, forming homogeneous vectors $\hat X_i=(X_i-\mu_i,1)$, with maps
$\widetilde A_i=[A_i,\mu_i+b_i]$ and concept covariances $\widehat C_i=[C_i;0]$. The effective score matrix
is $\widehat N=\widetilde A_1\T H\widetilde A_2$. Let $\widehat\Nset$ be the subspace defined by
$\widehat C_1\T\widehat N=0$ and $\widehat N\widehat C_2=0$.

\begin{restatable}[One-sided realization\level{A}]{theorem}{rthmonesided}\label{thm:onesided}
Let $d_1=d_2$, $H$ be invertible and the relevant score moments be finite. For centred linear edits, every $N\in\Nset$ can be realized with
$P_2=\Pi_2$. For affine edits, every $\widehat N\in\widehat\Nset$ can be realized with
$\widetilde A_2=[\Pi_2,\mu_2]$ if $\mu_2\notin\mathrm{range}(\Pi_2)$.
Under the respective realization conditions above, using LEACE for the gallery and optimizing the query attains the minimum score loss over all guarded pairs, and
among score-optimal pairs it minimizes gallery distortion for every $M_2\succeq0$.
\end{restatable}
\noindent\textit{Proof sketch.} In the centred case, $\mathrm{row}(\Pi_2)=\ker C_2\T$.
The affine mean condition gives $\mathrm{row}([\Pi_2,\mu_2])=\ker\widehat C_2\T$.
For the fixed gallery matrix $G$ (either $\Pi_2$ or $[\Pi_2,\mu_2]$) and a guarded score matrix $N$ in the
corresponding coordinates, the query map $(NG\pinv H^{-1})\T$ is guarded and realizes $N$.
LEACE minimizes gallery distortion (Appendix~\ref{app:proof-thm-onesided}).\hfill\qed

For affine edits, the mean condition is equivalent to a nonzero constant term $(I-\Pi_2)\mu_2$ in the map $x\mapsto\Pi_2x+(I-\Pi_2)\mu_2$. It held in the settings checked in Appendix~\ref{sec:onesided}.  The mean condition is needed for full attainability, not convexity. The query edit may need more distortion than in a jointly optimized pair; \Cref{prop:onesided-regularized} bounds the resulting increase in the two-sided regularized objective.

\noindent\textbf{Solvers.}
The \emph{score-preserving} edit minimizes the empirical score loss over an equal mixture of matched and independent
pairs, plus a distortion penalty $\lambda\Dcal_1$. We solve this convex problem iteratively, without a certified bound on the objective gap (Appendix~\ref{sec:solvers}). The \emph{ranking-preserving} edit minimizes
the divergence of \Cref{sec:ranking} plus a query-distortion penalty. Each batch contains about $1{,}000$ matched pairs, and each item is compared with all candidates of the other modality. A final projection enforces the empirical constraint to machine precision; the convex objective is minimized only approximately (\Cref{prop:rankconvex}).

\noindent\textbf{Score-concept guard and normalization.}
Marginal guardedness does not constrain the covariance of the edited similarity score with the concept. The \emph{score-concept guard} requires the matched-pair score to be uncorrelated with every concept component; with the gallery fixed, it adds
one linear constraint per component (\Cref{prop:scoreguard}). It implies neither independence of the score and the concept nor control of other functions of the pair. Normalizing a nonzero query alone preserves its ranking but can reintroduce concept covariance (\Cref{prop:norm}). We report raw scores, computed without renormalizing the edited embeddings, separately from cosine scores; the bilinear theory concerns raw scores. With a fixed LEACE-edited and normalized gallery, the order of candidates for a nonzero edited query is determined by scores linear in the query edit. The \emph{normalized-gallery} edit penalizes squared changes in relevant--irrelevant score differences (margins) using the unnormalized edited query, plus squared deviations from the LEACE-edited query. We fit this convex objective separately for each retrieval direction; it does not maximize recall itself (\Cref{prop:normalized-gallery}).

The distortion penalty also matters because the population concept covariance $C$ is known only through a finite-sample estimate $C_{\rm fit}$. If $AC_{\rm fit}=0$, then $AC=A(C-C_{\rm fit})$ (\Cref{lem:residual}). Under the assumptions of \Cref{thm:finite,prop:budget}, the penalty limits amplification of this error but does not guarantee held-out guardedness.

\noindent\textbf{Joint concept recovery.}
If $U,V$ are independent uniform random signs and $Z=UV$, each sign is uncorrelated with $Z$ but their product determines it. Bilinear probes, classifiers on a learned bilinear function of the two embeddings, can use such products. Requiring zero concept covariance for every bilinear function strengthens the score-concept guard and adds linear constraints to the query edit with a fixed gallery, potentially restricting its rank (\Cref{prop:bilincov,prop:bilinear-rank}). Differences in covariance between concept groups can still permit recovery (\Cref{prop:alignment}; Appendix~\ref{app:guard-hierarchy}).

\section{Shared Edits on Interaction Graphs}\label{sec:graph}

The audio--video--text model PE-AV \citep{vyas2025peav} compares each modality with the other two. We represent such comparisons by an undirected \emph{interaction graph} with vertex set $\mathcal V$ and edge set $\mathcal E$: each vertex is a modality, and each edge is a scored pair of distinct modalities. \Cref{fig:graphs} in Appendix~\ref{app:ext-graph} shows examples. An edge $e=(i,j)$, written in a fixed order, has a similarity matrix $H_e\in\R^{d_i\times d_j}$ and a pairing distribution $\pi_e$. All edges at vertex $i$ share a single edit $P_i$ with $P_iC_i=0$. For centred linear edits, let $q_e=q_{\pi_e}$ be the score loss \eqref{eq:scoreloss}, $\ell_e=q_e(P_i\T H_eP_j-H_e)$ its value after editing, and $\Nset_e=\{N:C_i\T N=0,\ NC_j=0\}$ the guarded score subspace. We weight edge losses by $w_e>0$ and modality distortions by $\lambda_i\ge0$. With $\widetilde X_i=P_iX_i$, let $\Dcal_i=\E\norm{\widetilde X_i-X_i}_{M_i}^2$ for $M_i\succeq0$. We minimize
\[
J=\sum_{e\in\mathcal E} w_e\ell_e+\sum_{i\in\mathcal V}\lambda_i\Dcal_i.
\]
We assume finite score moments and common modality marginals across incident edges and distortions.
An edit that compensates along one edge can change the scores along the others, so individual edge optima need not be jointly attainable. Their weighted relaxed minima give the score-only lower
bound $L=\sum_e w_e\min_{N\in\Nset_e}q_e(N-H_e)$. A star has one central vertex, called the hub, joined to all other vertices, called leaves, with no edges between leaves;
a star forest is a disjoint union of stars. The next theorem gives conditions for attaining $L$ and a lower bound for $J$.

\begin{restatable}[Shared edits on interaction graphs\level{A}]{theorem}{rthmgraph}\label{thm:graph}
Under this setup, for centred linear guarded edits, if every edge uses product pairing, separate LEACE edits minimize $J$,
uniquely if all $\lambda_i>0$, $M_i\succ0$ and the covariances are positive definite. On a star forest
with square invertible $H_e$, using LEACE for each hub and optimizing each leaf attains the score-only
minimum $L$ even for dependent pairings.

On any graph, $J\ge L+\sum_i\lambda_i\Dcal_i(\Pi_i)$. With all other edits fixed, minimizing $J$ over
one guarded edit is a convex quadratic problem; exact block minimization cannot increase $J$.
\end{restatable}
\noindent\textit{Proof sketch.} Under product pairing, separate LEACE edits minimize each edge loss and each distortion. On a centred star, each leaf can realize its edge optimum by \Cref{thm:onesided}, with the hub's LEACE map held fixed, transposing the edge if needed. Summing the edge and distortion minima gives the lower bound.
With all but one edit fixed, each incident score is linear in that edit.
See Appendix~\ref{app:proof-thm-graph}.\hfill\qed

The product-pair result extends to affine edits by \Cref{thm:pairing}. For square invertible edge matrices, the score-only star result also extends to affine edits if each hub satisfies the mean condition of Theorem~\ref{thm:onesided}. For general graphs, we initialize each edit with its LEACE map, then optimize one edit at a time while holding the others fixed. The gap to the regularized lower bound gives an upper bound on suboptimality. On synthetic score-loss triangles, the gap to the score-only lower bound was below $1\%$ of that bound (Appendix~\ref{app:synthetic}).
Even population edge optima can be incompatible on a triangle; a general characterization beyond star forests remains open (Appendix~\ref{app:ext-graph}).

\section{Experiments}\label{sec:experiments}

We test retrieval, shared edits across three modalities, and concept recovery on new data (\Cref{sec:rq1,sec:rq2,sec:flickr,sec:cosine-cap,sec:exp-three,sec:rq3,sec:rq4}).

\subsection{Setup}\label{sec:setup}

\begin{table*}[t]
\centering\footnotesize
\setlength{\tabcolsep}{3pt}
\begin{tabular}{@{}llcc>{\columncolor{oursgray}}c>{\columncolor{oursgray}}c>{\columncolor{oursgray}}c>{\columncolor{oursgray}}c>{\columncolor{oursgray}}c>{\columncolor{oursgray}}c@{}}
\toprule
& & \multicolumn{2}{c}{LEACE vs.\ unedited} & \multicolumn{3}{c}{Coordinated (score) vs.\ LEACE} & \multicolumn{3}{c}{Coordinated (rank) vs.\ LEACE}\\
\cmidrule(lr){3-4}\cmidrule(lr){5-7}\cmidrule(l){8-10}
model & concept & T2I & I2T & $\Delta$T2I & $\Delta$I2T & leak & $\Delta$T2I & $\Delta$I2T & leak\\
\midrule
CLIP & gender & $-2.85$ & $-3.34$ & \stackci{$+1.51$$^{\dagger}$}{[1.2,\,1.8]} & \stackci{$+1.76$$^{\dagger}$}{[1.1,\,2.4]} & 1.05 & \stackci{$+1.78$$^{\dagger}$}{[1.5,\,2.1]} & \stackci{$+2.08$$^{\dagger}$}{[1.4,\,2.8]} & 1.03\\
CLIP & animals & $-1.26$ & $-2.24$ & \stackci{$+1.00$$^{\dagger}$}{[0.7,\,1.3]} & \stackci{$+1.40$$^{\dagger}$}{[0.7,\,2.1]} & 1.07 & \stackci{$+0.41$$^{\dagger}$}{[0.1,\,0.7]} & \stackci{$+1.08$$^{\dagger}$}{[0.3,\,1.8]} & 1.13\\
CLIP & types & $-6.11$ & $-9.30$ & \stackci{$+4.12$$^{\dagger}$}{[3.7,\,4.6]} & \stackci{$+4.34$$^{\dagger}$}{[3.3,\,5.3]} & 1.16 & \stackci{$+4.19$$^{\dagger}$}{[3.7,\,4.7]} & \stackci{$+5.10$$^{\dagger}$}{[4.0,\,6.1]} & 1.16\\
\midrule
SigLIP & gender & $-2.90$ & $-3.40$ & \stackci{$+1.28$$^{\dagger}$}{[1.0,\,1.5]} & \stackci{$+1.32$$^{\dagger}$}{[0.7,\,1.9]} & 1.04 & \stackci{$+1.37$$^{\dagger}$}{[1.1,\,1.7]} & \stackci{$+1.52$$^{\dagger}$}{[0.9,\,2.2]} & 1.07\\
SigLIP & animals & $-1.58$ & $-2.06$ & \stackci{$+1.16$$^{\dagger}$}{[0.9,\,1.5]} & \stackci{$+1.16$$^{\dagger}$}{[0.5,\,1.8]} & 1.08 & \stackci{$+1.25$$^{\dagger}$}{[0.9,\,1.6]} & \stackci{$+0.96$$^{\dagger}$}{[0.3,\,1.6]} & 1.09\\
SigLIP & types & $-8.39$ & $-9.42$ & \stackci{$+3.91$$^{\dagger}$}{[3.5,\,4.4]} & \stackci{$+5.38$$^{\dagger}$}{[4.5,\,6.3]} & 1.15 & \stackci{$+4.92$$^{\dagger}$}{[4.4,\,5.4]} & \stackci{$+5.48$$^{\dagger}$}{[4.5,\,6.5]} & 1.14\\
\bottomrule
\end{tabular}
\caption{\textbf{Flickr30k under a fixed protocol, raw scores} ($4{,}999$ test images,
Recall@1 differences in percentage points, $95\%$ intervals). T2I: text-to-image; I2T: image-to-text. LEACE vs.\ unedited: change due to separate erasure. $\Delta$: gain of the selected edit over LEACE. Leak: held-out text leakage
relative to LEACE's. $^{\dagger}$: significant after Holm's correction over the $24$ comparisons (paired sign-flip tests).} \label{tab:flickr}
\end{table*}

We use frozen CLIP ViT-B/32 \citep{radford2021clip} and SigLIP ViT-B/16 \citep{zhai2023siglip} through OpenCLIP
\citep{cherti2023openclip}, with normalized embeddings, on COCO 2017 \citep{lin2014coco}. We fit on 48{,}625
training images, select on 5{,}402 and test on the 5{,}000 validation images and their 25{,}000 captions, excluding
near-duplicates (Appendix~\ref{app:data}). The training pool includes every gender-labelled image and a random sample of others, over-representing people. We erase
\emph{gender}, a noisy caption-derived proxy for perceived gender \citep{wang2021gender}, and use \emph{person} presence and indicators of the twelve COCO object supercategories as additional content concepts.

We compare with per-modality LEACE \citep{belrose2023leace}, orthogonal projection away from the concept subspace \citep{shao2023sal}, SPLINCE \citep{holstege2025splince}, INLP \citep{ravfogel2020inlp}, prompt-based methods
\citep{chuang2023debiasing,lian2026closed} under cosine scoring, a convex surrogate that linearizes the score change, and FairerCLIP \citep{dehdashtian2024fairerclip} adapted
to retrieval (Appendix~\ref{app:full-rq2}). Our score-preserving and ranking-preserving edits (\Cref{sec:method}), labelled Coordinated (score) and Coordinated (rank), use LEACE for the images.
Recall@$K$ is the fraction of queries with a match among the first $K$ candidates; we report $K=1$ in text-to-image (T2I) and image-to-text (I2T) retrieval, using raw scores unless stated otherwise. Linear leakage
is the Frobenius norm of test concept cross-covariance. We select the distortion weight in each family
on development data to maximize mean Recall@1 subject to text leakage at most $1.25$ times LEACE's. Intervals
are $95\%$ paired image-bootstrap intervals for a fixed gallery. The original COCO validation results are exploratory, as this split was used during development. A difference is resolved when its pointwise interval excludes zero.

\subsection{Fitted objective and retrieval on COCO}\label{sec:rq1}\label{sec:rq2}

To assess the predicted benefit of coordination (\Cref{thm:gain}), we measure the fraction of the score-loss gradient norm, evaluated at the LEACE score matrix, that lies in the guarded subspace. On CLIP, it is $68\%$ for gender and $63\%$ for person; at the selected distortion weights, the score edit lowers the fitted objective by $48\%$ and about $40\%$ relative to LEACE, respectively. The theorem concerns score loss, not recall: the held-out recall gain for person is unresolved (Appendix~\ref{app:full-rq1}).

On COCO, the ranking edit recovers part of the recall lost to LEACE for gender; gains are largest for supercategory, but recall remains below the unedited value (\Cref{tab:summary}).
Gains under raw scoring need not survive normalization: for CLIP gender, the score edit gains $0.46$ points of image-to-text Recall@1 over LEACE with raw scores but loses $2.13$ with normalized candidates (\Cref{tab:normdiag}).

\subsection{Flickr30k under a fixed protocol}\label{sec:flickr}

We fit on $22{,}014$ Flickr30k images \citep{young2014flickr,plummer2017entities}, select on $3{,}998$ and test on
$4{,}999$, with three concepts: perceived gender, animal presence (\emph{animals}), and the eight Flickr30k Entities phrase-type indicators (\emph{types}) from an image's captions. We use
the grids and selection rules of COCO. All 24 raw Recall@1 gains over LEACE are significant after Holm's correction \citep{holm1979simple} (\Cref{tab:flickr}). Cosine gains are less uniform (\Cref{tab:flickr-cos}): the ranking edit loses a significant $0.88$ points in CLIP animal T2I retrieval.
Training a retrieval adapter before LEACE outperforms our edits in some settings;
replacing LEACE by the score edit after adaptation improves $11$ of $12$ comparisons significantly, with more leakage. DebiasCLIP \citep{berg2022prompt} has higher recall on its eligible split but violates the covariance constraints (Appendix~\ref{app:full-flickr}).

\subsection{Cosine retrieval at a common leakage cap}\label{sec:cosine-cap}

We ran two COCO studies of cosine retrieval, each evaluated once on new images with a protocol fixed in advance (Appendices~\ref{app:full-cosine} and~\ref{app:highloss}). Selection maximizes development cosine Recall@1 among edits whose text and image leakage, before and
after normalization, are at most $1.05$ times LEACE's. A practical gain means at least $0.5$ points, significant after Holm's correction, with simultaneous $95\%$ upper bounds on all leakage ratios within this limit.

\begin{table}[t]
\centering\footnotesize
\setlength{\tabcolsep}{2pt}
\begin{tabular}{@{}llccc@{}}
\toprule
& comparison & T2I & I2T & leak bound\\
\midrule
CLIP & LEACE $-$ unedited & \stackci{$-4.89$}{[-5.30, -4.48]} & \stackci{$-5.46$}{[-6.29, -4.61]} & \\
\rowcolor{oursgray} & Coordinated (score) & \stackci{$+0.64$$^{\dagger}$}{[0.51, 0.77]} & \stackci{$+0.88$$^{\dagger}$}{[0.34, 1.42]} & $1.031$\\
\rowcolor{oursgray} & Coordinated (rank) & \stackci{$+0.82$$^{\dagger}$}{[0.67, 0.96]} & \stackci{$+1.87$$^{\dagger}$}{[1.16, 2.58]} & $1.025$\\
\rowcolor{oursgray} & Normalized gallery & \stackci{$+0.53$$^{\dagger}$}{[0.43, 0.64]} & \stackci{$+1.54$$^{\circ}$}{[1.09, 2.02]} & \twolinet{$1.024$}{$1.059$}\\
\midrule
SigLIP & LEACE $-$ unedited & \stackci{$-5.52$}{[-5.95, -5.10]} & \stackci{$-11.71$}{[-12.59, -10.85]} & \\
\rowcolor{oursgray} & Coordinated (score) & \stackci{$+0.82$$^{\dagger}$}{[0.68, 0.96]} & \stackci{$+5.27$$^{\dagger}$}{[4.62, 5.93]} & $1.046$\\
\rowcolor{oursgray} & Coordinated (rank) & \stackci{$+1.13$$^{\dagger}$}{[0.98, 1.28]} & \stackci{$+8.20$$^{\dagger}$}{[7.39, 9.03]} & $1.023$\\
\rowcolor{oursgray} & Normalized gallery & \stackci{$+0.66$$^{\dagger}$}{[0.54, 0.78]} & \stackci{$+3.16$$^{\dagger}$}{[2.69, 3.64]} & \twolinet{$1.036$}{$1.046$}\\
\bottomrule
\end{tabular}
\caption{\textbf{Cosine retrieval after erasing twelve supercategories} ($9{,}000$ new COCO images in two galleries). Recall@1 differences in percentage points with $95\%$ intervals; shaded rows: gains of our edits over LEACE. Leak bound: largest upper bound on leakage relative to LEACE (T2I above I2T for the normalized-gallery edit). $^{\dagger}$: gain $\ge0.5$ points, significant after Holm correction, with leak bound $\le1.05$; $^{\circ}$: significant but exceeds that bound.}
\label{tab:highloss}
\end{table}

The first study erases \emph{person} and \emph{animal} presence (any animal category), for which LEACE changes cosine Recall@1 by $-1.25$ to $+0.52$ points. None of the $16$ planned comparisons shows a significant gain (adjusted $p\ge0.097$); in four, no ranking edit in the grid met the development cap. This does not establish equivalence.

The second study jointly erases the twelve object-category group indicators, chosen before evaluation because separate erasure was costly on development images, and also tests the normalized-gallery edit. All $12$ planned gains over LEACE are significant after Holm's correction, and $11$ are practical (\Cref{tab:highloss}). The ranking edit gains most in every setting, recovering $17$--$70\%$ of LEACE's loss. The normalized-gallery edit exceeds the leakage bound for CLIP I2T and has lower recall than the ranking edit in three of four settings.

\begin{table*}[t]
\centering\footnotesize
\setlength{\tabcolsep}{\ByLayout{4pt}{2.4pt}}
\begin{tabular}{@{}lcccccccc@{}}
\toprule
& & \multicolumn{2}{c}{raw scores} & \multicolumn{2}{c}{cosine scores} & \multicolumn{3}{c}{held-out leakage $\downarrow$}\\
\cmidrule(lr){3-4}\cmidrule(lr){5-6}\cmidrule(l){7-9}
method & score loss $\downarrow$ & mR $\uparrow$ & graph $-$ method & mR $\uparrow$ & graph $-$ method & audio & video & text\\
\midrule
unedited & $0$ & $0.5728$ & & $0.5080$ & & $1$ & $1$ & $1$\\
\midrule
LEACE & $0.1714$ {\scriptsize[0.135,\,0.207]} & $0.5605$ & $+0.0083$$^{\dagger}$ & $0.5011$ & $+0.0113$$^{\dagger}$ & $\mathbf{0.235}$ & $\mathbf{0.391}$ & $\mathbf{0.254}$\\
star, audio hub & $0.1013$ & $0.5675$ & $+0.0013$ & $0.5083$ & $+0.0041$$^{\dagger}$ & $\mathbf{0.235}$ & $0.415$ & $0.272$\\
star, video hub & $0.0981$ & $0.5651$ & $+0.0037$$^{\dagger}$ & $0.5081$ & $+0.0044$$^{\dagger}$ & $0.244$ & $\mathbf{0.391}$ & $0.273$\\
star, text hub & $0.1081$ & $0.5641$ & $+0.0048$$^{\dagger}$ & $0.5090$ & $+0.0035$$^{\dagger}$ & $0.241$ & $0.414$ & $\mathbf{0.254}$\\
reconciliation & $0.0905$ & $0.5668$ & $+0.0021$ & $0.5081$ & $+0.0044$$^{\dagger}$ & $0.238$ & $0.402$ & $0.264$\\
\rowcolor{oursgray} Coordinated (graph) & $\mathbf{0.0896}$ {\scriptsize[0.076,\,0.104]} & $\mathbf{0.5688}$ & & $\mathbf{0.5124}$ & & $0.241$ & $0.407$ & $0.262$\\
\bottomrule
\end{tabular}
\caption{\textbf{Three modalities} (PE-AV on MSR-VTT, music concept, $879$ test clips). Score loss: held-out mean
squared change of raw scores, for matched plus independent pairs, summed over the modality
pairs, with $95\%$ clip-bootstrap intervals. mR: mean of Recall@1, 5 and 10 over the six retrieval directions. ``Graph $-$ method'': mR gain of Coordinated (graph); $^{\dagger}$: significant after Holm's correction over the
five comparisons for each scoring (paired sign-flip tests). Leakage: relative to the unedited model.
Star: LEACE for the hub, with the other edits fitted on its two edges. Reconciliation averages one-sided fits. Bold: best erasing method. Shaded: ours.}
\label{tab:three}
\end{table*}

\noindent\textbf{A second dataset.} We repeated the test on SigLIP embeddings of Open Images photographs \citep{kuznetsova2020openimages} with independently collected captions \citep{ponttuset2020narratives}, for two three-indicator concepts: \emph{vegetation} (plant, tree, flower) and \emph{person with vegetation} (person, plant, tree). We include only images with all three labels verified. The primary outcome, chosen after development but before the test, is cosine Recall@1 averaged over both directions and all galleries of $2{,}500$ held-out images. The ranking edit gains $0.78$ ($95\%$ interval $[0.66,0.90]$) and $2.07$ points ($[1.66,2.48]$) over LEACE, $27$ and $35\%$ of its loss. Both are practical gains, but LEACE and our edits retain $35$ to $63\%$ of the unedited leakage. Gains are larger for image-to-text retrieval; vegetation's text-to-image gain is below our practical threshold (Appendix~\ref{app:oi-retrieval}).

\subsection{Shared edits across modalities}\label{sec:exp-three}

We test shared edits with PE-AV \citep{vyas2025peav} on MSR-VTT \citep{xu2016msrvtt}, with
$5{,}757$ fitting, $1{,}741$ development and $879$ test clips and a caption-derived music concept. We fit one shared affine guarded map per modality. We compare with LEACE, three star baselines and reconciliation. For each star, we fix the hub's LEACE map and fit the leaf maps on its two edges with distortion penalties. Reconciliation averages the two one-sided fits per modality, each with the partner's LEACE map fixed. We evaluate all three edges and select weights on development clips, capping each modality's leakage at $1.25$ times LEACE's.

On held-out clips, the graph-based edit reduces raw score loss on every pair and nearly halves LEACE's total (\Cref{tab:three}). Reconciliation comes close with less distortion. On the fitting data, the gap to a lower bound without the matched-pair terms is $21\%$ of the graph objective (Appendix~\ref{app:full-three}).

With raw scores, the graph-based edit recovers about two thirds of the mean recall (mR) lost to LEACE, gaining $0.0083$ ($95\%$ interval $[0.0046,0.0123]$). It improves on the video- and text-hub stars, but not significantly on reconciliation or the audio-hub star. With cosine scores, the graph edit significantly outperforms all five erasing baselines; it also exceeds unedited mR, without a significance test.

\subsection{Leakage on new data}\label{sec:rq3}

Guarded edits satisfy the fitted covariance constraint to numerical precision, but held-out leakage depends on the distortion weight (\Cref{tab:lambda}). Without regularization, the CLIP gender score-preserving edit has test
text leakage $6.3$ times that of the \emph{unedited} model. The development cap is not a test guarantee: the selected edits in \Cref{tab:summary} have $1.01$ to $1.68$ times the held-out text leakage of LEACE. Refitting to COCO's natural composition reduces held-out person and supercategory leakage for all methods, but coordinated edits still leak more than LEACE (\Cref{tab:natural}).

\subsection{Concept recovery from edited representations}\label{sec:rq4}

To test joint recovery of gender from CLIP embeddings, we fit a logistic classifier with a bilinear score matrix of rank at most 16. Its accuracy is $0.873$ after LEACE and $0.891$
after the ranking edit, against $0.926$ before erasure. Logistic probes trained on edited fitting embeddings match the majority-class rate of $0.696$ on test images. A one-hidden-layer network recovers gender from LEACE-edited captions with
accuracy $0.935$. Such networks recover the supercategories almost as well as before erasure (Appendix~\ref{app:highloss}). A bilinear covariance constraint along $16$ directions lowers bilinear probe accuracy to $0.766$ at a cost of
$1.6$ and $4.1$ points of Recall@1 relative to LEACE (\Cref{tab:biguard}).

\section{Conclusion and Future Work}\label{sec:discussion}

We characterized the scores attainable under separate covariance constraints and showed when dependence makes coordination useful. Under the same fitted covariance constraint and with leakage close to LEACE's, coordination improved retrieval on two datasets for concepts costly to erase, but not significantly for two with little recall loss under LEACE. This association need not be causal, and most of the loss usually remains.

\noindent\textbf{Limitations and future work.} Open Images tests use one encoder, and three-modality tests use one model and a noisy caption-derived music label. Preliminary checks preceded the Flickr30k and PE-AV protocols (Appendices~\ref{app:protocols} and~\ref{app:beyond}). The rank relaxation can be inexact (Appendix~\ref{sec:counterexamples}), and the ranking and graph solvers are approximate. A logistic probe on normalized captions recovers gender more easily after coordination than after LEACE, and coordination partly restores a group recall gap that LEACE narrowed. Future work could study compatibility on general graphs, for jointly normalized scores and for nonlinear fusion.

\ImpactBreak
\section*{Impact Statement}
Coordinated erasure may help practitioners limit linear associations with sensitive attributes without sacrificing as much retrieval accuracy as separate erasure. However, our covariance constraints do not establish fairness or privacy. In particular, a concept can remain recoverable from a pair of edited embeddings, held-out covariance can increase, and normalization can reintroduce linear associations. Preserving retrieval can also preserve undesirable differences in retrieval accuracy between groups; we observe a partial return of such a disparity after coordination. The caption-derived gender labels describe perceived attributes rather than self-identified gender and do not represent the full range of gender identities. Treating them as demographic ground truth could lead to misleading assessments or harmful decisions. We therefore recommend evaluating group-level retrieval outcomes, recovery by richer probes and performance under distribution shift before any fairness- or privacy-sensitive use. The methods should not be used to infer a person's identity or to claim that sensitive information has been completely removed. The COCO, Flickr30k and Open Images images are Flickr photographs and the MSR-VTT clips are YouTube videos; they remain under their owners' copyright and may show identifiable people. We use existing benchmark data and report aggregate results without reproducing the source images, videos or captions. We collected no new media and made no attempt to identify anyone (Appendix~\ref{app:data}). The probes that measure recoverability, including gender classifiers, serve only as evaluation instruments and should not be deployed. Any release of derived artefacts, such as embeddings, labels or fitted maps, must respect the original terms and the privacy of the people depicted.

\section*{AI Disclosure Statement}
Generative AI tools were used to assist with drafting and revising the manuscript, identifying potentially relevant literature, providing feedback on mathematical arguments and proofs initially developed by the authors, writing and debugging code for experiments and data analysis, and preparing figures and tables. The authors assessed the mathematical feedback, revised the arguments where appropriate, and independently verified the final mathematical statements and proofs. All AI-assisted code was reviewed and tested by the authors, and the reported experimental results were independently verified. The authors consulted the original sources to verify citations and characterizations of prior work. The authors take full responsibility for the content of the paper.

\PaperBibliography

\newpage
\appendix
\AppendixLayout

\section{Related Work in Detail}\label{app:related}

Our comparison with existing erasure methods depends on both the information they remove and the quantity they seek to preserve. We expand the comparisons in \Cref{sec:related} along these two dimensions.

\paragraph{Linear concept erasure.}
Iterative nullspace projection (INLP) \citep{ravfogel2020inlp} removes a concept by repeatedly training a
linear classifier for it and projecting the representation onto the nullspace of the classifier's
weights. It does not in general guarantee zero concept cross-covariance or minimum representation distortion. Moreover, the number of directions removed by INLP can depend on the coordinate system of the representation \citep{jin2026iterative}. Relaxed linear adversarial concept erasure (RLACE) \citep{ravfogel2022rlace} replaces the
iteration by a single minimax problem, searching for the orthogonal projection that defeats the best
linear adversary, and spectral methods remove the leading directions of the cross-covariance between
representation and concept \citep{shao2023sal,haghighatkhah2022mp}. A kernelized variant of adversarial
erasure showed that protection against one class of nonlinear adversaries need not transfer to another
\citep{ravfogel2022kernel}, which suggests that any guarantee must be stated relative to a class of
predictors. \citet{belrose2023leace} gave such a guarantee for linear predictors. For binary and one-hot categorical concepts, they relate zero concept cross-covariance to the inability of affine predictors to improve on the best constant predictor under expected convex prediction loss. LEACE attains zero cross-covariance with the smallest expected quadratic change to the representation.

Linear guardedness need not prevent recovery of multi-class concepts by log-linear models
\citep{ravfogel2023loglinear}. Affine steering and higher-moment erasure use other criteria for modifying
representations \citep{singh2024surgery,quirke2025qleace}; their objectives and guarantees differ from
zero concept cross-covariance. A second
limitation concerns utility: LEACE minimizes a generic distortion and does not take into account what the
representation is later used for. SPLINCE \citep{holstege2025splince}, the closest predecessor of our
work within linear concept erasure, addresses this by additionally requiring that the covariance between the representation and a task
label be preserved. It proves that guarded projections with a common kernel lead to identical predictions
after unregularized retraining of a linear head whose optimum is unique, and it reports gains when the downstream layer is frozen
or regularized. We instead measure preservation by changes in the scores of a fixed similarity model rather than by
covariance with a task label. For
a similarity function, the relevant quantity involves both modalities at once and cannot be read off
either one. Asking an edit to preserve similarities rather than the vectors themselves has a precedent in the
soft debiasing of word embeddings by \citet{bolukbasi2016man}, which seeks a linear map that keeps all pairwise
inner products of the vocabulary while penalizing the component of gender-neutral words along a gender
direction. Their problem becomes convex when one optimizes over the product of the map with its transpose
instead of over the map itself. That map acts on a single space and only penalizes the concept. With a separate
edit for each modality and an exact erasure constraint on each, the corresponding question is which score
matrices the two edits can still produce, and \Cref{sec:lifting} answers it.

Distributional approaches seek stronger erasure than zero cross-covariance. Kernelized rate-distortion
maximization \citep{chowdhury2023kram}, density matching \citep{saillenfest2025leopard}, and Obliviator
\citep{akbari2025obliviator} optimize dependence or information-preservation criteria. The conditional
autoencoder of \citet{simai2026principled} uses reconstruction and independence to obtain nonlinear
guardedness under its stated assumptions. \citet{avitan2026mance} remove concepts iteratively with updates restricted to a local estimate of the representation manifold. These objectives differ from preserving the scores of a specified multimodal similarity function subject to marginal linear guardedness. \citet{aryan2026behavior} analyses
output changes after a given linear erasure map; our results concern which score matrices can be realized
by jointly chosen guarded edits.

\paragraph{Concept erasure and debiasing in vision-language models.}
Post-hoc methods for vision-language encoders differ in which embeddings they modify, in the
supervision they use, and in what they try to keep. Several modify only the text side.
\citet{chuang2023debiasing} project text embeddings away from directions spanned by spurious prompts
and calibrate the projection so that counterfactual prompt pairs, such as ``a photo of a male doctor''
and ``a photo of a female doctor'', become equally similar to a query; image embeddings are left
unchanged and no concept labels are needed. \citet{gerych2026wring} show that projecting an embedding and
normalizing it again rescales its cosine similarity to everything the projection leaves untouched, which can
amplify biases towards concepts nobody evaluated, and they replace the projection by a norm-preserving rotation.
BendVLM \citep{gerych2024bendvlm} adapts each query at test
time so that its mean similarity to labelled reference images is equal across groups, and SEM
\citep{guimard2026sem} modulates text features in the latent space of a sparse autoencoder.

Other methods
apply one shared transformation to both towers, obtained by clipping features that correlate with the
attribute \citep{wang2021gender}, by fair principal component analysis \citep{ali2023evaluating}, or by a
learned bias-alignment module trained to reproduce the original softmax similarity profiles of the
model \citep{zhang2025joint}. FairerCLIP \citep{dehdashtian2024fairerclip} learns a separate kernel map
for each modality, with an alignment term that rewards dependence between the two edited embeddings
rather than preservation of the original scores.

Among debiasing methods for vision-language
encoders, the closed form of \citet{lian2026closed} also edits both towers and comes with a guarantee about
image-text similarity. It builds an attribute subspace from the differences between text prototypes of the
groups and moves each normalized embedding on the unit sphere towards the complement of that subspace, stopping
where the remaining attribute component and the loss of similarity to the original embedding are balanced. The
attribute is therefore reduced rather than removed, and no concept labels are needed. The guarantee for a
matched pair follows from bounding the change of its similarity by the changes of the two embeddings, so each
embedding is edited on its own and a small change of each serves as a proxy for preserving the pair. For edits
that remove the concept, and measured by the expected squared change of similarities, this proxy is exactly
optimal when matched images and texts are statistically independent (\Cref{thm:pairing}). For dependent pairs, \Cref{thm:gain} characterizes improvement in the relaxed score objective; the gain is attainable when the rank restriction is inactive.

FairCLIP \citep{luo2024fairclip} fine-tunes the encoders so that the distributions of matched-pair scores
agree across groups. In text retrieval with a single encoder, applying LEACE to document embeddings removes
confounders and can improve retrieval \citep{fan2025medium}, and penalizing correlation with language
identity during training reduces language bias \citep{huang2024lancer}.

The distinction is between reducing a bias measure and imposing a specified erasure constraint. We require zero concept cross-covariance in both modalities on the fitting distribution, then characterize the attainable scores under these constraints. This gives an exact optimum for convex score-only objectives when the rank restriction is inactive, rather than a bound derived from individual embedding changes. It does not guarantee held-out guardedness or fairness.

\paragraph{Joint editing and erasure in other multimodal settings.}
Among methods that coordinate edits across modalities, \citet{zhang2025joint} is the closest in aim. It removes social biases from both CLIP modalities
while keeping their alignment: a bias-alignment module, shared by the image and the text embeddings, is trained
with a loss that aligns the biases of the two modalities and a counterfactual loss that keeps the text-to-image
similarity distributions of the debiased embeddings close to those of the original model. We pursue the same aim
with a different constraint and a different kind of solution: our edits are linear and linearly guarded in each
modality on the fitting data, and for squared score changes and softmax ranking divergences, we characterize the attainable scores and the optimum of the score-only objective under the stated rank conditions. Our regularized numerical edits are fitted on paired data. Concept erasure has also been studied extensively for
text-to-image diffusion models. Co-Erasing \citep{li2025coerasing} describes the unwanted concept jointly by text
prompts and by images that these prompts induce, and fine-tunes the generator with negative guidance; it uses both
modalities, but it edits a generative model rather than the representations that a similarity model compares.
CLIPErase \citep{yang2025cliperase} fine-tunes both CLIP encoders so that selected image-text associations are
forgotten, by lowering their cross-modal similarity, while contrastive alignment on the remaining data and
consistency with the original model are kept; this is an unlearning objective rather than the removal of a concept
from every representation. The cited joint debiasing methods do not analyse the shared-edit compatibility problem of \Cref{sec:graph}, where one representation participates in several scored interactions.

\section{Properties of Linear Guarded Erasure}\label{app:prelim}

The independent-pair and one-sided optimization results in \Cref{sec:bilinear,sec:method} use two properties of LEACE: its retained and removed components are uncorrelated, and it minimizes distortion for every quadratic metric. We establish these properties in Appendices~\ref{app:ext-prelim} and~\ref{app:leace-geometry}. To distinguish the fitted covariance constraint from stronger notions of erasure, Appendix~\ref{app:guard-accuracy} examines classification accuracy and joint concepts. The constrained least-squares formula used in the optimization proofs is given in Appendix~\ref{app:proof-lem-rls}.

\subsection{Affine edits and scope of guardedness}\label{app:ext-prelim}

\paragraph{Edits and linear guardedness.}
We restrict attention to affine edits $x\mapsto A(x-\mu)+\mu+b$, with $A\in\R^{d\times d}$ and $b\in\R^d$.
An affine map can be applied to each embedding before indexing, without access to the other modality. Its effect on concept covariance is particularly simple. We call an affine edit \emph{linearly guarded} when the edited
representation has zero cross-covariance with the encoded concept, $\Cov(AX,Z)=AC=0$; the offset $b$ plays no
role. We call the matrix $A$ \emph{guarded} in this case, and we refer to guarded edits as concept-erasing.
For a binary or one-hot categorical concept, the condition has a stronger interpretation: no affine predictor
of the concept trained with a loss that is convex in the prediction can outperform the best constant
predictor, under the usual regularity assumptions, and conversely \citep{belrose2023leace}. This concerns the
expected loss and not the classification accuracy, since a threshold classifier can exceed the majority rate on
a guarded representation when the concept changes the spread of the representation but not its mean
(\Cref{ex:guard-accuracy}). For a vector of indicators that may be active simultaneously, such as the
supercategory concept of \Cref{sec:experiments}, the condition removes the linear covariance with each indicator
but does not in general prevent prediction of their joint configuration (\Cref{prop:joint-config}).
Throughout the paper, our optimization constraints use the cross-covariance definition. When an affine edit must be
treated as a single matrix, as in \Cref{sec:method}, we append a constant coordinate to the centred
representation and act on these homogeneous coordinates with a $d\times(d+1)$ matrix; LEACE written in this
form is called affine LEACE.

The guarantee has three limitations that recur throughout the paper. First, it refers to the distribution
on which $C$ is computed. In practice, $C$ is estimated from a finite sample, and whether the guarantee holds
on new data must be established separately (Appendix~\ref{sec:estimation}). Second, it concerns linear predictors
only: it implies neither statistical independence of the edited representation and the concept nor
protection against nonlinear predictors. Third, in a multimodal model it concerns each modality on its own
and says nothing about what can be inferred from two embeddings together, which we study in Appendix~\ref{app:leakage}.

\paragraph{Geometry of LEACE and SPLINCE.}
In whitened coordinates, where $\Sigma=I$, LEACE is the orthogonal projector onto the complement of
the concept directions. In the original coordinates, it is an oblique projection: it removes
the concept directions and is self-adjoint in the $\Sigma^{-1}$ inner product, $\Pi\Sigma=\Sigma\Pi\T$.

The independence of the minimizer from the metric $M$ recurs below. Because LEACE is optimal for every metric, whenever the loss of a fixed downstream model
reduces to a quadratic distortion of the representation, LEACE is automatically optimal for that
model; this mechanism lies behind \Cref{thm:pairing} for independent pairs and the product-pair result of \Cref{thm:graph}.
SPLINCE \citep{holstege2025splince}, which we use as a per-modality baseline, keeps the minimum-distortion
objective but adds the constraint $AS=S$, where $S=\Cov(X,Y)$ is the cross-covariance with a task label $Y$, so
that this covariance is unchanged by the edit. When $\col(C)\cap\col(S)=\{0\}$, its solution is an oblique
projection, but in general not one
that is self-adjoint in the $\Sigma^{-1}$ inner product.

\paragraph{Optimization objectives.}
We minimize either squared score change or the divergence between ranking distributions, subject to guardedness
of each modality. Some results concern all guarded edits and others hold one LEACE map fixed. The population
objectives use distributional moments; the fitted objectives replace these with sample estimates.

\subsection{Geometry of the LEACE projector}\label{app:leace-geometry}

Whitening turns the representation covariance into the identity. In these coordinates, the LEACE map is the
orthogonal projector onto the complement of the whitened concept directions. Returning to the original
coordinates gives the identities below.

\begin{lemma}[LEACE identities]\label{lem:leace-identities}
Let $\Sigma\succ0$, $\Gm=(C\T\Sigma^{-1}C)\pinv$ and $\Pi=I-C\Gm C\T\Sigma^{-1}$.
\begin{enumerate}[label=(\alph*),nosep,leftmargin=*]
\item $\Pi C=0$.
\item $\Pi^2=\Pi$.
\item $\Pi\Sigma=\Sigma\Pi\T$.
\item $\ker\Pi=\col(C)$ and $\ker\Pi\T=\Sigma^{-1}\col(C)$.
\item $(\Pi-I)\Sigma\Pi\T=0$ and $\Pi\Sigma\Pi\T=\Pi\Sigma$.
\item $\Sigma^{-1}\Pi=\Pi\T\Sigma^{-1}=\Pi\T\Sigma^{-1}\Pi$.
\end{enumerate}
\end{lemma}
\begin{proof}
Write $W=\Sigma^{-1/2}C$ and $O=I-WW\pinv$. The matrix $O$ is the orthogonal projector onto
$\col(W)^\perp$, since $WW\pinv=W(W\T W)\pinv W\T$. Consequently
\[
\Pi=\Sigma^{1/2}O\Sigma^{-1/2}.
\]
Because $OW=0$ and $O^2=O$, we obtain (a) and (b). Symmetry of $O$ gives
$\Pi\Sigma=\Sigma^{1/2}O\Sigma^{1/2}=\Sigma\Pi\T$, proving (c).

The kernel of $O$ is $\col(W)$. Transforming this kernel back gives
$\ker\Pi=\Sigma^{1/2}\col(W)=\col(C)$. Similarly,
$\ker\Pi\T=\Sigma^{-1/2}\col(W)=\Sigma^{-1}\col(C)$, proving (d).

The retained and removed components are orthogonal in whitened coordinates, since $(O-I)O=0$.
Thus $(\Pi-I)\Sigma\Pi\T=0$ and $\Pi\Sigma\Pi\T=\Pi\Sigma$, proving (e). Finally,
$\Sigma^{-1}\Pi=\Sigma^{-1/2}O\Sigma^{-1/2}=\Pi\T\Sigma^{-1}$, and multiplying by $\Pi$ on the right
leaves the expression unchanged by (b). This proves (f).
\end{proof}

In particular, (e) states that the retained and removed components of the representation are uncorrelated.
This identity eliminates the cross term in the distortion of a guarded correction to LEACE.

\noindent\textbf{Singular covariances.} If $\Sigma$ is singular, then $\col(C)\subseteq\col(\Sigma)$:
any direction of zero variance has zero covariance with the concept. The identities can be applied on
$\col(\Sigma)$, where the restricted covariance is positive definite. On this support, the inverse agrees with
$\Sigma\pinv$. The action of an edit outside the support does not affect centred data or their distortion.

\subsection{Linear guardedness and classification accuracy}\label{app:guard-accuracy}

For a binary or one-hot concept, linear guardedness rules out improvement over a constant predictor under expected convex prediction loss. Classification accuracy is not such a loss. The following example shows that a linear threshold classifier can exceed the majority rate even when the covariance constraint holds.

\begin{example}\label{ex:guard-accuracy}
Let $Z$ be Bernoulli with parameter $1/2$, and let $X\mid Z=0\sim\mathcal N(0,1)$ and
$X\mid Z=1\sim\mathcal N(0,4)$. Both conditional means are zero, so $\E[X]=\E[XZ]=0$ and $\Cov(X,Z)=0$: the
representation is linearly guarded. The affine threshold classifier $h(x)=\mathbf 1\{x>1\}$ has accuracy
\[
\Pr(h(X)=Z)=\tfrac12\Phi(1)+\tfrac12\bigl(1-\Phi(1/2)\bigr)=\tfrac12+\tfrac12\bigl(\Phi(1)-\Phi(1/2)\bigr)>\tfrac12,
\]
where $\Phi$ is the standard normal distribution function, whereas the majority rule has accuracy $1/2$.
\end{example}

\noindent For a binary concept, as in this example, zero covariance does guarantee that a constant predictor
minimizes every loss that is convex in the prediction over affine predictors; for the logistic loss, for instance, the gradient at $w=0$ and $b=\log(\pi/(1-\pi))$, with
$\pi=\Pr(Z=1)$, is $(\E[(\pi-Z)X],\E[\pi-Z])=(-\Cov(X,Z),0)=0$. Probe accuracies at the majority rate, as
reported in \Cref{sec:experiments}, are therefore empirical observations, not consequences of the guarantee.

For a concept that is a vector of indicators, zero cross-covariance with the indicators is weaker than zero
cross-covariance with the one-hot encoding of their joint configuration, which is the condition behind the
convex-loss interpretation for categorical concepts \citep{belrose2023leace}.

\begin{proposition}[Coordinate covariance and joint-configuration covariance]\label{prop:joint-config}
Let $Z$ take values in a finite set $\{z_1,\dots,z_k\}\subseteq\R^p$, let $U$ be the one-hot encoding of
$Z$, and let $V=[z_1\ \cdots\ z_k]\in\R^{p\times k}$. Then $Z=VU$, and for every random vector $X$ with finite second moments, $\Cov(X,Z)=\Cov(X,U)V\T$. Consequently, $\Cov(X,U)=0$ implies $\Cov(X,Z)=0$, but the converse
does not hold in general.
\end{proposition}
\begin{proof}
Since $U$ is the one-hot encoding of $Z$, $Z=VU$ almost surely, and linearity of the covariance in its second
argument gives $\Cov(X,Z)=\Cov(X,VU)=\Cov(X,U)V\T$, which proves the implication. For the converse, let $Z_1,Z_2$
be independent Bernoulli$(1/2)$ variables, $Z=(Z_1,Z_2)$ and $X=(Z_1-\frac12)(Z_2-\frac12)$. Independence and
centring give $\Cov(X,Z_1)=\Cov(X,Z_2)=0$, so $\Cov(X,Z)=0$. However, $\E[X\mid Z_1=Z_2=1]=\frac14\neq0=\E X$,
so the class-conditional means of the joint configurations are not all equal, and $\Cov(X,U)\neq0$. The loss
$\ell(t,Z)=\bigl(t-(Z_1-\frac12)(Z_2-\frac12)\bigr)^2$, which is convex in $t$, is minimized with risk $0$ by the
affine predictor $t=X$, whereas every constant predictor has risk at least $\Var(X)=\frac1{16}$.
\end{proof}

\subsection{Weighted least squares with linear constraints}\label{app:proof-lem-rls}

Both guardedness and task-covariance preservation prescribe the action of a matrix on a subspace. More generally, a constraint $AG=T'$ fixes its action on the column space of $G$. The following lemma gives the matrix closest to $A_0$ under a weighted quadratic metric. It is the classical solution of a restricted least-squares problem \citep{chipmanrao1964restrictions,raomitra1971ginverse}, which also underlies linearly constrained minimum-variance filtering in signal processing \citep{frost1972lcmv}. The same formula is optimal for every
positive semidefinite output weight; uniqueness requires positive definite weights.
\begin{restatable}[Right-constrained weighted least squares\level{A, classical}]{lemma}{rlemrls}\label{lem:rls}
Let $\Sigma\succ0$, $G\in\R^{d\times r}$, $T'\in\R^{d'\times r}$ with $\ker G\subseteq\ker T'$, and
$A_0\in\R^{d'\times d}$. For every $M\succeq0$, the matrix
\[
A^\star=A_0+\big(T'-A_0G\big)\,(G\T\Sigma^{-1}G)\pinv G\T\Sigma^{-1}
\]
minimizes $\tr\big(M(A-A_0)\Sigma(A-A_0)\T\big)$ subject to $AG=T'$, and it is the unique minimizer
when $M\succ0$.
\end{restatable}
\begin{proof}
\emph{Feasibility.} Write $\Gm_G=(G\T\Sigma^{-1}G)\pinv$. Since $\Sigma^{-1}\succ0$, $\ker(G\T\Sigma^{-1}G)=\ker G$, so $\Gm_G(G\T\Sigma^{-1}G)$ is the
orthogonal projector $I-P_{\ker G}$. Since $\ker G\subseteq\ker T'$ and $\ker G\subseteq\ker(A_0G)$,
\[
A^\star G=A_0G+(T'-A_0G)(I-P_{\ker G})=T'.
\]
\emph{Optimality.} Every feasible $A$ has the form $A^\star+E$ with $EG=0$. Since
$(A^\star-A_0)\Sigma=(T'-A_0G)\Gm_G G\T$, we get $(A^\star-A_0)\Sigma E\T=(T'-A_0G)\Gm_G(EG)\T=0$.
Hence
\[
\tr\big(M(A-A_0)\Sigma(A-A_0)\T\big)=\tr\big(M(A^\star-A_0)\Sigma(A^\star-A_0)\T\big)+\tr(ME\Sigma E\T),
\]
and the last term is nonnegative, so $A^\star$ is optimal. If $M\succ0$, that term vanishes only when
$E=0$, which gives uniqueness. The same computation works for rectangular $A,A_0\in\R^{d'\times d}$.
\end{proof}

If $\Sigma\succeq0$ and $\col(G)\subseteq\col(\Sigma)$, the same result holds on the covariance support with
$\Sigma\pinv$ in place of $\Sigma^{-1}$. For $M\succ0$, the minimizer is unique on that support; its action on
the null space of $\Sigma$ is unconstrained by the objective and by $AG=T'$.

\section{Two-Tower Similarity Models: Proofs and Further Results}\label{app:bilinear}

The score-matrix characterization in \Cref{sec:bilinear} separates the constraints imposed by erasure from those imposed by the distribution of pairs. We first specify the deployment setting (Appendix~\ref{app:ext-twotower}) and derive the attainable set for general score objectives. This allows us to quantify the unavoidable loss on independent pairs and the possible improvement on dependent pairs, including Gaussian pairs. We then study the ranking divergence and the conditions under which it preserves retrieval outcomes.

\subsection{The two-tower setting in detail}\label{app:ext-twotower}

The separate encoders in \Cref{sec:prelim} allow image embeddings to be indexed independently of text queries.
Here we specify how their scores are computed and which edits preserve that deployment constraint. CLIP and SigLIP
also multiply similarities by a learned scale; SigLIP adds a learned bias. A positive
scale and an additive bias that are common to all candidates do not change the order in which a query
ranks the candidates, so for rankings we can work with $H$ alone. The scale does affect the probabilities used in the ranking objective of \Cref{sec:ranking}; the common additive bias cancels in the softmax.

We erase a concept $Z$ from both modalities with guarded edits, matrices $P_1$ and $P_2$ with
$P_1C_1=0$ and $P_2C_2=0$, where $C_i$ is the cross-covariance of the $i$-th embedding with the concept.
After editing, a text and an image have the score $x_1\T P_1\T HP_2x_2$. Throughout the section, the embeddings are centred unless stated otherwise; affine edits, which add offsets, are treated in \Cref{thm:pairing,thm:onesided}.

The way retrieval systems are deployed restricts the form of the edits. The image collection, which
we call the gallery, is embedded and indexed once, before any query is known, so the image edit can
depend only on the image embedding, and the text edit only on the text embedding. We therefore consider
\emph{modality-local} edits, one for each modality. The two edits may nevertheless be \emph{learned
jointly}, from paired data. Models that fuse the modalities can instead use a joint edit; \Cref{prop:locality} quantifies the possible
reduction in representation distortion.

A retrieval system compares each query with its matching image and
with many other images, so both matched and unrelated pairs matter. We describe the pairs of interest by
a \emph{pairing distribution} $\pi$ over $(X_1,X_2)$. It can be the distribution of matched image--caption
pairs, the product of the two marginal distributions (independent pairs), a distribution of hard
negatives (non-matching pairs with high original scores), or a mixture of these. For a pair of edits, the simplest measure of how much the model's
computation changes is the expected squared change of the score over the pairs of interest,
\[
q_\pi(P_1\T HP_2-H)=\E_\pi\big[(X_1\T P_1\T HP_2X_2-X_1\T HX_2)^2\big].
\]
Squared score loss penalizes common score shifts that do not affect rankings. \Cref{sec:ranking} instead
uses a divergence between retrieval distributions.

The change of score of a pair, $X_1\T KX_2$ with $K=P_1\T HP_2-H$, is
linear in the matrix $K$. The score loss is therefore a quadratic function of $K$. Writing $\vecop(K)$
for the vector of the entries of $K$, it takes the form $q_\pi(K)=\vecop(K)\T\G_\pi\vecop(K)$ with
\[
\G_\pi=\E_\pi[X_2X_2\T\otimes X_1X_1\T],
\]
where $\otimes$ is the Kronecker product. We call $\G_\pi$ the \emph{pairing operator}. Its entries are
the fourth moments $\E_\pi[X_{1a}X_{1b}X_{2c}X_{2d}]$ of the pairs, and it determines the expected squared score change for any perturbation of the effective score matrix. For independent centred pairs, this operator factors into the two marginal covariances. For dependent pairs,
the projected dependence term determines whether the squared score loss can be improved under the
conditions of \Cref{thm:gain}. We call this loss, written as a function of the effective score matrix
$N\in\Nset$, the \emph{lifted} loss; minimizing it over all of $\Nset$ is the relaxed problem of \Cref{sec:lifting}.

\subsection{Distortion under modality-local edits}\label{app:proof-prop-locality}
Separate indexing prevents an edit from using the other modality's embedding. To quantify the restriction,
we compare the least distortion of a guarded map on the concatenated representation with the least distortion
of two separate guarded maps.

\begin{restatable}[Distortion under separate and joint edits\level{A}]{proposition}{rproplocality}\label{prop:locality}
Let $X=(X_1,X_2)$ have joint covariance $\Sigma_J\succ0$ and stacked concept covariance $C_J=[C_1;C_2]$.
Let $M=\diag(M_1,M_2)$ with $M_i\succeq0$. The minimum distortion over unrestricted guarded edits
($AC_J=0$) is
\[
D_J=\tr\big(MC_J(C_J\T\Sigma_J^{-1}C_J)\pinv C_J\T\big).
\]
For modality-local guarded edits ($A=\diag(A_1,A_2)$, $A_iC_i=0$), it is
\[
D_{\rm loc}=\sum_i\tr\big(M_iC_i(C_i\T\Sigma_{ii}^{-1}C_i)\pinv C_i\T\big)\ge D_J.
\]
For scalar $X_i=Z+\varepsilon_i$, $M_i=1$, $\Var Z=1$ and mutually independent centred noises $\varepsilon_i$
of variance $\sigma^2>0$, independent also of $Z$, the two minima are $D_J=2+\sigma^2$ and
$D_{\rm loc}=2(1+\sigma^2)$.
\end{restatable}
\begin{proof}
Apply \Cref{lem:rls} to the concatenated representation. Write $G_J=(C_J\T\Sigma_J^{-1}C_J)\pinv$ and
$\Pi_J=I-C_JG_JC_J\T\Sigma_J^{-1}$. The covariance of the removed component is
\[
(I-\Pi_J)\Sigma_J(I-\Pi_J)\T=C_JG_JC_J\T.
\]
Taking the trace against $M$ gives $D_J$. For a block-diagonal edit, $AC_J=[A_1C_1;A_2C_2]$, so its
feasible set is contained in the unrestricted one. The distortion separates because $M$ is block diagonal;
minimizing each term by LEACE gives $D_{\rm loc}$.

In the scalar example, $C_J=(1,1)\T$ is an eigenvector of $\Sigma_J$ with eigenvalue $2+\sigma^2$.
Thus $C_J\T\Sigma_J^{-1}C_J=2/(2+\sigma^2)$ and $D_J=2+\sigma^2$. Each local term is
$\Var X_i=1+\sigma^2$, giving the stated $D_{\rm loc}$.
\end{proof}

The joint map can remove the common concept while retaining a contrast between the two embeddings. Such a map
is unavailable when the modalities must be indexed separately.

\subsection{Reachable score matrices and convex objectives}\label{app:ext-lifting}\label{app:proof-thm-convexlift}

The attainable score matrices determine when an objective can be optimized directly over scores rather than over both edits.

\begin{figure*}[t]
\centering
\resizebox{\textwidth}{!}{%
\begin{tikzpicture}[
  font=\small,
  box/.style={draw, rounded corners=2pt, minimum height=6mm, inner sep=3pt, align=center},
  enc/.style={box, fill=black!6},
  edit/.style={box, fill=blue!8, draw=blue!60!black},
  leace/.style={box, fill=orange!12, draw=orange!70!black},
  arr/.style={-{Latex[length=2mm]}, thick},
]
\node[enc] (tenc) at (0,1.1) {text encoder};
\node[enc] (ienc) at (0,-1.1) {image encoder};
\node (tin) [left=4mm of tenc] {\emph{``a photo of a doctor''}};
\node (iin) [left=4mm of ienc] {\emph{gallery images}};
\node[edit] (P1) at (3.2,1.1) {$P_1$: guarded,\\ compensating};
\node[leace] (P2) at (3.2,-1.1) {$\Pi_2$: LEACE};
\node[box, minimum width=22mm] (s) at (6.1,0) {$x_1\T P_1\T H\,\Pi_2x_2$};
\draw[arr] (tin) -- (tenc); \draw[arr] (iin) -- (ienc);
\draw[arr] (tenc) -- node[above]{$x_1$} (P1);
\draw[arr] (ienc) -- node[below]{$x_2$} (P2);
\draw[arr] (P1.east) -- (s.north west);
\draw[arr] (P2.east) -- (s.south west);
\node[align=center, font=\footnotesize, text=black!70] at (2.7,0) {both outputs linearly guarded:\\ $P_1C_1=0,\ \Pi_2C_2=0$};
\begin{scope}[xshift=9.2cm]
  \draw[fill=black!5, draw=black!45] (-1.5,-0.9) -- (0.1,-0.9) -- (0.6,0.9) -- (-1.0,0.9) -- cycle;
  \node[font=\footnotesize, align=center] at (-0.45,-1.6) {guarded edit pairs $(P_1,P_2)$:\\[-1pt] linear constraints,\\[-1pt] objective generally nonconvex};
  \draw[arr, black!70] (0.7,0.15) -- node[above, font=\footnotesize]{$N=P_1\T HP_2$} (2.25,0.15);
  \draw[fill=blue!6, draw=blue!50!black] (2.3,-1.05) -- (6.3,-1.05) -- (7.3,0.75) -- (3.3,0.75) -- cycle;
  \node[font=\footnotesize, text=blue!50!black, anchor=west] at (2.55,-0.82) {guarded subspace $\Nset$};
  \draw[thick, red!70!black] (3.05,0.39) -- (6.95,-0.11);
  \node[font=\footnotesize, text=red!70!black, anchor=west] at (7.0,-0.2) {score guard};
  \fill (5.0,1.75) circle (1.6pt) node[right=1pt]{$H$ (original scores)};
  \fill[orange!80!black] (4.3,-0.25) circle (1.9pt);
  \node[font=\footnotesize, text=orange!60!black, anchor=north east, fill=blue!6, inner sep=1pt] at (4.25,-0.3) {$N_{\mathrm{LEACE}}$};
  \fill[blue!70!black] (5.75,0.42) circle (1.9pt);
  \node[font=\footnotesize, text=blue!70!black, anchor=south west, fill=blue!6, inner sep=1pt] at (5.8,0.45) {$N^\star$};
  \fill[red!70!black] (5.55,0.0) circle (1.9pt);
  \node[font=\footnotesize, text=red!70!black, anchor=north west, fill=blue!6, inner sep=1pt] at (5.6,-0.05) {$N^\star_{\mathrm{SG}}$};
  \draw[densely dashed, orange!80!black] (5.0,1.75) -- (4.3,-0.25);
  \draw[densely dashed, blue!70!black] (5.0,1.75) -- (5.75,0.42);
  \node[font=\footnotesize, align=left, text=black!75, anchor=north west] at (2.3,-1.25) {independent pairs: $N^\star=N_{\mathrm{LEACE}}$ (Thm.~\ref{thm:pairing});\\ matched pairs: $N^\star$ departs only through dependence (Thm.~\ref{thm:gain});\\ score-concept guard: optimum restricted to a further linear subspace};
\end{scope}
\end{tikzpicture}}
\caption{\textbf{Coordinated concept erasure for a two-tower model.} \emph{Left:} the gallery (image) side is erased once
with LEACE; a guarded compensating edit is applied to the other modality. For centred embeddings of equal
dimension and invertible $H$, this realizes every guarded score matrix (\Cref{thm:onesided}); affine edits
require the additional mean condition. \emph{Right:} the objective is generally nonconvex in the pair of edits, but the score matrices they produce form the guarded
linear subspace $\Nset$ when $\rank H$ is at least the smaller retained dimension (\Cref{thm:lifting}). Preserving the frozen
model's computation means minimizing a convex function of the score matrix over $\Nset$. For independent
pairs and the squared score loss, the optimum $N^\star$ is the score matrix of separate LEACE edits; for matched pairs, it moves away only
through cross-modal dependence. The score-concept guard intersects $\Nset$ with a further subspace (red line), so its
optimum $N^\star_{\mathrm{SG}}$ generally differs from $N^\star$. The geometry is schematic.}
\label{fig:concept}
\end{figure*}
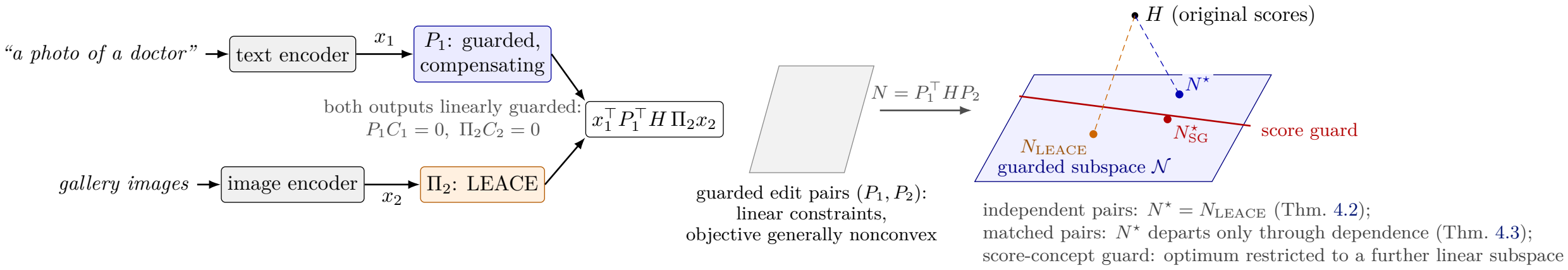

\Cref{fig:concept} illustrates the reachable set and the realization with the gallery edit fixed to its LEACE map. \Cref{thm:lifting} is an exact algebraic characterization. The rank enters because a composition
$P_1\T HP_2$ can never have larger rank than $H$; the theorem shows that this is the only restriction
beyond the two guardedness conditions. The threshold in the rank condition has a simple origin: the
columns of every $N\in\Nset$ are orthogonal to the concept directions $\col(C_1)$ and its rows to $\col(C_2)$,
so every guarded score matrix has rank at most $\min(d_1-\rank C_1,\,d_2-\rank C_2)$, and a similarity matrix
whose rank reaches this value restricts nothing further. When $H$ has sufficient rank, which is always the case for CLIP and SigLIP, where
$H$ is the identity, the reachable score matrices form a linear subspace, and a nonconvex problem over
pairs of edits becomes a convex quadratic problem over $N$. If $\rank H<\min(d_1-\rank C_1,d_2-\rank C_2)$, the rank restriction is not vacuous. Dropping it gives
a convex relaxation whose value is a lower bound, and the relaxed minimizer need not be reachable: in the synthetic rank-constrained instances, it was never reachable (\Cref{tab:audit} in Appendix~\ref{app:synthetic}).
Whether the rank-constrained problem can be solved efficiently in general is open
(\Cref{conj:hard}).

The argument above used nothing about the score loss except that it depends on the edits only through
the scores. Any other objective with this property, such as the ranking objective introduced in
\Cref{sec:ranking}, can be treated in the same way, and convexity in the scores becomes convexity in the
effective score matrix. When the rank bound is vacuous, a convex score objective can therefore be optimized directly over the
score subspace. For square invertible $H$, the gallery edit can be fixed to its LEACE map without changing the infimum.

\begin{restatable}[Lifting principle for score-based objectives\level{A}]{theorem}{rthmconvexlift}\label{thm:convexlift}
Let $\Phi:\R^{d_1\times d_2}\to\R\cup\{+\infty\}$ be any function, and suppose an objective depends on
the two edits only through the effective score matrix, $J(P_1,P_2)=\Phi(P_1\T HP_2)$. Then
\[
\inf_{\substack{P_1C_1=0\\P_2C_2=0}}J(P_1,P_2)
=\inf_{\substack{N\in\Nset\\\rank N\le\rank H}}\Phi(N).
\]
If $\Phi$ is convex and $\rank H\ge\min(d_1-\rank C_1,\,d_2-\rank C_2)$, the right-hand side is a convex
program over the linear subspace $\Nset$. If $d_1=d_2$ and $H$ is invertible, using LEACE for the gallery edit gives the same infimum for any $\Phi$:
\[
\inf_{P_1C_1=0}\Phi(P_1\T H\Pi_2)
=\inf_{N\in\Nset}\Phi(N).
\]
When $\Phi$ is convex, this query problem is convex in $P_1$; adding a convex query penalty or linear
constraints preserves convexity.
\end{restatable}
\begin{proof}
The objective depends on $(P_1,P_2)$ only through $N=P_1\T HP_2$, and the set of reachable $N$ is
$\{N\in\Nset:\rank N\le\rank H\}$ (Theorem~\ref{thm:lifting}); this gives the identity of infima. Under the rank condition, the reachable set is the subspace $\Nset$, so for convex $\Phi$ the problem is a convex
program. If $H$ is square and invertible, every $N\in\Nset$ is reached with $P_2=\Pi_2$
(\Cref{thm:onesided}), so restricting to $P_2=\Pi_2$ does not change the infimum. The map
$P_1\mapsto P_1\T H\Pi_2$ is linear; if $\Phi$ is convex, its composition with this map is convex.
Adding convex penalties or intersecting with linear constraints preserves convexity.
\end{proof}

The lifted objective depends only on the effective score matrix, whereas the distortion of each modality
depends on its individual edit. The two-sided distortion penalty therefore does not in general reduce to a
function of $N$. For a convex score objective, using LEACE for the gallery edit gives a convex query problem and keeps gallery
distortion minimal. It need not minimize the two-sided regularized objective (\Cref{prop:onesided-regularized}).

\subsection{Proof of \texorpdfstring{\Cref{thm:lifting}}{Theorem \ref{thm:lifting}}}\label{app:proof-thm-lifting}
\rthmlifting*
\begin{proof}
\emph{($\subseteq$).} If $P_1C_1=0$ and $P_2C_2=0$, then
$C_1\T P_1\T HP_2=(P_1C_1)\T HP_2=0$ and $P_1\T HP_2C_2=0$. Also
$\rank(P_1\T HP_2)\le\rank H$.

\emph{($\supseteq$).} The case $r=0$ is trivial, so let $r\ge1$, and let $N\in\Nset$ with
$\rank N=s\le r$. Choose a factorization $N=FG$ with $F\in\R^{d_1\times r}$ and $G\in\R^{r\times d_2}$
such that $\col(F)\subseteq\col(N)$ and $\mathrm{row}(G)\subseteq\mathrm{row}(N)$; for example, take a
rank factorization and pad with zero columns and rows. Then $C_1\T F=0$ and $GC_2=0$.

Let $H=KL$ be a rank factorization, $K\in\R^{d_1\times r}$ and $L\in\R^{r\times d_2}$ of rank $r$, so
that $K\pinv K=I_r$ and $LL\pinv=I_r$. Define $P_1:=(FK\pinv)\T$ and $P_2:=L\pinv G$. Then
$P_1C_1=(K\pinv)\T(C_1\T F)\T=0$, $P_2C_2=L\pinv GC_2=0$, and
\[
P_1\T HP_2=FK\pinv KLL\pinv G=FG=N .
\]
\emph{Infima.} Every guarded pair yields an element of $\Aset_H$, and every element of $\Aset_H$ is realized by a
guarded pair, so both infima in the statement are taken over the same set of score matrices.

\emph{Rank constraint.} Every $N\in\Nset$ satisfies $\col(N)\subseteq\ker C_1\T$ and
$\mathrm{row}(N)\subseteq\ker C_2\T$, so $\rank N\le\min(d_1-\rank C_1,\,d_2-\rank C_2)$. The rank
constraint is therefore vacuous under the stated condition.

\emph{Attainment.} Under the rank condition, the feasible set is the subspace $\Nset$, on which $q_\pi$ is a
convex quadratic, bounded below by $0$. To see that it attains its infimum, note that its linear term must vanish on the kernel of the restricted quadratic form, since otherwise the function would be unbounded below along a kernel direction. On the orthogonal complement, the quadratic form is positive definite and has a minimizer.

\emph{Realization.} If $H$ is invertible and $N\in\Nset$, then $NC_2=0$ implies
$N\Pi_2=N-NC_2\Gm_2C_2\T\Sigma_{22}^{-1}=N$, so $(NH^{-1})H\Pi_2=N$; and
$C_1\T(NH^{-1})=0$ gives $P_1C_1=0$.
\end{proof}

\subsection{A projection lemma for Kronecker-structured objectives}
Under independent pairing, the score objective is a squared matrix norm with a separate weight on each side.
The following lemma gives its projection onto the guarded score subspace, including the homogeneous coordinates
used for affine edits. Projections under such Kronecker-structured metrics also arise in the estimation of growth-curve models \citep{potthoff1964growth,vonrosen1989mle}.

\begin{lemma}[Two-sided projection]\label{lem:twosided}
For $S_1,S_2\succ0$ and $N_0$, the minimizer of $\tr\big((N-N_0)\T S_1(N-N_0)S_2\big)$ over
$\{N:\widehat C_1\T N=0,\ N\widehat C_2=0\}$ is $\Pi_1\T N_0\Pi_2$, with
$\Pi_i=\Pi^{S_i}_{\widehat C_i}=I-\widehat C_i(\widehat C_i\T S_i^{-1}\widehat C_i)\pinv\widehat C_i\T S_i^{-1}$, the LEACE projector for covariance $S_i$.
\end{lemma}
\begin{proof}
Substitute $\widetilde N=S_1^{1/2}NS_2^{1/2}$. The objective becomes
$\fro{\widetilde N-\widetilde N_0}^2$, and the constraints become $\widetilde N=O_1\widetilde NO_2$,
where $O_i$ is the orthogonal projector onto $(S_i^{-1/2}\widehat C_i)^\perp$. The map
$\widetilde N\mapsto O_1\widetilde NO_2$ is self-adjoint and idempotent in the Frobenius inner product,
so it is the orthogonal projector onto the constraint subspace. Undoing the substitution,
$S_1^{-1/2}O_1S_1^{1/2}=I-S_1^{-1}\widehat C_1(\widehat C_1\T S_1^{-1}\widehat C_1)\pinv\widehat C_1\T=\Pi_1\T$,
and similarly $S_2^{1/2}O_2S_2^{-1/2}=\Pi_2$.
\end{proof}

\subsection{Minimum score loss under independent pairing}\label{app:ext-pairing}\label{app:proof-thm-price}

Although the two-edit problem is generally nonconvex, \Cref{thm:pairing} shows that separate LEACE attains its minimum under independent pairing. This leaves the question of how much score loss is unavoidable. The following analysis expresses that loss in terms of the similarity matrix and the concept subspaces. It concerns squared score change, not retrieval accuracy, which also depends on matched pairs and their competitors.

To compute the minimum score loss, we work in whitened coordinates, in which each modality has identity covariance. There, the similarity matrix becomes $\Ht=\Sigma_{11}^{1/2}H\Sigma_{22}^{1/2}$,
the concept directions of modality $i$ are spanned by the orthonormal columns of a matrix $U_i$, and $O_i$
projects onto their orthogonal complement. Principal angles measure the alignment of two subspaces: for subspaces of the same Euclidean space, their cosines are the singular values of $U\T V$ for orthonormal basis matrices $U$ and $V$ \citep{bjorck1973angles}. When $\Ht=\rho O$ with $O$ orthogonal, the relevant principal angles are those between $\col(U_1)$ and $\col(OU_2)$: the second whitened concept subspace is mapped into the first modality's coordinates.

\begin{restatable}[Price of erasure\level{A}]{theorem}{rthmprice}\label{thm:price}
Under product pairing (centred, $\Sigma_{ii}\succ0$), let $\Ht=\Sigma_{11}^{1/2}H\Sigma_{22}^{1/2}$,
let $U_i$ have orthonormal columns spanning $\col(\Sigma_{ii}^{-1/2}C_i)$, and $O_i=I-U_iU_i\T$. The
minimal score loss over all guarded pairs is
\begin{align*}
\mathrm{price}&=\fro{\Ht}^2-\fro{O_1\Ht O_2}^2\\
&=\fro{U_1\T\Ht}^2+\fro{\Ht U_2}^2-\fro{U_1\T\Ht U_2}^2 .
\end{align*}
If $\Ht=\rho\,O$ with $O$ orthogonal, then
$\mathrm{price}=\rho^2\big(k_1+k_2-\sum_j\cos^2\theta_j\big)$, where $k_i=\rank C_i$ and $\theta_j$ are
the principal angles between $\col(U_1)$ and $\col(OU_2)$. In particular, $\rho^2\max(k_1,k_2)\le\mathrm{price}\le\rho^2(k_1+k_2)$. For fixed ranks and $\rho$, the minimum loss increases as the transported concept subspaces become less aligned.
\end{restatable}
\begin{proof}
By Theorems~\ref{thm:lifting} and~\ref{thm:pairing}, the minimum equals
$\fro{\Ht-O_1\Ht O_2}^2$ in whitened coordinates. This is $\fro{\Ht}^2-\fro{O_1\Ht O_2}^2$, because
$O_1\Ht O_2$ is an orthogonal projection of $\Ht$.

With $R_i=U_iU_i\T=I-O_i$, the four blocks $R_1\Ht R_2$, $R_1\Ht O_2$, $O_1\Ht R_2$, $O_1\Ht O_2$ are
mutually Frobenius-orthogonal and sum to $\Ht$. Since $\fro{U_1\T\Ht}^2=\fro{R_1\Ht R_2}^2+\fro{R_1\Ht O_2}^2$,
$\fro{\Ht U_2}^2=\fro{R_1\Ht R_2}^2+\fro{O_1\Ht R_2}^2$ and $\fro{U_1\T\Ht U_2}^2=\fro{R_1\Ht R_2}^2$,
the second expression follows.

If $\Ht=\rho O$ with $O$ orthogonal, then $\fro{U_1\T\Ht}^2=\rho^2k_1$, $\fro{\Ht U_2}^2=\rho^2k_2$,
and $\fro{U_1\T OU_2}^2=\sum_j\sigma_j^2(U_1\T OU_2)=\sum_j\cos^2\theta_j$. The bounds follow from
$0\le\sum_j\cos^2\theta_j\le\min(k_1,k_2)$.
\end{proof}

The minimum score loss is the squared norm of the components of the whitened similarity matrix removed by
the two concept projections, with their common contribution subtracted once.
For $\Ht=\rho O$, the common contribution is determined by the principal angles after mapping the second subspace by $O$. If one mapped subspace is contained in the other, the loss equals that of removing the larger subspace alone; if they are orthogonal, it equals the sum of the two losses (\Cref{fig:s2}(b)). This quantifies
the effect of cross-modal subspace alignment on independent-pair score loss, complementing the covariance-subspace discussion of \citet{holstege2025splince}.

\subsection{Proof of \texorpdfstring{\Cref{thm:pairing}}{Theorem \ref{thm:pairing}}}\label{app:proof-thm-pairing}
\rthmpairing*
\begin{proof}
\emph{Homogeneous coordinates.} Let $\bar x_i=x_i-\mu_i$ and $\hat x_i=(\bar x_i,1)$. An affine edit is
$\widetilde x_i=\widetilde A_i\hat x_i$ with $\widetilde A_i=[A_i,\ \mu_i+b_i]\in\R^{d_i\times(d_i+1)}$;
the identity corresponds to $\widetilde A_i^0=[I,\ \mu_i]$. Guardedness reads
$\widetilde A_i\widehat C_i=0$ with $\widehat C_i=[C_i;0]$.

\emph{Score term.} Under independent pairing, with $\widehat S_i=\E\hat x_i\hat x_i\T=\diag(\Sigma_{ii},1)\succ0$,
\[
\E_\pi(\widetilde X_1\T H\widetilde X_2-X_1\T HX_2)^2=\tr\big((\widehat N-\widehat N_0)\T\widehat S_1(\widehat N-\widehat N_0)\widehat S_2\big),
\]
where $\widehat N=\widetilde A_1\T H\widetilde A_2$ and $\widehat N_0=(\widetilde A_1^0)\T H\widetilde A_2^0$.
Every feasible pair gives $\widehat N$ in $\widehat\Nset=\{\widehat C_1\T\widehat N=0,\ \widehat N\widehat C_2=0\}$.
By Lemma~\ref{lem:twosided}, the minimum of the score term over $\widehat\Nset$ is attained at
$\widehat\Pi_1\T\widehat N_0\widehat\Pi_2$, where
$\widehat\Pi_i=\Pi^{\widehat S_i}_{\widehat C_i}=\diag(\Pi_i,1)$ (because $\widehat S_i$ is block
diagonal and $\widehat C_i$ is supported on the first block). This matrix equals
$(\widetilde A_1^0\widehat\Pi_1)\T H(\widetilde A_2^0\widehat\Pi_2)$ with
$\widetilde A_i^0\widehat\Pi_i=[\Pi_i,\ \mu_i]$, i.e.\ it is realized by affine LEACE. So LEACE
minimizes the score term over all feasible pairs.

\emph{Distortion terms.} $\E\norm{\widetilde X_i-X_i}^2_{M_i}=\tr\big(M_i(\widetilde A_i-\widetilde A_i^0)\widehat S_i(\widetilde A_i-\widetilde A_i^0)\T\big)$.
By Lemma~\ref{lem:rls} (rectangular, $A_0=\widetilde A_i^0$, $G=\widehat C_i$, $T'=0$), this is
minimized at $\widetilde A_i^0\widehat\Pi_i$, i.e.\ again by affine LEACE.

\emph{Conclusion.} All three terms are minimized simultaneously by the same feasible point, so it is a
global minimizer. Every global minimizer must attain the minimum score loss, since all distortion terms are bounded below by their LEACE values. The score term is strictly convex in $\widehat N$ because both $\widehat S_i$ are positive definite, so its minimizing effective score matrix is unique. If $\lambda_i>0$ and $M_i\succ0$, any global minimizer must minimize each distortion
term, and these minimizers are unique.
\end{proof}

\subsection{Projected gain and Gaussian pairings}\label{app:ext-gain}

The residual score matrix $K_L=\Pi_1\T H\Pi_2-H$ determines the score change caused by separate LEACE edits.
Every alternative guarded score matrix differs from $\Pi_1\T H\Pi_2$ by a matrix in $\Nset$. With $V$ an
orthonormal basis of $\vecop(\Nset)$, $A_\Nset=V\T\G_\pi V$ is half the Hessian in these coordinates and
$g=V\T\G_\pi\vecop(K_L)$ contains the coordinates of half the projected gradient. Minimizing the resulting quadratic gives the
reduction $g\T A_\Nset^{-1}g$ in \Cref{thm:gain}.

Separate LEACE edits minimize the product-pair loss (\Cref{thm:pairing}), so the independent term contributes
nothing to $g$. Only the component of $\Dep_\pi\vecop(K_L)$ in the guarded score subspace can yield a
strict improvement. For jointly Gaussian pairs, this component can be expressed using the whitened cross-covariance,
including its canonical directions and correlations (\Cref{cor:gaussian-gain}).

Under the positive-curvature assumption of \Cref{thm:gain}, the lifted optimum strictly improves on LEACE
exactly when $g\ne0$. The improvement $g\T A_\Nset^{-1}g$ is bounded below by $\norm g^2/\lambda_{\max}(A_\Nset)$ and above by
$\norm g^2/\lambda_{\min}(A_\Nset)$ for a nonzero guarded score subspace.

The Gaussian case gives the dependence operator explicitly. It depends on the canonical correlations between the two embeddings \citep{hotelling1936cca}, which are the singular values of their cross-covariance in whitened coordinates. As in \Cref{thm:price}, $\widetilde\Nset$ denotes the
guarded score subspace in whitened coordinates, $\widetilde\Nset=\{\Sigma_{11}^{1/2}N\Sigma_{22}^{1/2}:N\in\Nset\}$.

\begin{corollary}[Gaussian matched pairs]\label{cor:gaussian-gain}
Under the assumptions of \Cref{thm:gain}, suppose $(X_1,X_2)$ is jointly Gaussian with
$\Sigma_{ii}\succ0$ and canonical correlation matrix
$\Gamma=\Sigma_{11}^{-1/2}\Sigma_{12}\Sigma_{22}^{-1/2}$, with largest singular value $\rho_1<1$.
Write $\widetilde K=\Sigma_{11}^{1/2}K\Sigma_{22}^{1/2}$ and
$\Ht=\Sigma_{11}^{1/2}H\Sigma_{22}^{1/2}$. Let $O_i$ project orthogonally onto the complement of
$\col(\Sigma_{ii}^{-1/2}C_i)$ and let $\mathrm{price}=\fro{O_1\Ht O_2-\Ht}^2$.
The dependence operator in whitened coordinates acts as
$\widetilde K\mapsto\ip{\widetilde K}{\Gamma}\Gamma+\Gamma\widetilde K\T\Gamma$.
\begin{enumerate}
\item $\min_{N\in\Nset}q_\pi(N-H)\ge(1-\rho_1^2)\,\mathrm{price}$; the constant is sharp.
\item The loss under separate LEACE edits satisfies
\[
q_\pi(K_L)\le\frac{1+\rho_1^2+\fro{\Gamma}^2}{1-\rho_1^2}
\min_{N\in\Nset}q_\pi(N-H).
\]
\item If $\Gamma=\rho uv\T$ with unit $u,v$, put $c=2\rho^2$,
$a=u\T(O_1\Ht O_2-\Ht)v$ and $p^2=\norm{O_1u}^2\norm{O_2v}^2$. Then
\[
\Delta=\frac{c^2a^2p^2}{1+cp^2},\qquad
q_\pi(K_L)=\mathrm{price}+ca^2.
\]
\end{enumerate}
\end{corollary}
\begin{proof}
\emph{Gaussian case.} Isserlis' theorem \citep{isserlis1918} gives
$\E(X_1\T KX_2)^2=(\tr K\Sigma_{21})^2+\tr(K\T\Sigma_{11}K\Sigma_{22})+\tr(K\Sigma_{21}K\Sigma_{21})$,
which in whitened coordinates $\widetilde K=\Sigma_{11}^{1/2}K\Sigma_{22}^{1/2}$ is
$\ip{\widetilde K}{\Gamma}^2+\fro{\widetilde K}^2+\tr(\widetilde K\Gamma\T\widetilde K\Gamma\T)$.
Since $|\tr(A^2)|\le\fro A^2$ with $A=\widetilde K\Gamma\T$, the last term is bounded in absolute value
by $\rho_1^2\fro{\widetilde K}^2$. Hence
\[
(1-\rho_1^2)\fro{\widetilde K}^2\le q_\pi(K)\le(1+\rho_1^2+\fro\Gamma^2)\fro{\widetilde K}^2 .
\]
Minimizing the left side over $\widetilde K\in-\Ht+\widetilde\Nset$ gives (1), because
$\min\fro{\widetilde K}^2=\mathrm{price}=\fro{\widetilde K_L}^2$. Combining with the right side
evaluated at $\widetilde K_L$ gives (2).

For (3): with $\Gamma=\rho uv\T$, both dependence terms equal $\rho^2(u\T\widetilde Kv)^2$, so
$q_\pi=\fro{\widetilde K}^2+c\ip{\widetilde K}{w}^2$ with $w=uv\T$ and $c=2\rho^2$. Since
$\widetilde K_L\perp\widetilde\Nset$, for $\widetilde N\in\widetilde\Nset$,
\[
q_\pi(\widetilde K_L+\widetilde N)=\fro{\widetilde K_L}^2+\fro{\widetilde N}^2+c\big(a+\ip{\widetilde N}{W}\big)^2,
\]
where $W=O_1uv\T O_2$ is the projection of $w$ onto $\widetilde\Nset$, with $\fro W^2=p^2$. The minimizer lies in $\mathrm{span}(W)$; writing $\widetilde N=-tW$ and
minimizing over $t$ gives $t=ca/(1+cp^2)$ and minimum value $\fro{\widetilde K_L}^2+ca^2/(1+cp^2)$.
Subtracting this from $q_\pi(\widetilde K_L)=\fro{\widetilde K_L}^2+ca^2$ gives $\Delta$.

\emph{The constant in (1) is sharp.} Take whitened coordinates with $d_1=d_2=2$, $\widetilde C_1=\widetilde C_2=e_1$,
$\Gamma=\rho I$ ($0<\rho<1$) and $\Ht=\begin{psmallmatrix}0&1\\-1&1\end{psmallmatrix}$, which is invertible.
Guarded score matrices have zero first row and first column, $\widetilde N=\begin{psmallmatrix}0&0\\0&n\end{psmallmatrix}$, so
$\mathrm{price}=\min_n\fro{\widetilde N-\Ht}^2=2$, attained at $n=1$. For $\widetilde K=\widetilde N-\Ht$, we have
$\ip{\widetilde K}{\Gamma}=\rho(n-1)$ and $\tr(\widetilde K\Gamma\T\widetilde K\Gamma\T)=\rho^2\tr(\widetilde K^2)=\rho^2\big((n-1)^2-2\big)$, hence
\[
q_\pi(\widetilde K)=2(1-\rho^2)+(1+2\rho^2)(n-1)^2,
\]
whose minimum is $2(1-\rho^2)=(1-\rho_1^2)\,\mathrm{price}$. The optimal residual is antisymmetric and
orthogonal to $\Gamma$, which is exactly when the dependence term reaches its lower bound
$-\rho_1^2\fro{\widetilde K}^2$. In this instance, separate LEACE edits ($n=1$) remain optimal. Dependence lowers the minimum score loss from $2$ to $2(1-\rho^2)$, but does not permit an improvement over separate erasure.
\end{proof}

For a single canonical pair, the gain grows with $\rho$ and $|a|$ when the other quantities are fixed.
It vanishes if $p=0$, that is, if either canonical direction lies entirely in its concept subspace.
It also vanishes if $a=0$ or $\rho=0$. The general Gaussian bounds in \Cref{cor:gaussian-gain} quantify
the minimum attainable score loss and the possible improvement over separate LEACE edits.

Matched CLIP pairs on COCO exhibit substantial dependence, with $61$ canonical correlations above $0.5$ and $8$ above $0.9$ (Appendix~\ref{app:full-rq1}). These correlations do not by themselves establish a nonzero projected gradient. The gradient criterion and gain formula concern the population score objective, or its empirical version on the fitting data. Neither establishes a gain on held-out pairs or in retrieval accuracy; these are evaluated separately in \Cref{sec:experiments}.

\begin{figure*}[t]
\centering
\includegraphics[width=\textwidth]{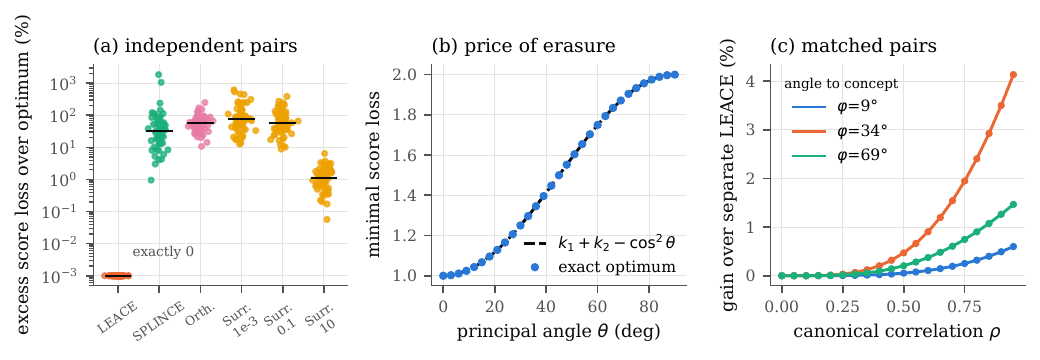}
\caption{\textbf{Testing the two-tower theory on synthetic data} (exact population quantities).
\textbf{(a)} Independent pairs, 60 random instances: excess squared score loss over the global optimum.
Per-modality LEACE is optimal (\Cref{thm:pairing}; the excess is zero to machine precision and is drawn at
the axis floor). SPLINCE, orthogonal projection and the linearized joint surrogate show positive median
excess loss in these instances. Bars mark medians.
\textbf{(b)} Minimal score loss for one-dimensional concepts at principal angle $\theta$, matching
$k_1+k_2-\cos^2\theta$ (\Cref{thm:price}): misaligned concepts cost more.
\textbf{(c)} Matched Gaussian pairs with one canonical pair: relative gain of coordinated erasure over separate LEACE edits, against the canonical correlation $\rho$ and the angle $\varphi$ between the
text-side canonical direction and the text concept subspace (the image-side direction is orthogonal to
the image concept, so $p=\sin\varphi$ in \Cref{cor:gaussian-gain}(3)). Lines show the closed form of \Cref{cor:gaussian-gain}(3); dots are
exact numerical optima.}
\label{fig:s2}
\end{figure*}

\subsection{Proof of \texorpdfstring{\Cref{thm:gain}}{Theorem \ref{thm:gain}}}\label{app:proof-thm-gain}
For the restatement, let $\pi$ have the centred marginals and finite mixed fourth moments, $\Dep_\pi=\G_\pi-\Sigma_{22}\otimes\Sigma_{11}$ and $K_L=\Pi_1\T H\Pi_2-H$. Suppose $\dim\Nset>0$ and let $V$ have orthonormal columns spanning $\vecop(\Nset)$. Define $A_\Nset=V\T\G_\pi V$, $g=V\T\Dep_\pi\vecop(K_L)$ and $\Delta=q_\pi(K_L)-\min_{N\in\Nset}q_\pi(N-H)$. Let $E_i=I-C_iC_i\pinv$ and let $\mathrm{mat}$ invert $\vecop$.
\rthmgain*
\begin{proof}
Write $N=N_L+\mathrm{mat}(Vf)$ with $N_L=\Pi_1\T H\Pi_2\in\Nset$. Since $N_L$ minimizes the independent-pair loss over $\Nset$ (Lemma~\ref{lem:twosided}), its first-order condition is
$V\T(\Sigma_{22}\otimes\Sigma_{11})\vecop K_L=0$. Thus $V\T\G_\pi\vecop K_L=V\T\Dep_\pi\vecop K_L=g$.
Expanding the loss gives $q_\pi(N-H)=q_\pi(K_L)+2f\T g+f\T A_\Nset f$, which is minimized at $f=-A_\Nset^{-1}g$ with decrease $g\T A_\Nset^{-1}g$. The Rayleigh bounds follow. Further,
$g\neq0$ iff $VV\T\Dep_\pi\vecop K_L\neq0$, and $VV\T=E_2\otimes E_1$ is the Euclidean projector
onto $\vecop(\Nset)$. If $\Nset=\{0\}$, the only lifted score matrix is $N_L=0$ and $\Delta=0$; the
eigenvalue bounds are used only when $\Nset$ has positive dimension. When the rank condition of
Theorem~\ref{thm:lifting} holds, $\Nset$ equals the reachable set.
\end{proof}

\subsection{Divergence between retrieval distributions}\label{app:ext-ranking}\label{app:proof-prop-klbregman}

Squared score loss penalizes changes common to all candidates even though they do not affect retrieval.
We instead compare the original and edited retrieval distributions. The inverse temperatures used in the experiments are discussed in Appendix~\ref{app:hyperparams}. We first derive the divergence and its local
quadratic approximation, then study independent candidate sets and the relation to retrieval outcomes.

For a query with original scores $s\in\R^m$, score changes $\delta\in\R^m$ and inverse temperature $\tau>0$,
write $p_t=\mathrm{softmax}(\tau(s+t\delta))$, $p=p_0$, $p'=p_1$ and
$A(v)=\log\sum_j e^{v_j}$. Let $r=\max_j\delta_j-\min_j\delta_j$.

\begin{restatable}[Ranking distortion as a Bregman divergence\level{A}]{proposition}{rpropklbregman}\label{prop:klbregman}
The divergence is convex in $\delta$ and satisfies
\begin{align*}
\mathrm{KL}(p\|p')&=A(\tau(s+\delta))-A(\tau s)-\tau p\T\delta,\\
\mathrm{KL}(p\|p')&=\tau^2\int_0^1(1-t)\,\mathrm{Var}_{j\sim p_t}(\delta_j)\,dt.
\end{align*}
It is invariant to a common shift of the scores and is at most $\tau^2r^2/8$.
\end{restatable}
\begin{proof}
With $\log p_j=\tau s_j-A(\tau s)$ and $\log p'_j=\tau(s_j+\delta_j)-A(\tau s+\tau\delta)$,
$\mathrm{KL}=\sum_jp_j(\log p_j-\log p'_j)=A(\tau s+\tau\delta)-A(\tau s)-\tau p\T\delta$. Since
$\nabla A(\tau s)=p$, this is the Bregman divergence of the convex function $A$, and it is convex in
$\delta$ (a convex function plus a linear one).

Let $f(t)=A(\tau s+t\tau\delta)$. Then $f'(t)=\tau p_t\T\delta$ and
$f''(t)=\tau^2\mathrm{Var}_{p_t}(\delta)$, the Hessian of the log-partition function being the
covariance. Taylor's formula with integral remainder gives
$f(1)-f(0)-f'(0)=\int_0^1(1-t)f''(t)\,dt$, which is the stated identity. Adding $c\mathbf 1$ to
$\delta$ changes neither $p_t$ nor any variance. Popoviciu's inequality \citep{popoviciu1935} gives
$\mathrm{Var}\le(\max\delta-\min\delta)^2/4$, and $\int_0^1(1-t)\,dt=\tfrac12$.
\end{proof}

The integral identity also gives a uniform bound on the error of the local quadratic approximation.
\begin{lemma}[Quadratic approximation of ranking divergence]\label{lem:rank-expansion}
Under the same definitions,
\[
\left|\mathrm{KL}(p\|p')-\frac{\tau^2}{2}\mathrm{Var}_{j\sim p}(\delta_j)\right|
\le \frac{\tau^3 r^3}{6}.
\]
\end{lemma}
\begin{proof}
$\frac{d}{dt}\mathrm{Var}_{p_t}(\delta)=\tau\,\kappa_3(t)$, where
$\kappa_3(t)=\E_{p_t}(\delta-\E_{p_t}\delta)^3$ is the third central moment (the third derivative of the
log-partition). For a variable with range $r$, $|\kappa_3|\le r^3$. Hence
$|\mathrm{Var}_{p_t}-\mathrm{Var}_{p_0}|\le\tau t r^3$, and
\[
\Big|\mathrm{KL}-\tfrac{\tau^2}{2}\mathrm{Var}_{p}(\delta)\Big|\le\tau^3r^3\int_0^1(1-t)t\,dt=\tfrac{\tau^3r^3}{6}.\qedhere
\]
\end{proof}

The divergence is convex in the effective score matrix, and the reachable-set result therefore applies
(\Cref{thm:convexlift}). With the gallery fixed, both score and ranking objectives are convex in the query
map even with a convex query-distortion penalty. The variance in the local approximation weights each
score change relative to its probability-weighted mean, unlike squared score loss.

\subsection{Independent candidate sets}\label{app:proof-thm-temperature}
To determine when the ranking objective favours a different edit from LEACE, consider a query and $m$ i.i.d.\
gallery candidates drawn independently of the query from their respective marginals, with finite fourth moments.
For affine edits, use $\hat X_i=(X_i-\mu_i,1)$, $\widetilde A_i=[A_i,\mu_i+b_i]$,
$\widehat N=\widetilde A_1\T H\widetilde A_2$ and $\widehat H=[I,\mu_1]\T H[I,\mu_2]$.
For the quadratic approximation and small-temperature limit, $N,H,X_i$ denote these homogeneous quantities, or ordinary matrices and
vectors for centred linear edits. Define
\[
\begin{aligned}
\Phi_\tau(N)&=\E\,\mathrm{KL}\big(\mathrm{softmax}(\tau s_H)\,\|\,\mathrm{softmax}(\tau s_N)\big),\\
s_N&=(X_1\T NX_{2,j})_{j\le m}.
\end{aligned}
\]
Let $p_\tau=\mathrm{softmax}(\tau s_H)$ and define
\[
\G_\tau=\E\big[\mathrm{Cov}_{j\sim p_\tau}(X_{2,j})\otimes X_1X_1\T\big].
\]
\begin{lemma}[Expected quadratic approximation]\label{lem:rank-expected}
Uniformly on bounded sets of $N$,
\[
\frac{\Phi_\tau(N)}{\tau^2}=\frac12\vecop(N-H)\T\G_\tau\vecop(N-H)+O(\tau).
\]
As $\tau\to0$, the operator converges to
\[
\frac{m-1}{m}\Cov(X_2,X_2)\otimes\E[X_1X_1\T].
\]
For homogeneous gallery vectors, their covariance is $\diag(\Sigma_{22},0)$.
\end{lemma}
\begin{proof}
Apply \Cref{lem:rank-expansion} per query with $p=p_\tau$, $\delta_j=X_1\T KX_{2,j}$ and $K=N-H$. Then
$\mathrm{Var}_{p}(\delta)=\vecop(K)\T[\mathrm{Cov}_{p}(X_{2,j})\otimes X_1X_1\T]\vecop(K)$, because
$X_1\T KX_{2,j}=(X_{2,j}\otimes X_1)\T\vecop K$. Take expectations. The remainder is at most
$\frac\tau6\E(\max_j\delta_j-\min_j\delta_j)^3\le\frac{4\tau}{3}\norm K^3\,m\,\E\norm{X_1}^3\,\E\norm{X_2}^3$, because
$|\delta_j|\le\norm{X_1}\norm K\norm{X_{2,j}}$ and the query and the candidates are independent. The vectors here
are the homogeneous ones for affine edits; the fourth-moment assumption gives finite third moments, so the bound
is uniform for $K$ in bounded sets.

As $\tau\to0$, $p_\tau\to$ uniform, so $\mathrm{Cov}_{p_\tau}(X_{2,j})\to\widehat\Sigma_{\rm cand}$,
the empirical covariance of the candidate set (dominated convergence). This is independent of the
query, with expectation $\frac{m-1}m\Cov(X_2,X_2)$, so
$\G_\tau\to\frac{m-1}m\Cov(X_2,X_2)\otimes\E[X_1X_1\T]$. In homogeneous coordinates, the gallery covariance
is $\diag(\Sigma_{22},0)$.
\end{proof}

In this limit, the candidate probabilities become uniform. The limiting score loss has a Kronecker
structure, so the independent-pair projection argument applies. Positive distortion penalties also
control the directions that are not determined by ranking probabilities.
\begin{restatable}[Small inverse-temperature limit\level{A}]{theorem}{rthmtemperature}\label{thm:temperature}
Assume the independent-candidate setting above, $\Sigma_{ii}\succ0$, $M_i\succ0$ and $\lambda>0$.
The global minimizers over guarded affine edit pairs of
\[
\Phi_\tau/\tau^2+\lambda(\Dcal_1+\Dcal_2),
\qquad \Dcal_i=\E\norm{\widetilde X_i-X_i}_{M_i}^2,
\]
converge to per-modality affine LEACE as $\tau\to0$. The limiting ranking objective and the independent-pair
squared score objective with positive distortion penalties therefore have the same minimizing edits.
\end{restatable}
\begin{proof}
For affine edits, write the query in homogeneous coordinates $\hat x=(\bar x_1,1)$. Gallery intercepts
are constant across candidates and drop out of every variance, so the last row and column of the homogeneous
gallery covariance vanish. Let $\widehat K$ be the difference of the first $d_2$ columns of the edited and
original homogeneous score matrices, $\widehat K=\widetilde A_1\T HA_2-[I,\mu_1]\T H$. The limit objective is therefore
$J_0=\frac12\tr(\widehat K\T\widehat S_1\widehat K\,\tfrac{m-1}m\Sigma_{22})+\lambda(\Dcal_1+\Dcal_2)$,
with $\widehat S_1=\diag(\Sigma_{11},1)$. By Lemma~\ref{lem:twosided} and the argument of
Theorem~\ref{thm:pairing}, its unique global minimizer over guarded affine pairs is affine LEACE: each
term is minimized separately by it, and $\lambda>0$ gives uniqueness.

By \Cref{lem:rank-expected}, $J_\tau=\Phi_\tau/\tau^2+\lambda(\Dcal_1+\Dcal_2)$ converges to $J_0$
uniformly on bounded sets. For each $\tau>0$, continuity and the coercive distortion term give a global
minimizer on the closed guarded set. Its objective is no larger than $J_\tau$ evaluated at the LEACE maps, which stays bounded
as $\tau\to0$. The distortion terms thus bound the minimizers uniformly. Every convergent subsequence
minimizes $J_0$ in the limit, by uniform convergence and comparison with each fixed feasible pair.
Since $J_0$ has a unique minimizer, all global minimizers converge to affine LEACE. This argument does
not require joint convexity in the edits.
\end{proof}

For positive inverse temperature, the candidate probabilities depend on the query, so the expected
operator need not factor into marginal moments. For centred linear edits, convexity in the effective
score matrix gives an exact optimality test.
\begin{proposition}[Optimality of LEACE at positive inverse temperature]\label{prop:rank-departure}
In the independent-candidate setting, consider centred linear edits and $\tau>0$. Assume
$\rank H\ge\min(d_1-\rank C_1,d_2-\rank C_2)$. Separate LEACE edits minimize $\Phi_\tau$ over guarded
pairs if and only if
\[
E_1\,\E\left[\sum_j(p^{\mathrm L}_j-p_j)X_1X_{2,j}\T\right]E_2=0,
\]
where $p$ and $p^{\mathrm L}$ are the original and LEACE-edited retrieval distributions and
$E_i=I-C_iC_i\pinv$. If the expression is nonzero, a guarded pair attains a strictly smaller divergence.
\end{proposition}
\begin{proof}
$\Phi_\tau$ is convex in $N$ (\Cref{prop:klbregman} composed with a linear map).
$\partial\mathrm{KL}/\partial s'_j=\tau(p'_j-p_j)$. The derivative in $N$ is bounded in Frobenius norm by $\tau\norm{X_1}\sum_j\norm{X_{2,j}}$, which is integrable under the moment assumptions. Differentiating under the expectation gives
$\nabla_N\Phi_\tau=\tau\,\E[\sum_j(p'_j-p_j)X_1X_{2,j}\T]$. A point of the subspace $\Nset$ minimizes a
convex function over $\Nset$ iff the projected gradient vanishes, and the Euclidean projector onto
$\Nset$ is $K\mapsto E_1KE_2$. Under the rank condition, $\Nset$ is the reachable set.
\end{proof}

These results concern independent candidates, not the in-batch objective containing matched items. The
latter may also benefit from dependence between matched embeddings, as in the squared score analysis.

\subsection{Retrieval stability}\label{app:proof-prop-stability}
Minimizing ranking divergence is useful only if changes in the distribution are related to changes in retrieval. The next proposition gives a sufficient condition for a relevant candidate to remain among the top $K$ after editing.
\begin{proposition}[Retrieval guarantee from divergence]\label{prop:kl-retrieval}
For original and edited softmax distributions $p,p'$ of a fixed query at the same $\tau>0$, and a relevant
candidate $j^+$,
\[
|p'_{j^+}-p_{j^+}|\le\sqrt{\mathrm{KL}(p\|p')/2}.
\]
If $p_{j^+}>1/(K+1)+\sqrt{\mathrm{KL}(p\|p')/2}$, then $j^+$ remains among the top $K$ edited candidates,
regardless of tie breaking. For $K=1$, the probability threshold before the divergence term is $1/2$.
\end{proposition}
\begin{proof}
Pinsker's inequality \citep{pinsker1964} gives the first bound. Under the hypothesis, $p'_{j^+}>1/(K+1)$. If at least $K$
other candidates had probability at least $p'_{j^+}$, their combined probability with $j^+$ would exceed
one. Thus fewer than $K$ other candidates can have probability at least $p'_{j^+}$. Softmax preserves
score order for $\tau>0$.
\end{proof}

A complementary guarantee uses the original score margin rather than retrieval probabilities.
\begin{restatable}[Ranking stability under bounded score perturbations\level{A}]{proposition}{rpropstability}\label{prop:stability}
Consider a query with one relevant candidate and $n$ irrelevant candidates. Let $s_+$ be the original
score of the relevant candidate and $s^-_{(1)}\ge s^-_{(2)}\ge\dots\ge s^-_{(n)}$ the irrelevant scores in
decreasing order, and for $1\le k\le n$ define the top-$k$ margin $m_k=s_+-s^-_{(k)}$. If ties are resolved in
favour of the relevant candidate, it is among the first $k$ exactly when $m_k\ge0$; if they are resolved
against it, exactly when $m_k>0$. If the edited scores satisfy $|\widetilde s_j-s_j|\le\varepsilon$
for every candidate, including the relevant one, then the edited margin satisfies
$|\widetilde m_k-m_k|\le2\varepsilon$. In particular, whenever $|m_k|>2\varepsilon$, the relevant candidate is
among the first $k$ after editing if and only if it was before, under either convention for ties.
\end{restatable}
\begin{proof}
For vectors $a,b\in\R^n$ and every $k$, the $k$-th largest entries satisfy
$|a_{(k)}-b_{(k)}|\le\max_j|a_j-b_j|$. Indeed, if $\max_j|a_j-b_j|=\delta$, then $b_j\ge a_j-\delta$ for all
$j$, so at least $k$ entries of $b$ are at least $a_{(k)}-\delta$, which gives $b_{(k)}\ge a_{(k)}-\delta$; the
reverse inequality follows by exchanging $a$ and $b$. Applied to the irrelevant scores, this gives
$|\widetilde s^-_{(k)}-s^-_{(k)}|\le\varepsilon$, and by assumption $|\widetilde s_+-s_+|\le\varepsilon$. Hence
\[
|\widetilde m_k-m_k|=\big|(\widetilde s_+-s_+)-(\widetilde s^-_{(k)}-s^-_{(k)})\big|\le2\varepsilon .
\]
If $m_k>2\varepsilon$, then $m_k>0$ and $\widetilde m_k\ge m_k-2\varepsilon>0$, so the relevant candidate is
among the first $k$ before and after editing under either convention. If $m_k<-2\varepsilon$, then $m_k<0$
and $\widetilde m_k\le m_k+2\varepsilon<0$, so it is outside the first $k$ before and after editing under
either convention.
\end{proof}

The margin bound applies directly to text-to-image retrieval with one relevant image. For image-to-text
retrieval with several relevant captions, use the maximum relevant score and the $k$-th largest irrelevant
score; both change by at most $\varepsilon$ under the same uniform perturbation bound. The result explains
why a large reduction in mean squared score change need not improve recall: the reduction may occur on
queries whose rankings are already stable. The probabilistic version (\Cref{prop:rank}) relates the score
loss to the lower tail of the original margins. The measured margins are reported in Appendix~\ref{app:full-rq2}.

\subsection{Score loss and ranking errors}\label{app:proof-prop-rank}
The preceding bound requires a uniform score perturbation bound. If only the mean squared score changes are
known, a probability bound instead follows from the distribution of the original margins.

\begin{restatable}[Score loss controls ranking errors\level{A}]{proposition}{rproprank}\label{prop:rank}
For a query $X_1$, a matching item $X_2^+$ and a non-matching item $X_2^-$, let
$m=s(X_1,X_2^+)-s(X_1,X_2^-)$ be the original margin and $m'=m+\delta$ the edited one. Then
$\E\delta^2\le2(q_{\mathrm{match}}+q_{\mathrm{neg}})$, where $q_{\mathrm{match}}$ and $q_{\mathrm{neg}}$ are
the score losses on matched and on (query, negative) pairs, and for every $t>0$,
\[
\Pr(m'\le0)\;\le\;\Pr(m\le t)+\frac{2(q_{\mathrm{match}}+q_{\mathrm{neg}})}{t^2}.
\]
With $n$ negatives, $\Pr(\text{the match is not ranked first after editing})\le
\sum_{j=1}^n\Pr(m_j'\le0)$. For a single relevant candidate, this bounds the probability of failure at rank one through the lower tail of
the original margins. For centred linear edits, if $X_2^-$ is independent of $(X_1,X_2^+)$ and centred, the factor $2$ can be dropped.
\end{restatable}
\begin{proof}
$\delta=\delta^+-\delta^-$ with $\delta^\pm$ the score changes on the two pairs, so
$\E\delta^2\le2\E(\delta^+)^2+2\E(\delta^-)^2$. For centred linear edits, if $X_2^-$ is independent of $(X_1,X_2^+)$ and centred, the cross term
$\E[\delta^+\delta^-]=\E[\delta^+X_1\T]K\,\E[X_2^-]$ vanishes, which removes the factor $2$. Next,
$\{m'\le0\}\subseteq\{m\le t\}\cup\{\delta\le-t\}$, and Markov's inequality applied to $\delta^2$ gives
$\Pr(|\delta|\ge t)\le\E\delta^2/t^2$. The statement about $n$ negatives is a union bound.
\end{proof}

\subsection{Complexity under an active rank constraint}
When the rank constraint is active, the convex problem over $\Nset$ is a relaxation of the reachable-set
problem (\Cref{thm:lifting}). For the unweighted Frobenius norm, without other constraints, the best approximation of bounded rank is a truncated singular value decomposition \citep{eckart1936approximation,mirsky1960symmetric}. \citet{golub1987eym} extend this result to approximations in which some columns must remain unchanged. No such closed form is known for general weights, and the computational complexity of our problem under dependent pairing remains open.

\begin{restatable}[Rank-constrained hardness\level{C}]{conjecture}{rconjhard}\label{conj:hard}
For dependent pairings and rank-deficient $H$, computing $\inf\{q_\pi(N-H):N\in\Nset,\rank N\le r\}$
to within a constant factor is NP-hard. Weighted low-rank approximation is NP-hard for general weights
\citep{gillis2011wlra}; whether the structured weights $\G_\pi$ (fourth-moment operators) keep the
problem hard is open.
\end{restatable}

\section{One-Sided Erasure, Optimization and Estimation}\label{app:method}

The one-sided construction in \Cref{sec:method} is useful because it preserves the gallery's minimum-distortion edit while reducing optimization to the query map. Appendix~\ref{sec:onesided} examines the conditions for this construction and the cost of fixing the gallery in a regularized objective; Appendix~\ref{app:proof-thm-onesided} gives the realization proof. The solvers and additional score-concept constraints are described in Appendices~\ref{sec:solvers} and~\ref{sec:guards}. Linearization and normalization can change the objective or the covariance guarantee (Appendix~\ref{sec:pitfalls}); the final results bound leakage due to estimation error and distribution shift (Appendices~\ref{sec:estimation} and~\ref{app:proof-prop-shift}).

\subsection{One-sided realization and distortion}\label{sec:onesided}

Under the assumptions of \Cref{thm:onesided}, using LEACE for the gallery edit does not restrict the
attainable guarded score matrices. It may nevertheless increase the objective when both edits are
penalized, because the query may require greater distortion than in a jointly optimized pair.
\Cref{prop:onesided-regularized} bounds this increase.

The mean condition is not needed for convexity. Without it, let $G=[\Pi_2,\mu_2]$ be the fixed affine
gallery map in homogeneous coordinates. For square invertible $H$, the attainable matrices are exactly
those satisfying $\widehat C_1\T\widehat N=0$ and $\widehat N=\widehat N G\pinv G$. Necessity follows
from the row space of $G$. Conversely, the query map $(\widehat N G\pinv H^{-1})\T$ is guarded and realizes
$\widehat N$. A convex score objective therefore remains convex in the query parameters, even if the reachable score subspace
is smaller than $\widehat\Nset$.

\paragraph{The mean condition on the fitting data.} Because $\Pi_2$ is idempotent, $\mu_2\in\mathrm{range}(\Pi_2)$ exactly
when the offset $(I-\Pi_2)\mu_2$ of affine LEACE vanishes, and $[\Pi_2,(I-\Pi_2)\mu_2]$ has the same rank as
$[\Pi_2,\mu_2]$. For the four Flickr30k settings with saved fitted LEACE maps and offsets (CLIP ViT-B/32 with gender and
CLIP ViT-L/14 with gender, animals and types), the image-gallery offset has Euclidean norm between $0.025$ and
$0.22$. The augmented map has rank one more than $\Pi_2$: its smallest retained singular value is at least
$1.0\times10^{-3}$, whereas the singular values of $\Pi_2$ discarded at the relative tolerance $10^{-8}$, which
exceeds the idempotence residuals of the fitted projectors, are below $5\times10^{-12}$. The saved image-side LEACE maps of the four settings of \Cref{sec:cosine-cap} also satisfy the condition, with offsets of norm $0.016$ to $0.066$, an augmented map of rank one more than $\Pi_2$ with smallest retained singular value at least $1.0\times10^{-4}$, and discarded singular values of $\Pi_2$ below $5\times10^{-14}$. For the three PE-AV
modalities, which serve as hubs, the saved maps $[\Pi_v,\mu_v]$ give $\norm{(I-\Pi_v)\mu_v}/\norm{\mu_v}$ between
$0.52$ and $0.80$, Euclidean distances of $\mu_v$ from the range of $\Pi_v$ between $1.1\times10^{-3}$ and $0.17$
times $\norm{\mu_v}$, and again an augmented rank one more than that of $\Pi_v$. For the six COCO settings and the other five Flickr30k settings, the fitting means were not saved, and
neither were the COCO gallery maps. We recomputed both from the cached fitting embeddings with the original
fitting code; the recomputed Flickr30k projectors equal the saved ones. In all eleven settings,
$\norm{(I-\Pi_2)\mu_2}/\norm{\mu_2}$ lies between $0.022$ and $0.48$, and $[\Pi_2,\mu_2]$ again has rank one more
than $\Pi_2$. Its smallest retained singular value is at least $5\times10^{-4}$, any discarded singular value is
below $2\times10^{-11}$, and the ranks are the same for relative tolerances from $10^{-12}$ to $10^{-6}$. These
are numerical findings on the fitting data, not exact statements.

The same pair of edits serves both retrieval directions. Images receive LEACE and captions receive
the compensating edit, even in image-to-text retrieval. We use the term \emph{query edit} for the caption
map throughout. Fixing the image edit allows the same edited image collection to be used when fitting
different compensating maps.

\paragraph{Regularized objectives.}
The score-only realization result does not imply that the same pair minimizes the sum of score loss and
both representation distortions. For this comparison, write $N,H,\Nset$ for the ordinary centred matrices
and subspace, or for $\widehat N,\widehat H=[I,\mu_1]\T H[I,\mu_2],\widehat\Nset$ in homogeneous
coordinates. In the affine case, the distortion includes the offset and $\Dcal_i(\Pi_i)$ denotes the distortion
of mean-preserving affine LEACE. Assume finite score moments, $\lambda_i\ge0$ and $M_i\succeq0$.

\begin{proposition}[Regularized fixed-gallery optimization]\label{prop:onesided-regularized}
With the gallery edit fixed to its LEACE map, the query objective $q_\pi(N-H)+\lambda_1\Dcal_1$ is convex. If
$\lambda_1>0$, $M_1\succ0$ and the query covariance is positive definite, it is strictly convex in the query
parameters (including the offset for affine edits) and has a unique minimizer.

Under the realization assumptions of \Cref{thm:onesided} and the strict-convexity assumptions above, let $N^\star$ minimize $q_\pi(N-H)$ over
$\Nset$ and let $A_1^{N^\star}$ be the least-distortion query edit realizing it with the gallery fixed.
For $\lambda_2\ge0$, the fixed-gallery optimum of the full regularized objective exceeds its global
infimum by at most
\[
\lambda_1\big(\Dcal_1(A_1^{N^\star})-\Dcal_1(\Pi_1)\big).
\]
A lower bound on the full regularized objective is
\[
\min_{N\in\Nset}q_\pi(N-H)+\lambda_1\Dcal_1(\Pi_1)+\lambda_2\Dcal_2(\Pi_2).
\]
\end{proposition}
\begin{proof}
With the gallery fixed, the score objective is a convex quadratic in the query map, $P_1$ in the
centred case and $\widetilde A_1$ in the affine case. The distortion is strictly convex in it when $\lambda_1>0$,
$M_1\succ0$ and the query second moment, $\Sigma_{11}$ or $\diag(\Sigma_{11},1)\succ0$, is positive definite; the
guard is linear, so the query problem has a unique solution. A score-optimal $N^\star$ exists: $q_\pi(N-H)$ is the
squared norm of a linear function of $N$ minus a fixed vector, and the image of the subspace $\Nset$ (or
$\widehat\Nset$) under that linear function is closed, so the least-squares minimum is attained. By \Cref{thm:onesided}, the query maps realizing $N^\star$ form a nonempty affine set, on which the strictly convex distortion has the unique
minimizer $A_1^{N^\star}$. For the gap, let $q^\star=\min_{N\in\Nset}q_\pi(N-H)$ in the centred case, and use the corresponding
homogeneous matrices and subspace for affine edits. Our value is at most
$q^\star+\lambda_1\Dcal_1(A_1^{N^\star})+\lambda_2\Dcal_2(\Pi_2)$. Every feasible pair has value at least
$q^\star+\lambda_1\Dcal_1(\Pi_1)+\lambda_2\Dcal_2(\Pi_2)$, because each term is bounded below
separately.
\end{proof}

\paragraph{Coordinate equivariance.} Let $X_i'=T_iX_i$ with $T_i$ invertible, and transform the
similarity function and the distortion metrics covariantly: $H'=T_1^{-\top}HT_2^{-1}$, $M_i'=T_i^{-\top}M_iT_i^{-1}$.
Then the lifted optimum (Theorem~\ref{thm:lifting}) and the edits obtained with the gallery's LEACE map fixed (Theorem~\ref{thm:onesided}) transform
as $P_i\mapsto T_iP_iT_i^{-1}$, and their score-loss and distortion values are unchanged. The map $P_i\mapsto T_iP_iT_i^{-1}$ is a bijection
between the guarded sets, since $(T_iP_iT_i^{-1})(T_iC_i)=T_iP_iC_i$. It preserves every score,
$X_1'^{\top}P_1'^{\top}H'P_2'X_2'=X_1\T P_1\T HP_2X_2$, and every distortion,
$\E\norm{(P_i'-I)X_i'}^2_{M_i'}=\E\norm{T_i(P_i-I)X_i}^2_{T_i^{-\top}M_iT_i^{-1}}=\Dcal_i(P_i)$. Optimal sets therefore
correspond under the bijection, and unique optima map to unique optima. Because LEACE minimizes distortion for every
metric, the gallery edit of the scheme is mapped to the LEACE projector of the transformed gallery.

\subsection{Proof of \texorpdfstring{\Cref{thm:onesided}}{Theorem \ref{thm:onesided}}}\label{app:proof-thm-onesided}
\rthmonesided*
\begin{proof}
\emph{Centred case.} Fix $P_2=\Pi_2$, and note $\mathrm{row}(\Pi_2)=\ker C_2\T$. For
$N\in\Nset$, put $Y=N\Pi_2\pinv$. Then $Y\Pi_2=N$ (the rows of $N$ lie in $\mathrm{row}(\Pi_2)$) and
$C_1\T Y=0$, so $P_1:=(YH^{-1})\T$ is guarded and $P_1\T H\Pi_2=N$. Thus the query-side problem
reaches all of $\Nset$, which contains the reachable set of Theorem~\ref{thm:lifting}.

\emph{Affine case.} Let $\widetilde A_2=[\Pi_2,\mu_2]$ and $\widehat C_i=[C_i;0]$.
Its row space is contained in $\ker\widehat C_2\T$ and has dimension $d_2-\rank C_2+1$
when $\mu_2\notin\mathrm{range}(\Pi_2)$. It therefore equals $\ker\widehat C_2\T$.
For any $\widehat N$ satisfying $\widehat C_1\T\widehat N=0$ and $\widehat N\widehat C_2=0$, set
$Y=\widehat N\widetilde A_2\pinv$. Then $Y\widetilde A_2=\widehat N$ and
$\widehat C_1\T Y=0$. With $\widetilde A_1=(YH^{-1})\T$, we have
$\widetilde A_1\widehat C_1=0$ and $\widetilde A_1\T H\widetilde A_2=\widehat N$.
Every such rectangular $\widetilde A_1$ defines an affine edit. Thus the homogeneous guarded score
subspace is reachable with the gallery fixed.

In either case, the attainable score matrices form a linear subspace. The score loss is a finite quadratic
least-squares objective on this subspace, so its minimum is attained. LEACE minimizes gallery distortion
among all guarded maps for every $M_2\succeq0$.
\end{proof}

\subsection{Solving the query problem}\label{sec:solvers}\label{app:proof-prop-rankconvex}

\paragraph{Score-preserving edit.}
With the gallery edit fixed, the score loss is a convex quadratic function of the affine query edit, a
$d\times(d+1)$ matrix $P$ acting on homogeneous coordinates, and the guardedness constraint is linear. The
pairing distribution that defines the loss is an equal mixture of matched caption--image pairs, which carry
the cross-modal structure that retrieval relies on, and independent pairs, which represent the
non-matching candidates against which a match must be ranked. We minimize the empirical version of this
loss plus the distortion penalty $\lambda\Dcal$ by projected, preconditioned conjugate gradients. Writing
$u_i=H\Pi_2x_{2i}$ for the LEACE-edited gallery embedding of pair $i$, mapped through the similarity matrix,
the solver needs only sums of the form $\sum_i(x_{1i}\T P\T u_i)\,u_ix_{1i}\T$ and never forms the
$d^2\times d^2$ pairing operator. It stops at a relative residual of $10^{-8}$, so its output approximates the global
minimizer of this convex problem to that residual; we do not report a certified bound on its objective gap.

\paragraph{Ranking-preserving edit.}
Score preservation treats every score alike, whereas retrieval depends only on how each query orders its
candidates. The ranking-preserving edit therefore minimizes the ranking divergence of \Cref{sec:ranking}: for each query, the
Kullback--Leibler divergence from the softmax distribution over candidates induced by the original scores to
the one induced by the edited scores at inverse temperature $\tau$. Because this divergence involves all candidates
of a query, we evaluate it over in-batch candidate sets. For a batch of matched pairs, each caption is
compared with all images of the batch and each image with all captions, and the divergences of both
retrieval directions are summed. A quadratic penalty keeps the edit close to a reference map $R$, which
leaves the query embedding unchanged. The following proposition gives the convexity and optimality conditions for this fixed-gallery objective.

\begin{restatable}[Convexity and optimality conditions for guarded ranking\level{A}]{proposition}{rproprankconvex}\label{prop:rankconvex}
Let $\{\hat x_i\}_{i=1}^n\subset\R^{d+1}$ be query vectors in homogeneous coordinates and
$\{u_j\}_{j=1}^m\subset\R^d$ fixed candidate vectors, let $R\in\R^{d\times(d+1)}$, $\tau>0$, and let
$p_i\in\Delta_m$ be fixed probability vectors. Let $C_h\in\R^{(d+1)\times p}$, and consider
\[
F(P)=\sum_iw_i\,\mathrm{KL}\Big(p_i\,\Big\|\,\mathrm{softmax}\big(\tau(u_j\T P\hat x_i)_{j=1}^m\big)\Big)+\lambda\tr\big((P-R)\Sigma_h(P-R)\T M\big),
\]
with $w_i\ge0$, $\Sigma_h\succeq0$, $M\succeq0$ and $\lambda\ge0$. More generally, let each term be a
divergence of this form in which every score is an affine function of $P$, as for the image-to-text
direction, in which the query is fixed and the candidates are edited. Then $F$ is convex in $P$ and the
constraint $PC_h=0$ is affine. A feasible $P_\star$ is a global minimizer of $F$ on
$\{P:PC_h=0\}$ if and only if $\ip{\nabla F(P_\star)}{D}=0$ for all $D$ with $DC_h=0$, that is, if and
only if the projected gradient $\nabla F(P_\star)\,(I-C_hC_h\pinv)$ vanishes. If $\lambda>0$,
$\Sigma_h\succ0$ and $M\succ0$, a minimizer exists and is unique. If $\lambda=0$, a minimizer exists whenever
every $p_i$ with $w_i>0$ has strictly positive entries, as the softmax distributions of the original
model do, but it need not exist when some $p_i$ has zero entries.
\end{restatable}
\begin{proof}
\emph{Convexity.} Write $s_{ij}(P)$ for the $j$-th score of the $i$-th term; by assumption each
$s_{ij}$ is an affine function of $P$ (for the text-to-image direction $s_{ij}(P)=u_j\T P\hat x_i$). For a
fixed probability vector $p_i$,
\[
\mathrm{KL}\big(p_i\,\|\,\mathrm{softmax}(\tau s_i)\big)=\sum_jp_{ij}\log p_{ij}-\tau\sum_jp_{ij}s_{ij}
+\log\sum_j\exp(\tau s_{ij}).
\]
The first sum does not depend on $P$, the second is affine in $P$, and the log-sum-exp of affine
functions is convex \citep[Sec.~3.1.5]{boyd2004convex}. Nonnegative combinations of convex functions are
convex, and $\tr((P-R)\Sigma_h(P-R)\T M)=\fro{M^{1/2}(P-R)\Sigma_h^{1/2}}^2$ is convex because $\Sigma_h,M\succeq0$. Hence $F$
is convex, and $\{P:PC_h=0\}$ is an affine (indeed linear) subspace.

\emph{Optimality conditions.} $F$ is differentiable. For a differentiable convex function restricted to a
linear subspace $\mathcal T$, a point $P_\star\in\mathcal T$ is a global minimizer if and only if the
directional derivative vanishes in every direction of $\mathcal T$, that is,
$\ip{\nabla F(P_\star)}{D}=0$ for all $D\in\mathcal T$: necessity is the first-order condition along the
line $P_\star+tD$, and sufficiency follows from $F(P)\ge F(P_\star)+\ip{\nabla F(P_\star)}{P-P_\star}$ with
$P-P_\star\in\mathcal T$. Here $\mathcal T=\{D:DC_h=0\}$, whose orthogonal projector acts as
$D\mapsto D(I-C_hC_h\pinv)$, so the condition is that $\nabla F(P_\star)(I-C_hC_h\pinv)=0$.

\emph{Existence and uniqueness with regularization.} If $\lambda>0$, $\Sigma_h\succ0$ and $M\succ0$, the
regularizer is a strictly convex quadratic function of $P$ that tends to infinity as $\fro P\to\infty$.
The divergence terms are nonnegative, so $F$ is continuous, coercive and strictly convex on $\mathcal T$,
and has exactly one minimizer there.

\emph{Existence without regularization.} Let $\lambda=0$ and suppose every $p_i$ with $w_i>0$ has entries
at least $p_{\min}>0$. For a score vector $s$ and $q=\mathrm{softmax}(\tau s)$, let $j_0$ be an index with
$s_{j_0}=\min_js_j$. Since $-\log q_{j_0}=\log\sum_j\exp(\tau s_j)-\tau s_{j_0}\ge\tau(\max_js_j-\min_js_j)$
and $\sum_jp_j\log p_j\ge-\log m$,
\[
\mathrm{KL}(p\,\|\,q)\ge-\log m+p_{\min}\,\tau\,\big(\max_js_j-\min_js_j\big).
\]
Let $L\subseteq\mathcal T$ be the subspace of directions $D$ along which, for every $i$ with $w_i>0$, all
scores $s_{ij}$ change by the same amount, $s_{ij}(P+D)-s_{ij}(P)=c_i(D)$ for all $j$. Each divergence
term is invariant under such common shifts (\Cref{prop:klbregman}), so $F(P+D)=F(P)$ for $D\in L$.
On a complement $L'$ of $L$ in $\mathcal T$, the function
$D\mapsto\sum_iw_i(\max_j-\min_j)\big(s_{ij}(D)-s_{ij}(0)\big)$ is a norm, because it is a seminorm whose
kernel within $\mathcal T$ is $L$. By the displayed inequality, $F$ restricted to $P_0+L'$ is coercive
for any fixed feasible $P_0$; being continuous and convex, it attains its minimum there, and by the
invariance along $L$ this is a minimum over $\mathcal T$.

\emph{Non-existence with zero entries.} Take $d=1$, a single query $\hat x=(1,1)\T$, two candidates $u_1=1$
and $u_2=-1$, no constraint ($C_h=0$), $\lambda=0$ and $p=(1,0)$. With $P=(t/2,\,t/2)$, the scores are $t$
and $-t$, and $F(P)=\log(1+e^{-2\tau t})$, which tends to $0$ as $t\to\infty$ but is positive for every
finite $t$. Since $F\ge0$ everywhere, the infimum $0$ is not attained.
\end{proof}

When the penalty is strongly convex, the projected gradient also bounds the objective gap. We evaluate
this bound in Appendix~\ref{app:full-rq2}.

\begin{proposition}[A posteriori objective-gap bound]\label{prop:gapbound}
Let $\mathcal F=\{P\in\R^{d\times h}:PC=0\}$ and $F(P)=L(P)+\lambda\tr\big((P-R)\Sigma(P-R)\T M\big)$, where
$L$ is convex and differentiable, $\lambda>0$, $\Sigma\succ0$ and $M\succ0$. Set
$\mu=2\lambda\lambda_{\min}(\Sigma)\lambda_{\min}(M)$ and $Q_C=I-CC\pinv$. Then $F$ has a unique minimizer
$P^\star$ over $\mathcal F$, and for every $P\in\mathcal F$,
\[
0\le F(P)-F(P^\star)\le\frac{\fro{\nabla F(P)Q_C}^2}{2\mu}.
\]
\end{proposition}
\begin{proof}
The Hessian quadratic form of the regularization term in direction $D$ is
$2\lambda\tr(D\Sigma D\T M)\ge\mu\fro{D}^2$. Since $L$ is convex, $F$ is $\mu$-strongly convex. The
regularizer is coercive, so $F$ attains its minimum on the closed nonempty linear subspace $\mathcal F$, and
strong convexity implies uniqueness. The tangent space of $\mathcal F$ is $\mathcal T=\{D:DC=0\}$, and its
Frobenius-orthogonal projector maps $G$ to $GQ_C$. For feasible $P$ and $P^\star$, strong convexity gives
$F(P^\star)\ge F(P)+\ip{\nabla F(P)}{P^\star-P}+\frac\mu2\fro{P^\star-P}^2$. Because $P^\star-P\in\mathcal T$,
$\ip{\nabla F(P)}{P^\star-P}=\ip{\nabla F(P)Q_C}{P^\star-P}$. Writing $r=\fro{\nabla F(P)Q_C}$ and
$t=\fro{P^\star-P}$, we obtain $F(P)-F(P^\star)\le rt-\frac\mu2t^2\le r^2/(2\mu)$.
\end{proof}

The bound applies to a deterministic objective, such as the in-batch objective on one fixed partition of
the data; it is not a bound for the expected in-batch objective that a stochastic solver targets, nor for
retrieval over a full gallery. In our implementation, $M=I$ and $\Sigma=\Sigma_h$ is the second moment of the
homogeneous centred queries. On CLIP and gender, its smallest eigenvalue is $6.5\times10^{-12}$, caused by a
near-exact linear dependence between two embedding coordinates, so $\mu\approx1.3\times10^{-12}$ and the
bound is vacuous except at points where the projected gradient is extremely small. Restricting the input
directions to those in which $\Sigma_h$ has eigenvalue above $10^{-9}$ raises the constant to
$7.4\times10^{-10}$, which still gives a vacuous bound. The implementation forms $\Sigma_h$ in double
precision and evaluates the penalty as $\fro{M^{1/2}(P-R)L}^2$ with $LL\T=\Sigma_h$, so the matrix it
represents in single precision is positive semidefinite. An earlier implementation formed $\Sigma_h$ as a
single-precision product, whose rounding error of about $10^{-7}$ made it indefinite; refitting all
reported edits with the corrected implementation changed no selected hyperparameter and no reported
Recall@1 by more than $0.06$ points.

Our numerical solution only approximates the minimizer characterized above. We use Adam \citep{kingma2015adam} on random batches in single precision, projecting each step
onto the guarded subspace and applying a final double-precision projection. The resulting map satisfies the
fitted constraint to machine precision, but these finite iterations do not certify global optimality.

We report the projected-gradient norm of a fixed, deterministic version of the in-batch objective, its variation
across random seeds, and a comparison with a general-purpose convex solver on small problems
(Appendix~\ref{app:full-rq2}). Because the solver draws new batches at every step, it targets the expected
in-batch objective; the fixed version is a different objective with a different minimizer. A small
projected gradient indicates approximate stationarity. It bounds the suboptimality only through a strong
convexity constant (\Cref{prop:gapbound}), and for our data, that constant is too small to give a useful
bound.

The fitted objective uses batches of about one thousand pairs, whereas retrieval accuracy is measured over
a gallery of five thousand images. For SigLIP, the softmax is a ranking surrogate rather than its training objective; see Appendix~\ref{app:hyperparams} for the experimental temperatures.
On a single Apple M4 Max, fitting either objective to about $2.4\times10^5$ caption--image pairs with $d=512$
takes one to two minutes.

\subsection{Additional linear constraints}\label{sec:guards}\label{app:proof-prop-scoreguard}

\Cref{thm:convexlift} allows further linear constraints on the query edit without loss of convexity, and
one such constraint concerns the association between the concept and the edited scores. If the original matched-pair scores are correlated with the concept, preserving them exactly also preserves that correlation. For example, one group may have systematically higher image--caption similarities. Linear guardedness of each
embedding does not prevent this, because the score is a product of the two embeddings rather than a linear
function of either. The \emph{score-concept guard} removes this association by requiring the matched-pair score to be
uncorrelated with every component of the concept. Because the score is linear in the effective score
matrix, this adds one linear constraint per component. This is score decorrelation, level (G2) of \Cref{def:levels}.

\begin{restatable}[Score-attribute decorrelation (score-concept guard) and its price\level{A}]{proposition}{rpropscoreguard}\label{prop:scoreguard}
Consider centred linear edits and the lifted squared score loss of \Cref{thm:gain}, with
$A_\Nset\succ0$ on a nonzero guarded score subspace. Let $T^s_k=\E_\pi[X_1X_2\T(Z_k-\E Z_k)]$. Score guardedness of an edit pair (level (G2) of \Cref{def:levels}) is the set of $p$
linear constraints $\ip{N}{T^s_k}=0$ on $N=P_1\T HP_2$, so the score-guarded problem is again a convex
quadratic program over a subspace of $\Nset$. If the rank condition of \Cref{thm:lifting} holds, its minimizer is reachable; under the centred conditions of \Cref{thm:onesided}, the gallery edit can also be fixed to its LEACE map. Its extra loss relative to the optimum $N^\star$ before imposing the score guard is
\[
c\T(\Theta\T A_\Nset^{-1}\Theta)\pinv c,
\]
where
$c_k=\ip{N^\star}{T^s_k}=\Cov(s_{N^\star},Z_k)$ and $\Theta=[V\T\vecop T^s_1,\dots,V\T\vecop T^s_p]$. The cost is zero iff the optimum without the score-concept guard already satisfies it. The guarantee concerns only the
covariance between the scalar score and $Z$: it implies neither independence of score and $Z$, nor
bilinear or nonlinear guardedness of the edited pair.
\end{restatable}
\begin{proof}
$\Cov(X_1\T NX_2,Z_k)=\E[X_1\T NX_2(Z_k-\E Z_k)]=\ip N{T^s_k}$, which is linear in $N$. The set
$\{N\in\Nset:\ip N{T^s_k}=0\ \forall k\}$ is a subspace of $\Nset$. Reachability and fixed-gallery
realization follow under the respective rank and invertibility assumptions in \Cref{thm:lifting,thm:onesided}. In the coordinates $N=N^\star+\mathrm{mat}(Vf)$, the constraints are
$\Theta\T f=-c$. These constraints are feasible because $N=0$ satisfies them. Set $u=A_\Nset^{1/2}f$ and $B=A_\Nset^{-1/2}\Theta$. The problem is to minimize $\norm u^2$ subject to $B\T u=-c$. Its minimum-norm solution is $u=-(B\T)\pinv c$, so the extra loss is $c\T(B\T B)\pinv c$. This gives the displayed formula even if the constraints are redundant.
\end{proof}

The increase in the lifted score loss is a quadratic function of the optimum's score-concept covariance
before imposing the score guard. It is zero exactly when that covariance is already zero.
The constraint controls only the covariance of the scalar score with the concept, not independence or
recovery from the pair of embeddings. The stronger bilinear constraints are studied in Appendix~\ref{app:guard-hierarchy}.

\subsection{Linearized objectives and re-normalized embeddings}\label{sec:pitfalls}\label{app:proof-prop-norm}

\paragraph{Linearization.}
One can obtain a convex surrogate by linearizing the score change around the unedited model. Writing
$P_i=I+D_i$ gives $P_1\T HP_2-H=D_1\T H+HD_2+D_1\T HD_2$. Dropping the last term yields a jointly
convex quadratic objective, but there is no general small-perturbation guarantee: $D_iC_i=-C_i$ forces a
nonzero change whenever $C_i\ne0$. The omitted term can be substantial, although it vanishes in
some instances. \Cref{prop:surrogate} gives an example in which LEACE improves on the linearized solution
in both score loss and distortion for every positive regularization weight and in the zero-weight limit. Over sixty random instances, the median
excess loss of the linearized optimum was $74\%$ (\Cref{fig:s2}(a)). The exact score-only lifting avoids
this approximation when the rank constraint is vacuous.

\paragraph{Re-normalization.}
Vision--language systems usually compare normalized embeddings. Normalization after editing can change
both retrieval scores and concept covariance; its effect depends on which modality is normalized.

\begin{restatable}[Re-normalization\level{A}]{proposition}{rpropnorm}\label{prop:norm}
\begin{enumerate}
\item For a fixed query $x_1$, the ranking of gallery items by $x_1\T P_1\T HP_2x_2$ is invariant to
  positive rescaling of the query, so normalizing a nonzero query does not affect retrieval rankings.
\item Linear guardedness is not preserved by normalization: there are $W=PX$ with $\Cov(W,Z)=0$ but
  $\Cov(W/\norm W,Z)\neq0$. For example, take $Z\sim\mathrm{Bern}(1/2)$ and an independent random sign $\eta$ taking values $-1$ and $1$ with equal probability, and
  $W=(1,\,Z\eta)$; then $\E[W\mid Z]=(1,0)$ for both values of $Z$, while
  $\E[W/\norm W\mid Z=1]=(1/\sqrt2,0)\neq(1,0)=\E[W/\norm W\mid Z=0]$.
\item $n(w)=w/\norm w$ has Jacobian $(I-ww\T/\norm w^2)/\norm w$ for $w\neq0$. If $X$ has a density and
  $P\neq0$, then $PX=0$ with probability zero.
\end{enumerate}
\end{restatable}
\begin{proof}
(1) Scaling the query by $c>0$ scales every score by $c$. (2) Direct computation:
$W/\norm W=(1,0)$ when $Z=0$, and $(1,\pm1)/\sqrt2$ when $Z=1$. (3) The Jacobian is standard. Since
$\ker P$ is a proper subspace when $P\neq0$, it is Lebesgue-null.
\end{proof}

Normalizing a query multiplies all its candidate scores by the same positive factor, whereas normalizing
gallery items can multiply different scores by different factors. Only the first operation preserves the
ranking automatically. Normalization can also reintroduce concept covariance: in the example, a difference
in conditional spread becomes a difference in conditional mean after division by the norm. Part (3) gives
the conditions for normalization to be defined and its Jacobian. We report raw
and cosine scores separately and measure leakage after normalization.

The bilinear theory controls raw scores. The following consequence of \Cref{prop:stability} states when a
small change in raw scores also leaves cosine rankings unchanged.

\begin{corollary}[Cosine margins]\label{cor:cosine-margin}
Let $H=I$ and consider one relevant and $n$ irrelevant candidates. Let the original query $x_1$ and candidates $x_{2,1},\dots,x_{2,n+1}$ have unit norm, and let
$s_j=x_1\T x_{2,j}$. Let $\widetilde x_1$ and $\widetilde x_{2,j}$ be the edited embeddings, with raw scores
$t_j=\widetilde x_1\T\widetilde x_{2,j}$ and norm products $n_j=\norm{\widetilde x_1}\norm{\widetilde x_{2,j}}$.
If $|t_j-s_j|\le\delta$ and $|n_j-1|\le\varepsilon<1$ for every candidate, then the cosine scores
$u_j=t_j/n_j$ satisfy $|u_j-s_j|\le(\delta+\varepsilon)/(1-\varepsilon)$. Consequently, in the notation of
\Cref{prop:stability}, whenever $|m_k|>2(\delta+\varepsilon)/(1-\varepsilon)$, the relevant candidate is among
the first $k$ under the edited cosine scores if and only if it was under the original scores.
\end{corollary}
\begin{proof}
Since $n_j\ge1-\varepsilon>0$, the edited embeddings are nonzero and $u_j$ is defined. Write
$u_j-s_j=\big(t_j-s_j+s_j(1-n_j)\big)/n_j$. By the Cauchy--Schwarz inequality $|s_j|\le1$, so
$|u_j-s_j|\le(\delta+\varepsilon)/(1-\varepsilon)$. Because the original embeddings have unit norm, the
original scores are also cosine scores, and \Cref{prop:stability} applied with this bound gives the second
statement.
\end{proof}

The condition is sufficient, deterministic and holds query by query. A small expected squared score change
bounds an average, not the largest change over a gallery, so it does not imply the condition, and our solvers
control neither $\delta$ nor $\varepsilon$; we have not evaluated them for the fitted edits. The corollary gives a sufficient condition for preserving cosine rankings; it does not establish why the
cosine results in \Cref{sec:cosine-cap} differ from the raw-score results.

\subsection{A guarded edit for a normalized gallery}\label{app:normalized-gallery}

Normalizing gallery items can change their relative scores. If we fix the edited gallery and normalize its vectors before fitting the query edit, however, only the query varies. Normalizing a nonzero query rescales all its scores by the same positive factor and leaves their order unchanged (\Cref{prop:norm}). We can therefore fit the query edit by comparing margins against the fixed, normalized gallery.

Let $v_j=\widetilde x_{2,j}/\norm{\widetilde x_{2,j}}$ denote a fixed, nonzero edited gallery vector after normalization. Write the affine query edit as $P\hat x_1$, where $\hat x_1=(x_1-\mu_1,1)$, $P\in\R^{d\times(d+1)}$ and $P\widehat C_1=0$ is the guardedness constraint. Let $P_L=[\Pi_1,\mu_1]$ be the fitted LEACE map and $R=[I,\mu_1]$ the identity edit in these coordinates. For fitting query $i$, select a relevant candidate and a set of irrelevant candidates indexed by $k$. Let $m_{ik}$ be the original score difference between the relevant candidate and candidate $k$, and $g_{ik}$ the difference between their normalized edited gallery vectors. The objective used in our experiments is
\begin{equation}\label{eq:norm-gallery}
\mathcal J_\lambda(P)=\E_{i,k}[(g_{ik}\T P\hat x_{1,i}-m_{ik})^2]+\lambda\E_i\norm{(P-P_L)\hat x_{1,i}}^2,
\qquad P\widehat C_1=0.
\end{equation}
The first term penalizes squared changes in the original margins; the second penalizes squared deviations from the LEACE-edited queries. The two averages need not use the same observations as those used to estimate the guard. Let $H_q=\E_i[\hat x_{1,i}\hat x_{1,i}\T]$ and $Q_C=I-\widehat C_1\widehat C_1\pinv$.

\begin{proposition}[Guarded query edits for a normalized gallery]\label{prop:normalized-gallery}
For a fixed normalized gallery and a nonzero edited query, cosine ranking is equivalent to ranking by $(P\hat x_1)\T v_j$. The problem in \eqref{eq:norm-gallery} is convex for $\lambda\ge0$, with a unique minimizer if $\lambda>0$ and $H_q\succ0$. LEACE minimizes it if and only if
\[
\E_{i,k}[(g_{ik}\T P_L\hat x_{1,i}-m_{ik})g_{ik}\hat x_{1,i}\T]Q_C=0.
\]
If this condition fails and $\lambda>0$, $H_q\succ0$, the minimizer has strictly smaller fitted squared margin error than LEACE.
\end{proposition}
\begin{proof}
The cosine score is $(P\hat x_1)\T v_j/\norm{P\hat x_1}$. Its denominator is positive and independent of $j$, proving the ranking claim. Both terms in the objective are squared norms of affine functions of $P$. The second derivative along a feasible direction $D$, with $D\widehat C_1=0$, is
\[
2\E_{i,k}(g_{ik}\T D\hat x_{1,i})^2+2\lambda\tr(DH_qD\T).
\]
For $\lambda>0$ and $H_q\succ0$, this is strictly positive for $D\ne0$. The objective is then strictly convex and coercive on the feasible subspace, so the minimizer exists and is unique.

At $P_L$, the second term has zero gradient. The gradient of the first term is twice the expectation in the statement. Each row of a feasible direction lies in the range of $Q_C$, so the gradient is orthogonal to every feasible direction exactly when the displayed condition holds. Convexity makes this condition necessary and sufficient. If it fails, the minimizer has a strictly smaller objective than $P_L$. Since the penalty is nonnegative and vanishes at $P_L$, its margin error must also be strictly smaller.
\end{proof}

If the query moments in the penalty are those used to fit LEACE, then for any feasible $P$,
\[
\E_i\norm{(P-R)\hat x_{1,i}}^2
=\E_i\norm{(P_L-R)\hat x_{1,i}}^2
 +\E_i\norm{(P-P_L)\hat x_{1,i}}^2.
\]
Indeed, the cross term vanishes by the first-order optimality of LEACE for distortion under these moments. In that case, the objective differs from the distortion-penalized objective only by a constant. This equivalence need not hold when the fitting queries are a subset of the data used to fit LEACE. Our text-to-image experiment uses one fixed caption per fitting image for the margins and penalty, while LEACE and the guard use all fitting captions (Appendix~\ref{app:highloss}).

The objective does not maximize Recall@$K$ or preserve the cosine values themselves. It concerns one retrieval direction and a fixed gallery; reversing the direction changes the problem. Guardedness applies before normalization, so residual covariance after normalization must be measured. Fitting a linear query map to a fixed index is not new in itself; the result identifies the guarded feasible directions and when LEACE is optimal for this margin objective. We use preconditioned conjugate gradients in coordinates that enforce the guard and make the penalty a squared Euclidean norm.

\subsection{Failure of the linearized objective}\label{app:proof-prop-surrogate}
The discarded product term in Appendix~\ref{sec:pitfalls} can change the optimum even under independent pairing.
The following example compares the surrogate solution with the exact score-optimal LEACE maps.

\begin{restatable}[The linearized joint surrogate is not consistent\level{A}]{proposition}{rpropsurrogate}\label{prop:surrogate}
The quadratic surrogate obtained by dropping $D_1\T HD_2$ can be strictly suboptimal for the exact score
loss, even when separate LEACE edits are optimal. For $\Sigma_{11}=\Sigma_{22}=H=I_2$, $C_1=e_1$,
$C_2=(1,1)\T/\sqrt2$, product pairing and $M_i=I$, the unique surrogate minimizer for $\lambda>0$ (and its limit at $\lambda=0$) has exact score loss
$\tfrac32+\tfrac1{8(1+\lambda)^4}$, whereas LEACE (the exact optimum) attains
$\tfrac32$; the surrogate's total distortion is $2+(1+\lambda)^{-2}$ versus $2$ for LEACE. Thus LEACE strictly dominates these surrogate solutions in both criteria.
\end{restatable}
\begin{proof}
Under product pairing with identity covariances and $H=I$, the surrogate objective is
$\fro{\Delta_1\T+\Delta_2}^2+\lambda(\fro{\Delta_1}^2+\fro{\Delta_2}^2)$. The constraints are
parametrized by
\[
\Delta_1=\begin{bmatrix}-1&a\\0&b\end{bmatrix},\qquad \Delta_2=-c_2c_2\T+\gamma w\T,
\]
with $c_2=(1,1)\T/\sqrt2$, $w=(1,-1)\T/\sqrt2$ and $\gamma\in\R^2$. The objective is a strictly convex
quadratic in $(a,b,\gamma)$ for $\lambda>0$, with stationary point
\[
P_1=\begin{bmatrix}0&\frac1{2(1+\lambda)}\\[2pt]0&\frac{\lambda+3/2}{1+\lambda}\end{bmatrix},\qquad
P_2=\begin{bmatrix}\frac{\lambda+2}{2(1+\lambda)}&-\frac{\lambda+2}{2(1+\lambda)}\\[2pt]-\frac12&\frac12\end{bmatrix}.
\]
At $\lambda=0$, the displayed limit is a minimizer by continuity; uniqueness is not asserted. Direct computation gives
$\fro{P_1\T P_2-I}^2=\tfrac32+\tfrac1{8(1+\lambda)^4}$ and
$\fro{P_1-I}^2+\fro{P_2-I}^2=2+(1+\lambda)^{-2}$. LEACE gives
$P_1=\diag(0,1)$ and $P_2=I-c_2c_2\T$, with score loss $2-\cos^2(\pi/4)=\tfrac32$ (Theorem~\ref{thm:price})
and distortion $1+1=2$.
\end{proof}

\subsection{Finite-sample guardedness and leakage bounds}\label{sec:estimation}\label{app:proof-lem-residual}\label{app:proof-thm-finite}\label{app:proof-prop-budget}

Guardedness is imposed on an estimated cross-covariance $\widehat C$ computed from the fitting data, and
an edit that satisfies $\widehat A\widehat C=0$ exactly can still leak on new data. Recent work quantifies residual separation in finite samples. \citet{aimoldin2026detecting} derive minimax limits for linear repair of a mean shift from paired calibration measurements under a distortion budget, and \citet{kaleem2026labels} gives a lower bound for affine-equivariant concept erasers under a Gaussian model. We instead bound the norm of the concept covariance, for vector-valued concepts and any edit guarded on the fitting data. The following identity relates that leakage to the covariance estimation error.

\begin{restatable}[Residual population leakage after empirical erasure\level{A}]{lemma}{rlemresidual}\label{lem:residual}
Let $C=\Cov(X,Z)$ be the population cross-covariance and $\widehat C$ an estimate of it. For every,
possibly data-dependent, matrix $\widehat A$ with $\widehat A\widehat C=0$,
\[
\widehat AC=\widehat A(C-\widehat C),\qquad \fro{\widehat AC}\le\norm{\widehat A}_2\,\fro{C-\widehat C}.
\]
No independence between $\widehat A$ and $\widehat C$ is required. For each realized fitted affine edit
$x\mapsto\widehat A(x-\mu)+\mu+b$, its covariance with $Z$ on the population is $\widehat AC$,
so the offset does not affect leakage.
\end{restatable}
\begin{proof}
Since $\widehat A\widehat C=0$, we have $\widehat AC=\widehat AC-\widehat A\widehat C=\widehat A(C-\widehat C)$.
The inequality follows from $\fro{XY}\le\norm X_2\fro Y$. The identity and inequality hold deterministically for every matrix satisfying $\widehat A\widehat C=0$, so they remain valid when $\widehat A$ is
computed from the same sample as $\widehat C$. For the affine edit,
$\Cov\big(\widehat A(X-\mu)+\mu+b,\,Z\big)=\widehat A\Cov(X,Z)=\widehat AC$, because adding a constant
vector does not change a covariance.
\end{proof}

The residual identity expresses population leakage in terms of the error in the fitted cross-covariance. Concentration of this error gives the following high-probability bound.

\begin{restatable}[Finite-sample leakage\level{A}]{theorem}{rthmfinite}\label{thm:finite}
Let $(X,Z)$ have means $\mu,\nu$ and covariances $\Sigma,\Sigma_Z$, respectively, with
$\norm{X-\mu}\le R_X$ and $\norm{Z-\nu}\le R_Z$ almost surely (for unit-norm embeddings, $R_X\le2$).
Let $\widehat C$ be the sample cross-covariance (with divisor $n$) from $n\ge1$ i.i.d.\ draws.
For $0<\delta<1$, put $L=\log(6/\delta)$ and define
\[
\begin{aligned}
a_X&=\frac{2R_XL}{n}+\sqrt{\frac{2\tr(\Sigma)L}{n}},\\
a_Z&=\frac{2R_ZL}{n}+\sqrt{\frac{2\tr(\Sigma_Z)L}{n}},\\
\varepsilon_n(\delta)&=\frac{2R_XR_ZL}{n}+R_Z\sqrt{\frac{2\tr(\Sigma)L}{n}}+a_Xa_Z.
\end{aligned}
\]
With probability at least $1-\delta$, simultaneously for every (possibly data-dependent) edit
$\widehat P$ with $\widehat P\widehat C=0$,
\[
\fro{\Cov(\widehat PX,Z)}\le\norm{\widehat P}_2\,\varepsilon_n(\delta).
\]
\end{restatable}
\begin{proof}
We use the Hilbert-space Bernstein inequality \citep{pinelis1994,smale2007}: if $\xi_1,\dots,\xi_n$ are
i.i.d.\ in a Hilbert space with $\norm\xi\le\widetilde M$ a.s.\ and $\E\norm\xi^2\le\sigma^2$, then
with probability at least $1-\delta$
\[
\Big\lVert\frac1n\textstyle\sum_i\xi_i-\E\xi\Big\rVert\le\frac{2\widetilde M\log(2/\delta)}n+\sqrt{\frac{2\sigma^2\log(2/\delta)}n}.
\]
We have the identity
$\widehat C-C=\big[\frac1n\sum_i(x_i-\mu)(z_i-\nu)\T-C\big]-(\bar x-\mu)(\bar z-\nu)\T$, and apply the
inequality three times, each with failure probability $\delta/3$:
\begin{itemize}
\item to $\eta=(X-\mu)(Z-\nu)\T$ in Frobenius norm, with $\norm\eta\le R_XR_Z$ and
  $\E\norm\eta^2\le R_Z^2\tr\Sigma$;
\item to $X-\mu$, with $\E\norm{X-\mu}^2=\tr\Sigma$;
\item to $Z-\nu$, with $\E\norm{Z-\nu}^2=\tr\Sigma_Z$.
\end{itemize}
A union bound gives $\fro{\widehat C-C}\le\varepsilon_n(\delta)$. On this event, every $\widehat P$
with $\widehat P\widehat C=0$ satisfies
$\fro{\widehat PC}=\fro{\widehat P(C-\widehat C)}\le\norm{\widehat P}_2\fro{C-\widehat C}$.
\end{proof}

The bound depends on total variance rather than explicitly on the ambient dimension. A separate
concentration result controls the estimation error in the score loss itself.
\begin{lemma}[Deviation of empirical score loss]\label{lem:score-deviation}
Let $(X_{1i},X_{2i})_{i=1}^n$ be i.i.d.\ pairs from $\pi$, with $\norm{X_1}\norm{X_2}\le R^2$ almost surely.
Let $\widehat\G$ be the empirical average of $(X_2\otimes X_1)(X_2\otimes X_1)\T$ and
$\widehat q(K)=\vecop(K)\T\widehat\G\vecop(K)$. With probability at least $1-\delta$, simultaneously for all $K$,
\begin{align*}
|\widehat q(K)-q(K)|&\le\varepsilon_G\fro K^2,\\
\varepsilon_G&=\sqrt{\frac{2R^4\norm{\G}\log(2d_1d_2/\delta)}{n}}
+\frac{2R^4\log(2d_1d_2/\delta)}{3n}.
\end{align*}
\end{lemma}
\begin{proof}
Apply matrix Bernstein \citep[Thm.~6.1.1]{tropp2015} to
$Y_i=(a_ia_i\T-\G)/n$, where $a_i=x_{2i}\otimes x_{1i}$. Here $\norm{Y_i}\le R^4/n$ (a difference of
p.s.d.\ matrices of norm at most $R^4$), and
$\norm{\sum\E Y_i^2}\le\norm{\E\norm a^2aa\T}/n\le R^4\norm\G/n$. Finally,
$|\widehat q(K)-q(K)|=|\vecop K\T(\widehat\G-\G)\vecop K|\le\norm{\widehat\G-\G}\fro K^2$.
\end{proof}

The cross-covariance estimation bound decreases with sample size and involves the total variance
$\tr\Sigma$. The operator norm determines how much the edit can amplify that error. The score-loss bound controls the deviation between fitted and population score loss uniformly over score-matrix changes $K$;
the deviation is bounded in proportion to $\fro K^2$. A small fitted loss alone
is therefore insufficient when the score-matrix change is large.

An unregularized compensating edit can have a large operator norm and amplify estimation error. In our
experiments, satisfying the fitting constraint to machine precision does not prevent substantial leakage
on new data (\Cref{sec:experiments}). As a quantitative tool, however, the bound is weak. On CLIP, the operator norm of the compensating edits is in the thousands and that of LEACE about $19$, so the bound
exceeds the leakage of the unedited model by orders of magnitude.

The operator norm does not account for the variance of the data in the directions changed by an edit.
A large change along a low-variance direction may contribute little to representation distortion but amplify
error in the estimated concept covariance. The following bound uses both distortion and whitened covariance
estimation error.

\begin{restatable}[A leakage budget for regularized compensation\level{A}]{proposition}{rpropbudget}\label{prop:budget}
Let $\widehat\Sigma\succ0$ and $\widehat C$ be the fitted covariance and cross-covariance of one modality,
$\widehat\Pi$ the corresponding LEACE projector, and $\widehat\Dcal(A)=\fro{(A-I)\widehat\Sigma^{1/2}}^2$ the
distortion of an edit $A$. Let $f\ge0$ be any objective of the edit (for instance the score loss or the
ranking divergence with the other modality's edit fixed), let $\lambda>0$, and let $\widehat A$ satisfy
$\widehat A\widehat C=0$ and $f(\widehat A)+\lambda\widehat\Dcal(\widehat A)\le
f(\widehat\Pi)+\lambda\widehat\Dcal(\widehat\Pi)$; every minimizer of the regularized problem does. Then,
for every matrix $C$ of the shape of $\widehat C$, such as the population or a held-out cross-covariance,
and with $\eta=\norm{\widehat\Sigma^{-1/2}(C-\widehat C)}_2$:
\begin{enumerate}
\item $\widehat\Dcal(\widehat A)\le\widehat\Dcal(\widehat\Pi)+\big(f(\widehat\Pi)-f(\widehat A)\big)/\lambda$;
\item $\fro{\widehat AC}\le\fro{C-\widehat C}+\sqrt{\widehat\Dcal(\widehat A)}\,\eta$, and the same holds for
  $\widehat\Pi$ with $\widehat\Dcal(\widehat\Pi)$;
\item $\fro{\widehat AC}\le\fro{C-\widehat C}+\Big(\sqrt{\widehat\Dcal(\widehat\Pi)}+\sqrt{f(\widehat\Pi)/\lambda}\Big)\eta$.
  In particular, $\lambda\ge f(\widehat\Pi)\,\eta^2/\varepsilon^2$ guarantees that this bound exceeds the
  corresponding bound for LEACE by at most $\varepsilon$.
\end{enumerate}
\end{restatable}
\begin{proof}
(1) Rearrange the assumed inequality: $\lambda\widehat\Dcal(\widehat A)\le\lambda\widehat\Dcal(\widehat\Pi)+f(\widehat\Pi)-f(\widehat A)$,
and divide by $\lambda>0$.

(2) Because $\widehat A\widehat C=0$,
\[
\widehat AC=\widehat A(C-\widehat C)=(\widehat A-I)(C-\widehat C)+(C-\widehat C).
\]
By the triangle inequality and $\fro{XY}\le\fro X\norm Y_2$,
\[
\fro{(\widehat A-I)(C-\widehat C)}=\fro{(\widehat A-I)\widehat\Sigma^{1/2}\,\widehat\Sigma^{-1/2}(C-\widehat C)}
\le\sqrt{\widehat\Dcal(\widehat A)}\;\eta .
\]
The same argument applies to $\widehat\Pi$, since $\widehat\Pi\widehat C=0$.

(3) Insert (1) into (2), drop $-f(\widehat A)\le0$, and use $\sqrt{a+b}\le\sqrt a+\sqrt b$. The bound for
LEACE from (2) is $\fro{C-\widehat C}+\sqrt{\widehat\Dcal(\widehat\Pi)}\,\eta$, so the excess is at most
$\sqrt{f(\widehat\Pi)/\lambda}\,\eta\le\varepsilon$ under the stated condition on $\lambda$.

For affine edits in homogeneous coordinates, the regularizer used by the solvers is
$\widehat\Dcal(A)+\norm{b-b_0}^2$, where $b-b_0$ is the change of offset relative to the reference map;
it vanishes for affine LEACE. The offset term is nonnegative, so (1) to (3) hold verbatim with
$\widehat\Dcal(\widehat A)$ bounded by the full regularizer. Cross-covariances do not depend on offsets.
\end{proof}

Part (1) bounds the additional distortion by the reduction in the fitted objective divided by $\lambda$.
Part (2) combines this distortion with the whitened covariance estimation error: changes along low-variance
directions may have small distortion but amplify estimation error. On CLIP, the bound is much tighter than the operator-norm bound and tracks
the increase in leakage as $\lambda\to0$ (\Cref{sec:experiments}).

Part (3) gives a rule for choosing $\lambda$ for a specified target covariance. Using development data to estimate $\eta$ gives a tuning heuristic, not a certified population bound. In our example, it is conservative: with $\varepsilon$ equal to a quarter of the leakage of LEACE, it selects $\lambda\approx2.7$ on CLIP, a value at which the score-preserving edit has returned almost to LEACE. In our experiments, we therefore choose $\lambda$ on a development split by a rule fixed in advance
(\Cref{sec:setup}): maximize retrieval accuracy subject to development leakage at most $1.25$ times that of
LEACE. This caps leakage on the development split but, as \Cref{sec:rq3} shows, not exactly on the test
split.

\subsection{Leakage under distribution shift}\label{app:proof-prop-shift}
Even with exact source-distribution moments, guardedness need not transfer when the concept covariance changes.
The following bound identifies the part of the target concept covariance that can remain after such an edit.

\begin{restatable}[Leakage under distribution shift\level{A}]{proposition}{rpropshift}\label{prop:shift}
If $PC_s=0$ for the source concept covariance $C_s$, then on any target distribution
$\fro{\Cov_t(PX,Z)}\le\norm P_2\,\fro{(I-\Pi_s)C_t}$, where $\Pi_s$ is any projector onto $\col(C_s)$.
Guardedness transfers exactly iff $\col(C_t)\subseteq\ker P$ (which contains $\col(C_s)$).
\end{restatable}
\begin{proof}
Since $PC_s=0$, $P\Pi_s=0$ and $PC_t=P(I-\Pi_s)C_t$. Taking norms gives the bound. Exact
transfer, $PC_t=0$, means $\col(C_t)\subseteq\ker P$.
\end{proof}

If labelled data from several source distributions with concept covariances $C_{s_1},\dots,C_{s_K}$ are available, one can require $PC_{s_k}=0$ for all of them. This is the single constraint $PC_\star=0$ with $C_\star=[C_{s_1},\dots,C_{s_K}]$. The characterization of attainable score matrices and the convex formulations in \Cref{thm:lifting,thm:convexlift} use the concept matrices only through such constraints. They therefore remain valid with the stacked matrix of each modality, while the score moments are those of the distribution on which the objective is defined. The role of separate LEACE edits is then taken by the minimum-distortion edits for the stacked constraints. \Cref{prop:shift} also applies, with $\Pi_s$ a projector onto $\col(C_\star)$, so the bound can only become tighter in its second factor. Additional constraints cannot lower the optimal loss, however, and a new distribution can still contribute directions outside $\col(C_\star)$. We state this extension for completeness and do not evaluate it for retrieval.

\section{Joint Concept Recovery and Stronger Guardedness}\label{app:leakage}

Marginal covariance constraints do not control interactions between two edited representations.
Appendix~\ref{app:ext-leakage} gives an example of joint concept recovery; Appendix~\ref{app:guard-hierarchy}
distinguishes the stronger score and bilinear constraints from independence. Appendix~\ref{app:interaction-leakage}
explains how class-conditional second moments allow recovery. For jointly Gaussian data, the stronger constraints
add nothing to marginal guardedness (Appendix~\ref{app:proof-prop-gauss}); on finite samples, exact bilinear
guardedness can severely restrict the edits (Appendix~\ref{app:proof-rem-samplerank}).

\subsection{Joint recovery from marginally guarded representations}\label{app:ext-leakage}

Coordinated erasure, like LEACE and SPLINCE applied to each modality, guarantees that each edited embedding is linearly
guarded on the data used for fitting. For binary or one-hot concepts, no affine predictor on either embedding improves on the best constant predictor under expected convex loss, as explained in \Cref{sec:prelim}. In a multimodal system, however, an
observer may have access to both embeddings of a matched pair, and this changes what can be inferred. For example, let $U$ and $V$ be independent uniform random signs and $Z=UV$. Then $U$
and $V$ are each uncorrelated with $Z$, yet the pair determines $Z$ exactly through the single product
feature $UV$.

\subsection{A hierarchy of guarantees}\label{app:guard-hierarchy}\label{app:proof-prop-bilincov}\label{app:proof-thm-hierarchy}

Consider matched pairs with centred embeddings $\bar X_i=X_i-\E X_i$ and edited embeddings
$\widetilde X_i=P_i\bar X_i$. The guarantees that can be asked of such a pair differ in which functions of
the pair they control.

\begin{definition}[Levels of guardedness for a pair of edits]\label{def:levels}
We say that the edited pair satisfies
(G1) \emph{marginal linear guardedness} if $\Cov(\widetilde X_i,Z)=0$ for both modalities;
(G2) \emph{score decorrelation} if $\Cov(\widetilde X_1\T H\widetilde X_2,Z)=0$, which is what the score-concept guard enforces;
(G3) \emph{bilinear guardedness} if $\Cov(\widetilde X_1\T W\widetilde X_2,Z)=0$ for every matrix $W$;
(G4) \emph{degree-two guardedness} if (G1) and (G3) hold and, in addition, no quadratic form
$\widetilde X_i\T W\widetilde X_i$ within one modality covaries with $Z$; and
(G5) \emph{independence} if the edited pair is statistically independent of $Z$.
\end{definition}

(G1) is what LEACE, SPLINCE and coordinated erasure enforce, one modality at a time. (G2) adds one function of the pair, the score the model actually computes,
so that the similarity of a matched pair has zero covariance with the concept. (G3) extends this
to every bilinear function of the pair, that is, to every probe that may multiply a coordinate of the
caption with a coordinate of the image, as in the sign example. (G4) further includes quadratic functions
within one modality, which detect differences in spread rather than in mean, and (G5) requires independence of the entire pair and the concept. (G1) is linear in each edit, and (G2) is linear in the effective score matrix. Both (G2) and (G3)
are linear in the query edit when the gallery is fixed, so they can be imposed in the fixed-gallery
optimization.

Just as linear probes on one embedding are governed by its cross-covariance $C$ with the concept, bilinear
probes on the pair are governed by a single moment of the data. Let $T_k=\E[\bar X_1\bar X_2\T(Z_k-\E Z_k)]$,
a $d_1\times d_2$ matrix, be the centred third cross-moment of the pair with the $k$-th component of the
concept. Its $(a,b)$ entry measures how the product of the $a$-th caption coordinate and the $b$-th image
coordinate covaries with the concept. In the sign example, it is the single number $\E[UVZ]=1$, while both
cross-covariances vanish.

\begin{restatable}[Bilinear covariance and the third cross-moment\level{A}]{proposition}{rpropbilincov}\label{prop:bilincov}
Assume the expectations below exist, and let $P_1$, $P_2$ be deterministic matrices and
$\widetilde X_i=P_i\bar X_i$. Then for every matrix $W$ and every component $k$,
\[
\Cov\big(\widetilde X_1\T W\widetilde X_2,Z_k\big)=\ip{W}{P_1T_kP_2\T}.
\]
Consequently, every centred bilinear probe of the edited pair has zero covariance with each $Z_k$ if and
only if $P_1T_kP_2\T=0$ for every $k$.
\end{restatable}
\begin{proof}
Write $\bar Z_k=Z_k-\E Z_k$. Since $\widetilde X_1\T W\widetilde X_2$ is a scalar,
$\widetilde X_1\T W\widetilde X_2=\tr\big(W\T P_1\bar X_1\bar X_2\T P_2\T\big)$, and therefore
\[
\Cov\big(\widetilde X_1\T W\widetilde X_2,Z_k\big)=\E\big[\widetilde X_1\T W\widetilde X_2\,\bar Z_k\big]
=\tr\Big(W\T P_1\,\E\big[\bar X_1\bar X_2\T\bar Z_k\big]P_2\T\Big)=\ip{W}{P_1T_kP_2\T},
\]
where the first equality uses $\E\bar Z_k=0$ and linearity of the trace, and the expectation moves inside
because $P_1$, $P_2$ and $W$ are deterministic. The inner product vanishes for every $W$ if and only if
$P_1T_kP_2\T=0$, which proves the second statement.
\end{proof}

For centred pairs, bilinear guardedness is equivalent to one matrix equation per concept component. For affine edits, the bilinear form also contains terms linear in either
embedding. Their concept covariances vanish under marginal guardedness, which is why (G1) is required in
part (2) of the next theorem.

\begin{restatable}[Guardedness hierarchy\level{A}]{theorem}{rthmhierarchy}\label{thm:hierarchy}
\begin{enumerate}
\item (G5) $\Rightarrow$ (G4) $\Rightarrow$ (G1)$\wedge$(G3) $\Rightarrow$ (G1)$\wedge$(G2)
  $\Rightarrow$ (G1), and every implication is strict.
\item For edit pairs satisfying (G1), (G3) holds iff $P_1T_kP_2\T=0$ for every $k$.
\end{enumerate}
\end{restatable}
\begin{proof}
\emph{(1) Implications.} (G5)$\Rightarrow$(G4) because covariances of functions of independent
variables vanish. (G4)$\Rightarrow$(G1)$\wedge$(G3) by definition. (G3) with $W=H$ is (G2).

\emph{(1) Strictness.} The following examples show that none of the implications can be reversed in general.
\begin{itemize}
\item (G1) without (G2): $U,V$ independent uniform random signs, $Z=UV$, $X_1=U$, $X_2=V$, $H=1$. Then
  $\Cov(U,Z)=\E V=0$, but $\Cov(UV,Z)=1$.
\item (G1)$\wedge$(G2) without (G3): $X_1=(U,U')$, $X_2=(V,V')$ with $U',V'$ independent uniform random signs, also independent of $U,V$, and
  $H=\diag(0,1)$. Then the score $U'V'$ is independent of $Z$, but $W=e_1e_1\T$ recovers $Z$.
\item (G1)$\wedge$(G3) without (G4): $X_1=\sigma_Z\xi$ with $Z\sim\mathrm{Bern}(1/2)$, $\xi$ an independent uniform random sign, $\sigma_0=1$, $\sigma_1=2$,
  and $X_2$ independent noise. All cross moments vanish, but $\Cov(X_1^2,Z)\neq0$.
\item (G4) without (G5): let $X_2$ be independent of $(X_1,Z)$ with finite second moments, and take
  $Z\sim\mathrm{Bern}(1/2)$, $X_1\mid Z=0\sim\mathrm{Unif}\{-1,1\}$ and
  $X_1\mid Z=1$ takes the values $-\sqrt2,0,\sqrt2$ with probabilities $1/4,1/2,1/4$; first and second moments match, but the laws
  differ.
\end{itemize}

\emph{(2)} Expanding the affine edits, $\E[\widetilde X_1\widetilde X_2\T(Z_k-\E Z_k)]$ equals
$P_1T_kP_2\T$ plus terms containing $P_iC_i$, which vanish under (G1).
\end{proof}

The bilinear constraint may require removing many directions. With the gallery fixed, however, it is
linear in the remaining edit and can be enforced using constrained least squares.
\begin{proposition}[Rank bound and fixed-gallery bilinear guardedness]\label{prop:bilinear-rank}
If $P_1T_kP_2\T=0$, then
\[
\rank P_1+\rank P_2\le d_1+d_2-\rank T_k,
\]
and this bound is tight. Given a guarded $P_2$, a minimum-distortion $P_1$ (for every metric) satisfying
(G1) and (G3) is the LEACE projector of modality~1 for the enlarged concept matrix
\[
[C_1,\,T_1P_2\T,\dots,T_pP_2\T].
\]
\end{proposition}
\begin{proof}
\emph{Rank bound.} Let $\mathcal U=\mathrm{row}(P_1)$ and $\mathcal V=\mathrm{row}(P_2)$. Then
$P_1T_kP_2\T=0$ iff $\mathcal U\perp T_k\mathcal V$. Hence
\[
\dim\mathcal U\le d_1-\dim T_k\mathcal V\le d_1-(\dim\mathcal V-(d_2-\rank T_k)).
\]
Tightness: take $\mathcal V=\R^{d_2}$ and $\mathcal U=(\col T_k)^\perp$.

\emph{Fixed gallery.} For fixed $P_2$, the conditions are linear in $P_1$:
$P_1[C_1,T_1P_2\T,\dots]=0$. The columns lie in $\col(\Sigma_{11})$, because $T_k$ is a cross-moment of
$\bar X_1$. The fixed gallery is guarded by assumption, so Lemma~\ref{lem:rls} applies to the query constraint.
\end{proof}

Eliminating the cross-moment $T_k$ requires removing at least $\rank T_k$ dimensions in total.
With the gallery fixed, the enlarged concept matrix specifies the directions the query edit must remove. The extra constraints are linear in the query edit, so they can
be included in either coordinated objective without losing convexity.

The rank of the empirical cross-moment can exceed that of its population counterpart. When it is full rank,
\Cref{rem:samplerank} bounds the combined ranks of exactly bilinearly guarded edits. For equal-dimensional
modalities with a high-rank gallery LEACE map, this can leave very few query dimensions. We therefore constrain
only the $r$ leading singular directions of the stacked matrix
$[\widehat T_1\Pi_2\T,\dots,\widehat T_p\Pi_2\T]$, which we call \emph{rank-truncated bilinear suppression}
of rank $r$. It does not impose exact bilinear guardedness. \Cref{sec:rq4} reports the empirical trade-off
with retrieval accuracy, and Appendix~\ref{app:full-rq4} gives the residuals $\fro{P_1\widehat T_kP_2\T}$.

\subsection{Bilinear recovery under an alignment model}\label{app:interaction-leakage}\label{app:proof-prop-alignment}

A bilinear probe can recover differences in conditional second moments when matched embeddings are
related by a linear map. To characterize this mechanism, let $M$ be the probe matrix, $W$ the linear
map relating the two embeddings, and $Q_k$ a within-modality third moment. The result below assumes
independent residual noise; it does not establish that this model holds for all contrastive embeddings.

\begin{restatable}[Why bilinear leakage survives linear erasure\level{A}]{proposition}{rpropalignment}\label{prop:alignment}
Suppose matched pairs satisfy $X_2=WX_1+\varepsilon$, with $\varepsilon$ independent of $(X_1,Z)$,
$\E\varepsilon=0$ and centred $X_1$. Then, for all $P_1,P_2,M$,
\begin{gather*}
\Cov\big((P_1X_1)\T M(P_2X_2),Z_k\big)=\ip{P_1\T MP_2W}{Q_k},\\
Q_k=\E\big[X_1X_1\T(Z_k-\E Z_k)\big],
\end{gather*}
so the concept covariance of every bilinear probe equals that of a quadratic probe on one modality, and bilinear guardedness
holds iff $P_1Q_k(P_2W)\T=0$ for all $k$. If $Z$ is binary with $\Pr(Z=1)=\pi$ and both edits are
linearly guarded ($P_iC_i=0$), then
\[
P_1Q(P_2W)\T=\pi(1-\pi)\,P_1\big(\Sigma_{X_1\mid Z=1}-\Sigma_{X_1\mid Z=0}\big)(P_2W)\T ,
\]
which depends only on class-conditional \emph{covariance} differences. Linear guardedness does not
constrain these. If $(X_1,Z)$ is jointly Gaussian, $Q_k=0$.
\end{restatable}
\begin{proof}
With $\bar Z=Z_k-\E Z_k$,
$\E[(P_1X_1)\T MP_2(WX_1+\varepsilon)\bar Z]=\E[X_1\T P_1\T MP_2WX_1\bar Z]+\E[X_1\T P_1\T MP_2\varepsilon\bar Z]$.
The second term vanishes: $\varepsilon$ is independent of $(X_1,Z)$ and has mean zero. The first equals
$\ip{P_1\T MP_2W}{\E[X_1X_1\T\bar Z]}$. Writing
$\ip{P_1\T MP_2W}{Q}=\tr(W\T P_2\T M\T P_1Q)=\ip{M}{P_1QW\T P_2\T}$, the covariance vanishes for all $M$
iff $P_1QW\T P_2\T=0$.

For binary $Z$ and centred $X_1$, put $\mu_z=\E[X_1\mid Z=z]$ and $\Sigma_z=\Cov(X_1\mid Z=z)$. Then
$Q=\pi(1-\pi)\big(\Sigma_1-\Sigma_0+\mu_1\mu_1\T-\mu_0\mu_0\T\big)$. Since $C_1\propto\mu_1-\mu_0$,
guardedness gives $P_1\mu_1=P_1\mu_0=:v$, and
\[
P_1(\mu_1\mu_1\T-\mu_0\mu_0\T)=v(\mu_1-\mu_0)\T .
\]
Further, $W(\mu_1-\mu_0)$ is the class-mean difference of $X_2$, which is proportional to $C_2$ and so
is killed by $P_2$. Hence $v(\mu_1-\mu_0)\T W\T P_2\T=0$. For jointly Gaussian $(X_1,Z)$, all third
central moments vanish.
\end{proof}

Under the alignment model, the covariance of a bilinear probe with the concept is determined by its quadratic component on the first modality. For a binary concept,
its covariance with the concept depends on differences in class-conditional covariances. LEACE equalizes conditional means but does not generally equalize
conditional covariances; the latter are transformed by the edit and may still differ. For jointly Gaussian
$(X_1,X_2,Z)$, marginal linear guardedness instead implies independence of the edited pair and $Z$
(\Cref{prop:gauss}).

The bilinear probes in \Cref{sec:rq4} recover the concept above the majority rate after marginally guarded
edits, including coordinated erasure. Constraints on the empirical cross-moments reduce this recoverability in
our experiments. The score-concept guard imposes zero covariance for the model's score only; it does not
constrain all bilinear functions of the pair.

The score is itself a bilinear function of the two embeddings. If its covariance with the concept is nonzero,
exact bilinear guardedness requires changing that covariance. The rank bound in \Cref{prop:bilinear-rank} describes
one restriction imposed by the stronger guard. In our experiments, stronger empirical bilinear suppression
reduces probe performance but also lowers retrieval accuracy. Truncating the constraints permits intermediate
levels of suppression.

\subsection{Joint Gaussian representations}\label{app:proof-prop-gauss}

For jointly Gaussian data, zero cross-covariance between two blocks implies their independence. The next
result applies this fact to the concatenated edited representations.
\begin{restatable}[Gaussian collapse of the hierarchy\level{A}]{proposition}{rpropgauss}\label{prop:gauss}
If $(X_1,X_2,Z)$ is jointly Gaussian and $P_1C_1=0$, $P_2C_2=0$, then the edited pair
$(P_1X_1,P_2X_2)$ is statistically independent of $Z$. Hence (G1)$\Leftrightarrow$(G5) for jointly Gaussian
data, and $P_1T_kP_2\T=0$ for every $k$. Interaction leakage (G1 without G3) is therefore a purely
non-Gaussian phenomenon, measured by third cross-cumulants.
\end{restatable}
\begin{proof}
$(P_1X_1,P_2X_2,Z)$ is a linear image of the jointly Gaussian vector $(X_1,X_2,Z)$, so it is jointly
Gaussian. Its cross-covariance between $(P_1X_1,P_2X_2)$ and $Z$ is $[P_1C_1;P_2C_2]=0$. Uncorrelated
blocks of a jointly Gaussian vector are independent. Independence makes every covariance in
(G2) to (G4) vanish, and in particular
$\E[P_1\bar X_1\bar X_2\T P_2\T(Z-\E Z)]=\E[P_1\bar X_1\bar X_2\T P_2\T]\,\E[Z-\E Z]=0$.
\end{proof}

\subsection{Rank of empirical cross-moments}\label{app:proof-rem-samplerank}

Exact bilinear guardedness imposes rank restrictions on the two edits. The next proposition explains why
these restrictions can be severe for empirical cross-moments, even when the population moment has lower rank.
\begin{restatable}[Rank of sample third moments]{proposition}{rremsamplerank}\label{rem:samplerank}
Let $r=\min(d_1,d_2)$ and $n\ge\max(3,r+1)$. If the $n$ observations of $(X_1,X_2,Z_k)$ have a joint density,
the sample-centred cross-moment $\widehat T_k$ has rank $r$ almost surely, even if the population moment has
lower rank. For any sample with $\rank\widehat T_k=r$, exact sample bilinear guardedness implies
$\rank P_1+\rank P_2\le\max(d_1,d_2)$ by \Cref{prop:bilinear-rank}. If the gallery uses the LEACE map of rank $d_2-k_2$, the query rank is at most $\max(d_1,d_2)-d_2+k_2$, which is $k_2$ when $d_1=d_2$.
\end{restatable}
\begin{proof}
A maximal minor of the sample-centred cross-moment is a polynomial in the observations. To show that one
such polynomial is nonzero, use the first $r$ coordinates of both modalities and set the remaining
coordinates to zero. For $r\ge2$, choose $r$ observations with $x_{1i}=x_{2i}=e_i$ and $z_i=1$,
and one with $x_{1,r+1}=x_{2,r+1}=-\mathbf 1$ and $z_{r+1}=-r$. Set any remaining observations to zero.
All sample means are zero, and the first $r\times r$ minor of $n\widehat T_k$ is
$I_r-r\mathbf 1\mathbf 1\T$, whose eigenvalues are $1$ and $1-r^2$. It is invertible. For $r=1$, use
three observations with $x_1=x_2=z$ equal to $1,1,-2$, and pad with zeros. The scalar cross-moment is nonzero.
A nonzero polynomial vanishes only on a Lebesgue-null set, which proves the rank claim under the joint-density
assumption. The rank inequalities follow directly from \Cref{prop:bilinear-rank}.
\end{proof}

The joint-density assumption does not cover discrete concept indicators. For such concepts, the rank condition
must be checked on the actual sample rather than inferred from this argument. When the empirical moment has
high rank, enforcing all its constraints can remove many query dimensions. Our implementation instead constrains
a truncated set of leading singular directions; this does not establish exact bilinear guardedness.

\section{Shared Edits on Interaction Graphs}\label{app:graph}

When a modality participates in several interactions, each edge may prefer a different edit of that
modality. Appendix~\ref{app:ext-graph} defines the interaction graph, gives examples and formulates this compatibility problem. Appendix~\ref{app:proof-thm-graph} proves the independent-pair, star and general-graph results.

\subsection{Interaction graphs and compatibility of shared edits}\label{app:ext-graph}

\paragraph{Interaction graphs.}
An interaction graph records which modalities a model compares. It consists of a finite vertex set $\mathcal V$, with one vertex for each modality, and a set $\mathcal E$ of edges, each joining two distinct modalities whose embeddings are compared. Vertex $i$ carries the embedding $X_i\in\R^{d_i}$, its covariance with the concept $C_i$ and one edit $P_i$ with $P_iC_i=0$. We use an undirected graph for a shared bilinear comparison, which can serve retrieval in both directions. To write the similarity as a matrix, we nevertheless fix an order $e=(i,j)$ for each edge. The edge then carries a similarity matrix $H_e\in\R^{d_i\times d_j}$, a pairing distribution $\pi_e$ on $(X_i,X_j)$ and a weight $w_e>0$. Reversing the order transposes $H_e$ and swaps the two coordinates of $\pi_e$, leaving the score loss unchanged.

We allow at most one edge between two modalities. If the same similarity matrix is used with several pairing distributions, their weighted losses combine into the loss of a single mixture distribution, so this case is included. A modality is not compared with itself. A vertex may also stand for a type of query rather than a separate encoder, as with captions and lists of object categories that are embedded by the same text encoder.

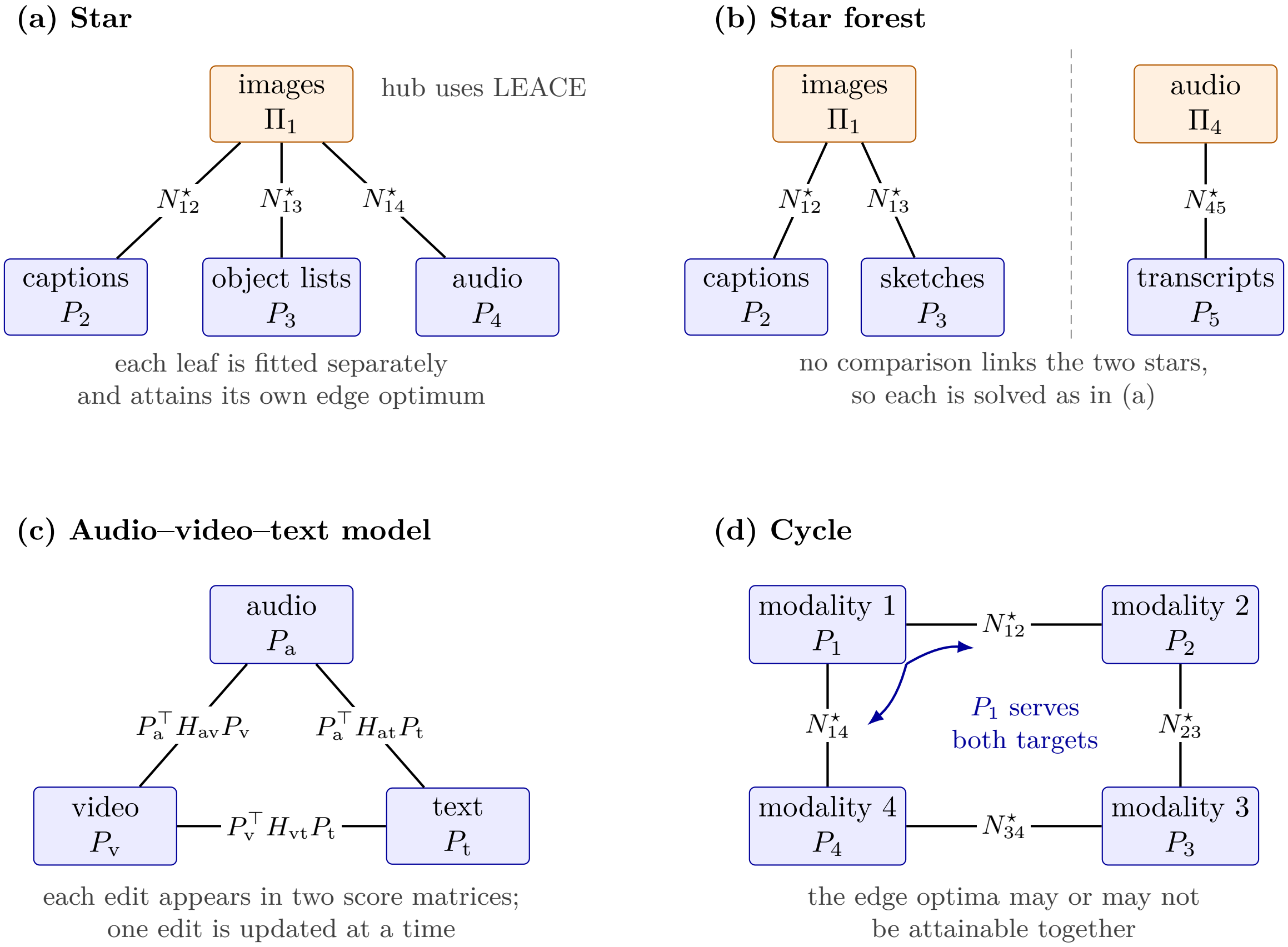
\begin{figure}[t]
\centering
\begin{tikzpicture}[
  font=\small,
  box/.style={draw, rounded corners=2pt, minimum height=9mm, minimum width=17mm, inner sep=3pt, align=center},
  edit/.style={box, fill=blue!8, draw=blue!60!black},
  leace/.style={box, fill=orange!12, draw=orange!70!black},
  scored/.style={thick},
  lab/.style={font=\footnotesize, fill=white, inner sep=1.5pt},
  note/.style={font=\footnotesize, align=center, text=black!75},
  title/.style={font=\small\bfseries, anchor=west},
]
\begin{scope}
  \node[title] at (-3.3,2.55) {(a) Star};
  \node[leace] (h) at (0,1.55) {images\\ $\Pi_1$};
  \node[edit] (a) at (-2.45,-0.75) {captions\\ $P_2$};
  \node[edit] (b) at (0,-0.75) {object lists\\ $P_3$};
  \node[edit] (c) at (2.45,-0.75) {audio\\ $P_4$};
  \draw[scored] (h) -- node[lab]{$N_{12}^\star$} (a);
  \draw[scored] (h) -- node[lab]{$N_{13}^\star$} (b);
  \draw[scored] (h) -- node[lab]{$N_{14}^\star$} (c);
  \node[note, anchor=west] at (1.05,1.75) {hub uses LEACE};
  \node[note] at (0,-1.75) {each leaf is fitted separately\\ and attains its own edge optimum};
\end{scope}
\begin{scope}[xshift=8.6cm]
  \node[title] at (-3.6,2.55) {(b) Star forest};
  \node[leace] (h1) at (-1.9,1.55) {images\\ $\Pi_1$};
  \node[edit] (a1) at (-2.95,-0.75) {captions\\ $P_2$};
  \node[edit] (b1) at (-0.85,-0.75) {sketches\\ $P_3$};
  \node[leace] (h2) at (2.4,1.55) {audio\\ $\Pi_4$};
  \node[edit] (a2) at (2.4,-0.75) {transcripts\\ $P_5$};
  \draw[scored] (h1) -- node[lab]{$N_{12}^\star$} (a1);
  \draw[scored] (h1) -- node[lab]{$N_{13}^\star$} (b1);
  \draw[scored] (h2) -- node[lab]{$N_{45}^\star$} (a2);
  \draw[densely dashed, black!40] (0.8,2.2) -- (0.8,-1.3);
  \node[note] at (0,-1.75) {no comparison links the two stars,\\ so each is solved as in (a)};
\end{scope}
\begin{scope}[yshift=-6.1cm]
  \node[title] at (-3.3,2.55) {(c) Audio--video--text model};
  \node[edit] (au) at (0,1.45) {audio\\ $P_{\mathrm a}$};
  \node[edit] (vi) at (-2.1,-0.95) {video\\ $P_{\mathrm v}$};
  \node[edit] (te) at (2.1,-0.95) {text\\ $P_{\mathrm t}$};
  \draw[scored] (au) -- node[lab]{$P_{\mathrm a}\T H_{\mathrm{av}}P_{\mathrm v}$} (vi);
  \draw[scored] (au) -- node[lab]{$P_{\mathrm a}\T H_{\mathrm{at}}P_{\mathrm t}$} (te);
  \draw[scored] (vi) -- node[lab]{$P_{\mathrm v}\T H_{\mathrm{vt}}P_{\mathrm t}$} (te);
  \node[note] at (0,-2.0) {each edit appears in two score matrices;\\ one edit is updated at a time};
\end{scope}
\begin{scope}[xshift=8.6cm, yshift=-6.1cm]
  \node[title] at (-3.6,2.55) {(d) Cycle};
  \node[edit] (x1) at (-2.1,1.45) {modality 1\\ $P_1$};
  \node[edit] (x2) at (2.1,1.45) {modality 2\\ $P_2$};
  \node[edit] (x3) at (2.1,-0.95) {modality 3\\ $P_3$};
  \node[edit] (x4) at (-2.1,-0.95) {modality 4\\ $P_4$};
  \draw[scored] (x1) -- node[lab]{$N_{12}^\star$} (x2);
  \draw[scored] (x2) -- node[lab]{$N_{23}^\star$} (x3);
  \draw[scored] (x3) -- node[lab]{$N_{34}^\star$} (x4);
  \draw[scored] (x4) -- node[lab]{$N_{14}^\star$} (x1);
  \draw[-{Latex[length=2mm]}, thick, blue!60!black] (x1.south east) to[bend left=18] ($(x1)!0.5!(x2)+(-0.35,-0.28)$);
  \draw[-{Latex[length=2mm]}, thick, blue!60!black] (x1.south east) to[bend left=18] ($(x1)!0.5!(x4)+(0.47,0.0)$);
  \node[note, text=blue!60!black] at (0.25,0.25) {$P_1$ serves\\ both targets};
  \node[note] at (0,-2.0) {the edge optima may or may not\\ be attainable together};
\end{scope}
\end{tikzpicture}
\caption{\textbf{Interaction graphs and shared edits.} Each box is a modality with its single guarded edit, and each line is a scored pair of modalities. Orange: the LEACE map is held fixed. Blue: the edit is fitted to the scores. $N_{ij}^\star$ is a guarded score matrix that minimizes the loss of edge $(i,j)$ alone. \emph{(a)} In a star, fixing the hub's edit to its LEACE map leaves one separate problem for each leaf, and each leaf attains its own optimum (\Cref{thm:graph}, for score loss alone and square invertible similarity matrices). \emph{(b)} The same holds in every star of a star forest. \emph{(c)} In the audio--video--text model of \Cref{sec:exp-three}, every edit serves two comparisons. Exact minimization over one edit at a time cannot increase the objective. We compare the numerical solution with a lower bound. \emph{(d)} In a longer cycle, each $P_i$ enters two edge losses. Fitting $P_1$ to $N_{12}^\star$ can change the scores on edge $(1,4)$. Whether all edge optima can be attained together depends on the problem.}
\label{fig:graphs}
\end{figure}

The edits belong to the vertices, whereas the score objectives belong to the edges. For centred linear edits, the scores on edge $(i,j)$ are determined by $P_i\T H_eP_j$, and the same matrix $P_i$ appears on every edge at $i$. \Cref{fig:graphs} shows four examples.

\paragraph{Compatibility of edge optima.}
A modality that participates in several comparisons must use the same edit in all of them. Consequently, the optimal score matrices obtained by minimizing the edge losses separately need not be realizable by a single collection of edits. For centred linear edits on a single edge with a square invertible similarity matrix, \Cref{thm:lifting,thm:onesided} allow us to hold one LEACE map fixed and attain an optimal score matrix by choosing the other edit. This construction extends to a star: using LEACE for the hub leaves one independent optimization problem for each leaf. It also applies to a star forest, since its components share no modalities (\Cref{fig:graphs}(a,b)). This guarantee concerns the score loss alone, without distortion penalties.

With independent pairings, LEACE minimizes every edge loss and every distortion term, so the shared edits attain all of these minima simultaneously (\Cref{thm:graph}). For other pairing distributions on general graphs, the weighted sum of the relaxed edge minima remains a lower bound. Adding the weighted minimum distortions gives a lower bound on the full objective. Exact block minimization cannot increase the objective, and the gap between the current value and this lower bound bounds the suboptimality of the current edits. It does not show that the iterates approach the global optimum.

\paragraph{Cycles.}
A cycle does not by itself prevent the edge optima from being attained together. With independent pairings, LEACE attains all of them on every graph. Compatibility is also possible for dependent pairings. Consider a triangle of two-dimensional embeddings with $H_e=I$ and a one-dimensional concept subspace in each modality, and let $u_i$ be a unit vector orthogonal to $C_i$. The guarded score matrices on edge $(i,j)$ are then the multiples $c_{ij}u_iu_j\T$. For any targets $c_{12},c_{13},c_{23}$, the guarded edits $P_i=b_iu_i\T$ with
\[
b_1=(1,0)\T,\qquad b_2=(c_{12},1)\T,\qquad b_3=(c_{13},\,c_{23}-c_{12}c_{13})\T
\]
satisfy $P_i\T P_j=(b_i\T b_j)u_iu_j\T=c_{ij}u_iu_j\T$ on all three edges. They therefore attain all three edge optima.

In higher dimensions, some triples of guarded score matrices cannot be realized by shared edits. Let the embeddings have dimension $r+1$, with $H_e=I$ and a one-dimensional concept subspace in each modality. In orthonormal bases of the spaces $\ker C_i\T$, a guarded score matrix has $r^2$ free coordinates, so the three edge targets together have $3r^2$. Write each edit as $P_i=F_iU_i\T$, where the columns of $U_i$ form the basis for modality $i$ and $F_i\in\R^{(r+1)\times r}$. The three score matrices in these bases are the off-diagonal blocks of the Gram matrix $F\T F$, where $F=[F_1,F_2,F_3]$. This positive semidefinite matrix has rank at most $r+1$.

The set of positive semidefinite $3r\times3r$ matrices of rank $k$ has dimension $k(3r-k)+k(k+1)/2$. The first term counts the dimensions needed to choose the $k$-dimensional range, and the second counts the entries of a symmetric positive definite form on that range. For $0\le k\le r+1$, this dimension is largest at $k=r+1$. The linear map that extracts the three off-diagonal blocks cannot increase the dimension of any of these sets. Thus the attainable triples have dimension at most $3r(r+1)-r(r+1)/2$, less than $3r^2$ when $r\ge6$. Some triples are therefore unattainable. This argument alone does not establish whether any such triple minimizes the three edge losses for a given pairing distribution. The next example gives such a distribution for every $r\ge2$.

\paragraph{Incompatible edge optima.}
We construct a pairing distribution for which the optimal score matrices on two edges are identities and the optimum on the third is a negative identity. Realizing the first two optima leaves only one free output direction for each of the other edits, which is insufficient to realize the third optimum when $r\ge2$. The case $r\ge2$ is needed: for $r=1$, the construction above attains all targets.

Let $r\ge2$, and let $\xi_1,\xi_2,\xi_3$ be independent vectors, each containing $r$ independent uniform signs. The concept $Z$ is another independent uniform sign. Set $X_i=(\xi_i,a s_i)$ with $a=\sqrt{8r}$, where the last coordinate carries the concept through a sign $s_i$. Conditional on $\xi_1,\xi_2,\xi_3$ and $Z$, the signs $s_2$ and $s_3$ have joint probabilities
\[
\Pr(s_2=t,\,s_3=t'\mid \xi_1,\xi_2,\xi_3,Z)
=\frac14\Bigl(1+\frac{Z(t+t')}{4}-\frac{tt'\,\xi_2\T\xi_3}{2r}\Bigr),
\qquad t,t'\in\{-1,1\}.
\]
These are nonnegative because $|\xi_2\T\xi_3|\le r$, and they sum to one. The sign $s_1$ is conditionally independent of $(s_2,s_3)$ and also has conditional mean $Z/4$, as do $s_2$ and $s_3$. Every modality therefore has mean zero, covariance $\diag(I_r,a^2)$ and concept covariance $C_i=(a/4)e_{r+1}$, where $e_{r+1}$ is the last standard basis vector. On every edge, let $H_e=I$, and let $\pi_e$ be an equal mixture of matched and independent pairs.

A guarded edit must annihilate the last input coordinate, so $P_i=[F_i,0]$ with $F_i\in\R^{(r+1)\times r}$, and the edited score on edge $(i,j)$ is $\xi_i\T N_{ij}\xi_j$ with $N_{ij}=F_i\T F_j$. The original score is $\xi_i\T\xi_j+a^2s_is_j$. We expand the squared score change, using $\E[(\xi_i\T N\xi_j)(\xi_i\T N'\xi_j)]=\tr(N\T N')$ for independent sign vectors. For matched pairs, the conditional mean of $a^2s_is_j$ given $\xi_1,\xi_2,\xi_3$ is the constant $a^2/16$ on edges $(1,2)$ and $(1,3)$, which does not contribute to the term linear in $N_{ij}$. On edge $(2,3)$, it is $-4\,\xi_2\T\xi_3$. For independent pairs, $s_i$ and $s_j$ are independent with mean zero given $\xi_i$ and $\xi_j$, so their product does not contribute either. On edge $(2,3)$, the coefficient of $-2\tr N_{23}$ is thus $1-4=-3$ for matched pairs and $1$ for independent pairs, with average $-1$. On the other two edges, it is $1$. Each edge loss therefore equals $\fro{N_{ij}-N_{ij}^\star}^2$ plus a constant, with unique minimizers $N_{12}^\star=N_{13}^\star=I_r$ and $N_{23}^\star=-I_r$. Each of these can be attained on its own edge.

They cannot be attained together. If $N_{12}=N_{13}=I_r$, then $F_1$ has rank $r$. Let $n$ be a unit vector orthogonal to its columns and set $\Gamma=F_1\T F_1$, which is positive definite. The solutions of $F_1\T F_2=I_r$ and $F_1\T F_3=I_r$ are $F_2=F_1\Gamma^{-1}+nu\T$ and $F_3=F_1\Gamma^{-1}+nv\T$ with $u,v\in\R^r$, and hence
\[
N_{23}=\Gamma^{-1}+uv\T .
\]
For $N_{23}=-I_r$, the matrix $uv\T$ would have to equal $-I_r-\Gamma^{-1}$, which has rank $r\ge2$. This is impossible.

The conflict also cannot be avoided in the limit. We show that, for unit edge weights, every choice of shared guarded edits has a total loss at least $0.01$ above the sum $L$ of the edge minima. Suppose instead that $\fro{N_{ij}-N_{ij}^\star}<0.1$ on all three edges. Then $N_{12}$ and $N_{13}$ are invertible, and their inverses have operator norm at most $1/0.9$. Since $F_1\T(F_2N_{12}^{-1})=F_1\T(F_3N_{13}^{-1})=I_r$, the decomposition above applies to $F_2N_{12}^{-1}$ and $F_3N_{13}^{-1}$ and gives
\[
N_{12}^{-\top}N_{23}N_{13}^{-1}=\Gamma^{-1}+uv\T
\]
for some $u,v\in\R^r$. The left-hand side is close to $-I_r$:
\[
\norm{N_{12}^{-\top}N_{23}N_{13}^{-1}+I_r}_2
=\norm{N_{12}^{-\top}(N_{23}+N_{12}\T N_{13})N_{13}^{-1}}_2
\le\frac{0.1+0.1+0.1+0.01}{0.9^2}<1 .
\]
Its quadratic form is therefore negative at every nonzero vector. However, since $r\ge2$, there is a nonzero $x$ with $v\T x=0$, and at this vector the right-hand side gives $x\T\Gamma^{-1}x>0$. This contradiction shows that at least one of the three distances is at least $0.1$, and its square contributes at least $0.01$ to the total loss.

The dimension count shows only that some targets are unattainable. This example shows that independently optimal edge score matrices can be incompatible with shared edits for an actual pairing distribution, even when the retained input subspace has dimension two. The bound $L$ in \Cref{thm:graph} can then be strictly below the score loss of all shared edits, regardless of their distortion, and the exact construction for star forests does not extend to all triangles. The constant $0.01$ is not optimized, and the example does not indicate how large the conflict is for real embeddings.

\paragraph{Experiments on interaction graphs.}
We illustrate these results on synthetic three-modality problems (Appendix~\ref{app:synthetic}). On real data, we first evaluate the hub case, with
one image collection queried by two kinds of text, captions and lists of object categories
(Appendix~\ref{sec:exp-gallery}). Both are processed by the same text encoder, so this experiment tests two query
distributions sharing a gallery rather than three modalities. We then evaluate a model with three encoders,
for audio, video and text, that scores every pair of modalities (\Cref{sec:exp-three}). Its interaction graph
is the triangle of \Cref{fig:graphs}(c), so the star-forest construction does not apply to its three dependent edges.

A general characterization of compatibility remains open.

\subsection{Proof of \texorpdfstring{\Cref{thm:graph}}{Theorem \ref{thm:graph}}}\label{app:proof-thm-graph}
\rthmgraph*
\begin{proof}
\emph{Product pairing.} By \Cref{thm:pairing}, each edge term is minimized over its own relaxation
$\Nset_e$ by $\Pi_i\T H_e\Pi_j$, and each distortion term by $\Pi_i$. Using LEACE for every modality achieves all of these minima simultaneously. If every $\lambda_i>0$, $M_i\succ0$ and $\Sigma_i\succ0$, each distortion term has a unique minimizer over the guarded maps. Equality in the summed lower bound therefore requires every edit to equal its LEACE map.

\emph{Star forests.} Consider centred linear edits. Each leaf appears in exactly one edge. With each hub's LEACE map fixed, the leaves' maps can be
chosen independently (\Cref{thm:onesided}) to realize each edge's lifted optimum. Hence the score-only lower bound $L$ is attained.

\emph{General graphs.} Each edge loss is at least its lifted minimum. Multiplying by $w_e>0$ and summing gives $L$.
Each distortion is at least $\Dcal_i(\Pi_i)$, so adding its nonnegative weighted minimum gives the regularized
lower bound. With all but one edit fixed, the incident scores are linear in the remaining edit, the distortion is quadratic,
and the guard is linear. The resulting convex quadratic can be minimized exactly without increasing $J$.
If $J^\star$ is the global infimum and
$J_t$ the objective of a feasible iterate, then $0\le J_t-J^\star\le J_t-L-\sum_i\lambda_i\Dcal_i(\Pi_i)$.

\emph{Affine edits.} The product-pair result follows from \Cref{thm:pairing} using homogeneous edge matrices
and offset penalties. The affine one-sided conditions of \Cref{thm:onesided} at every hub suffice for exact
score-only star solutions. The centred bound is not applied to
affine raw scores without homogeneous coordinates.
\end{proof}

\section{Experimental Protocols and Supplementary Analyses}\label{app:experiments}

The retrieval and leakage comparisons depend on how the fitting pairs, candidate sets and evaluation collections are constructed. Appendices~\ref{app:data}, \ref{app:protocols} and~\ref{app:hyperparams} specify these choices and the solver settings. We use synthetic experiments to isolate the mathematical assumptions (Appendix~\ref{app:synthetic}), and describe the larger-encoder and three-modality protocols in Appendix~\ref{app:beyond}. The complete retrieval and leakage comparisons follow in Appendix~\ref{app:fullexp}.

\subsection{COCO data}\label{app:data}
\paragraph{Embeddings.}
We use COCO 2017 \citep{lin2014coco}. Image and caption embeddings are extracted with OpenCLIP
\citep{cherti2023openclip} for two models: CLIP ViT-B/32 (\texttt{ViT-B-32-quickgelu}, OpenAI weights)
and SigLIP ViT-B/16 (\texttt{ViT-B-16-SigLIP}, WebLI weights). All embeddings are L2-normalized before
any edit. For train2017, we extract every image with a gender label (see below) together with 20{,}000
randomly chosen unlabelled images, 54{,}027 images in total, each with its first five captions. For val2017, we extract all 5{,}000 images and 25{,}000 captions.

\paragraph{Splits.}
Train2017 images are split 90/10, \emph{by image} and with a fixed seed, into a \emph{fitting} split (48{,}625
images) and a \emph{development} split (5{,}402 images). All captions of an image stay with that image.
Val2017 serves as the \emph{test} split; we remove 12 (CLIP) or 8 (SigLIP) test images whose image
embedding has cosine similarity above $0.97$ with some extracted training image, as a guard against near
duplicates. Erasers are fitted on the fitting split and hyperparameters are selected on the development split.

The pool from which the fitting and development splits are drawn is not a uniform sample of the training set. It contains every image with a gender label but only a sample of the others, so images with people are over-represented relative to the test split. This matters for the
concepts that are defined for every image (\Cref{sec:rq3}). The COCO test split was used throughout the development of
this work, and some choices were made after test results had been seen, such as the extension of one grid and the
modified FairerCLIP variant; we disclose them where they occur. The COCO test results are therefore exploratory and
not those of a single evaluation fixed in advance. The Flickr30k experiments (\Cref{sec:flickr}) followed a protocol
recorded before they were run.

\paragraph{Concepts.}
\emph{Gender} is a caption-derived proxy for perceived gender, following \citet{wang2021gender}: an image
is labelled ``male'' (``female'') if at least two of its captions contain words from a male (female) word
list and none contain words from the other list; otherwise it is unlabelled. These are noisy, binary
proxies of how annotators described people, not demographic ground truth. For the text side, each caption
inherits the label of its image. \emph{Person} indicates whether the image contains an annotated COCO
``person'' instance. It is defined for every image and is related to caption content, although its removal need not cause a large
retrieval loss (\Cref{sec:rq2}). \emph{Supercategory} is the vector of twelve indicators of the COCO object
supercategories present in the image. Person and supercategory are content labels, not protected attributes. We use
them as stress tests, since removing them interferes with what captions describe and the supercategory concept can
require removing up to twelve directions from each embedding. Several supercategories can be present in one image, so
guardedness for this concept removes the linear covariance with each indicator but does not guarantee zero covariance with indicators of their joint configurations
(\Cref{prop:joint-config}). For SPLINCE, we use the 80 COCO object categories as task labels,
excluding the erased category when the concept is ``person'', as SPLINCE's constraints require.

\paragraph{Previously unused COCO images.}
The cosine comparison of \Cref{sec:cosine-cap} is evaluated on train2017 images that none of our earlier experiments used. Of
the 118{,}287 train2017 images, 84{,}260 have no gender label; the $64{,}260$ of them outside the extracted training
pool were eligible. Before any of their embeddings was computed, a SHA-256 hash of a fixed seed and the image
identifier assigned $25{,}000$ of them to this study, $25{,}000$ to a separate study of frozen predictors and the
remaining $14{,}260$ to an unused reserve. We removed images whose file is identical to, or whose image embedding
has cosine similarity above $0.97$ under either encoder with, an image used in any of our earlier experiments with these
encoders, including Flickr30k, and pairs of near duplicates across the two studies, without replacement; $24{,}834$
images remain, each with its first five captions. Re-embedding $256$ training images and the captions of $32$ of
them reproduces the stored embeddings, so the encoders and preprocessing are those of the earlier experiments.
Our earlier work had only counted caption-based gender labels and object annotations over all training images; none
of our earlier experiments had computed a model output for these images. The encoders' pretraining data are not public and may include them.
Because these images lack a gender label, people appear in them less often than in the training pool: the person
prevalence is $0.36$ in the primary gallery. The images are disjoint from those of our earlier experiments but come
from the same dataset, so they do not form an independent replication. Of the $24{,}834$ screened images, the three
galleries of the first study in \Cref{sec:cosine-cap} use $15{,}000$, three consecutive blocks of $5{,}000$ in a fixed hash order. The second study uses the next $9{,}000$ as two galleries of $4{,}500$; no retrieval or leakage result had been computed for them before. The last $834$ were not used.

\paragraph{Licences and terms of use.}
The COCO annotations are licensed under CC BY 4.0. The COCO Consortium does not own the copyright of the images,
whose use is subject to the Flickr terms and applicable image-specific rights.
The annotations of Open Images and the Localized Narratives captions are licensed under CC BY 4.0. The Open Images photographs are listed under CC BY 2.0, although the providers ask users to verify the licence of each image; we release none of them.
Flickr30k and Flickr30k Entities likewise provide Flickr images, which their providers do not own, solely for
non-commercial research and educational use under the Flickr Terms of Use. MSR-VTT contains web video clips. Our records identify the archive as the Frozen in Time distribution \citep{bain2021frozen}, although its identity has not been verified by checksum. We make no claim of a dataset-wide media licence. CLIP, OpenCLIP, the DebiasCLIP code and FairerCLIP are released under the MIT
licence, and the SigLIP and PE-AV weights under the Apache 2.0 licence. We do not distribute the source media with this paper. The concept labels are computed by fixed rules from
the released captions and annotations; no new media were collected and no person was contacted.

\subsection{Evaluation protocol}\label{app:protocols}
\paragraph{Score protocols.}
We consider two score protocols. In the raw protocol, we take dot products of the edited embeddings, as in the bilinear theory. In the cosine protocol, we normalize the edited embeddings to unit length before computing their dot products. For the original COCO comparisons, we report raw scores for the guarded linear methods and cosine scores for the methods of \citet{chuang2023debiasing} and \citet{lian2026closed}, whose outputs are normalized. We also compare the methods under cosine scoring where indicated.

\paragraph{Retrieval.}
In text-to-image retrieval (T2I), each caption is a query and the test images are the candidates; in image-to-text
retrieval (I2T), each image is a query and the captions are the candidates. Recall@$K$ is the percentage of queries for
which a correct match is among the first $K$ retrieved candidates. We report $K\in\{1,5,10\}$ in both directions on the
5k test images (25k captions), mean and median rank of the first correct match, and the mean margin between the
matching item and the strongest non-matching item, together with its change relative to the original model. We also
report the fraction of queries whose original positive margin becomes non-positive, agreement of the top-1 item and of
the top-10 set with the original model, squared score changes on matched pairs, random pairs and the 10 hardest
original negatives, and recall separately for the two concept groups. Group gaps are differences in T2I Recall@1
between captions of images with different gender labels. Unless stated otherwise, scores are raw dot products of the
edited embeddings, the protocol under which the theory holds.

\paragraph{Score loss and ranking divergence.}
The \emph{score loss}, the objective of the score-preserving edit, is the mean squared change of the scores over an equal
mixture of matched caption--image pairs and independent pairs. The \emph{ranking divergence}, the objective of the
ranking-preserving edit, is the Kullback--Leibler divergence between a query's softmax retrieval distributions over its
candidates before and after editing (\Cref{sec:ranking}). Lowering these objectives on the fitting data is a different
claim from improving held-out Recall@$K$, and we report the two separately.

\paragraph{Leakage.}
\emph{Linear leakage} measures how much linear covariance with the concept an edited embedding retains. For each modality, we report the relative test cross-covariance
$\fro{\widehat\Cov_{\rm test}(\widetilde X,Z)}/\allowbreak\fro{\widehat\Cov_{\rm test}(X,Z)}$, so that $1$ means no
reduction. Zero leakage does not imply independence. We also report the training-constraint
residual $\fro{\widehat P\widehat C_{\rm fit}}$ and the operator norm $\norm{\widehat P}_2$. Probes are
trained on 8{,}000 edited fitting images (one caption each) and evaluated on the labelled test images:
\begin{itemize}
\item logistic regression (image and text);
\item a one-hidden-layer network with 256 units (image and text);
\item a radial basis function (RBF) kernel probe on images, using $1{,}000$ Nystr\"om features \citep{williams2001nystrom};
\item a bilinear probe with a score matrix of rank at most 16 on matched caption--image pairs.
\end{itemize}
The majority rate is the accuracy of always predicting the more frequent class. A probe accuracy near this rate does
not establish absence of concept information, since it only describes the tested classifier and metric, and accuracy
below it is not evidence of additional privacy. Because the training images belong to the edit-fitting split, the probes may understate recovery by predictors trained on independent labelled images.
We also report the correlation between the matched score and the concept, and, for gender, how strongly
retrieval for gender-neutralized captions follows the gender of the caption's own image. For the
12-dimensional supercategory concept, leakage is the Frobenius norm of the full cross-covariance, the
linear and bilinear probes are trained per supercategory and their accuracies averaged, and the
score-attribute correlation is the component with the largest absolute value. The RBF-kernel probe
turned out to be uninformative: with $\gamma=1$ on standardized 512-dimensional features, the kernel is
nearly diagonal, and the probe returns the majority rate for every method, including the unedited
model. We therefore do not report it.

\paragraph{Statistics.}
Differences in recall between two methods are computed on the same queries. Their intervals come from a paired
bootstrap with 2{,}000 resamples of test images, each carrying its five captions, with the gallery fixed. We call a
difference resolved when the resulting $95\%$ interval excludes zero. The intervals are pointwise and are not adjusted
for the number of comparisons, except where stated. The $p$-values come from a paired sign-flip test on the per-image
differences, which assumes that under the null hypothesis these differences are symmetric about zero, a stronger
condition than a zero mean.

Both procedures are conditional on the fitted edits and treat the differences as independent draws given the gallery.
This is an idealization: the gallery consists of the same test images whose captions are the queries, so changing one
image can affect the outcomes of many other queries. The intervals and tests therefore summarize variability under this
resampling scheme for the observed test collection. They do not establish coverage for a newly sampled collection,
whose gallery would change together with its queries, nor for other datasets. The tests and multiplicity corrections for
each experiment are specified with its results.

\paragraph{Effect of normalization on retrieval.}
To determine how normalization affects retrieval, we evaluate the CLIP edits for gender with only the query normalized, only the candidates normalized, and both normalized (\Cref{tab:normdiag}). Normalizing a nonzero query
leaves its ranking unchanged in exact arithmetic, as \Cref{prop:norm} states. In double precision, the rank of the best correct candidate was unchanged for every query; full candidate orderings also agreed for the first $200$ queries in each direction. The single-precision evaluation ranks a few queries differently with and without query normalization,
at most eight of the $24{,}940$ captions and one of the $4{,}988$ images per method. Each such difference arises
because one of the two single-precision rankings departs from the double-precision ranking, and every departure
is a single comparison between the correct item and one competitor whose scores differ by less than
$2.2\times10^{-7}$. These differences are consistent with a standard bound on the rounding error of
single-precision inner products, under the assumption, which we cannot verify for the accelerator, that its
matrix products accumulate in single precision. Normalizing only the candidates reproduces the cosine Recall@1 values exactly. The reduction in image-to-text recall for
the score-preserving edit under cosine scoring therefore arises from normalizing the edited captions, which changes the
rank of the correct caption for $49\%$ of the image queries, against $26\%$ after LEACE.

\begin{table}[h]
\centering\small
\begin{tabular}{@{}lcccc@{}}
\toprule
edit & raw & query normalized & candidates normalized & both\\
\midrule
\multicolumn{5}{@{}l}{\emph{image to text, Recall@1}}\\
LEACE & $48.58$ & $48.58$ & $48.64$ & $48.64$\\
\rowcolor{oursgray} Coordinated (score) & $49.04$ & $49.04$ & $46.51$ & $46.51$\\
\rowcolor{oursgray} Coordinated (rank) & $49.42$ & $49.42$ & $49.06$ & $49.06$\\
\midrule
\multicolumn{5}{@{}l}{\emph{text to image, Recall@1}}\\
LEACE & $29.27$ & $29.27$ & $29.56$ & $29.56$\\
\rowcolor{oursgray} Coordinated (score) & $29.79$ & $29.79$ & $30.00$ & $30.00$\\
\rowcolor{oursgray} Coordinated (rank) & $30.12$ & $30.12$ & $30.19$ & $30.19$\\
\bottomrule
\end{tabular}
\caption{Recall@1 on CLIP and gender when only the queries, only the candidates, or both are normalized after
editing. In image-to-text retrieval, the candidates are the edited captions; in text-to-image retrieval, they
are the images. This is a diagnostic, so no entry is marked as best; shaded rows: our methods.}
\label{tab:normdiag}
\end{table}

\paragraph{Reweighting the fitting data.}
The fitting pool contains every gender-labelled training image and a uniform sample of $20{,}000$ others. For the
refit of \Cref{tab:natural}, each fitting image is weighted so that labelled images make up their share of the
whole training set, $28.8\%$, computed from the caption annotations. All fitted moments use these weights: the
means, the covariances of the embeddings, the concept covariances, the covariance with the object labels for
SPLINCE, and the averages in the objective of the score-preserving edit. For a target distribution $P$ that is absolutely continuous with respect to the sampling distribution $Q$, let $w=dP/dQ$ be their density ratio. Then
$\Cov_P(X,Z)=\E_Q[wXZ^\top]-\E_Q[wX]\,\E_Q[wZ]^\top$ holds exactly. Because the pool contains every labelled training
image and a uniform sample of the others, the stratum weights are this density ratio, and the weighted moments target
those of the natural composition. Their plug-in estimates are consistent but, like the ordinary sample covariance,
biased in finite samples.

The ranking-preserving edit draws its batches without replacement with
probabilities proportional to the weights, so that queries and in-batch candidates approximately follow the
natural composition, with labelled images making up $29.1\%$ of a batch of $1{,}024$ on average instead of
$28.8\%$; its distortion penalty uses the weighted second moment. Sampling without replacement in proportion
to fixed weights does not reproduce the weighted distribution of a batch exactly, so the batch gradients estimate the gradient of the expected in-batch objective under this sampling scheme, not that of the intended objective, in which the
number of labelled images in a batch is binomial with the natural proportion and the images of each stratum
are drawn uniformly. At the reported edits, Monte Carlo estimates over $1{,}000$ batches put the projected
gradient of the intended objective at the level of the estimation noise and below $1\%$ of its value at the
starting point, and refitting the four selected edits with batches drawn from the intended scheme changes
held-out leakage relative to LEACE by at most $0.002$ and Recall@1 by at most $0.24$ points, about as much
as changing the random seed (\Cref{tab:solver}).

Development selection uses the same rule as the main runs on
a subsample of the development split with the natural composition, built from all its unlabelled images and a
random subset of its labelled ones; the probes are trained on a subsample of the fitting split built in the same
way. The score-concept guard and rank-truncated bilinear suppression are not refitted. Under the original composition,
the covariance of the person indicator with the embeddings is dominated by the difference between the mean
embeddings of labelled and unlabelled images, since nearly every labelled image shows a person; reweighting changes
this term and the concept covariance by $20$ to $29\%$, so an edit that is guarded under one composition is not
guarded under the other (\Cref{lem:residual}).

\paragraph{Checking the batch-sampling approximation.}
Because the refit solver samples batches without replacement in proportion to the weights (\emph{Reweighting the fitting data} above), we also repeated the development stage of the ranking-preserving edit with batches drawn exactly from the intended scheme.
Every grid point kept its feasibility under the leakage cap, and its development Recall@1 changed by at most
$0.25$ points; the selected configuration was unchanged for two settings and changed for the other two, between
candidates that differed by less than $0.04$ points on the development split. On the test split, the re-selected
edits recover the same supercategory gains on SigLIP within $0.2$ points at $1.31$ times the leakage of LEACE, and, for person on CLIP, there is still no clear gain in raw-score recall.

\paragraph{Flickr30k protocol.}
The protocol, its split manifest and the label construction were recorded before any of the compared erasure
methods was evaluated on test data. Both encoders and every grid and selection rule are those of the COCO experiments. We use the $31{,}014$ images of the Karpathy split \citep{karpathy2015deep}; the other $769$ Flickr30k images are not assigned by that
split and are not used. From its training split, $4{,}000$ images are held out and join the standard $1{,}000$-image test split, and $2{,}986$ join the
validation split for development; a development or test image whose CLIP image embedding has cosine similarity above
$0.97$ with a fitting image is dropped, which removes three. This leaves $22{,}014$ fitting, $3{,}998$ development and $4{,}999$ test images, $3{,}999$ of them held out from the training split. Concept labels are image-level and are shared by the
five captions of an image. \emph{Gender} follows the COCO rule on the five captions and labels $62\%$ of the images, now at their natural share. \emph{Animals} is a single content indicator, present in $12\%$ of the images. \emph{Types} marks each
of the eight visual Entities phrase types that occurs in any caption, a content concept analogous to the COCO supercategories. The primary family of tests compares each
coordinated edit with LEACE in raw Recall@1 in both directions for both encoders and three concepts ($24$ tests,
Holm's correction); further families cover cosine scoring, the learned baselines, the adapter followed by coordinated erasure
against the adapter followed by LEACE, the standard $1{,}000$-image Karpathy test split, and the published
baseline. On the standard split alone, $17$ of the $24$ primary differences remain significant; this split is a
subset of the main test set and not an independent replication. Before the protocol was recorded, while verifying
the released DebiasCLIP checkpoint, we computed its retrieval and that of unedited CLIP ViT-B/16 on the standard
split and read the results; no erasure method and neither of the two main encoders was evaluated on any test
image before the protocol was recorded, and the $3{,}999$ held-out training images were not evaluated by any method.

\paragraph{Cosine retrieval at a common leakage cap.}
This paragraph describes the first study of \Cref{sec:cosine-cap}; Appendix~\ref{app:highloss} describes the second. The protocol and its code were recorded with hashes before the development stage, and the
evaluation images were opened once, after these hashes had been checked. Maps are fitted on the fitting split above,
with \emph{person} and \emph{animal} (any of bird, cat, dog, horse, sheep, cow, elephant, bear, zebra and giraffe)
as concepts; each caption inherits its image's label. SPLINCE preserves covariance with the object indicators that do not define the erased concept, the other $79$ for
person and the $70$ outside the animal categories, and is a reported comparator. These task labels omit the categories that define the concept, and SPLINCE's feasibility condition holds here, whereas for the supercategory concept it fails (Appendix~\ref{app:full-rq2}). The score-preserving edit uses
$\lambda\in\{10^{-6},10^{-4},10^{-3},10^{-2},10^{-1},1\}$ and the ranking-preserving edit
$\lambda\in\{0,10^{-2},10^{-1}\}$, with the native temperature for CLIP and $\tau\in\{117.33,30,100\}$ for SigLIP.
A candidate is eligible if its fitted residual $\norm{A_mC_m}/\norm{C_m}$ is at most $10^{-8}$ in both modalities.
It is within the cap if each of four development leakage measures, text and image before and after normalization,
is at most $1.05$ times LEACE's plus $10^{-6}$ times the unedited value, a numerical guard. Among eligible
candidates within the cap, cosine selection maximizes mean development cosine Recall@1, with ties broken by smaller
distortion; raw selection uses the two raw measures and raw Recall@1 and forms a secondary family. A family without
such a candidate is reported as infeasible and enters its family with $p=1$; the cap, grids and families were not
changed. The galleries are disjoint blocks of $5{,}000$ images in a fixed hash order, the first being primary. Each
comparison uses per-image differences, with text-to-image values averaged over an image's five captions, a
large-sample paired $z$-test, Holm's correction within the family of $16$, and $95\%$ percentile intervals from
$10{,}000$ paired image-bootstrap resamples. Leakage comparability uses one-sided bootstrap upper bounds on the ratios
to LEACE, simultaneous over the $24$ edit--measure pairs. A practical gain was defined in advance as an estimate of
at least $0.5$ points with a significant adjusted test and all four upper bounds at most $1.05$; it is a planning
margin, not a threshold of relevance.

\paragraph{Amendment of the development limits.}
The protocol required the development stage to finish within $7{,}200$\,s and the fitted residuals of the LEACE and
SPLINCE reference maps to be at most $10^{-8}$. The four settings ran as concurrent processes, alongside an
unrelated process on the same GPU; the two SigLIP processes took $7{,}754$ and $7{,}937$\,s and were allowed to
continue past the limit. The CLIP animal LEACE map had a text-side residual of $2.2\times10^{-8}$, and SPLINCE was
recorded as infeasible there for the same reason ($3.3\times10^{-8}$). Validation therefore failed, and the test
images were not evaluated at that point. A separate check attributed the residuals to rounding: the text covariance has condition number
$4.9\times10^{9}$ and full numerical rank, the column spaces of the concept and task covariances intersect only in zero, and one step of
iterative refinement lowers the residuals below $2.2\times10^{-13}$ while changing the maps by at most
$2.3\times10^{-8}$ in relative terms. Before the test, the time limit was raised to $8{,}000$\,s and the reference
tolerance to $10^{-7}$; the eligibility rule for the coordinated edits, their grids, the cap, the selections and the
families were unchanged, but these amendments departed from the original protocol. The CLIP animal SPLINCE map was
refitted with the unchanged formulation and reproduces the recorded diagnostics exactly. The original validation failure remains part of the experimental record. As a further prespecified sensitivity analysis, images whose
embeddings have cosine similarity above $0.97$ within a gallery were grouped into clusters for cluster-robust tests.

\subsection{Fitting the erasure methods}\label{app:hyperparams}
\paragraph{Coordinated edits.}
Our score- and ranking-preserving edits keep the LEACE map for the images fixed and fit the text edit. We evaluate each edit with and without the score-concept guard (Appendix~\ref{sec:guards}), which makes the matched-pair score uncorrelated with the concept on the fitting data. The larger-encoder and three-modality experiments are described in Appendix~\ref{app:beyond}.

\paragraph{Baselines.}
We compare with per-modality linear erasers, a linearized joint surrogate and two prompt-based vision-language methods. The latter do not aim at linear guardedness and are included for context rather than as comparisons under the same guarantee. We use the following settings in the original COCO experiments.
\begin{itemize}
\item \emph{LEACE} \citep{belrose2023leace}, \emph{orthogonal projection} (identical to spectral attribute removal, SAL \citep{shao2023sal}, and mean projection \citep{haghighatkhah2022mp} for a binary
  concept), \emph{SPLINCE} \citep{holstege2025splince}, \emph{INLP} \citep{ravfogel2020inlp} (8 iterations) and a \emph{random} rank-one projection
  (control), all applied per modality.
\item The \emph{linearized joint surrogate} ($\lambda=1$; 30{,}000 pairs), solved by matrix-free conjugate
  gradients. The solver reached its cap of 1{,}000 iterations before the relative tolerance $10^{-7}$
  in our runs, so the reported surrogate edits are approximate minimizers of the surrogate. This does
  not affect the conclusion of \Cref{prop:surrogate}, which concerns the surrogate's exact optimum.
\item \citet{chuang2023debiasing}, Orth-Cali (orthogonal projection with calibration): the official formulation (projection, calibration matrix
  and $\lambda=1000$, as in the authors' code), with COCO-adapted spurious prompts and 20 male/female
  noun calibration pairs. It edits text only and re-normalizes.
\item \citet{lian2026closed}: we apply their per-embedding closed form
  (Theorem~1) to both modalities. To construct the attribute subspace,
  we use four male and four female template prompts rather than the
  GPT-generated prompt variants used by \citet{lian2026closed}.
\end{itemize}

\paragraph{FairerCLIP.}
We use the released implementation of FairerCLIP \citep{dehdashtian2024fairerclip}, leaving its solver unchanged. We adapt the method to retrieval as follows. The task label is the vector of the $80$ COCO object indicators, which the solver accepts without
assuming one-hot labels; the concept label is gender on the labelled fitting images, or the
supercategory vector on all fitting images. The text map is learned from captions paired with their images, which share
the image's labels, instead of from class prompts. The output dimension is selected on development data from
$\{16,32,64,80\}$, jointly with the weights of the two dependence terms and the number of random features,
rather than set to $c-1$ for $c$ mutually exclusive classes as in FairerCLIP, because a centred multi-label target can have rank $80$.

We apply the released implementation's sign rule separately to each output coordinate rather than using one sign for the whole output. We also considered an orthogonal alignment of the text map to the image map, which is not part of FairerCLIP. The selected configurations use this alignment for gender and supercategory, including in the variant described below. We select the configuration with the highest mean cosine Recall@1 on the development split, subject to the larger of the two modality-specific logistic-probe accuracies not exceeding the corresponding maximum for LEACE by more than $0.02$. For supercategories, each modality's accuracy is averaged over the indicators that vary in both the probe's training sample and the development data. Ties in mean recall are broken by the lower maximum probe accuracy, then by the smaller output dimension.

The variant that keeps all output dimensions
was introduced after we had examined the development diagnostics and test results of the original adaptation. We selected its hyperparameters separately on the development split, using a rule fixed before evaluating this variant on the same test split. The label-free mode of FairerCLIP has lower recall than the label-based mode; its results are included with the code.

As a check of the released implementation, we also ran it on the Waterbirds classification benchmark \citep{sagawa2020groupdro}. Our results with labels are close to those reported in Table~2 of \citet{dehdashtian2024fairerclip}, but we did not reproduce the label-free ViT-L/14 result. The reproduction record with the code gives the configurations and results.

\paragraph{Learned baselines.}
Each tower receives a residual adapter, either linear or with one hidden layer of $512$ units, initialized at the
identity. Batches contain $256$ images and all their captions; the image-to-text loss treats the five captions of
an image as its positives and the text-to-image loss has one positive image per caption. Concept removal uses a
linear adversary on each tower, trained in alternation with the adapters, or a penalty on the squared
cross-covariance of the adapted embeddings with the concept, normalized by that of the unedited embeddings on the
fitting set, or LEACE fitted on the adapter's outputs. All variants include a squared distortion penalty and are
trained for $3{,}000$ steps. The learned baseline is selected among the erasing variants by the development rule
of the main experiments, with the leakage cap applied to both towers.

In a separate diagnostic on COCO (CLIP, gender), we trained linear adapters for $1{,}500$ steps with one or five adversary steps per adapter step. With one step, the adversary's binary cross-entropy on the labelled fitting data exceeded the entropy of the labels; with five, it was close to that entropy. Yet in both cases a separately trained logistic probe recovered gender from the adapted development embeddings. The area under the receiver operating characteristic curve (AUROC), which measures how well a probe distinguishes the two groups across decision thresholds, was $0.98$ for images and $0.99$ for captions. The adversary's own loss therefore did not establish removal. We assess leakage using held-out cross-covariance and separately trained probes.

\paragraph{Development selection rule.}
For each coordinated method, we choose on the development split the distortion weight that maximizes the mean of text-to-image
and image-to-text Recall@1 under the raw protocol, subject to the development text leakage being at most $1.25$
times that of LEACE. The original COCO grids are:
\begin{itemize}
\item The score-preserving edit: $\lambda\in\{10^{-6},10^{-4},10^{-3},10^{-2},10^{-1},1\}$;
\item The ranking-preserving edit: $\lambda\in\{0,10^{-2},10^{-1}\}$.
\end{itemize}
The extension of the grid for CLIP supercategory is described in Appendix~\ref{app:full-rq2}. Only the selected configuration enters the main tables. The full grids were
also evaluated on the test split, after the selection, and are shown only as exploratory frontiers.

\paragraph{Solver settings.}
The score-preserving edit uses projected preconditioned conjugate gradients in float64, with relative residual
tolerance $10^{-8}$ and at most 3{,}000 iterations, on all fitting pairs, with matched and independent pairs
equally weighted. The ranking-preserving edit uses Adam with learning rate $2\times10^{-3}$, cosine decay, 20{,}000 steps,
in-batch galleries of 1{,}024 matched pairs, inverse temperature $\tau=100$ for CLIP (the logit scale) and
an explicit softmax-surrogate temperature for SigLIP, and a projection after every step; it runs in float32 on the Apple GPU. Both end with an exact float64
projection onto the guarded subspace. The score-concept guard uses the matched pairs whose concept is observed.
Rank-truncated bilinear suppression keeps the $r\in\{1,4,16,64\}$ leading singular directions of the stacked sample bilinear constraint $[\widehat T_1\Pi_2\T,\dots,\widehat T_p\Pi_2\T]$ (Appendix~\ref{app:guard-hierarchy}).

\paragraph{SigLIP temperature.}
SigLIP is trained with a sigmoid loss, so we use its learned logit scale (approximately $117.33$) as one candidate inverse temperature for the softmax ranking objective. We select the inverse temperature and distortion weight jointly on development data using the rule above, with $\tau\in\{30,100,117.33\}$ and $\lambda\in\{0,10^{-2},10^{-1}\}$.
The selected temperatures differ between settings: on COCO, $\tau=100$ for gender and person and $\tau\simeq117.33$ for
supercategory. On Flickr30k, the selected values are $30$, approximately $117.33$ and $100$ for gender, animals and types, respectively. In the natural-composition refits, they are $30$ for person and approximately $117.33$ for supercategory; the latter changes to $100$ under exact-batch reselection (\emph{Checking the batch-sampling approximation}, Appendix~\ref{app:protocols}). On COCO, the score-concept guard and bilinear suppression use the inverse temperature of the selected ranking edit.

The COCO SigLIP ranking edits were originally fitted
with $\tau=100$ and later refitted under this selection rule; the supercategory file's run-level metadata still lists
only that original fixed grid of $\{100\}$, whereas its selection record lists all three temperatures.

\subsection{Additional synthetic results}\label{app:synthetic}

\paragraph{Numerical evaluation of reachable score matrices.}
We evaluated the reachable-set relaxation of \Cref{thm:lifting} on 205 instances across nine regimes (\Cref{tab:audit}). For each instance, we computed the relaxation optimum over $\Nset$ and checked whether its rank was at most $\rank H$. We realized the optimum when this condition held and used a rank-truncated approximation otherwise. We also ran 10 nonconvex local searches and retained the best solution. We used fixed random seeds, scale-aware rank
tolerances and, for jointly Gaussian pairs, population fourth moments from Isserlis' formula \citep{isserlis1918}. For non-Gaussian pairs, we estimated the fourth moments from $2\times10^5$ sampled pairs, on which the reported gain is computed, and evaluated the edits on $4\times10^5$ new pairs (Appendix~\ref{sec:counterexamples}, CE7; \Cref{lem:student} gives the fourth moment of the standardized Student variables).

\begin{table}[h]
\centering\small
\begin{tabular}{@{}lccccc@{}}
\toprule
regime & $n$ & exact & \twoline{median gain}{over LEACE} & \twoline{max.\ gap}{to bound} & \twoline{local search}{$<$ bound}\\
\midrule
baseline (invertible $H$) & 25 & 25 & 7.2\% & 0 & 0\\
weak coupling & 25 & 25 & 0.02\% & 0 & 0\\
ill-conditioned ($\kappa=10^6$) & 25 & 25 & 39.2\% & 0 & 0\\
singular joint covariance & 25 & 25 & 38.0\% & 0 & 0\\
rectangular $H$ ($5\times7$) & 25 & 25 & 7.8\% & 0 & 0\\
maximal concept rank & 25 & 25 & 0.5\% & 0 & 0\\
aligned concept subspaces & 25 & 25 & 7.9\% & 0 & 0\\
non-Gaussian ($t_8$/uniform-sign latents) & 5 & 5 & 11.5\% & 0 & 0\\
\textbf{rank-deficient $H$} ($\rank 2$) & 25 & \textbf{0} & 5.5\% & 5.1\% & 0\\
\bottomrule
\end{tabular}
\caption{Numerical evaluation of reachable score matrices. ``Exact'': number of instances in which the relaxation optimum satisfies the rank bound at the numerical rank tolerance. When the rank condition holds exactly, the relaxation optimum is realizable and globally optimal for the score objective used in the calculation. Gains and gaps for the non-Gaussian instances refer to the fitting sample, not population moments. ``Gap to bound'': relative excess of the best feasible solution over the relaxation value (zero when exact). The relaxation is a lower bound by \Cref{thm:lifting}; in these instances, no local search produced a lower value. For the tested rank-deficient matrices, the relaxation optimum was not reachable.}
\label{tab:audit}
\end{table}

\begin{figure}[h]
\centering
\includegraphics[width=0.42\textwidth]{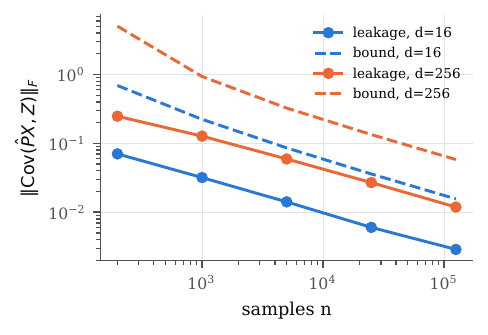}
\caption{Population leakage of LEACE fitted on $n$ samples (solid lines) against the bound of
\Cref{thm:finite} (dashed lines).}
\label{fig:s4}
\end{figure}

\paragraph{Finite-sample leakage (\Cref{thm:finite}).}
We use a bounded model with analytic moments: $X=Za+U$, with $Z\sim\mathrm{Bern}(0.3)$ and
$U\sim\mathrm{Unif}[-1,1]^d$. LEACE is fitted on $n$ samples, and its \emph{population} leakage is measured
over 20 trials per $n$. The bound $\norm{\widehat P}_2\varepsilon_n(0.05)$ was never violated (0 of 200
trials). It is conservative by a factor of $5$ to $10$, and both quantities decay as $n^{-1/2}$
(\Cref{fig:s4}).

\paragraph{Three modalities (\Cref{thm:graph}).}
We use 20 random instances with $d=4$ per modality. For product pairings, the edges share the modality covariances. For the dependent-pairing instances, Gaussian pairing operators are generated separately for each edge, so their marginals need not agree. These are algebraic score-loss problems, initialized with LEACE maps from the separately generated modality covariances.
\begin{itemize}
\item With product pairings, using LEACE for every modality attained the lifted lower bound to relative precision $10^{-15}$.
\item For a star with dependent pairings, three sweeps of block-coordinate descent attained the score-only lower bound to numerical precision, improving on the initial maps by a median of $49\%$.
\item For a triangle with dependent pairings, block-coordinate descent was monotone in every instance,
  with a median gap to the lower bound of $0.06\%$ of that bound (maximum $0.75\%$).
\end{itemize}

\subsection{Evaluation with additional models}\label{app:beyond}

The experiments of \Cref{sec:flickr} with the larger encoder and of \Cref{sec:exp-three} were each run under a
written protocol that was recorded before the test data were evaluated. Development selections were recorded
before the single test evaluation, and an automated check covered the protocol, the definition code and the hashes of the selected
operators before any test data were read. Results on development data are exploratory.

\paragraph{Larger encoder on Flickr30k.}
The protocol for CLIP ViT-L/14 was recorded before its embeddings were extracted and keeps the data, splits,
concepts, methods, grids, selection rules, metrics and statistics of the Flickr30k protocol above. We use the
OpenCLIP release of the original OpenAI weights, whose embeddings have dimension $768$; on development images, its text and image features agree with an independent implementation up to a cosine distance below $10^{-11}$. The test collections
had already been evaluated with the two smaller encoders, so this evaluation confirms the earlier findings for
the new encoder under a prospective protocol; it is not a fresh holdout. The primary family compares each coordinated erasure
variant with LEACE in raw Recall@1 in both directions for the three concepts ($12$ tests, Holm's correction).
The text covariance of this encoder is badly conditioned, with a condition number of $3.6\times10^{11}$, but the
solvers reached a relative residual below $10^{-8}$. For gender, three distortion weights of the ranking-preserving edit lie within
$0.13$ points of development Recall@1, and refitting with more steps reorders them, so this selection is a
practical tie.

\paragraph{Audio, video and text.}
PE-AV \citep{vyas2025peav}, in its released checkpoint \texttt{facebook/pe-av-base-16-frame}, embeds the audio of a clip, its video frames and a caption, each with its own encoder. Every pair of modalities is scored by the dot product of two
heads, each a layer normalization followed by a linear map; the text embedding is shared by the two pairs that
contain text, with a separate head for each. We edit the standardized pooled vector that the heads consume,
written in a basis of the subspace orthogonal to the all-ones vector, so the scores of each pair are bilinear in the
edited vectors. On development clips, scores reconstructed this way agree with the model's own forward pass to
$3\times10^{-6}$ in logits. The splits come from MSR-VTT and are separated by source video: the test set is the
JSFusion 1k-A list \citep{yu2018joint}, the training clips that share a source video with a test clip are removed, and the remaining
clips are divided by source video into $6{,}585$ fitting and $2{,}000$ development clips. Clips without an audio
stream, with less than one second of audio or with silent audio are excluded from all three modalities, which
leaves $5{,}757$ fitting, $1{,}741$ development and $879$ test clips. The music label is a keyword rule written
with term frequencies on the fitting clips. A clip is positive when at least three of its twenty captions mention
music, singing or an instrument, and negative when none does. The label describes what the annotators wrote, not the
audio track. Clips with one or two matching captions are left unlabelled; they stay
in retrieval and in the second moments but not in the concept covariances. On development clips, $1{,}569$ are
labelled, $15\%$ of them positive. Against the coarse MSR-VTT category \emph{music}, which is not ground truth, the
label has a precision of $0.36$ and a recall of $0.93$. Every caption carries the label of its clip.

Each modality receives an affine edit of its centred vector, guarded on the labelled fitting clips. The objective
of each pair is the mean squared change of the raw score over matched pairs, a clip and its own audio, video or
captions with every clip weighted equally, plus the expected squared change over independent pairs, with equal
weights. The three pairs are weighted equally, since their logit scales agree within $4\%$, and the distortion of
each modality is weighted by $\lambda$ times the ratio of LEACE's score loss to its distortion, with $\lambda$ in
$\{10^{-3},10^{-2},10^{-1},1,10\}$. We initialize all three edits with their LEACE maps and use block-coordinate descent over audio, video and text, solving each convex quadratic subproblem approximately by preconditioned projected conjugate gradients, for at most $15$ sweeps. The certified lower bound drops the matched term and is attained by LEACE in all modalities. Each star uses two one-sided regularized solves; reconciliation uses two per modality. Selection maximizes development mR under raw scores subject to a
development-clip cross-covariance of at most $1.25$ times that of LEACE in every modality. This rule selected $\lambda=10^{-2}$ for the graph-based edit and every
star, and $\lambda=10^{-1}$ for reconciliation. The test clips were evaluated once. The clip is the statistical
unit: intervals come from a paired clip-cluster bootstrap with $2{,}000$ resamples and $p$-values from a paired
sign-flip test with $10{,}000$ draws, which assumes differences symmetric about zero under the null hypothesis and is conditional on the fitted edits and the test gallery. The two families compare the graph-based edit with LEACE, the reconciliation and the three
stars in raw and in cosine mR, five tests each with Holm's correction. Score losses, leakage and probes are
descriptive. Before the protocol was recorded, the test features had been extracted without any edit, score or
label statistic being computed on them, and the audio streams of $60$ test clips had been checked for presence and
duration.

\section{Detailed Retrieval and Leakage Results}\label{app:fullexp}

This appendix gives the absolute retrieval scores, leakage and additional baselines behind the recall differences in \Cref{sec:experiments}. Solver diagnostics distinguish improvements in the fitted objective from those in held-out retrieval. The two-tower and graph experiments use different models, data
and statistical protocols; their statistics are not pooled. COCO is exploratory, whereas the Flickr30k and
three-modality protocols were fixed before test evaluation, subject to the disclosed baseline computation.
The data, concepts, methods, metrics and statistics are defined in Appendices~\ref{app:data} to~\ref{app:hyperparams}; the detailed COCO and Flickr30k results
are in Appendices~\ref{app:full-rq2} and~\ref{app:full-flickr}. Appendices~\ref{app:full-cosine}, \ref{app:highloss} and~\ref{app:oi-retrieval} cover the three cosine retrieval studies on COCO and Open Images, whose protocols were also fixed before evaluation.

\subsection{Fitted objectives and held-out retrieval}\label{app:full-rq1}

\Cref{thm:gain} reduces the question of whether coordinated erasure can improve the squared score loss to a
certificate computed at the score matrix of separate LEACE edits: the part of the gradient of the objective that lies in the
guarded subspace. We compute it on the fitting split before any optimization, as the ratio
$\fro{E_1\nabla_{\mathrm L}E_2}/\fro{\nabla_{\mathrm L}}$ for the gradient $\nabla_{\mathrm L}$ of the objective evaluated at the LEACE score matrix, provided the denominator is nonzero. A zero gradient gives no improvement certificate. Under the
conditions of \Cref{thm:gain}, a nonzero projected gradient certifies strict improvement of the lifted objective. This is a diagnostic of the mechanism, not a prediction of test
accuracy.

For CLIP and gender, $68\%$ of the norm of the score-loss gradient and $83\%$ of the norm of the
gradient of the in-batch ranking divergence lie in the guarded subspace, so the certificate is far from
zero. Matched CLIP pairs have $61$ canonical correlations above $0.5$ and $8$ above $0.9$, indicating substantial cross-modal dependence. The projected gradient, rather than the canonical correlations alone, certifies a gain under the assumptions of \Cref{thm:gain}. The improvement on the fitting data is
substantial: at the selected distortion weight, the score-preserving edit lowers the fitted score objective by $48\%$
relative to LEACE. For the person concept on CLIP, the corresponding projected-gradient ratios are $63\%$ and $74\%$, the fitted reduction is about $40\%$, and the canonical correlations are similar. Despite these improvements in the fitting objective, the held-out retrieval comparison does not establish a gain for this concept. The certificate thus
correctly identifies when the training objective can be improved, but it does not tell us whether the
improvement survives on new data or reaches retrieval accuracy.

\subsection{Retrieval accuracy on COCO}\label{app:full-rq2}

A lower fitted score loss need not imply higher held-out recall (\Cref{sec:ranking}). \Cref{tab:summary} summarizes the
COCO settings and \Cref{tab:main} gives the CLIP gender results. Coordinated erasure recovers more recall where separate erasure causes larger losses. For person on CLIP, where LEACE loses least, the gains are unresolved.
None of the evaluated edits exceeds the unedited model's recall. This is an empirical observation, not a bound
implied by the theory.

\begin{table*}[t]
\centering\small
\setlength{\tabcolsep}{2.8pt}
\begin{tabular}{@{}llcc ccc ccc@{}}
\toprule
& & \multicolumn{2}{c}{LEACE vs.\ unedited} & \multicolumn{3}{c}{Coordinated (score) vs.\ LEACE} & \multicolumn{3}{c}{Coordinated (rank) vs.\ LEACE}\\
\cmidrule(lr){3-4}\cmidrule(lr){5-7}\cmidrule(l){8-10}
model & concept & T2I & I2T & $\Delta$T2I & $\Delta$I2T & leak & $\Delta$T2I & $\Delta$I2T & leak\\
\midrule
CLIP & gender & $-1.14$ & $-1.50$ & \stackci{$+0.52$}{[+0.29, +0.76]} & \stackci{$+0.46$}{[-0.14, +1.04]} & 1.10 & \stackci{$\mathbf{+0.86}$}{[+0.62, +1.11]} & \stackci{$\mathbf{+0.84}$}{[+0.20, +1.48]} & \textbf{1.06}\\
CLIP & person & $-0.64$ & $-1.14$ & \stackci{$-0.04$}{[-0.25, +0.18]} & \stackci{$\mathbf{+0.38}$}{[-0.26, +1.02]} & \textbf{1.01} & \stackci{$\mathbf{+0.06}$}{[-0.20, +0.34]} & \stackci{$+0.30$}{[-0.42, +1.02]} & \textbf{1.01}\\
CLIP & supercat. & $-4.62$ & $-8.62$ & \stackci{$+2.96$}{[+2.61, +3.29]} & \stackci{$+4.13$}{[+3.11, +5.09]} & \textbf{1.21} & \stackci{$\mathbf{+2.97}$}{[+2.51, +3.41]$^\dagger$} & \stackci{$\mathbf{+4.95}$}{[+3.87, +6.03]} & 1.31\\
SigLIP & gender & $-1.24$ & $-1.80$ & \stackci{$+0.33$}{[+0.08, +0.59]} & \stackci{$+0.74$}{[+0.12, +1.36]} & 1.04 & \stackci{$\mathbf{+0.43}$}{[+0.14, +0.74]} & \stackci{$\mathbf{+0.76}$}{[+0.02, +1.46]} & \textbf{1.02}\\
SigLIP & person & $-1.15$ & $-2.12$ & \stackci{$+0.06$}{[-0.20, +0.32]} & \stackci{$+0.74$}{[+0.14, +1.38]} & 1.07 & \stackci{$\mathbf{+0.77}$}{[+0.47, +1.08]} & \stackci{$\mathbf{+1.32}$}{[+0.62, +2.06]} & \textbf{1.01}\\
SigLIP & supercat. & $-6.87$ & $-13.08$ & \stackci{$+2.92$}{[+2.56, +3.31]} & \stackci{$+8.17$}{[+7.13, +9.25]} & \textbf{1.27} & \stackci{$\mathbf{+4.13}$}{[+3.60, +4.69]} & \stackci{$\mathbf{+9.64}$}{[+8.53, +10.88]} & 1.68\\

\bottomrule
\end{tabular}
\caption{\textbf{Recall@1 changes after separate and coordinated erasure.} Recall@1
differences in points on COCO val2017 (paired cluster bootstrap, 95\% intervals). ``LEACE vs.\
unedited'' is the cost of separate erasure; the coordinated columns are gains over LEACE under the same
per-modality linear guarantee on the fitting data and the same development leakage cap. Held-out leakage is not
matched: ``leak'' is held-out text leakage relative to LEACE's (the image map is LEACE's). $^\dagger$No point of the prespecified ranking-preserving grid met the
development leakage cap; the grid was extended on the development split only (Appendix~\ref{app:full-rq2}). Bold, within each row: the larger
gain of the two variants in each direction and the smaller leakage ratio; bold does not imply a resolved
difference between the variants.}
\label{tab:summary}
\end{table*}

The comparison is made under a common selection protocol, in which every edit is chosen on development data
subject to the same leakage cap, and not at matched held-out leakage. In every setting, the selected coordinated erasure edits
have higher held-out text leakage than LEACE, by $1\%$ to $68\%$, and the largest retrieval gains come with the
largest increases. This is an empirical trade-off between the selected edits, not a necessary consequence of
compensation. Every guarded edit has zero covariance with the concept on the distribution from which the
constraint is computed. The additional leakage on new data reflects how the edit amplifies the estimation error
of the concept covariance (\Cref{lem:residual,prop:budget}) and, for the person and supercategory concepts, also
the different composition of the fitting data (\Cref{sec:rq3}). Among the evaluated grid
points, an exploratory comparison on the test split identifies configurations whose held-out leakage is within
$5\%$ of that of LEACE and whose retrieval is still higher for the gender concept, while for the supercategory
concept the gains of such configurations are much smaller than those of the selected edits. Because these
configurations were chosen using test outcomes, we report this comparison descriptively and without intervals.

\begin{table*}[t]
\centering\small
\setlength{\tabcolsep}{4.4pt}
\begin{tabular}{@{}lcccccccc@{}}
\toprule
& \twoline{T2I}{R@1} & \twoline{$\Delta$ vs.}{LEACE} & \twoline{I2T}{R@1} & \twoline{$\Delta$ vs.}{LEACE} & \twoline{text}{leak} & \twoline{image}{leak} & \twoline{bilinear}{probe}\\
\midrule
\multicolumn{8}{@{}l}{\emph{CLIP ViT-B/32, gender} (majority rate $0.696$)}\\
\midrule
No erasure & 30.41 & \stackci{$+1.14$}{[+0.92, +1.38]} & 50.08 & \stackci{$+1.50$}{[+0.94, +2.09]} & 1.000 & 1.000 & 0.926\\
LEACE & 29.27 & n/a & 48.58 & n/a & \textbf{0.119} & 0.204 & 0.873\\
\midrule
Orth.\ proj.\ (SAL) & 29.27 & \stackci{$+0.00$}{[-0.13, +0.13]} & 48.36 & \stackci{$-0.22$}{[-0.68, +0.26]} & \textbf{0.119} & 0.204 & 0.872\\
SPLINCE & 25.56 & \stackci{$-3.71$}{[-4.12, -3.28]} & 40.94 & \stackci{$-7.64$}{[-8.70, -6.58]} & \textbf{0.119} & 0.205 & 0.874\\
INLP & 27.93 & \stackci{$-1.34$}{[-1.66, -0.99]} & 45.49 & \stackci{$-3.09$}{[-3.95, -2.23]} & 0.152 & 0.301 & 0.860\\
Chuang et al.\ (cos) & 29.90 & \stackci{$+0.34$}{[-0.19, +0.86]} & 46.43 & \stackci{$-2.21$}{[-3.09, -1.34]} & 0.670 & 1.000 & 0.899\\
Lian et al.\ (cos, adapt.) & 29.82 & \stackci{$+0.26$}{[+0.10, +0.41]} & 49.20 & \stackci{$+0.56$}{[+0.04, +1.06]} & 0.654 & 0.834 & 0.911\\
Linearized surrogate & 29.51 & \stackci{$+0.24$}{[+0.10, +0.39]} & 48.58 & \stackci{$+0.00$}{[-0.38, +0.40]} & 0.120 & 0.205 & 0.878\\
\midrule
\rowcolor{oursgray} Coordinated (score) & 29.79 & \stackci{$+0.52$}{[+0.29, +0.76]} & 49.04 & \stackci{$+0.46$}{[-0.14, +1.04]} & 0.131 & 0.204 & 0.876\\
\rowcolor{oursgray} Coordinated (score) + score guard & 29.83 & \stackci{$+0.57$}{[+0.34, +0.79]} & 49.20 & \stackci{$+0.62$}{[+0.04, +1.20]} & 0.129 & 0.204 & 0.882\\
\rowcolor{oursgray} Coordinated (rank) & \textbf{30.12} & \stackci{$+0.86$}{[+0.62, +1.11]} & \textbf{49.42} & \stackci{$+0.84$}{[+0.20, +1.48]} & 0.126 & 0.204 & 0.891\\
\rowcolor{oursgray} Coordinated (rank) + score guard & 30.02 & \stackci{$+0.75$}{[+0.51, +0.99]} & 49.40 & \stackci{$+0.82$}{[+0.20, +1.46]} & 0.126 & 0.204 & 0.883\\

\bottomrule
\end{tabular}
\caption{\textbf{Retrieval and leakage on COCO val2017} (CLIP, gender; the other model-concept pairs are
in \Cref{tab:more-clip,tab:more-siglip}). Recall@1 in \%, both directions. $\Delta$: paired difference to LEACE with
95\% cluster-bootstrap interval. Leakage: test cross-covariance with the concept relative to the unedited
model. Bilinear probe: accuracy of a bilinear classifier with a score matrix of rank at most 16 on matched caption--image pairs. Methods
marked ``cos'' re-normalize, are evaluated with cosine scores, and do not aim at linear guardedness. Bold: the
best concept-erasing method in each column for Recall@1 (higher) and text leakage (lower), ties at the
displayed precision all marked; the unedited model is a reference and is not eligible, the $\Delta$ columns
rank like Recall@1, and the image leakage of every coordinated row is that of LEACE by construction, so these
columns are not marked. Probe accuracies are not marked because a lower accuracy of one trained probe is not
a stronger guarantee of removal. Bold does not imply a resolved difference. Shaded rows: our methods.}
\label{tab:main}
\end{table*}

\paragraph{Gender.}
On CLIP, LEACE costs $1.14$ points of T2I and $1.50$ points of I2T Recall@1 (\Cref{tab:main}). The ranking-preserving edit
recovers $0.86$ and $0.84$ of them, about three quarters and a little more than half of the loss. Its held-out text
leakage is $0.126$, against $0.119$ for LEACE, and the image map is the same as LEACE's. The score-preserving edit recovers $0.52$ and
$0.46$ points and the linearized objective $0.24$ and $0.00$, consistent with the linearization being a poor model of the
score change. Every other per-modality
eraser loses at least as much as LEACE: the difference between orthogonal projection and LEACE is not statistically resolved, while INLP and SPLINCE lose more. SPLINCE loses a further $3.7$ and $7.6$ points, because its constraints preserve the covariance
with object labels, which is not what a similarity function needs. On synthetic independent pairs, where LEACE
is provably optimal, SPLINCE is likewise far from optimal (\Cref{fig:s2}(a)). The vision-language methods keep
text-to-image retrieval close to that of the unedited model, and the adaptation of \citet{lian2026closed} also
image-to-text retrieval, whereas the method of \citet{chuang2023debiasing} loses $2.21$ points of I2T Recall@1
relative to LEACE. Both leave about two thirds of the linear covariance between text and concept in place, in
line with their different goal. SigLIP shows the same pattern with smaller recovery: the ranking-preserving edit recovers about a third to two fifths
of LEACE's loss and the score-preserving edit between a quarter and two fifths (\Cref{tab:summary}).

\paragraph{Retrieval losses across concepts.}
For supercategory, LEACE causes the largest recall losses, $4.62$ to $13.08$ points, and both coordinated edits recover
between two fifths and three quarters of them on both encoders (\Cref{tab:summary}). These are the largest and most robust improvements in our experiments, and they come
with the largest increases in held-out leakage, from $1.21$ to $1.68$ times that of LEACE. No point of the
ranking-preserving grid specified in advance met the development leakage cap for this concept on CLIP; we therefore
extended the grid using the development split only and mark the result in \Cref{tab:summary}. On CLIP, the ranking objective has little advantage over the score objective for this concept, unlike for gender, and we
do not have an explanation for this difference.

For person on CLIP, LEACE reduces recall by only $0.64$ and $1.14$ points, less than we expected when choosing
this concept, and neither coordinated edit shows a statistically resolved improvement over LEACE. On SigLIP, the same concept costs more, $1.15$ and $2.12$ points, and the ranking-preserving edit recovers $0.77$ and $1.32$ of them. Across
these settings, larger recall losses from LEACE were associated with larger gains from coordinated erasure, although our
expectation about which concepts would cause the largest losses was not borne out.

\paragraph{Results across encoders and concepts.}
\Cref{tab:more-clip,tab:more-siglip} repeat \Cref{tab:main} for the remaining settings. For the supercategory concept, SPLINCE is
infeasible. Its two constraints can be met together only if the column spaces of the concept and task cross-covariances intersect in zero alone. The COCO supercategory \emph{person} contains only the category \emph{person}, so its cross-covariance is also a column of the task cross-covariance. In both modalities of both encoders, the two matrices have ranks $12$ and $80$ on the fitting data, but rank $91$ together. We did not run INLP for this concept because our implementation handles binary labels only; the multi-label extension fits one classifier per label. The prompt-based methods target a binary attribute direction. Probe accuracies are
averages over the twelve components. A common positive scale and additive bias do not affect the order of SigLIP scores. The inverse temperature in the ranking loss, however, affects the fitted edit (Appendix~\ref{app:hyperparams}).

\begin{table*}[!t]
\centering\small
\setlength{\tabcolsep}{3pt}
\begin{tabular}{@{}lccccccc@{}}
\toprule
& \twoline{T2I}{R@1} & \twoline{$\Delta$ vs.}{LEACE} & \twoline{I2T}{R@1} & \twoline{$\Delta$ vs.}{LEACE} & \twoline{text}{leak} & \twoline{image}{leak} & \twoline{bilinear}{probe}\\
\midrule
\multicolumn{8}{@{}l}{\emph{CLIP ViT-B/32, person}}\\
\midrule
No erasure & 30.41 & $+0.64$ {\scriptsize[+0.32, +0.97]} & 50.08 & $+1.14$ {\scriptsize[+0.38, +1.94]} & 1.000 & 1.000 & 0.887\\
LEACE & 29.77 & n/a & 48.94 & n/a & 0.201 & 0.201 & 0.871\\
\midrule
Orth.\ proj.\ (SAL) & 29.40 & $-0.37$ {\scriptsize[-0.59, -0.13]} & 48.76 & $-0.18$ {\scriptsize[-0.88, +0.54]} & 0.187 & 0.193 & 0.873\\
SPLINCE & 23.48 & $-6.30$ {\scriptsize[-6.82, -5.78]} & 34.94 & $-13.99$ {\scriptsize[-15.16, -12.73]} & 0.190 & 0.199 & 0.864\\
INLP & 27.95 & $-1.82$ {\scriptsize[-2.18, -1.43]} & 46.91 & $-2.02$ {\scriptsize[-2.99, -1.04]} & \textbf{0.183} & 0.235 & 0.874\\
Linearized surrogate & 29.58 & $-0.19$ {\scriptsize[-0.38, -0.01]} & 48.78 & $-0.16$ {\scriptsize[-0.68, +0.42]} & 0.199 & 0.200 & 0.870\\
\midrule
\rowcolor{oursgray} Coordinated (score) & 29.74 & $-0.04$ {\scriptsize[-0.25, +0.18]} & \textbf{49.32} & $+0.38$ {\scriptsize[-0.26, +1.02]} & 0.204 & 0.201 & 0.866\\
\rowcolor{oursgray} \twolinel{Coordinated (score)}{+ score guard} & 29.71 & $-0.06$ {\scriptsize[-0.28, +0.16]} & 49.26 & $+0.32$ {\scriptsize[-0.32, +0.96]} & 0.204 & 0.201 & 0.867\\
\rowcolor{oursgray} Coordinated (rank) & \textbf{29.83} & $+0.06$ {\scriptsize[-0.20, +0.34]} & 49.24 & $+0.30$ {\scriptsize[-0.42, +1.02]} & 0.202 & 0.201 & 0.867\\
\rowcolor{oursgray} \twolinel{Coordinated (rank)}{+ score guard} & \textbf{29.83} & $+0.06$ {\scriptsize[-0.22, +0.33]} & 49.22 & $+0.28$ {\scriptsize[-0.48, +1.04]} & 0.203 & 0.201 & 0.870\\

\midrule
\multicolumn{8}{@{}l}{\emph{CLIP ViT-B/32, supercategory}}\\
\midrule
No erasure & 30.41 & $+4.62$ {\scriptsize[+4.04, +5.20]} & 50.08 & $+8.62$ {\scriptsize[+7.46, +9.82]} & 1.000 & 1.000 & 0.914\\
LEACE & 25.79 & n/a & 41.46 & n/a & 0.179 & 0.171 & 0.875\\
\midrule
Orth.\ proj.\ (SAL) & 25.20 & $-0.59$ {\scriptsize[-0.93, -0.27]} & 40.94 & $-0.52$ {\scriptsize[-1.36, +0.36]} & \textbf{0.168} & 0.157 & 0.875\\
Linearized surrogate & 26.30 & $+0.51$ {\scriptsize[+0.21, +0.81]} & 42.56 & $+1.10$ {\scriptsize[+0.38, +1.84]} & 0.184 & 0.177 & 0.877\\
\midrule
\rowcolor{oursgray} Coordinated (score) & 28.75 & $+2.96$ {\scriptsize[+2.61, +3.29]} & 45.59 & $+4.13$ {\scriptsize[+3.11, +5.09]} & 0.217 & 0.171 & 0.876\\
\rowcolor{oursgray} \twolinel{Coordinated (score)}{+ score guard} & 28.45 & $+2.66$ {\scriptsize[+2.27, +3.04]} & 44.37 & $+2.91$ {\scriptsize[+1.82, +3.97]} & 0.221 & 0.171 & 0.876\\
\rowcolor{oursgray} Coordinated (rank)$^\dagger$ & \textbf{28.76} & $+2.97$ {\scriptsize[+2.51, +3.41]} & \textbf{46.41} & $+4.95$ {\scriptsize[+3.87, +6.03]} & 0.234 & 0.171 & 0.877\\
\rowcolor{oursgray} \twolinel{Coordinated (rank)$^\dagger$}{+ score guard} & 28.56 & $+2.77$ {\scriptsize[+2.32, +3.21]} & 45.89 & $+4.43$ {\scriptsize[+3.37, +5.59]} & 0.235 & 0.171 & 0.877\\

\bottomrule
\end{tabular}
\caption{As \Cref{tab:main}, for CLIP ViT-B/32; CLIP and gender are in \Cref{tab:main}. Bold and shading follow
\Cref{tab:main}.}
\label{tab:more-clip}
\end{table*}

\begin{table*}[!t]
\centering\small
\setlength{\tabcolsep}{2.6pt}
\begin{tabular}{@{}lccccccc@{}}
\toprule
& \twoline{T2I}{R@1} & \twoline{$\Delta$ vs.}{LEACE} & \twoline{I2T}{R@1} & \twoline{$\Delta$ vs.}{LEACE} & \twoline{text}{leak} & \twoline{image}{leak} & \twoline{bilinear}{probe}\\
\midrule
\multicolumn{8}{@{}l}{\emph{SigLIP ViT-B/16, gender}}\\
\midrule
No erasure & 47.20 & $+1.24$ {\scriptsize[+0.96, +1.54]} & 65.58 & $+1.80$ {\scriptsize[+1.18, +2.42]} & 1.000 & 1.000 & 0.916\\
LEACE & 45.97 & n/a & 63.78 & n/a & \textbf{0.127} & 0.192 & 0.868\\
\midrule
Orth.\ proj.\ (SAL) & 45.82 & $-0.14$ {\scriptsize[-0.31, +0.02]} & 63.88 & $+0.10$ {\scriptsize[-0.36, +0.56]} & \textbf{0.127} & 0.192 & 0.857\\
SPLINCE & 41.65 & $-4.31$ {\scriptsize[-4.77, -3.85]} & 56.99 & $-6.79$ {\scriptsize[-7.75, -5.85]} & \textbf{0.127} & 0.193 & 0.861\\
INLP & 44.14 & $-1.83$ {\scriptsize[-2.20, -1.47]} & 61.06 & $-2.72$ {\scriptsize[-3.57, -1.86]} & 0.177 & 0.266 & 0.837\\
Chuang et al.\ (cos) & 43.73 & $-2.30$ {\scriptsize[-2.82, -1.75]} & 55.69 & $-8.27$ {\scriptsize[-9.38, -7.15]} & 0.574 & 1.000 & 0.888\\
Lian et al.\ (cos, adapt.) & 46.31 & $+0.28$ {\scriptsize[+0.08, +0.50]} & \textbf{64.80} & $+0.84$ {\scriptsize[+0.30, +1.36]} & 0.602 & 0.746 & 0.910\\
Linearized surrogate & 46.00 & $+0.03$ {\scriptsize[-0.17, +0.25]} & 63.88 & $+0.10$ {\scriptsize[-0.34, +0.54]} & 0.128 & 0.194 & 0.861\\
\midrule
\rowcolor{oursgray} Coordinated (score) & 46.29 & $+0.33$ {\scriptsize[+0.08, +0.59]} & 64.52 & $+0.74$ {\scriptsize[+0.12, +1.36]} & 0.133 & 0.192 & 0.862\\
\rowcolor{oursgray} \twolinel{Coordinated (score)}{+ score guard} & 46.28 & $+0.32$ {\scriptsize[+0.07, +0.58]} & 64.72 & $+0.94$ {\scriptsize[+0.30, +1.58]} & 0.133 & 0.192 & 0.870\\
\rowcolor{oursgray} Coordinated (rank) & \textbf{46.40} & $+0.43$ {\scriptsize[+0.14, +0.74]} & 64.54 & $+0.76$ {\scriptsize[+0.02, +1.46]} & 0.130 & 0.192 & 0.879\\
\rowcolor{oursgray} \twolinel{Coordinated (rank)}{+ score guard} & 46.36 & $+0.39$ {\scriptsize[+0.09, +0.71]} & 64.36 & $+0.58$ {\scriptsize[-0.16, +1.28]} & 0.129 & 0.192 & 0.879\\

\midrule
\multicolumn{8}{@{}l}{\emph{SigLIP ViT-B/16, person}}\\
\midrule
No erasure & 47.20 & $+1.15$ {\scriptsize[+0.81, +1.51]} & 65.58 & $+2.12$ {\scriptsize[+1.40, +2.88]} & 1.000 & 1.000 & 0.898\\
LEACE & 46.06 & n/a & 63.46 & n/a & 0.181 & 0.207 & 0.868\\
\midrule
Orth.\ proj.\ (SAL) & 45.40 & $-0.66$ {\scriptsize[-0.95, -0.35]} & 62.34 & $-1.12$ {\scriptsize[-1.74, -0.52]} & 0.173 & 0.198 & 0.862\\
SPLINCE & 35.80 & $-10.26$ {\scriptsize[-10.90, -9.66]} & 49.98 & $-13.48$ {\scriptsize[-14.60, -12.28]} & 0.179 & 0.198 & 0.867\\
INLP & 44.04 & $-2.02$ {\scriptsize[-2.45, -1.60]} & 58.77 & $-4.69$ {\scriptsize[-5.55, -3.83]} & \textbf{0.135} & 0.205 & 0.859\\
Linearized surrogate & 45.56 & $-0.49$ {\scriptsize[-0.78, -0.19]} & 63.02 & $-0.44$ {\scriptsize[-1.00, +0.14]} & 0.181 & 0.210 & 0.866\\
\midrule
\rowcolor{oursgray} Coordinated (score) & 46.11 & $+0.06$ {\scriptsize[-0.20, +0.32]} & 64.20 & $+0.74$ {\scriptsize[+0.14, +1.38]} & 0.195 & 0.207 & 0.860\\
\rowcolor{oursgray} \twolinel{Coordinated (score)}{+ score guard} & 46.13 & $+0.07$ {\scriptsize[-0.19, +0.34]} & 64.26 & $+0.80$ {\scriptsize[+0.18, +1.46]} & 0.195 & 0.207 & 0.861\\
\rowcolor{oursgray} Coordinated (rank) & \textbf{46.82} & $+0.77$ {\scriptsize[+0.47, +1.08]} & \textbf{64.78} & $+1.32$ {\scriptsize[+0.62, +2.06]} & 0.183 & 0.207 & 0.871\\
\rowcolor{oursgray} \twolinel{Coordinated (rank)}{+ score guard} & 46.79 & $+0.73$ {\scriptsize[+0.44, +1.04]} & 64.70 & $+1.24$ {\scriptsize[+0.54, +1.98]} & 0.184 & 0.207 & 0.870\\

\midrule
\multicolumn{8}{@{}l}{\emph{SigLIP ViT-B/16, supercategory}}\\
\midrule
No erasure & 47.20 & $+6.87$ {\scriptsize[+6.30, +7.48]} & 65.58 & $+13.08$ {\scriptsize[+11.90, +14.28]} & 1.000 & 1.000 & 0.916\\
LEACE & 40.34 & n/a & 52.50 & n/a & 0.176 & 0.168 & 0.882\\
\midrule
Orth.\ proj.\ (SAL) & 39.72 & $-0.61$ {\scriptsize[-1.01, -0.22]} & 51.32 & $-1.18$ {\scriptsize[-2.02, -0.40]} & \textbf{0.167} & 0.155 & 0.880\\
Linearized surrogate & 39.56 & $-0.78$ {\scriptsize[-1.17, -0.36]} & 55.03 & $+2.52$ {\scriptsize[+1.70, +3.39]} & 0.184 & 0.178 & 0.883\\
\midrule
\rowcolor{oursgray} Coordinated (score) & 43.25 & $+2.92$ {\scriptsize[+2.56, +3.31]} & 60.68 & $+8.17$ {\scriptsize[+7.13, +9.25]} & 0.224 & 0.168 & 0.882\\
\rowcolor{oursgray} \twolinel{Coordinated (score)}{+ score guard} & 42.66 & $+2.32$ {\scriptsize[+1.94, +2.73]} & 60.02 & $+7.51$ {\scriptsize[+6.39, +8.57]} & 0.227 & 0.168 & 0.882\\
\rowcolor{oursgray} Coordinated (rank) & \textbf{44.46} & $+4.13$ {\scriptsize[+3.60, +4.69]} & \textbf{62.14} & $+9.64$ {\scriptsize[+8.53, +10.88]} & 0.296 & 0.168 & 0.883\\
\rowcolor{oursgray} \twolinel{Coordinated (rank)}{+ score guard} & 44.06 & $+3.72$ {\scriptsize[+3.17, +4.28]} & 61.94 & $+9.44$ {\scriptsize[+8.29, +10.68]} & 0.295 & 0.168 & 0.881\\

\bottomrule
\end{tabular}
\caption{As \Cref{tab:main}, for SigLIP ViT-B/16. Bold and shading follow \Cref{tab:main}.}
\label{tab:more-siglip}
\end{table*}

\paragraph{A learned joint debiaser.}
We adapted FairerCLIP \citep{dehdashtian2024fairerclip} to retrieval. It learns kernel maps of both embeddings that encourage dependence on a task label and reduce dependence on the protected attribute. Appendix~\ref{app:hyperparams} describes our adaptations. The original adaptation and the variant without truncation described below both achieve lower recall than LEACE and coordinated erasure in this setting (\Cref{tab:fairerclip}).

On COCO, the selected FairerCLIP maps retain only $10$ to $21$ dimensions after eigenvalue truncation, which discards output dimensions with small eigenvalues. Their Recall@1 is below $5\%$ in both retrieval directions for both concepts. We therefore also evaluated a modified variant that retains all output dimensions (Appendix~\ref{app:hyperparams}). The test
set had already been used for the original adaptation, so this is an exploratory follow-up whose intervals do not
account for the adaptive development. The variant without truncation achieves substantially higher recall, but its Recall@1 remains $10$--$28$ percentage points below that of LEACE and the coordinated edits. This suggests that the adapted representation-learning objective and
alignment procedure are not well matched to instance-level retrieval, although our experiments do not isolate
the contribution of each component. On the normalized embeddings used for retrieval, logistic probes for gender
on the modified variant are close to chance, with an AUROC of $0.53$ on images and $0.52$ on
captions, and nonlinear probes are about as accurate as after LEACE. FairerCLIP was designed for zero-shot
classification and uses task labels that coordinated erasure does not use, so the comparison concerns our adaptation to retrieval rather than the effectiveness of FairerCLIP on its original classification tasks.
Learned baselines designed for retrieval are compared in \Cref{sec:flickr}.

\begin{table*}[t]
\centering\footnotesize
\setlength{\tabcolsep}{3pt}
\begin{tabular}{@{}lccccc@{}}
\toprule
& & \multicolumn{2}{c}{gender} & \multicolumn{2}{c}{supercategory}\\
\cmidrule(lr){3-4}\cmidrule(l){5-6}
method & dim. & T2I & I2T & T2I & I2T\\
\midrule
LEACE & $512$ & $29.56$ & $48.64$ & $25.70$ & $43.91$\\
\rowcolor{oursgray} Coordinated (score) & $512$ & $30.00$ & $46.51$ & $\mathbf{28.16}$ & $\mathbf{46.65}$\\
\rowcolor{oursgray} Coordinated (rank) & $512$ & $\mathbf{30.19}$ & $\mathbf{49.06}$ & $27.15$ & $46.41$\\
FairerCLIP & $10$ to $21$ & $1.66$ & $1.44$ & $4.01$ & $4.53$\\
FairerCLIP, all dimensions$^{\S}$ & $80$ & $13.29$ & $20.89$ & $15.38$ & $23.54$\\
\bottomrule
\end{tabular}
\caption{\textbf{Comparison with a learned joint debiaser} (CLIP ViT-B/32, test split, cosine Recall@1, the
native protocol of FairerCLIP). Dim.: dimension of the edited embedding (for FairerCLIP, the dimensions kept by
its eigenvalue truncation). $^{\S}$A modification of FairerCLIP that keeps all output dimensions, introduced after the
results of the original adaptation were seen, with hyperparameters selected separately under a rule fixed before its test evaluation;
exploratory. For each FairerCLIP variant, the pointwise $95\%$ paired intervals for all Recall@1 differences from LEACE and the two coordinated edits exclude zero. Bold: highest
Recall@1 in each column; shaded rows: our methods.}
\label{tab:fairerclip}
\end{table*}

\paragraph{Score changes and retrieval rankings.}
Preserving the scores more closely does not by itself preserve retrieval. On CLIP and gender, the score-preserving edit
attains the smallest mean squared change of the matched scores, $1.7\times10^{-5}$ against $3.8\times10^{-5}$
for the ranking-preserving edit and $6.8\times10^{-5}$ for LEACE, and also of the scores of the ten hardest negatives of each
query, yet it recovers less recall than the ranking-preserving edit. This is the
gap between score preservation and retrieval described in \Cref{sec:ranking}, and we considered two
explanations. The first is that most of the score change removed by the score-preserving edit is a constant shift of
all scores of a query, to which rankings are insensitive. A direct decomposition rejects this
(Appendix~\ref{sec:counterexamples}, CE8). The second explanation, which is consistent with the
data, follows from the local variance expression in \Cref{lem:rank-expansion}: the squared loss weights all candidates equally, whereas
retrieval depends on the comparison between the matching item and its strongest competitors, which the
ranking divergence emphasizes. The ranking-preserving edit lowers the mean per-query divergence on the test set from
$0.077$ for LEACE to $0.048$, against $0.061$ for the score-preserving edit. This is consistent with the explanation but
does not establish it, since the ranking-preserving edit is trained on this quantity; the two solvers also differ in other
respects, for example in the operator norm of the edits they return, about $6$ for the ranking-preserving edit and
thousands for the score-preserving edit.

\paragraph{Changes in retrieval outcomes.}
The recall gains reflect more corrected retrieval errors than newly introduced ones, not necessarily fewer changed outcomes (\Cref{tab:margins}). \Cref{prop:stability} predicts that a query
can change its top-$k$ outcome only if its margin is at most twice the largest change of its scores, and
the margin analysis confirms this and shows how the gains arise. We compute, for every caption on the test set, the top-1 and top-5 margins before and after editing
and the largest change of its scores over all $5{,}000$ images, using exactly the evaluation protocol of the
main tables. The resulting success indicators agree with the main runs for every query. An exact tie would
count in favour of the relevant image, but none occurs. No query whose margin exceeded twice its score change
changed its outcome. Each method's net effect on recall is the difference of two much larger flows. On CLIP
and gender, LEACE turns $482$ correct top-1 retrievals into errors and $197$ errors into correct
retrievals. Both coordinated edits gain more retrievals than LEACE, and the ranking-preserving edit also loses fewer. The edits of
coordinated erasure do not change scores less overall: the root mean squared change over all query-image pairs is larger than for LEACE, and fewer queries are certified
stable, that is, have a margin larger than twice their largest score change. The reduction of score change that the score-preserving edit achieves is specific to matched pairs, and only the
part of it that falls on queries near the decision boundary matters for retrieval. For the supercategory concept, almost no query is certified stable for any method, and both coordinated edits lose fewer retrievals and gain more than LEACE. For the person concept, they lose fewer correct retrievals than
LEACE but also gain fewer, and the two effects nearly cancel.

\begin{table*}[t]
\centering\footnotesize
\setlength{\tabcolsep}{2.5pt}
\begin{tabular}{@{}llccccc@{}}
\toprule
concept & edit & T2I R@1 & lost & gained & stable & RMS change\\
\midrule
gender & LEACE & $29.27$ & $482$ & $197$ & $0.47$ & $0.0057$\\
\rowcolor{oursgray} & Coordinated (score) & $29.79$ & $494$ & $339$ & $0.29$ & $0.0063$\\
\rowcolor{oursgray} & Coordinated (rank) & $\mathbf{30.12}$ & $\mathbf{424}$ & $\mathbf{353}$ & $0.18$ & $0.0079$\\
\midrule
person & LEACE & $29.77$ & $682$ & $\mathbf{523}$ & $0.14$ & $0.0135$\\
\rowcolor{oursgray} & Coordinated (score) & $29.74$ & $626$ & $458$ & $0.10$ & $0.0142$\\
\rowcolor{oursgray} & Coordinated (rank) & $\mathbf{29.83}$ & $\mathbf{555}$ & $411$ & $0.07$ & $0.0161$\\
\midrule
supercat. & LEACE & $25.79$ & $2100$ & $948$ & $0.00$ & $0.0258$\\
\rowcolor{oursgray} & Coordinated (score) & $28.75$ & $1633$ & $\mathbf{1220}$ & $0.00$ & $0.0299$\\
\rowcolor{oursgray} & Coordinated (rank) & $\mathbf{28.76}$ & $\mathbf{1458}$ & $1046$ & $0.00$ & $0.0302$\\
\bottomrule
\end{tabular}
\caption{\textbf{Where top-1 retrieval outcomes change} (CLIP ViT-B/32, $25{,}000$ test captions; unedited
T2I Recall@1 is $30.41$). Lost and gained: captions whose correct image leaves or enters the first rank.
Stable: fraction of captions whose top-1 margin exceeds twice their largest score change, which by
\Cref{prop:stability} cannot change outcome; none did. RMS change: root mean squared change of all
caption--image scores. Bold, within each concept: highest Recall@1, fewest lost and most gained retrievals;
the last two columns are diagnostics and are not marked. Shaded rows: our methods.}
\label{tab:margins}
\end{table*}

\paragraph{Accuracy of the ranking solver.}
The ranking-preserving objective is convex (\Cref{prop:rankconvex}), but the reported edits are obtained using
stochastic projected optimization and are not certified global minimizers. We therefore evaluate the numerical
stability of the fitted operators separately from their optimality. On small problems, where a general-purpose
convex solver is available, the two agree to a relative objective gap below $10^{-11}$. On real data, two objectives must be kept apart. The solver draws new batches $\mathcal B$ of $1{,}024$ pairs at every step, so it
targets the expected in-batch objective
\[
F_{\mathrm{batch}}(P)=\E_{\mathcal B}\bigl[\ell_{\mathcal B}(P)\bigr]+R(P),
\]
where $\ell_{\mathcal B}$ is the divergence on batch $\mathcal B$ and $R$ the distortion penalty. Splitting the
fitting pairs into $K$ fixed partitions, partition $k$ consisting of batches $\mathcal B_{k,1},\dots,\mathcal
B_{k,m_k}$, defines the deterministic objective
\[
F_{\mathrm{part},K}(P)=\frac1K\sum_{k=1}^{K}\frac1{m_k}\sum_{j=1}^{m_k}\ell_{\mathcal B_{k,j}}(P)+R(P),
\]
which need not have the same minimizer. On CLIP and gender, the projected gradient of $F_{\mathrm{part},K}$ at
the reported edit has norm $0.046$ for $K=1$ and $0.016$ for $K=64$, and a Monte Carlo estimate for
$F_{\mathrm{batch}}$ is $0.015$ ($95\%$ interval $[0.014,0.016]$); the reported edit is therefore not a
stationary point of the objective it targets. Across five random seeds, the resulting operators produce similar
score matrices and retrieval results. The edits differ by $8\%$ in parameters but the test score matrices only
by $0.5\%$, and the seeds agree on $F_{\mathrm{batch}}$ to $10^{-5}$. Their Recall@1 differs from that of the
reported seed by at most $0.24$ points, with no paired interval excluding zero after correction for the number
of comparisons. This stability does not establish a bound on the suboptimality of the fitted operators.

Minimizing $F_{\mathrm{part},K}$ for a few partitions with a deterministic quasi-Newton method lowers that
objective but raises $F_{\mathrm{batch}}$, and the resulting edits retrieve no better (\Cref{tab:solver}); this
concerns a different objective and does not show that further optimization of $F_{\mathrm{batch}}$ would change
retrieval. The smallest-curvature direction of $F_{\mathrm{part},1}$ on the feasible set is strongly aligned with
a near-null direction of the empirical second-moment matrix of the queries, whose smallest eigenvalues are
$6.5\times10^{-12}$, $3.7\times10^{-9}$ and $7.2\times10^{-9}$, with nine below $10^{-6}$. Several other
directions also have small second moments, so the optimization problem is poorly conditioned, although its
curvature is not uniformly small: in other directions, the Hessian has eigenvalues as large as $65$. The available strong-convexity
bounds, including that of \Cref{prop:gapbound} and its restriction to the better-conditioned directions, are
consequently too loose to certify a useful objective gap at the reported solution
(Appendix~\ref{app:proof-prop-rankconvex}). We make no claim that the ranking-preserving edit attains the optimum of either objective.

\begin{table}[t]
\centering\footnotesize
\setlength{\tabcolsep}{3pt}
\begin{tabular}{@{}lcccc@{}}
\toprule
solution & distance & T2I R@1 & I2T R@1 & text leak\\
\midrule
reported (seed 0) & $0$ & $30.12$ & $49.42$ & $0.126$\\
seeds 1 to 4, lowest & \multirow{2}{*}{$0.08$} & $29.99$ & $49.18$ & $0.126$\\
seeds 1 to 4, highest & & $30.09$ & $49.40$ & $0.127$\\
$F_{\mathrm{part},16}$, refined & $4.9$ & $29.99$ & $49.32$ & $0.126$\\
$F_{\mathrm{part},4}$, minimized & $6.1$ & $29.97$ & $48.92$ & $0.126$\\
$F_{\mathrm{part},1}$, minimized & $8.4$ & $29.58$ & $48.44$ & $0.130$\\
\bottomrule
\end{tabular}
\caption{\textbf{Sensitivity of the ranking-preserving edit to its solver} (CLIP ViT-B/32, gender, $\lambda=0.1$, $\tau=100$,
test split). Distance: Frobenius distance of the query edit to the reported one, relative to its norm. The
two seed rows give the lowest and the highest value of each column over the four seeds.
$F_{\mathrm{part},K}$ rows start from the reported edit and run a deterministic quasi-Newton method on the
in-batch objective of $K$ fixed partitions of the fitting pairs; for $K=16$ it was stopped before
convergence. Each of these three rows has a higher expected in-batch objective than the reported edit.}
\label{tab:solver}
\end{table}

\paragraph{Certified retrieval.}
\Cref{prop:kl-retrieval} gives a per-query certificate: a correct match at
rank $K$ remains in the top $K$ if its original retrieval probability exceeds $1/(K+1)$ by more than
$\sqrt{\mathrm{KL}/2}$. On CLIP and gender, the certificate was never violated. It is, however,
conservative: it certifies $16$ to $17\%$ of queries at $K=1$, a little more than half of the original
correct matches, for every method, and so it does not distinguish methods whose actual recall differs.

\subsection{Prospective Flickr30k evaluation}\label{app:full-flickr}

The COCO test split was used throughout the development of this work, so we tested the central retrieval
finding again on Flickr30k \citep{young2014flickr} with Flickr30k Entities annotations \citep{plummer2017entities}. The
protocol, including the families of tests and their multiplicity corrections, was recorded before any of the compared
erasure methods was evaluated on test data (Appendix~\ref{app:protocols}). On this new data, both coordinated edits improve raw recall over separate erasure in every setting, with generally larger gains where separate erasure costs more recall (\Cref{tab:flickr}).

Across the twelve primary comparisons per variant, both coordinated edits improve raw Recall@1 over LEACE in both
directions, and all $24$ differences remain significant after Holm's correction. For the types concept, LEACE loses $6$ to $9$ points, and coordinated erasure recovers $3.9$ to $5.5$ of
them on both encoders. For gender, LEACE loses about $3$ points and coordinated erasure recovers $1.3$ to $2.1$, and, for the animals concept, the gains are $0.4$ to $1.4$ points. Over the six settings, the rank correlation between
LEACE's cost and the gain of coordinated erasure is $0.89$ for the score-preserving edit and $0.94$ for the ranking-preserving edit. The selected edits leak
$1.03$ to $1.16$ times as much as LEACE on the test images, a smaller excess than in the original COCO fits,
which agrees with the role of the oversampled COCO fitting pool identified in \Cref{sec:rq3}. Restricted to the
queries of the $3{,}999$ held-out training images, which no method had been evaluated on before, $23$ of the
$24$ differences remain significant.

The comparison under cosine scoring (\Cref{tab:flickr-cos}) repeats the pattern of COCO. All text-to-image gains for the types and
gender concepts survive normalization, as do all four gains for types on SigLIP, but none of the image-to-text
gains on CLIP does. For the animals concept on CLIP, the normalized ranking-preserving edit is worse than LEACE by $0.9$
points in text-to-image retrieval, with a confidence interval excluding zero; the similar image-to-text difference is not statistically resolved.

Normalization also makes the concept easier to recover from the edited captions after coordinated erasure than after
LEACE: for gender, a logistic probe on normalized captions reaches an AUROC of $0.83$ to
$0.92$ after coordinated erasure against $0.63$ to $0.75$ after LEACE, whereas for the types concept the order is reversed.

\begin{table}[t]
\centering\footnotesize
\setlength{\tabcolsep}{3pt}
\begin{tabular}{@{}ll>{\columncolor{oursgray}}c>{\columncolor{oursgray}}c>{\columncolor{oursgray}}c>{\columncolor{oursgray}}c@{}}
\toprule
& & \multicolumn{2}{c}{Coordinated (score)} & \multicolumn{2}{c}{Coordinated (rank)}\\
\cmidrule(lr){3-4}\cmidrule(l){5-6}
model & concept & cos T2I & cos I2T & cos T2I & cos I2T\\
\midrule
CLIP & gender & $+1.28$$^{\dagger}$ & $+0.38$ & $+1.33$$^{\dagger}$ & $+0.30$\\
CLIP & animals & $-0.18$ & $+0.44$ & $-0.88$$^{\dagger}$ & $-0.94$\\
CLIP & types & $+2.30$$^{\dagger}$ & $+0.50$ & $+1.44$$^{\dagger}$ & $-0.40$\\
\midrule
SigLIP & gender & $+1.20$$^{\dagger}$ & $+0.76$ & $+1.35$$^{\dagger}$ & $+1.10$$^{\dagger}$\\
SigLIP & animals & $+0.98$$^{\dagger}$ & $+0.74$ & $+0.94$$^{\dagger}$ & $+0.86$\\
SigLIP & types & $+3.90$$^{\dagger}$ & $+3.42$$^{\dagger}$ & $+4.45$$^{\dagger}$ & $+3.68$$^{\dagger}$\\
\bottomrule
\end{tabular}
\caption{\textbf{Flickr30k under cosine scoring} (the setting and the development-selected edits of
\Cref{tab:flickr}). ``cos'': gain over LEACE in Recall@1 points under cosine scoring. $^{\dagger}$: null hypothesis of no difference rejected at level $0.05$ after
Holm's correction within the declared family of $24$ cosine comparisons, separate from the raw family, using paired
sign-flip tests over test images. Shaded columns: our methods.}
\label{tab:flickr-cos}
\end{table}

\begin{table*}[t]
\centering\footnotesize
\setlength{\tabcolsep}{3.3pt}
\begin{tabular}{@{}llcc|c>{\columncolor{oursgray}}c>{\columncolor{oursgray}}cc>{\columncolor{oursgray}}c@{}}
\toprule
& & \multicolumn{2}{c|}{no erasure} & \multicolumn{5}{c}{concept-erasing edits}\\
model & concept & unedited & adapter & LEACE & \twoline{Coordinated}{(score)} & \twoline{Coordinated}{(rank)} & learned & \twoline{adapter +}{Coordinated (score)}\\
\midrule
CLIP & gender & 50.73 & 55.03 & 47.63 {\scriptsize(0.100)} & 49.27 {\scriptsize(0.105)} & 49.56 {\scriptsize(0.102)} & 52.07 {\scriptsize(0.103)} & \textbf{53.35} {\scriptsize(0.108)}\\
CLIP & animals & 50.73 & 55.03 & 48.98 {\scriptsize(0.085)} & 50.18 {\scriptsize(0.091)} & 49.72 {\scriptsize(0.096)} & 53.33 {\scriptsize(0.089)} & \textbf{54.07} {\scriptsize(0.093)}\\
CLIP & types & 50.73 & 55.03 & 43.02 {\scriptsize(0.129)} & 47.25 {\scriptsize(0.150)} & \textbf{47.67} {\scriptsize(0.150)} & 46.99 {\scriptsize(0.134)} & 50.18$^{\ddagger}$ {\scriptsize(0.159)}\\
\midrule
SigLIP & gender & 67.82 & 68.77 & 64.66 {\scriptsize(0.092)} & 65.96 {\scriptsize(0.095)} & 66.11 {\scriptsize(0.099)} & 66.17 {\scriptsize(0.093)} & \textbf{66.81} {\scriptsize(0.097)}\\
SigLIP & animals & 67.82 & 68.77 & 65.99 {\scriptsize(0.091)} & 67.15 {\scriptsize(0.098)} & 67.10 {\scriptsize(0.099)} & 67.07 {\scriptsize(0.091)} & \textbf{67.94} {\scriptsize(0.101)}\\
SigLIP & types & 67.82 & 68.77 & 58.91 {\scriptsize(0.135)} & 63.55 {\scriptsize(0.156)} & 64.11 {\scriptsize(0.154)} & 60.79 {\scriptsize(0.136)} & \textbf{64.23} {\scriptsize(0.159)}\\
\bottomrule
\end{tabular}
\caption{\textbf{Learned retrieval-preserving baselines on Flickr30k} (test collection, mean of T2I and I2T
Recall@1 under raw scores, with held-out text leakage relative to the unedited embeddings in parentheses).
``Adapter'': residual adapters trained on the fitting pairs with a contrastive retrieval loss and no erasure.
``Learned'': the development-selected member of the learned family under the common leakage cap, in every
setting the adapter followed by LEACE fitted on its outputs. ``Adapter + Coordinated (score)'': the same adapter followed
by the score-preserving edit fitted on its outputs. Bold: highest Recall@1 among the concept-erasing edits that meet the common development leakage cap
($1.25$ times LEACE's), as recorded at selection; $^{\ddagger}$: selected only under the cap relative to the
adapter followed by LEACE and not meeting the common cap, so not eligible for bold; shaded columns:
our methods. The learned baselines are our own design, not published methods.}
\label{tab:flickr-learned}
\end{table*}

\paragraph{Learned retrieval-preserving baselines.}
In several settings, the retrieval gain from learned adaptation exceeds the loss from subsequent LEACE. Applying the score-preserving edit instead of LEACE to the adapted embeddings improves retrieval further in most comparisons
(\Cref{tab:flickr-learned}). We trained residual adapters on both towers and removed the concept with an adversarial classifier, with a penalty on
the cross-covariance of the adapted embeddings with the concept, or by applying LEACE to the adapter's outputs
(Appendix~\ref{app:hyperparams}). The design was fixed on COCO development data
before the Flickr30k evaluation. Adaptation without erasure raises mean Recall@1 above that of the unedited model,
from $50.7$ to $55.0$ on CLIP, but keeps the concept fully. None of the adversarially trained adapters met the
common development leakage cap in any setting. Appendix~\ref{app:hyperparams} examines this failure, which concerns our adversarial training, not adversarial
concept removal in general. The covariance penalty met the cap in four settings but retrieved worse than the adapter followed by LEACE in
all four and worse than LEACE itself in three.
The selected baseline was therefore always the adapter followed by LEACE.

Compared with coordinated erasure on the frozen embeddings, this baseline is better in text-to-image retrieval on CLIP for
gender and animals, by $4.3$ to $5.7$ points, where adapting to the domain gains about four points, but no
image-to-text difference survives Holm's correction there. It is worse for the types concept on SigLIP, by $2.3$
to $3.3$ points in both directions, where adaptation gains only one point. For the types concept on CLIP, it is better in text-to-image and worse in image-to-text retrieval, each difference surviving
Holm's correction against only one of the two coordinated edits, and, on SigLIP for gender and animals, the differences are not resolved. Applied to the adapter's outputs instead of LEACE, the score-preserving edit improves on
the adapter followed by LEACE in $11$ of $12$ comparisons after Holm's correction, by $0.7$ to $3.6$ points, at
$1.04$ to $1.19$ times its held-out leakage; for the types concept on CLIP, this edit was selected under a cap
relative to the adapter followed by LEACE and does not meet the common cap, so it is marked in
\Cref{tab:flickr-learned}. Thus, coordinated erasure can also improve retrieval on adapted embeddings, although held-out leakage increases.

\paragraph{A published retrieval-oriented debiaser.}
We also evaluated DebiasCLIP \citep{berg2022prompt}, which learns prompt tokens for the text encoder of CLIP
ViT-B/16 with an adversarial loss on face images and a contrastive loss on Flickr30k training images, and whose
training excluded only the standard Karpathy test split, so it can be evaluated only there. Its recall is higher
than that of both LEACE and coordinated erasure on that split, by about $3$ to $8$ points, but it does not satisfy
the per-modality covariance constraint. Its text leakage of the caption-derived gender label is $1.10$ times that
of the unedited model, its images are unedited, and a probe recovers the label with an AUROC of
$0.99$; its retrieval is also $4.6$ points above that of the unedited model, which may reflect its in-domain
contrastive training. The method targets a different notion of bias, the gender skew of the images retrieved for
neutral queries, and the comparison shows that this notion and linear erasure of a gender label do not coincide.
The retrieval of this model and of unedited CLIP ViT-B/16 on the standard split had been computed before the protocol
was recorded (Appendix~\ref{app:protocols}).

\paragraph{A larger encoder.}
As a check of robustness, we repeated the Flickr30k evaluation with CLIP ViT-L/14 under its own prospective protocol
(Appendix~\ref{app:beyond}). The test collection had already been used with the smaller encoders, so this is not a new
holdout. The score-preserving edit improves raw Recall@1 over LEACE in all six comparisons and the ranking-preserving
edit in five, all after Holm's correction (\Cref{tab:flickr-l14}). The gains of the score-preserving edit are almost the
same as with ViT-B/32, $1.72$, $1.24$ and $4.36$ points of mean Recall@1 for gender, animals and types against $1.64$,
$1.20$ and $4.23$, whereas those of the ranking-preserving edit are smaller for every concept. For animals, where LEACE
costs about one point, the score-preserving edit retrieves as well as the unedited encoder. The gains hold up better
under cosine scoring than with ViT-B/32, with $8$ of the $12$ comparisons resolved, but the ranking-preserving edit no
longer improves on LEACE for animals. With this encoder, the score-preserving edit is at least as good as the
ranking-preserving edit for every concept; we did not test this difference. The selected edits leak $1.04$ to $1.13$ times
as much as LEACE on the test images.

The adapter followed by LEACE has higher recall than either coordinated edit in five of six comparisons, and for gender
and animals higher recall than the unedited encoder in both directions. The two approaches still combine: applying the
score-preserving edit to the adapter's outputs instead of LEACE improves it in five of six comparisons after Holm's
correction, and this combination is the best configuration we evaluated.

\begin{table*}[t]
\centering\footnotesize
\setlength{\tabcolsep}{3pt}
\begin{tabular}{@{}lcc>{\columncolor{oursgray}}c>{\columncolor{oursgray}}c>{\columncolor{oursgray}}c>{\columncolor{oursgray}}c>{\columncolor{oursgray}}c>{\columncolor{oursgray}}c@{}}
\toprule
& \multicolumn{2}{c}{LEACE vs.\ unedited} & \multicolumn{3}{c}{Coordinated (score) vs.\ LEACE} & \multicolumn{3}{c}{Coordinated (rank) vs.\ LEACE}\\
\cmidrule(lr){2-3}\cmidrule(lr){4-6}\cmidrule(l){7-9}
concept & T2I & I2T & $\Delta$T2I & $\Delta$I2T & leak & $\Delta$T2I & $\Delta$I2T & leak\\
\midrule
\multicolumn{9}{@{}l}{\emph{raw scores}}\\
gender & $-3.02$ & $-3.16$ & \stackci{$\mathbf{+1.70}$$^{\dagger}$}{[1.5,\,2.0]} & \stackci{$+1.74$$^{\dagger}$}{[1.2,\,2.3]} & 1.05 & \stackci{$+1.58$$^{\dagger}$}{[1.3,\,1.9]} & \stackci{$\mathbf{+1.78}$$^{\dagger}$}{[1.1,\,2.5]} & 1.04\\
animals & $-0.94$ & $-1.38$ & \stackci{$\mathbf{+1.10}$$^{\dagger}$}{[0.8,\,1.4]} & \stackci{$\mathbf{+1.38}$$^{\dagger}$}{[0.8,\,2.0]} & 1.07 & \stackci{$+0.67$$^{\dagger}$}{[0.4,\,1.0]} & \stackci{$+0.64$}{[$-0.04$,\,1.3]} & 1.06\\
types & $-5.09$ & $-7.06$ & \stackci{$\mathbf{+3.96}$$^{\dagger}$}{[3.6,\,4.4]} & \stackci{$\mathbf{+4.76}$$^{\dagger}$}{[3.8,\,5.6]} & 1.13 & \stackci{$+2.80$$^{\dagger}$}{[2.3,\,3.3]} & \stackci{$+3.80$$^{\dagger}$}{[2.8,\,4.8]} & 1.12\\
\midrule
\multicolumn{9}{@{}l}{\emph{cosine scores}}\\
gender & & & $\mathbf{+1.46}$$^{\dagger}$ & $\mathbf{+0.64}$ & & $+1.26$$^{\dagger}$ & $-0.14$ & \\
animals & & & $\mathbf{+0.40}$$^{\dagger}$ & $\mathbf{+1.06}$$^{\dagger}$ & & $-0.11$ & $-0.04$ & \\
types & & & $\mathbf{+2.92}$$^{\dagger}$ & $\mathbf{+1.82}$$^{\dagger}$ & & $+1.55$$^{\dagger}$ & $+1.52$$^{\dagger}$ & \\
\bottomrule
\end{tabular}
\caption{\textbf{A larger encoder on Flickr30k} (CLIP ViT-L/14, test collection of $4{,}999$ images,
Recall@1 differences in points, paired image-cluster bootstrap $95\%$ intervals with the gallery fixed). The columns
are those of \Cref{tab:flickr}; for cosine scores we give the gains only. Under raw scoring, unedited Recall@1 is $46.79$ (T2I) and $70.75$ (I2T). $^{\dagger}$: null hypothesis of no difference rejected at level $0.05$ after Holm's correction within the declared
family of $12$ comparisons, raw and cosine scoring forming separate families. Bold: the larger gain of the two
variants in each direction; it does not imply a resolved difference between them. Shaded columns: our methods.}
\label{tab:flickr-l14}
\end{table*}

\subsection{Cosine retrieval at a common leakage cap: full results}\label{app:full-cosine}

We report the first cosine study of \Cref{sec:cosine-cap} in full. It tests whether coordinated edits improve retrieval after erasing person or animal presence when their leakage is limited to about that of LEACE. Appendix~\ref{app:protocols} gives the protocol, including two development limits that were amended before the evaluation images were opened. \Cref{tab:cosine-cap} gives the primary comparisons with their intervals, \Cref{tab:cosine-full} the primary
gallery in full and \Cref{tab:cosine-rep} the contrasts on all three galleries. The primary gallery contains two pairs of near duplicates and the second gallery one; the third contains
none. The cluster-robust sensitivity analysis gives the same intervals to within $0.03$ points and the same
Holm-adjusted $p$-values to two decimals. The second and third galleries, evaluated with the same maps, are
consistent with the primary result: most intervals include zero, a few gains exceed zero, and one CLIP person loss
($-0.64$ points, image-to-text, gallery 3) excludes zero. For the selected edits on the primary gallery, all $24$ simultaneous upper bounds on the leakage ratios to LEACE are below $1.05$, so it is the size and significance of the gains, not leakage, that fail the criterion. Under raw scoring, with separately selected edits, $3$ of the $12$ estimated gains are significant ($0.16$ to $1.26$ points; Holm's correction over the same $16$ slots). 

For animal, the selected cosine score edits have distortion within $0.0001$ of LEACE's and differ
from it in cosine Recall@1 by at most $0.40$ points on the primary gallery and $0.64$ points on the others. SPLINCE is below LEACE in every setting and gallery, by $2.7$ to $8.4$ points under
cosine scoring and $5.7$ to $14.8$ points under raw scoring. Its leakage is lower than LEACE's in most settings; it
did not meet the cosine caps on development data and is reported as a comparator only. The guarded edits keep
between $0.40$ and $0.61$ of the unedited leakage on these images, which have fewer people than the fitting data.

\begin{table}[h]
\centering\footnotesize
\setlength{\tabcolsep}{1.6pt}
\begin{tabular}{@{}l>{\columncolor{oursgray}}c>{\columncolor{oursgray}}c>{\columncolor{oursgray}}c>{\columncolor{oursgray}}c@{}}
\toprule
& \multicolumn{2}{c}{Coordinated (score)} & \multicolumn{2}{c}{Coordinated (rank)}\\
\cmidrule(lr){2-3}\cmidrule(l){4-5}
setting & $\Delta$T2I & $\Delta$I2T & $\Delta$T2I & $\Delta$I2T\\
\midrule
CLIP person & \stackci{$+0.02$}{[-0.20, +0.25]} & \stackci{$-0.32$}{[-0.90, +0.28]} & \stackci{$-0.06$}{[-0.32, +0.22]} & \stackci{$-0.70$}{[-1.46, +0.06]}\\
CLIP animal & \stackci{$+0.01$}{[-0.04, +0.06]} & \stackci{$+0.10$}{[-0.20, +0.40]} & \multicolumn{2}{c}{no candidate within the cap}\\
SigLIP person & \stackci{$+0.10$}{[-0.07, +0.28]} & \stackci{$+0.78$}{[+0.20, +1.38]} & \stackci{$+0.37$}{[+0.11, +0.62]} & \stackci{$+0.84$}{[+0.20, +1.50]}\\
SigLIP animal & \stackci{$+0.03$}{[-0.02, +0.08]} & \stackci{$+0.40$}{[+0.02, +0.78]} & \multicolumn{2}{c}{no candidate within the cap}\\
\bottomrule
\end{tabular}
\caption{\textbf{Cosine retrieval at a common leakage cap, primary family.} Cosine Recall@1 gains over LEACE (points;
primary gallery of $5{,}000$ previously unevaluated COCO images; paired image-bootstrap $95\%$ intervals). None is
significant after Holm's correction within the family of $16$, in which the slots without a candidate enter with
$p=1$. Shaded: our methods.}
\label{tab:cosine-cap}
\end{table}

\begin{table*}[h]
\centering\footnotesize
\setlength{\tabcolsep}{\ByLayout{3pt}{2.4pt}}
\begin{tabular}{@{}lcccccccccc@{}}
\toprule
& \multicolumn{2}{c}{cosine Recall@1} & \multicolumn{2}{c}{raw Recall@1} & \multicolumn{2}{c}{distortion} & \multicolumn{4}{c}{leakage relative to LEACE}\\
\cmidrule(lr){2-3}\cmidrule(lr){4-5}\cmidrule(lr){6-7}\cmidrule(l){8-11}
map & T2I & I2T & T2I & I2T & text & image & \HeadPair{text,}{cos} & \HeadPair{image,}{cos} & \HeadPair{text,}{raw} & \HeadPair{image,}{raw}\\
\midrule
\multicolumn{11}{@{}l}{\emph{CLIP, person} (prevalence $0.357$)}\\
unedited & 29.48 & 48.42 & 29.48 & 48.42 & 0.0000 & 0.0000 & 1.666 & 1.783 & 1.678 & 1.826\\
LEACE & 28.23 & 48.94 & 28.52 & 47.80 & 0.0333 & 0.0311 & 1.000 & 1.000 & 1.000 & 1.000\\
SPLINCE & 24.86 & 44.44 & 22.14 & 34.08 & 0.0774 & 0.0703 & 0.919 & 0.952 & 0.943 & 0.967\\
rank, $\lambda=10^{-1},\ \tau=100$ (cos, raw) & 28.17 & 48.24 & 28.75 & 47.78 & 0.0732 & 0.0311 & 0.985 & 1.000 & 0.993 & 1.000\\
score, $\lambda=10^{-3}$ (cos, raw) & 28.25 & 48.62 & 28.61 & 48.22 & 0.0413 & 0.0311 & 1.004 & 1.000 & 1.018 & 1.000\\
\multicolumn{11}{@{}l}{\emph{CLIP, animal} (prevalence $0.234$)}\\
unedited & 29.48 & 48.42 & 29.48 & 48.42 & 0.0000 & 0.0000 & 2.264 & 2.264 & 2.284 & 2.385\\
LEACE & 28.83 & 48.18 & 28.98 & 47.64 & 0.0161 & 0.0210 & 1.000 & 1.000 & 1.000 & 1.000\\
SPLINCE & 25.94 & 44.54 & 22.99 & 37.14 & 0.0575 & 0.0594 & 1.006 & 0.961 & 0.993 & 1.002\\
score, $\lambda=10^{-1}$ (raw) & 28.93 & 48.34 & 29.13 & 47.84 & 0.0163 & 0.0210 & 1.005 & 1.000 & 1.006 & 1.000\\
score, $\lambda=1$ (cos) & 28.84 & 48.28 & 29.00 & 47.84 & 0.0161 & 0.0210 & 1.001 & 1.000 & 1.001 & 1.000\\
\multicolumn{11}{@{}l}{\emph{SigLIP, person} (prevalence $0.357$)}\\
unedited & 46.66 & 65.18 & 46.66 & 65.18 & 0.0000 & 0.0000 & 1.772 & 1.777 & 1.779 & 1.787\\
LEACE & 46.16 & 63.94 & 45.97 & 63.70 & 0.0381 & 0.0253 & 1.000 & 1.000 & 1.000 & 1.000\\
SPLINCE & 37.72 & 56.48 & 34.87 & 49.00 & 0.0802 & 0.0463 & 0.936 & 0.954 & 0.957 & 0.966\\
rank, $\lambda=10^{-1},\ \tau=100$ (raw) & 46.33 & 64.78 & 46.24 & 64.96 & 0.0850 & 0.0253 & 0.978 & 1.000 & 0.985 & 1.000\\
rank, $\lambda=10^{-1},\ \tau=30$ (cos) & 46.52 & 64.78 & 46.37 & 64.86 & 0.0596 & 0.0253 & 1.025 & 1.000 & 1.038 & 1.000\\
score, $\lambda=10^{-4}$ (raw) & 46.29 & 64.54 & 46.11 & 64.48 & 0.0652 & 0.0253 & 1.006 & 1.000 & 1.030 & 1.000\\
score, $\lambda=10^{-2}$ (cos) & 46.26 & 64.72 & 46.17 & 64.70 & 0.0404 & 0.0253 & 1.013 & 1.000 & 1.021 & 1.000\\
\multicolumn{11}{@{}l}{\emph{SigLIP, animal} (prevalence $0.234$)}\\
unedited & 46.66 & 65.18 & 46.66 & 65.18 & 0.0000 & 0.0000 & 2.340 & 2.298 & 2.342 & 2.487\\
LEACE & 46.24 & 64.56 & 46.18 & 64.22 & 0.0155 & 0.0168 & 1.000 & 1.000 & 1.000 & 1.000\\
SPLINCE & 41.69 & 59.96 & 39.35 & 55.56 & 0.0482 & 0.0412 & 0.970 & 0.954 & 0.981 & 0.995\\
score, $\lambda=10^{-3}$ (raw) & 46.46 & 65.24 & 46.46 & 65.16 & 0.0215 & 0.0168 & 1.013 & 1.000 & 1.033 & 1.000\\
score, $\lambda=1$ (cos) & 46.26 & 64.96 & 46.20 & 64.82 & 0.0155 & 0.0168 & 1.002 & 1.000 & 1.003 & 1.000\\
\bottomrule
\end{tabular}
\caption{\textbf{Cosine retrieval at a common leakage cap, primary gallery} ($5{,}000$ images). Recall@1 in percent;
distortion: mean squared embedding change; leakage: Frobenius norm of the concept cross-covariance on the gallery,
relative to LEACE, after (cos) or before (raw) normalization. Prevalence: fraction of gallery images with the
concept. Score, rank: the coordinated score- and ranking-preserving edits, with the protocol (cos, raw) whose
development selection chose them. The ranking-preserving edit had no candidate within the cap for animal.}
\label{tab:cosine-full}
\end{table*}

\begin{table*}[h]
\centering\footnotesize
\setlength{\tabcolsep}{\ByLayout{2.6pt}{1.7pt}}
\begin{tabular}{@{}lllcccccccccccc@{}}
\toprule
& & & \multicolumn{6}{c}{cosine-selected edit, cosine scores} & \multicolumn{6}{c}{raw-selected edit, raw scores}\\
\cmidrule(lr){4-9}\cmidrule(l){10-15}
& & & \multicolumn{2}{c}{gallery 1} & \multicolumn{2}{c}{gallery 2} & \multicolumn{2}{c}{gallery 3} & \multicolumn{2}{c}{gallery 1} & \multicolumn{2}{c}{gallery 2} & \multicolumn{2}{c}{gallery 3}\\
\cmidrule(lr){4-5}\cmidrule(lr){6-7}\cmidrule(lr){8-9}\cmidrule(lr){10-11}\cmidrule(lr){12-13}\cmidrule(l){14-15}
model & concept & edit & T2I & I2T & T2I & I2T & T2I & I2T & T2I & I2T & T2I & I2T & T2I & I2T\\
\midrule
CLIP & person & score & $+0.02$ & $-0.32$ & $-0.09$ & $+0.20$ & $+0.17$ & $-0.64^{\circ}$ & $+0.10$ & $+0.42$ & $+0.07$ & $+0.22$ & $+0.22$ & $-0.32$\\
 &  & rank & $-0.06$ & $-0.70$ & $+0.25$ & $+0.10$ & $+0.31^{\circ}$ & $-0.52$ & $+0.23$ & $-0.02$ & $+0.46^{\circ}$ & $+1.24^{\circ}$ & $+0.36^{\circ}$ & $+0.04$\\
CLIP & animal & score & $+0.01$ & $+0.10$ & $+0.02$ & $+0.06$ & $+0.03$ & $-0.16$ & $+0.16^{\circ\dagger}$ & $+0.20$ & $+0.15^{\circ}$ & $+0.24$ & $+0.18^{\circ}$ & $-0.26$\\
 &  & rank & \multicolumn{6}{c}{no candidate within the cap} & \multicolumn{6}{c}{no candidate within the cap}\\
SigLIP & person & score & $+0.10$ & $+0.78^{\circ}$ & $+0.15$ & $+0.20$ & $+0.10$ & $+0.28$ & $+0.14$ & $+0.78^{\circ}$ & $+0.15$ & $+0.38$ & $+0.14$ & $+0.98^{\circ}$\\
 &  & rank & $+0.37^{\circ}$ & $+0.84^{\circ}$ & $+0.16$ & $+0.30$ & $+0.65^{\circ}$ & $+0.20$ & $+0.28$ & $+1.26^{\circ\dagger}$ & $+0.38^{\circ}$ & $+0.14$ & $+0.54^{\circ}$ & $+0.54$\\
SigLIP & animal & score & $+0.03$ & $+0.40^{\circ}$ & $-0.04$ & $+0.64^{\circ}$ & $+0.01$ & $+0.24$ & $+0.28^{\circ}$ & $+0.94^{\circ\dagger}$ & $+0.26^{\circ}$ & $+0.98^{\circ}$ & $+0.27^{\circ}$ & $+0.34$\\
 &  & rank & \multicolumn{6}{c}{no candidate within the cap} & \multicolumn{6}{c}{no candidate within the cap}\\
\bottomrule
\end{tabular}
\caption{\textbf{Recall@1 gains over LEACE on the three galleries} (points). $^{\circ}$: pointwise $95\%$
bootstrap interval excludes zero. $^{\dagger}$: significant after Holm's correction within the family of $16$
(gallery 1 only; cosine is the primary family and raw a secondary family). Galleries 2 and 3 are replication checks
without multiplicity adjustment.}
\label{tab:cosine-rep}
\end{table*}

\subsection{Cosine retrieval for a concept that is costly to erase}\label{app:highloss}

This section gives the protocol and full results of the second study of \Cref{sec:cosine-cap}, which asks whether coordinated edits help when erasure costs much retrieval accuracy.

\paragraph{Concept and data.} The concept is the vector of the twelve COCO supercategories. It was chosen in advance because its erasure had been the most costly in our earlier COCO experiments, and no other concept was examined. As a condition for running the study, LEACE had to lose at least three points of mean cosine Recall@1 on the development images; it loses $5.0$ points on CLIP and $8.1$ on SigLIP. Edits are fitted and selected on the same COCO splits as in the main experiments. The two evaluation galleries of $4{,}500$ images, each with its $22{,}500$ captions, are described in Appendix~\ref{app:data}. The study thus uses new images from a familiar dataset, not a new dataset. Appendix~\ref{app:oi-retrieval} reports a later study on another dataset.

\paragraph{Edits.} The score- and ranking-preserving edits change the captions, use LEACE for the images and serve both retrieval directions. The normalized-gallery edit of \Cref{prop:normalized-gallery} is fitted separately for each direction: an edit of the captions for the normalized LEACE image gallery, and an edit of the images for the normalized LEACE caption gallery. For each fitting query, it uses the ten irrelevant candidates with the highest original scores and ten random ones, drawn within blocks of about $5{,}000$ images. For an image query, the relevant candidate is its own caption with the highest original score. For text-to-image fitting, one fixed caption per image is used in both the margin loss and the penalty on deviations from the LEACE-edited queries; the guard and LEACE use all fitting captions. SPLINCE is infeasible for this concept (Appendix~\ref{app:full-rq2}). A subsequent fitting-only reconstruction of the original text moments, using all $243{,}125$ fitting captions per encoder, retains all twelve concept directions at the original pseudoinverse threshold. The smallest eigenvalue of $C\T\Sigma^+C$ relative to the largest is $0.024$ (CLIP) and $0.027$ (SigLIP), far above $10^{-10}$. The embedding covariance retains $512$ and $767$ directions, respectively. The original text maps for these fits were not saved, so this check establishes the reconstructed rank decisions rather than equality with the deployed maps.

\paragraph{Selection.} The distortion weights of the first study were used, with $\lambda\in\{10^{-4},\dots,1\}$ for the normalized-gallery edit. Because few of these weights met the cap on development data, we added $\lambda\in\{0.03,0.3\}$ for the score and normalized-gallery edits and $\lambda\in\{1,10,100\}$ for the ranking edit before the protocol was fixed. A candidate had to meet the cap of $1.05$ on all four development leakage ratios, and so did their simultaneous one-sided $95\%$ bootstrap upper bounds. Among these candidates, selection maximized mean cosine Recall@1, or Recall@1 in its own direction for the normalized-gallery edit. The selected weight of the ranking edit, $100$, is the largest in its grid, so a larger one might do better. To remove rounding errors of up to $10^{-8}$ in the constraint, we projected every map once more onto the guarded maps, which changed no entry by more than $3\times10^{-9}$. The selection used metrics computed before this projection; repeating it with the projected maps on the development images changes no recall value and no selection. The simultaneous bounds used in selection are a heuristic safeguard and do not account for the number of candidates searched. The family of held-out comparisons was fixed in advance.

\paragraph{Inference.} The primary family contains the $12$ gains over LEACE in \Cref{tab:highloss}. We use large-sample paired tests with images as units and near duplicates grouped (four pairs), Holm's correction, and intervals from $10{,}000$ cluster-bootstrap resamples. The $32$ leakage bounds are simultaneous. All statements are conditional on the fitted edits and the two galleries. The protocol, code, edits and probes were recorded with hashes before any result was computed on the evaluation images, and the test was run once.

\begin{table*}[h]
\centering\footnotesize
\setlength{\tabcolsep}{\ByLayout{2.2pt}{2.0pt}}
\begin{tabular}{@{}lcccccccccccc@{}}
\toprule
& \multicolumn{3}{c}{T2I recall at} & \multicolumn{3}{c}{I2T recall at} & \multicolumn{2}{c}{distortion} & \multicolumn{4}{c}{leakage relative to LEACE}\\
\cmidrule(lr){2-4}\cmidrule(lr){5-7}\cmidrule(lr){8-9}\cmidrule(l){10-13}
edit & 1 & 5 & 10 & 1 & 5 & 10 & text & image & \HeadPair{text,}{raw} & \HeadPair{text,}{cos} & \HeadPair{image,}{raw} & \HeadPair{image,}{cos}\\
\midrule
\multicolumn{13}{@{}l}{\emph{CLIP}}\\
unedited & 30.69 & 56.42 & 67.52 & 49.93 & 75.66 & 84.12 & 0.0000 & 0.0000 & 3.080 & 2.892 & 3.620 & 3.210\\
LEACE & 25.80 & 49.82 & 60.90 & 44.48 & 69.66 & 78.62 & 0.1153 & 0.1269 & 1.000 & 1.000 & 1.000 & 1.000\\
\rowcolor{oursgray} score, $\lambda=0.3$ & 26.44 & 50.71 & 61.86 & 45.36 & 71.77 & 80.82 & 0.1171 & 0.1269 & \stackci{1.029}{(1.031)} & \stackci{1.014}{(1.016)} & 1.000 & 1.000\\
\rowcolor{oursgray} rank, $\lambda=100$, $\tau=100$ & 26.61 & 50.99 & 62.34 & 46.34 & 72.33 & 81.73 & 0.1174 & 0.1269 & \stackci{1.022}{(1.025)} & \stackci{1.015}{(1.018)} & 1.000 & 1.000\\
\rowcolor{oursgray} normalized gallery, T2I, $\lambda=0.1$ & 27.00 & 51.53 & 62.87 & 45.86 & 71.69 & 80.87 & 0.1176 & 0.1269 & \stackci{1.054}{(1.057)} & \stackci{1.037}{(1.040)} & 1.000 & 1.000\\
\rowcolor{oursgray} normalized gallery, T2I, $\lambda=0.3$ & 26.33 & 50.74 & 61.98 & 45.28 & 70.84 & 79.72 & 0.1158 & 0.1269 & \stackci{1.023}{(1.024)} & \stackci{1.016}{(1.017)} & 1.000 & 1.000\\
\rowcolor{oursgray} normalized gallery, I2T, $\lambda=0.1$ & 27.27 & 51.79 & 63.22 & 46.02 & 71.70 & 80.56 & 0.1153 & 0.1295 & 1.000 & 1.000 & \stackci{1.055}{(1.059)} & \stackci{1.028}{(1.031)}\\
\multicolumn{13}{@{}l}{\emph{SigLIP}}\\
unedited & 47.68 & 72.44 & 81.16 & 66.73 & 86.89 & 92.43 & 0.0000 & 0.0000 & 3.118 & 2.974 & 3.645 & 3.412\\
LEACE & 42.16 & 66.15 & 74.96 & 55.02 & 77.13 & 84.36 & 0.1167 & 0.1103 & 1.000 & 1.000 & 1.000 & 1.000\\
\rowcolor{oursgray} score, $\lambda=0.3$ & 42.98 & 67.05 & 76.07 & 60.29 & 82.52 & 89.08 & 0.1194 & 0.1103 & \stackci{1.043}{(1.046)} & \stackci{1.033}{(1.035)} & 1.000 & 1.000\\
\rowcolor{oursgray} rank, $\lambda=100$, $\tau=100$ & 43.29 & 67.43 & 76.54 & 63.22 & 84.84 & 91.12 & 0.1194 & 0.1103 & \stackci{1.020}{(1.023)} & \stackci{1.017}{(1.020)} & 1.000 & 1.000\\
\rowcolor{oursgray} normalized gallery, T2I, $\lambda=0.3$ & 42.82 & 66.92 & 75.88 & 57.01 & 79.36 & 86.00 & 0.1177 & 0.1103 & \stackci{1.034}{(1.036)} & \stackci{1.024}{(1.026)} & 1.000 & 1.000\\
\rowcolor{oursgray} normalized gallery, I2T, $\lambda=0.1$ & 43.78 & 68.11 & 77.14 & 60.49 & 81.87 & 88.63 & 0.1167 & 0.1145 & 1.000 & 1.000 & \stackci{1.091}{(1.097)} & \stackci{1.065}{(1.071)}\\
\rowcolor{oursgray} normalized gallery, I2T, $\lambda=0.3$ & 43.23 & 67.40 & 76.36 & 58.18 & 80.17 & 86.91 & 0.1167 & 0.1113 & 1.000 & 1.000 & \stackci{1.043}{(1.046)} & \stackci{1.031}{(1.034)}\\
\bottomrule
\end{tabular}
\caption{\textbf{Cosine retrieval after erasing twelve supercategories, full results} (recall in percent, mean of the two galleries). Leakage: Frobenius norm of the cross-covariance with the twelve labels, before (raw) and after (cos) normalization, divided by LEACE's, with simultaneous upper bounds in parentheses. T2I and I2T name the direction for which a normalized-gallery edit was fitted. For this edit, $\lambda=0.1$ for CLIP T2I and SigLIP I2T was selected by the development cap alone, without the upper bounds. Shaded rows: our edits.}
\label{tab:highloss-full}
\end{table*}

\begin{table*}[h]
\centering\footnotesize
\setlength{\tabcolsep}{4pt}
\begin{tabular}{@{}Fcccc@{}}
\toprule
& \multicolumn{2}{c}{CLIP} & \multicolumn{2}{c}{SigLIP}\\
\cmidrule(lr){2-3}\cmidrule(l){4-5}
comparison & T2I & I2T & T2I & I2T\\
\midrule
normalized gallery $-$ score & $-0.11$ {\scriptsize [-0.21, 0.00]} & $+0.67$ {\scriptsize [0.17, 1.17]} & $-0.16$ {\scriptsize [-0.27, -0.06]} & $-2.11$ {\scriptsize [-2.68, -1.54]}\\
normalized gallery $-$ rank & $-0.28$ {\scriptsize [-0.41, -0.15]} & $-0.32$ {\scriptsize [-0.97, 0.33]} & $-0.47$ {\scriptsize [-0.60, -0.34]} & $-5.04$ {\scriptsize [-5.81, -4.30]}\\
normalized gallery, point cap $-$ LEACE & $+1.21$ {\scriptsize [1.04, 1.37]} & $+1.54$ {\scriptsize [1.09, 2.02]} & $+0.66$ {\scriptsize [0.54, 0.78]} & $+5.47$ {\scriptsize [4.87, 6.08]}\\
normalized gallery $-$ LEACE, raw scores & $+0.59$ {\scriptsize [0.49, 0.70]} & $+2.51$ {\scriptsize [2.06, 2.99]} & $+0.59$ {\scriptsize [0.48, 0.70]} & $+3.29$ {\scriptsize [2.83, 3.76]}\\
edit fitted for the other direction $-$ LEACE & $+1.47$ {\scriptsize [1.28, 1.66]} & $+0.80$ {\scriptsize [0.49, 1.12]} & $+1.07$ {\scriptsize [0.91, 1.24]} & $+1.99$ {\scriptsize [1.61, 2.38]}\\
\bottomrule
\end{tabular}

\vspace{6pt}
\begin{tabular}{@{}lcccccccc@{}}
\toprule
& \multicolumn{4}{c}{CLIP} & \multicolumn{4}{c}{SigLIP}\\
\cmidrule(lr){2-5}\cmidrule(l){6-9}
& \multicolumn{2}{c}{T2I} & \multicolumn{2}{c}{I2T} & \multicolumn{2}{c}{T2I} & \multicolumn{2}{c}{I2T}\\
\cmidrule(lr){2-3}\cmidrule(lr){4-5}\cmidrule(lr){6-7}\cmidrule(l){8-9}
gain over LEACE & 1 & 2 & 1 & 2 & 1 & 2 & 1 & 2\\
\midrule
Coordinated (score) & $+0.71$ & $+0.57$ & $+1.69$ & $+0.07$ & $+0.92$ & $+0.72$ & $+5.16$ & $+5.38$\\
Coordinated (rank) & $+0.78$ & $+0.85$ & $+2.36$ & $+1.38$ & $+1.16$ & $+1.10$ & $+8.33$ & $+8.07$\\
Normalized gallery & $+0.54$ & $+0.53$ & $+1.78$ & $+1.31$ & $+0.66$ & $+0.65$ & $+2.89$ & $+3.42$\\
\bottomrule
\end{tabular}
\caption{\textbf{Secondary comparisons} (cosine Recall@1 differences in points unless stated). Top: comparisons involving the normalized-gallery edit, with pointwise $95\%$ intervals; the score and ranking edits are those selected for the same direction. Bottom: gains of the selected edits in galleries 1 and 2.}
\label{tab:highloss-secondary}
\end{table*}

\paragraph{Results.} \Cref{tab:highloss-full} gives recall, distortion and leakage, and \Cref{tab:highloss-secondary} the secondary comparisons. The same maps also gain under raw scores: $+0.67$ and $+1.24$ points (score and rank, text-to-image) and $+2.59$ and $+4.68$ points (image-to-text) for CLIP, and $+0.56$, $+0.98$, $+5.47$ and $+9.43$ for SigLIP, without separate intervals. A small ratio for the leakage of all twelve labels together could hide a larger one for a single label. Estimated label by label after normalization, the leakage of the ranking edit is $0.99$ to $1.05$ times LEACE's, and that of the score edit at most $1.05$; these are point estimates without simultaneous bounds. The gains are stable across the two galleries except for the score edit in CLIP image-to-text retrieval, which gains $1.69$ points in one gallery and $0.07$ in the other. The normalized-gallery edit improves on the score edit in one of four direct comparisons and is worse in two; for CLIP text-to-image retrieval, the interval ends at zero. It is worse than the ranking edit in three. When it is selected by the development cap alone, its gains rise to $1.21$ (CLIP, text-to-image) and $5.47$ points (SigLIP, image-to-text), but its leakage bounds then reach $1.057$ and $1.097$. The ranking-preserving edit performs better in this study, but the comparison does not isolate which difference between the objectives or fitting procedures accounts for the gain. The development records also show the cost of the leakage constraint: for example, in SigLIP image-to-text retrieval, the best gain without the upper-bound requirement is $7.11$ points, compared with $3.61$ for the selected normalized-gallery edit. In all four encoder and direction settings, the best development gain fails the leakage requirement. These comparisons concern development data only.

\paragraph{Concept recovery.} On these images, which contain fewer people than the fitting images, LEACE retains $27$ to $35\%$ of the unedited leakage and the coordinated edits up to $36\%$. We trained linear and one-hidden-layer probes for the twelve labels on edited, normalized fitting embeddings and evaluated them once. Averaged over labels, the linear probes have an AUROC of $0.93$ to $0.96$ before erasure and $0.58$ to $0.67$ after LEACE or any coordinated edit. The nonlinear probes retain $0.94$ to $0.96$ after every edit, against $0.95$ to $0.97$ before. Probe training uses the same images as edit fitting, with one caption per image and normalized edited embeddings. These probes may understate recovery by predictors trained on independent labelled images. None of these edits removes the concepts from nonlinear predictors.

\paragraph{Independent linear probes.} In a subsequent exploratory check on the development images, we held the maps fixed and excluded $29$ images per encoder whose near-duplicate groups contain fitting images, leaving $5{,}373$. We used five group-disjoint folds, training logistic probes on three, selecting the penalty on one and evaluating on the remaining fold. We averaged AUROC within folds and over the twelve labels. On normalized embeddings, probes trained on about $3{,}200$ independent images give AUROC $0.56$--$0.58$ after erasure, compared with $0.61$--$0.65$ for comparison probes trained on all $48{,}625$ fitting images. In the six primary comparisons, the differences are negative and their simultaneous $95\%$ intervals exclude zero. With approximately equal training sizes, independent training instead increases AUROC by $0.011$--$0.014$ (secondary, pointwise intervals above zero). Without normalization, the comparison with all fitting images is mixed on CLIP: after LEACE, independent training increases AUROC by $0.018$ for images and decreases it by $0.027$ for captions (pointwise intervals exclude zero). On normalized captions, independently trained probes give AUROC differences between the ranking edit and LEACE of $-0.002$ for CLIP and $+0.006$ for SigLIP (pointwise intervals exclude zero). Thus similar covariance leakage does not imply identical linear recovery. The intervals condition on the fitted probes and folds, and the development images had selected the edits. These comparisons do not replace the earlier evaluation or establish a bound on concept recovery.

\subsection{Cosine retrieval on Open Images}\label{app:oi-retrieval}

The two COCO studies share a dataset with the experiments in which the edits were developed. This section asks whether the ranking-preserving edit also recovers retrieval accuracy on another collection, with captions and concept labels from other sources. We describe the data, the outcome and its standard error, the changes made while planning the study, and all results, including those that miss the criterion.

\paragraph{Data and concepts.} Localized Narratives \citep{ponttuset2020narratives} provides spoken descriptions, transcribed as text, for part of Open Images V7 \citep{kuznetsova2020openimages}. We use one description per image, the first by annotator number; $11\%$ exceed the input length of SigLIP and are truncated. A concept is a vector of three labels, and an image enters the study only if annotators verified all three as present or absent. A label that nobody verified is unknown and is never treated as absent. An image verified to contain a man, woman, boy or girl also counts as containing a person. The two concepts, chosen before any image was processed, are vegetation (plant, tree, flower) and person with vegetation (person, plant, tree). They share two labels, and their image sets may overlap, so the two tests are not independent. Edits are fitted on $12{,}706$ and $12{,}754$ official training images and selected on $3{,}158$ and $3{,}230$ others. The held-out images come from the official validation and test sets. Files, licences and near duplicates were screened, and no group of near duplicates was divided between fitting, development and held-out images.

As a condition for entering the study, LEACE had to reduce development cosine Recall@1, averaged over the two directions, by at least three points. It costs SigLIP $4.6$ and $4.4$ points, but CLIP only $2.3$ and $1.2$, so the study concerns SigLIP alone. The images were not verified at random, and the results apply to this collection and not to Open Images in general.

\paragraph{Outcome.} Recall@1 depends on the size of the gallery and on which images it contains. We therefore average over all galleries of a fixed size $g=2{,}500$ that can be drawn from the $N$ held-out images. This average can be computed exactly. Let $r_i$ be the number of incorrect candidates among the $N-1$ others that score at least as high for query $i$ as its correct match. A gallery that contains the match counts as a success if it contains none of these $r_i$ candidates. With $\binom ab=0$ for $a<b$, the average Recall@1 is thus
\begin{equation}\label{eq:gallery-recall}
U_N=\frac1N\sum_{i=1}^N\binom{N-1-r_i}{g-1}\Big/\binom{N-1}{g-1}.
\end{equation}
The primary outcome is the difference of $U_N$ between the ranking-preserving edit and LEACE, averaged over text-to-image and image-to-text retrieval. So that images are the units of analysis, we keep one image from each group of near duplicates, the one with the smallest hash of its identifier. This leaves $N=10{,}266$ images for vegetation and $5{,}060$ for person with vegetation.

Queries share candidates, so their outcomes are dependent and an ordinary paired standard error can be too small. We use the jackknife, which recomputes the outcome after deleting one image together with its caption, both as a query and as a candidate.

\begin{proposition}[Recall averaged over galleries]\label{prop:gallery-jackknife}
Let the $N>g$ image--caption pairs be independent draws from one distribution and let the edits be fixed. Let $U_N$ be the primary outcome, $U_{(-i)}$ its value after deleting pair $i$ with $g$ unchanged, and $\bar U$ the mean of the $U_{(-i)}$. Then $\E U_N$ is the expected outcome in a gallery of $g$ new pairs, and
\[
\E\Bigl[\frac{N-1}N\sum_{i=1}^N\bigl(U_{(-i)}-\bar U\bigr)^2\Bigr]\ge\Var(U_N).
\]
\end{proposition}
\begin{proof}
For a set $G$ of $g$ pairs, let $h(G)$ be the difference in Recall@1 between the two edits when $G$ is the gallery and supplies the queries, averaged over directions. Pair $i$ belongs to $\binom{N-1}{g-1}$ sets, and in $\binom{N-1-r_i}{g-1}$ of them no competitor of its query is present. Since $g\binom Ng=N\binom{N-1}{g-1}$, averaging the recall over all $\binom Ng$ sets gives \eqref{eq:gallery-recall}. Hence $U_N$ is the average of $h$ over all sets of size $g$, which is a U-statistic of order $g$, and $\E U_N=\E h(G)$.

The Efron--Stein inequality \citep{efron1981jackknife} gives $\E\sum_i(U_{(-i)}-\bar U)^2\ge\Var(U_{N-1})$. For U-statistics, $N\Var(U_N)$ does not increase with $N$ \citep{hoeffding1948class}, so $\frac{N-1}N\Var(U_{N-1})\ge\Var(U_N)$. These inequalities prove the claim.
\end{proof}

The squared standard error is thus not too small on average. This is a statement about an expectation. It does not establish the nominal level of the tests or the nominal coverage of the intervals: the standard error of one sample can be too small, and since $g$ is large, the distribution of $U_N$ need not be close to normal. As a check, we drew repeated samples of the held-out sizes from the fitting images. There, the root-mean-square jackknife standard error was $1.16$ to $1.31$ times the spread estimated from the repeated draws after a finite-population correction. This supports the use of the tests but does not certify their level. The proposition also assumes independent pairs. We kept one image, with its caption, from each group of near duplicates and treat the remaining pairs as independent draws from a population of such images. Weaker dependence, for example between photographs by the same author, is not excluded. The inference is conditional on the fitted edits.

\paragraph{Selection, criterion and leakage limits.} The candidate edits are LEACE, the score- and ranking-preserving edits and the normalized-gallery edit fitted separately for each direction. Among candidates whose upper confidence bounds satisfy the leakage limits on development images, selection maximizes development Recall@1. A comparison meets the criterion if its adjusted $p$-value is at most $0.05$, the gain is at least $0.5$ points, and every leakage limit holds. The limits require that the leakage of the edit be at most $1.05$ times that of LEACE, for the three labels together and for each label, before and after normalization, on every side that the edit changes. We test the difference between the two sides of this inequality with a joint bootstrap; the bounds are simultaneous over the $16$ primary limits. Holm's correction is applied separately to the two primary tests, to the four tests of the ranking edit by direction, and to the eight tests of the other coordinated edits. INLP and SAL are included as baselines with their own leakage, not as equally guarded edits.

\paragraph{Changes during planning.} The first protocol planned four primary tests, one per concept and direction, in fixed galleries of $2{,}500$ images, and required $80\%$ power for a gain of $0.5$ points. Development data gave a power between $0.12$ and $0.79$ for the four tests. This condition failed, and the study was stopped before any held-out embedding, label or result was read. The outcome above, with two tests and $80\%$ power for a gain of one point, was then adopted. The criterion of at least $0.5$ points and the leakage limits stayed the same. The change was made before the test but with knowledge of the development results.

The new collection of representatives also affected the selection. On all development representatives, the two ranking edits selected before, with $\lambda=100$ and $10$, no longer satisfied the original selection rule for one label. Applying the same rule to these images selected $\lambda=1{,}000$ and $100$, which lie closer to LEACE and have smaller development gains ($1.08$ and $1.37$ points instead of $2.06$ and $1.94$). We report the earlier edits for description only. For a true gain of one point, the projected power was above $0.99$ for both concepts. For $0.5$ points, it was above $0.99$ for vegetation but only $0.69$ for person with vegetation, so a gain near the practical threshold could have been missed there. A normal approximation gave a probability of $0.72$ that this concept would satisfy all leakage limits; this is a projection, not a rigorous bound. The protocol, code and edits were then recorded with hashes, and the test was run once.

\begin{table*}[h]
\centering\footnotesize
\setlength{\tabcolsep}{4pt}
\begin{tabular}{@{}Fcccccc@{}}
\toprule
& \multicolumn{3}{c}{vegetation ($10{,}266$ images)} & \multicolumn{3}{c}{person with vegetation ($5{,}060$ images)}\\
\cmidrule(lr){2-4}\cmidrule(l){5-7}
edit & gain over LEACE & adjusted $p$ & criterion & gain over LEACE & adjusted $p$ & criterion\\
\midrule
\multicolumn{7}{@{}l}{\emph{Primary: mean of the two directions}}\\
ranking & \ValueCI{$+0.78$}{$[0.66,\,0.90]$} & $8\times10^{-37}$ & met & \ValueCI{$+2.07$}{$[1.66,\,2.48]$} & $5\times10^{-23}$ & met\\
\midrule
\multicolumn{7}{@{}l}{\emph{Secondary: ranking-preserving edit by direction}}\\
text to image & \ValueCI{$+0.15$}{$[0.08,\,0.22]$} & $1\times10^{-5}$ & not met & \ValueCI{$+0.85$}{$[0.53,\,1.17]$} & $4\times10^{-7}$ & met\\
image to text & \ValueCI{$+1.41$}{$[1.18,\,1.65]$} & $1\times10^{-32}$ & met & \ValueCI{$+3.29$}{$[2.54,\,4.03]$} & $1\times10^{-17}$ & met\\
\midrule
\multicolumn{7}{@{}l}{\emph{Secondary: other coordinated edits}}\\
score, text to image & \ValueCI{$+0.38$}{$[0.27,\,0.50]$} & $3\times10^{-10}$ & not met & \ValueCI{$+1.04$}{$[0.61,\,1.47]$} & $4\times10^{-6}$ & met\\
score, image to text & \ValueCI{$+0.86$}{$[0.66,\,1.06]$} & $9\times10^{-16}$ & met & \ValueCI{$+1.55$}{$[0.96,\,2.14]$} & $7\times10^{-7}$ & met\\
normalized gallery, text to image & \ValueCI{$+0.38$}{$[0.28,\,0.49]$} & $8\times10^{-12}$ & not met & \ValueCI{$+0.59$}{$[0.25,\,0.93]$} & $7\times10^{-4}$ & met\\
normalized gallery, image to text & \ValueCI{$+0.95$}{$[0.79,\,1.11]$} & $2\times10^{-29}$ & met & \ValueCI{$+1.16$}{$[0.75,\,1.57]$} & $1\times10^{-7}$ & met\\
\midrule
\multicolumn{7}{@{}l}{\emph{Descriptive}}\\
LEACE $-$ unedited, mean & \ValueCI{$-2.95$}{$[-3.23,\,-2.68]$} &  &  & \ValueCI{$-5.96$}{$[-6.66,\,-5.26]$} &  & \\
score, mean & \ValueCI{$+0.62$}{$[0.50,\,0.74]$} &  &  & \ValueCI{$+1.29$}{$[0.92,\,1.67]$} &  & \\
ranking, before the amendment, mean & \ValueCI{$+1.35$}{$[1.18,\,1.51]$} &  &  & \ValueCI{$+2.77$}{$[2.28,\,3.26]$} &  & \\
\bottomrule
\end{tabular}
\caption{\textbf{Planned comparisons on Open Images} (SigLIP, cosine Recall@1 averaged over all galleries of $2{,}500$ images; differences in percentage points with pointwise $95\%$ intervals). Holm's correction is applied within each family. Comparisons that miss the criterion do so because the gain is below $0.5$ points. The last row gives the ranking edits selected before the selection was repeated on the final collection.}
\label{tab:oi-retrieval}
\end{table*}

\begin{table*}[h]
\centering\footnotesize
\setlength{\tabcolsep}{5pt}
\begin{tabular}{@{}lccccccccc@{}}
\toprule
& \multicolumn{3}{c}{Recall@1} & \multicolumn{2}{c}{Recall@10} & \multicolumn{4}{c}{leakage relative to unedited}\\
\cmidrule(lr){2-4}\cmidrule(lr){5-6}\cmidrule(l){7-10}
edit & T2I & I2T & mean & T2I & I2T & text, raw & text, cos & image, raw & image, cos\\
\midrule
\multicolumn{10}{@{}l}{\emph{Vegetation}}\\
unedited & $18.40$ & $19.94$ & $19.17$ & $41.70$ & $42.26$ & $1.000$ & $1.000$ & $1.000$ & $1.000$\\
LEACE & $16.01$ & $16.43$ & $16.22$ & $36.20$ & $35.08$ & $0.376$ & $0.406$ & $0.551$ & $0.562$\\
INLP, $1$ round & $16.20$ & $16.45$ & $16.32$ & $36.34$ & $34.95$ & $0.697$ & $0.707$ & $0.733$ & $0.739$\\
INLP, $8$ rounds & $13.90$ & $14.66$ & $14.28$ & $32.05$ & $33.60$ & $0.321$ & $0.364$ & $0.420$ & $0.453$\\
SAL & $15.56$ & $16.20$ & $15.88$ & $35.20$ & $34.15$ & $0.353$ & $0.385$ & $0.527$ & $0.540$\\
\rowcolor{oursgray} score & $16.39$ & $17.28$ & $16.84$ & $37.08$ & $37.20$ & $0.383$ & $0.411$ & $0.551$ & $0.562$\\
\rowcolor{oursgray} normalized gallery, T2I & $16.39$ & $16.94$ & $16.67$ & $37.05$ & $36.46$ & $0.382$ & $0.412$ & $0.551$ & $0.562$\\
\rowcolor{oursgray} normalized gallery, I2T & $16.92$ & $17.38$ & $17.15$ & $38.17$ & $37.30$ & $0.376$ & $0.406$ & $0.573$ & $0.578$\\
\rowcolor{oursgray} ranking & $16.16$ & $17.84$ & $17.00$ & $36.44$ & $38.33$ & $0.377$ & $0.407$ & $0.551$ & $0.562$\\
\midrule
\multicolumn{10}{@{}l}{\emph{Person with vegetation}}\\
unedited & $35.72$ & $42.19$ & $38.95$ & $69.08$ & $75.71$ & $1.000$ & $1.000$ & $1.000$ & $1.000$\\
LEACE & $31.44$ & $34.55$ & $32.99$ & $63.11$ & $68.23$ & $0.353$ & $0.368$ & $0.620$ & $0.616$\\
INLP, $1$ round & $31.41$ & $36.53$ & $33.97$ & $63.95$ & $69.52$ & $0.760$ & $0.764$ & $0.702$ & $0.706$\\
INLP, $8$ rounds & $24.82$ & $27.43$ & $26.12$ & $53.06$ & $57.54$ & $0.289$ & $0.316$ & $0.464$ & $0.495$\\
SAL & $30.04$ & $31.37$ & $30.71$ & $62.06$ & $64.15$ & $0.343$ & $0.363$ & $0.556$ & $0.565$\\
\rowcolor{oursgray} score & $32.48$ & $36.10$ & $34.29$ & $64.56$ & $70.12$ & $0.360$ & $0.372$ & $0.620$ & $0.616$\\
\rowcolor{oursgray} normalized gallery, T2I & $32.03$ & $34.81$ & $33.42$ & $63.84$ & $68.90$ & $0.360$ & $0.372$ & $0.620$ & $0.616$\\
\rowcolor{oursgray} normalized gallery, I2T & $31.96$ & $35.71$ & $33.83$ & $63.86$ & $69.40$ & $0.353$ & $0.368$ & $0.634$ & $0.628$\\
\rowcolor{oursgray} ranking & $32.29$ & $37.84$ & $35.06$ & $64.00$ & $71.41$ & $0.352$ & $0.368$ & $0.620$ & $0.616$\\
\bottomrule
\end{tabular}
\caption{\textbf{Recall and leakage of every edit on Open Images} (SigLIP, held-out images, galleries of $2{,}500$). Recall in percent under cosine scoring. Leakage: norm of the covariance with the three labels, before (raw) and after (cos) normalization, relative to the unedited embeddings. T2I and I2T name the direction for which a normalized-gallery edit was fitted. INLP and SAL do not impose the exact covariance constraint. Shaded rows: our edits.}
\label{tab:oi-retrieval-full}
\end{table*}

\paragraph{Results.} Both primary comparisons meet the criterion (\Cref{tab:oi-retrieval}). The ranking-preserving edit gains $0.78$ points for vegetation and $2.07$ points for person with vegetation, $27$ and $35\%$ of the $2.95$ and $5.96$ points lost by LEACE. All leakage limits hold, and for the three labels together and for each label, its leakage is between $0.996$ and $1.007$ times that of LEACE. The gains are uneven across directions. Image-to-text retrieval improves by $1.41$ and $3.29$ points and text-to-image retrieval by $0.15$ and $0.85$. For vegetation, the text-to-image gain is significant but below the practical threshold. The same maps gain $0.78$ and $1.72$ points under raw scores.

The other coordinated edits improve on LEACE in all eight secondary comparisons, two of which miss the threshold of $0.5$ points. For vegetation, the score- and normalized-gallery edits have higher text-to-image recall than the ranking edit, so the ranking objective is not uniformly best here. The edits selected before the final collection was fixed gain more, $1.35$ and $2.77$ points, and also meet the leakage limits on the held-out images; we attach no test to them.

\Cref{tab:oi-retrieval-full} shows the limits of these gains. The ranking edit remains $2.2$ and $3.9$ points below the unedited model. LEACE and the coordinated edits retain $35$ to $41\%$ of the unedited leakage in the text embeddings and $55$ to $63\%$ in the image embeddings, because the concept covariance differs between the official training and held-out images. One round of INLP costs less accuracy than LEACE but leaves up to $2.6$ times its leakage. Eight rounds reduce leakage further than LEACE for most labels at a much higher cost in recall.

\paragraph{Concept recovery.} Linear and one-hidden-layer probes were trained on the edited fitting embeddings and evaluated once on the held-out images. For the individual labels, the linear probes have AUROC $0.83$ to $0.97$ before erasure and $0.46$ to $0.69$ after LEACE or a coordinated edit. The nonlinear probes retain $0.78$ to $0.95$, against $0.82$ to $0.97$ before. As in the COCO studies, coordination recovers accuracy at a level of leakage close to LEACE's, but neither form of erasure removes the concept from nonlinear predictors. The probes use the edit-fitting images for training, so their scores do not bound recovery by predictors trained on independent labelled images.

\subsection{Retrieval with two query distributions}\label{sec:exp-gallery}

One image collection that serves two query distributions gives a star-shaped graph in \Cref{thm:graph}. Under the
one-sided realization conditions, using LEACE for the images allows each query distribution to attain its separate
minimum score loss in the unregularized problem. We illustrate this with COCO captions and queries generated from the
object categories of each image (``a photo of a dog, a frisbee and a person''). Both are text, so this is not an
experiment with three modalities. Because many images share the same categories, $64\%$ of test images share their
generated query with another image, and we count as relevant every image whose generated query is identical. This is
relevance by identical sets of object categories, not complete semantic relevance. The regularization parameter for the
generated queries is selected by the same rule from the development queries.

Fitting a separate compensating edit for each query distribution improves retrieval over separate erasure for both
(\Cref{tab:graph}). For generated queries, the hit rate at one candidate improves by $1.6$ points (interval $[1.0,
2.1]$) for query-to-image and by $0.8$ points ($[0.1, 1.4]$) for image-to-query retrieval, at the same displayed held-out
leakage. For captions, the result is that of the score-preserving edit in \Cref{tab:main}. The summed held-out score loss
over both edges falls from $2.2\times10^{-4}$ to $1.1\times10^{-4}$. This concerns the operators selected for retrieval
under the leakage constraint and does not show that they attain the minimum of the unregularized loss in
\Cref{thm:graph}.

\begin{table*}[t]
\centering\footnotesize
\setlength{\tabcolsep}{4pt}
\begin{tabular}{@{}lccccc@{}}
\toprule
edit & loss & leak & q$\to$i & i$\to$q & $\Delta$ q$\to$i\\
\midrule
\multicolumn{6}{@{}l}{\emph{caption queries}}\\
LEACE & $1.01$ & $\mathbf{0.119}$ & $29.27$ & $48.58$ & \\
\rowcolor{oursgray} Coordinated (score) & $\mathbf{0.56}$ & $0.131$ & $\mathbf{29.79}$ & $\mathbf{49.04}$ & $+0.52$ {\scriptsize$[0.29,0.76]$}\\
\midrule
\multicolumn{6}{@{}l}{\emph{generated queries}}\\
LEACE & $1.24$ & $\mathbf{0.325}$ & $31.05$ & $21.27$ & \\
\rowcolor{oursgray} Coordinated (score) & $\mathbf{0.52}$ & $\mathbf{0.325}$ & $\mathbf{32.62}$ & $\mathbf{22.03}$ & $+1.56$ {\scriptsize$[1.04,2.11]$}\\
\bottomrule
\end{tabular}
\caption{\textbf{Two query distributions sharing one image collection} (CLIP ViT-B/32, gender, test split).
The images receive the same LEACE edit in every row; the queries receive LEACE or their own compensating edit.
Loss: matched-pair plus independent-pair mean squared score change, in units of $10^{-4}$. Leak: held-out
linear leakage of the queries relative to no erasure. Retrieval columns (q$\to$i, query to image; i$\to$q,
image to query) are Recall@1 for captions, where the paired image is the only relevant item, and the hit rate
at one candidate for generated queries, where every item with an identical generated query is relevant.
$\Delta$: difference in q$\to$i from LEACE with a $95\%$ paired cluster-bootstrap interval. Bold: better of the
two edits for each query type; shaded rows: our method.}
\label{tab:graph}
\end{table*}

\subsection{Three modalities: audio, video and text}\label{app:full-three}

When three modalities are scored against each other, the interaction graph is a triangle and every edit has to
serve two pairs at once. The general-graph bound in \Cref{thm:graph} allows us to assess the feasible
objective of block-coordinate optimization. We compare its score loss and retrieval accuracy with separate LEACE and with reconciliation, which averages one-sided regularized fits. Synthetic instances illustrating the graph results are reported
in Appendix~\ref{app:synthetic}.
Appendix~\ref{app:beyond} describes the model, the data, the caption-derived music label, the objective and the selection.

We compare the graph-based edit of \Cref{sec:graph}, labelled Coordinated (graph) in \Cref{tab:three}, with LEACE and two kinds of feasible baselines that require only separate convex problems. For each of the three possible hubs (audio, video or text), the star baseline fixes that modality's LEACE map and fits each other modality on its edge to the hub, with its distortion penalty. The edge between the two leaves is omitted during fitting but included in evaluation. For reconciliation, each modality is fitted separately on each of its two incident edges, holding the partner's LEACE map fixed and including the fitted modality's distortion penalty. Its two resulting maps are averaged. Both baselines use approximate one-sided solves. Retrieval is summarized by mR, the mean of
Recall@1, 5 and 10 over the six directions between the three modalities.

On held-out clips, the graph-based edit reduces summed raw score loss from $0.1714$ under LEACE to $0.0896$, with a
reduction on every pair, and reconciliation reaches $0.0905$ (\Cref{tab:three}). At the same distortion weight, the joint edit also has a lower fitted objective than reconciliation: $0.0664$ versus $0.1251$ at $\lambda=0.01$, and $0.1309$ versus $0.1478$ at $\lambda=0.1$. These are comparisons of the fitting objective, not of held-out performance. The two methods selected different weights. The graph edit incurs held-out distortion of $0.924$, $0.314$ and $0.155$ for audio, video and text, respectively, compared with $0.632$, $0.242$ and $0.110$ for reconciliation. Only the video--text score-loss difference relative to reconciliation has a pointwise interval entirely below zero. The difference in summed score loss is not resolved. On development clips, at the common weight $\lambda=0.1$, the graph edit has $2.5\%$ lower summed score loss ($0.0790$ versus $0.0810$) and the sum of modality distortions differs by $0.2\%$ (audio $3\%$ higher, video $8\%$ lower and text less than $1\%$ lower). At $\lambda=10$, the graph edit has $6.5\%$ lower score loss with each modality's distortion within $0.3\%$ of reconciliation's. These are descriptive comparisons on the selection clips, without intervals. On the fitting data, the regularized graph objective exceeds a lower bound by $0.014$, or $21\%$ of the objective; the bound is obtained by dropping the matched-pair terms and minimizing the remaining independent-pair and distortion
terms using the LEACE maps. The solver stops after at most 15 sweeps, and the resulting edit is approximate.

LEACE lowers mR from $0.573$ to $0.561$ under raw scores, and the graph-based edit recovers about two thirds of
this loss. For raw retrieval, the graph edit improves on LEACE by $0.0083$ mR (95\% interval $[0.0046,0.0123]$, Holm-adjusted $p=0.0005$) and on the video- and text-hub stars, but neither the gain over reconciliation nor that over the audio-hub star is significant. Under cosine scoring, it improves on all five erasing comparators after
Holm's correction; its mR is $0.512$, compared with $0.508$ unedited (descriptive).

The linear guarantee behaves as in the two-tower experiments. Every method is guarded on the fitting data to
a relative residual of $1.8\times10^{-9}$, and logistic probes trained on the edited fitting clips have AUROC near $0.5$ on
the test clips. This training choice may understate recovery from independent labelled clips. On held-out clips, the cross-covariance of the graph-based edit is slightly higher than that of LEACE in every
modality. The guarantee does not survive the model's own normalization of its head outputs: probes on the
normalized outputs recover the concept after every method, LEACE included. The graph-based edit makes this recovery harder
than LEACE does for video and text, which it was not designed to do, and we draw no conclusion from it.

\subsection{Held-out leakage and sample size}\label{app:full-rq3}

\begin{figure}[t]
\centering
\includegraphics[width=\textwidth]{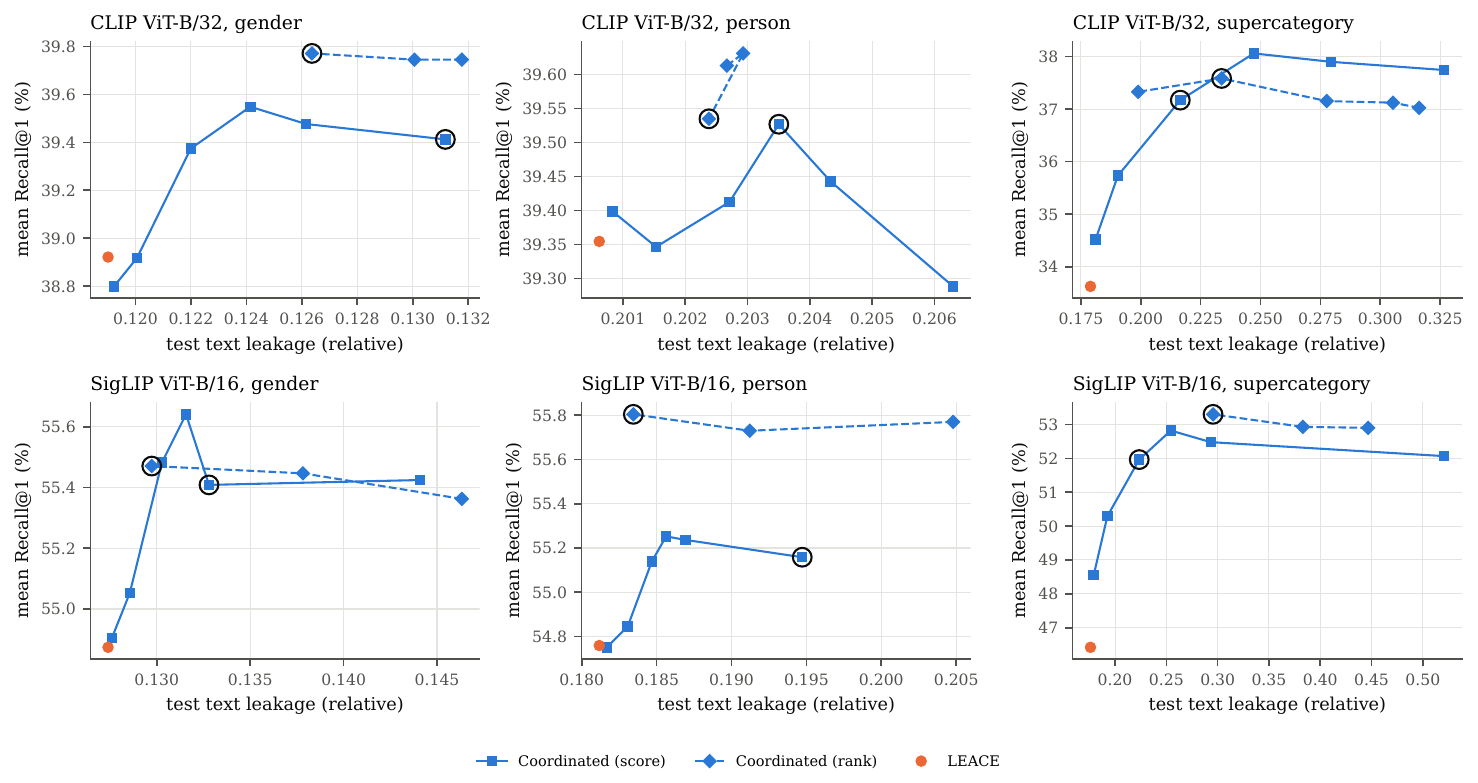}
\caption{The score-preserving edit and the ranking-preserving edit over their $\lambda$ grids: held-out text leakage (relative to the
unedited model) against mean Recall@1. The point selected on the development split is ringed; LEACE for reference.}
\label{fig:lambda}
\end{figure}

Every guarded method satisfies the constraint on the fitting data up to rounding (residual norms below
$1.2\times10^{-9}$ on COCO), but leakage on
new data depends on the distortion weight and on the amount of fitting data, as \Cref{lem:residual} and
\Cref{prop:budget} predict. \Cref{tab:lambda} shows the sweep of the distortion weight for the score-preserving edit on
CLIP and gender, and \Cref{fig:lambda} shows the grids for all settings.

\begin{table}[t]
\centering\small
\begin{tabular}{@{}lcccc@{}}
\toprule
$\lambda$ & $\norm{\widehat P}_2$ & text leak & T2I & I2T\\
\midrule
\rowcolor{oursgray} 0 & 20507 & 6.302 & 29.82 & 49.06\\
\rowcolor{oursgray} $10^{-10}$ & 17861 & 3.706 & 29.81 & 49.00\\
\rowcolor{oursgray} $10^{-8}$ & 4617 & 0.160 & 29.80 & 49.02\\
\rowcolor{oursgray} $10^{-6}$ & 3273 & 0.131 & 29.79 & 49.04\\
\rowcolor{oursgray} $10^{-4}$ & 1697 & 0.126 & \textbf{29.86} & \textbf{49.10}\\
\rowcolor{oursgray} $10^{-2}$ & 388 & 0.122 & 29.73 & 49.02\\
\rowcolor{oursgray} $10^{0}$ & 173 & \textbf{0.119} & 29.32 & 48.28\\
\midrule
LEACE & 19 & \textbf{0.119} & 29.27 & 48.58\\

\bottomrule
\end{tabular}
\caption{The score-preserving edit on CLIP (gender) as the distortion weight $\lambda$ decreases. The training constraint
holds to $10^{-13}$ in every row, yet held-out leakage grows steeply as $\lambda\to0$, to more than six times
that of the unedited model at $\lambda=0$, together with the edit's distortion and operator norm
(\Cref{prop:budget}). Bold: lowest leakage and highest Recall@1; shaded
rows: the score-preserving edit.}
\label{tab:lambda}
\end{table}

Without regularization, at $\lambda=0$, the query edit preserves scores best, but its operator norm is
$2.1\times10^4$ and its text leakage on the test set is $6.3$ times that of the \emph{unedited} model: the
constraint holds exactly on the fitting data, yet the edit amplifies the concept on new data. Leakage
falls steeply as $\lambda$ grows, to $0.131$ at the selected $\lambda=10^{-6}$. \Cref{prop:budget} explains why: at $\lambda=10^{-10}$, the covariance-weighted distortion of the query edit is about $5\times10^3$ times that of
LEACE. The square root of this distortion enters the bound on amplification of cross-covariance estimation error in whitened coordinates. The bound of the proposition holds at every $\lambda$; at the selected value it lies below
the leakage of the unedited model, whereas the operator-norm bound of \Cref{thm:finite} is about $400$
times larger. In this experiment, the distortion penalty substantially reduces held-out leakage, although it does not ensure guardedness on new data. The ranking-preserving edit, whose solver and objective keep the operator norm near $6$, did not
show this failure at any $\lambda$ of its grid.

We also vary the number of fitting images (\Cref{tab:dq}). With $2{,}000$ fitting
images, the ranking-preserving edit is worse than LEACE in I2T retrieval by $1.4$ to $1.9$ points and no better in T2I
retrieval, and the test text leakage of every regularized method, LEACE included, is $27$ to $45\%$ higher
than with all fitting data. With $8{,}000$ images, the ranking-preserving edit is ahead in T2I retrieval but not
consistently in I2T retrieval, and with $32{,}000$ images, it is ahead in both. The coordinated edit depends on estimates of cross-modal score moments as well as concept covariance, but this experiment does not isolate their contributions to the sample-size effect.

\begin{table}[t]
\centering\small
\begin{tabular}{@{}rlcccc@{}}
\toprule
fitting images & method & T2I R@1 & I2T R@1 & text leak & $\norm{\widehat P_1}_2$\\
\midrule
2{,}000 & LEACE & [28.89, 29.15] & [48.10, 48.66] & \textbf{0.159} & 474\\
\rowcolor{oursgray} 2{,}000 & Coordinated (score), $\lambda=0$ & \textbf{[29.41, 29.51]} & [48.32, 48.58] & 0.942 & 18441\\
\rowcolor{oursgray} 2{,}000 & Coordinated (score), $\lambda=10^{-6}$ & [29.41, 29.47] & \textbf{[48.40, 48.54]} & 0.170 & 3302\\
\rowcolor{oursgray} 2{,}000 & Coordinated (rank), $\lambda=10^{-1}$ & [28.79, 28.83] & [46.69, 46.79] & 0.181 & 7\\
\midrule
8{,}000 & LEACE & [29.16, 29.27] & [48.32, 48.38] & \textbf{0.118} & 116\\
\rowcolor{oursgray} 8{,}000 & Coordinated (score), $\lambda=0$ & [29.59, 29.60] & [48.92, 49.00] & 1.807 & 21621\\
\rowcolor{oursgray} 8{,}000 & Coordinated (score), $\lambda=10^{-6}$ & \textbf{[29.63, 29.63]} & \textbf{[48.96, 49.06]} & 0.130 & 3488\\
\rowcolor{oursgray} 8{,}000 & Coordinated (rank), $\lambda=10^{-1}$ & [29.40, 29.45] & [48.04, 48.74] & 0.128 & 7\\
\midrule
32{,}000 & LEACE & [29.23, 29.29] & [48.38, 48.54] & \textbf{0.120} & 34\\
\rowcolor{oursgray} 32{,}000 & Coordinated (score), $\lambda=0$ & [29.83, 29.90] & [48.98, 49.24] & 4.928 & 10548\\
\rowcolor{oursgray} 32{,}000 & Coordinated (score), $\lambda=10^{-6}$ & [29.80, 29.86] & [49.02, 49.14] & 0.131 & 3524\\
\rowcolor{oursgray} 32{,}000 & Coordinated (rank), $\lambda=10^{-1}$ & \textbf{[29.94, 29.94]} & \textbf{[49.32, 49.54]} & 0.125 & 6\\
\midrule
48{,}625 & LEACE & 29.27 & 48.58 & \textbf{0.119} & 19\\
\rowcolor{oursgray} 48{,}625 & Coordinated (score), $\lambda=0$ & 29.82 & 49.06 & 6.302 & 20507\\
\rowcolor{oursgray} 48{,}625 & Coordinated (score), $\lambda=10^{-6}$ & 29.79 & 49.04 & 0.131 & 3273\\
\rowcolor{oursgray} 48{,}625 & Coordinated (rank), $\lambda=10^{-1}$ & \textbf{30.12} & \textbf{49.42} & 0.126 & 6\\

\bottomrule
\end{tabular}
\caption{Data quantity (CLIP, gender). Two random subsamples per size (range shown for Recall@1, mean
for leakage and operator norm); $\lambda$ selected on the development split in the full-data run. Bold, within each size: highest
mean Recall@1 and lowest leakage; shaded rows: our methods.}
\label{tab:dq}
\end{table}

The development leakage cap does not transfer exactly to the test split. For the supercategory concept,
the ranking-preserving configuration selected on the extended grid met the cap of $1.25$ times the leakage of
LEACE on the development split but reached $1.31$ times on the test split, and the test leakage of every
method, LEACE included, is about two and a half times its development value for this concept. Most of the gap
reflects the over-representation of images with people in the fitting and development data, whereas the test
split has the natural composition of COCO (Appendix~\ref{app:data}). Reweighting the development images to the composition of the
full training set brings the development leakage of LEACE to within $12\%$ of its test leakage for the
supercategory and person concepts. For LEACE, the composition of the fitting data thus accounts for most of
the gap, without any need to invoke a difference between the training and validation images of COCO. The
measured proportions of labelled images and of images with people are similar in the two, although this does
not make their joint distributions identical. For these two concepts, which are defined
for every image, the guarantee on the fitting data refers to this over-represented composition.
On SigLIP, the gap is larger: both selected edits met the cap on the development split, but the test
leakage of the score-preserving edit is $1.27$ times and that of the ranking-preserving edit $1.68$ times that of LEACE, whose own test leakage is
$2.2$ times its development value. The cap constrains the
development split; it is not a guarantee for new data, and we do not claim that the selected edits are
as well guarded as LEACE in the population.

\paragraph{Fitting to the natural composition.}
Refitting the erasers to the natural composition of the training images substantially reduces held-out concept
covariance for every evaluated method, and coordinated erasure keeps its retrieval gains (\Cref{tab:natural}). We refitted
LEACE, SPLINCE and both coordinated edits for the person and supercategory concepts with weighted moments, and selected
every hyperparameter on a development subsample with the natural composition (Appendix~\ref{app:protocols}).

Held-out leakage falls by a factor of two to almost three for every method, LEACE included. This shows that the
composition of the original fitting pool accounts for a large part of the leakage reported above for these
concepts. The additional leakage of coordinated erasure relative to LEACE fitted in the same way remains method-dependent and
does not disappear: it falls for the supercategory concept, from at most $1.68$ to at most $1.27$ times, and
rises for the person concept, to between $1.03$ and $1.16$ times. Selecting the ranking-preserving edit again with batches drawn exactly from the natural composition changes two of the
four configurations, both between near ties, and raises the ratio for the supercategory concept on SigLIP to $1.31$
(Appendix~\ref{app:protocols}). The retrieval gains of coordinated erasure over LEACE are of
similar size for the supercategory concept, and for the person concept on SigLIP, both coordinated edits now improve
on LEACE in both directions. The edits in \Cref{tab:natural} were selected on development data. Separately,
among the evaluated grid points whose held-out leakage is within $5\%$ of that of LEACE, the natural fits keep a
gain of four points of mean Recall@1 for the supercategory concept on CLIP, where the original fits of
the ranking-preserving edit had no such point; these points are chosen using test outcomes, so this comparison is exploratory.

\begin{table*}[t]
\centering\small
\setlength{\tabcolsep}{6pt}
\begin{tabular}{@{}lccccc@{}}
\toprule
& LEACE leak & \multicolumn{2}{c}{Coordinated (score)} & \multicolumn{2}{c}{Coordinated (rank)}\\
\cmidrule(lr){3-4}\cmidrule(l){5-6}
setting & orig.\ / nat. & $\Delta$ T2I / I2T & ratio & $\Delta$ T2I / I2T & ratio\\
\midrule
CLIP supercat. & $0.179$ / $0.078$ & $\mathbf{+3.16}^{*}$ / $+5.35^{*}$ & $1.21$ / $1.17$ & $+2.95^{*}$ / $\mathbf{+5.61}^{*}$ & $1.31$ / $\mathbf{1.14}$\\
CLIP person & $0.201$ / $0.084$ & $\mathbf{+0.08}$ / $\mathbf{+0.82}^{*}$ & $1.01$ / $1.05$ & $-0.06$ / $+0.60$ & $1.01$ / $\mathbf{1.03}$\\
SigLIP supercat. & $0.176$ / $0.083$ & $+2.97^{*}$ / $+9.38^{*}$ & $1.27$ / $\mathbf{1.20}$ & $\mathbf{+3.86}^{*}$ / $\mathbf{+9.72}^{*}$ & $1.68$ / $1.27$\\
SigLIP person & $0.181$ / $0.073$ & $+0.77^{*}$ / $+1.22^{*}$ & $1.07$ / $1.16$ & $\mathbf{+0.82}^{*}$ / $\mathbf{+1.30}^{*}$ & $1.01$ / $\mathbf{1.12}$\\
\bottomrule
\end{tabular}
\caption{\textbf{Fitting to the natural composition} (test split, raw scores). LEACE leak: held-out text
leakage of LEACE fitted to the original pool and to the natural composition. $\Delta$: Recall@1 gain of the
naturally fitted coordinated erasure edits over the naturally fitted LEACE; $^{*}$: pointwise $95\%$ paired interval excludes
zero. Ratio: held-out text leakage relative to LEACE of the same fit, original / natural. Bold, within each
row: the larger gain of the two variants in each direction and the smaller natural-fit leakage ratio.}
\label{tab:natural}
\end{table*}

\subsection{Concept recovery from edited representations}\label{app:full-rq4}

In this experiment, the concept remains recoverable from image--caption pairs after each method that enforces only per-modality linear guardedness. Rank-truncated bilinear suppression reduces probe accuracy at a substantial cost in retrieval accuracy. On CLIP and gender, a bilinear probe whose score matrix has rank at most 16
reaches, on matched pairs, an accuracy of $0.873$ after LEACE and $0.891$ after the ranking-preserving edit, against $0.926$
before erasure and a majority rate of $0.696$, while logistic probes on either embedding are at the
majority rate. The probe is trained on $8{,}000$ fitting pairs and tested on the $1{,}390$ labelled test
images, so these accuracies are uncertain to about one point: the difference between the ranking-preserving edit and LEACE,
$0.019$, has a paired bootstrap interval of $[0.003, 0.035]$ over test images, and five initializations of
the probe change each accuracy with a standard deviation of at most $0.010$. The higher bilinear-probe accuracy after the ranking-preserving edit is consistent with the possibility that restoring matched scores also restores some concept-dependent interactions (Appendix~\ref{app:interaction-leakage}). The experiment does not establish that mechanism. Nonlinear probes on a single
embedding also succeed. A neural network with one hidden layer recovers gender from LEACE-edited captions
with accuracy $0.935$ and from LEACE-edited images with accuracy $0.904$. Marginal guardedness does not preclude either form of recovery.

\begin{table*}[t]
\centering\small
\setlength{\tabcolsep}{5pt}
\begin{tabular}{@{}lcccccc@{}}
\toprule
$r$ & T2I & $\Delta$ & I2T & $\Delta$ & text leak & bilinear\\
\midrule
\rowcolor{oursgray} 0 (Coordinated (rank)) & \textbf{30.12} & $+0.86$ {\scriptsize[+0.62, +1.11]} & \textbf{49.42} & $+0.84$ {\scriptsize[+0.20, +1.48]} & 0.126 & 0.891\\
\rowcolor{oursgray} 1 & 29.97 & $+0.71$ {\scriptsize[+0.45, +0.99]} & 49.16 & $+0.58$ {\scriptsize[-0.12, +1.30]} & 0.134 & 0.896\\
\rowcolor{oursgray} 4 & 29.34 & $+0.08$ {\scriptsize[-0.24, +0.43]} & 48.50 & $-0.08$ {\scriptsize[-0.92, +0.70]} & 0.124 & 0.878\\
\rowcolor{oursgray} 16 & 27.65 & $-1.62$ {\scriptsize[-2.06, -1.16]} & 44.53 & $-4.05$ {\scriptsize[-5.15, -3.03]} & 0.113 & 0.766\\
\rowcolor{oursgray} 64 & 23.71 & $-5.55$ {\scriptsize[-6.15, -4.96]} & 35.45 & $-13.13$ {\scriptsize[-14.47, -11.79]} & \textbf{0.112} & 0.628\\
\midrule LEACE & 29.27 & n/a & 48.58 & n/a & 0.119 & 0.873\\
No erasure & 30.41 & n/a & 50.08 & n/a & 1.000 & 0.926\\

\bottomrule
\end{tabular}
\caption{Rank-truncated bilinear suppression on CLIP (gender): the ranking-preserving edit with the $r$ leading directions of the sample bilinear
moment constrained. $\Delta$: difference to LEACE with 95\% interval. Bold: the best concept-erasing row for
Recall@1 (higher) and text leakage (lower); the unedited model is not eligible. Probe accuracies are not
marked: a lower accuracy of one trained probe is not a stronger guarantee of removal, and accuracies below the
majority rate need not mean that the concept is gone (see the text). Shaded rows: the ranking-preserving edit.}
\label{tab:biguard}
\end{table*}

\begin{figure*}[t]
\centering
\includegraphics[width=\textwidth]{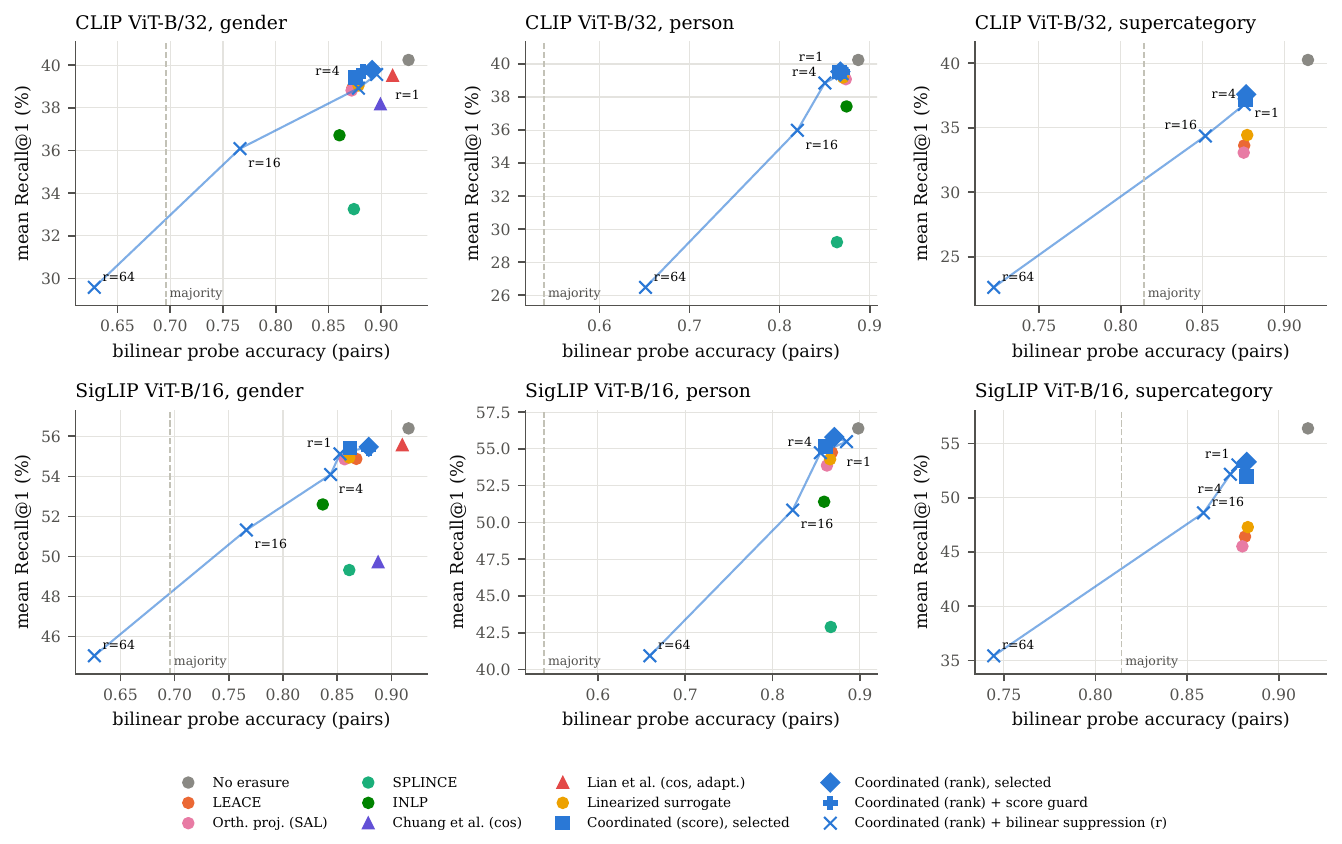}
\caption{\textbf{Interaction leakage against retrieval.} Each point is a method on the test split: the
accuracy of a bilinear probe with a score matrix of rank at most 16 on matched caption--image pairs (lower is less leakage) against
mean Recall@1. The dashed line is the majority rate. The blue path is the ranking-preserving edit with rank-$r$ bilinear
suppression for increasing $r$. Methods marked with triangles re-normalize and do not aim at linear
guardedness.}
\label{fig:frontier}
\end{figure*}

Suppressing the bilinear association reduces the leakage that remains after linear erasure, but only at a
large cost in retrieval accuracy (\Cref{tab:biguard} and \Cref{fig:frontier}). Constraining a few leading
directions of the sample bilinear moment changes little: with $r=4$, the bilinear probe still reaches $0.878$,
about as much as after LEACE, and retrieval returns to the level of LEACE, so the gain of the ranking-preserving edit is lost
without a measurable reduction in leakage. With $r=16$, the probe falls to $0.766$ at a cost of $1.6$ and
$4.1$ points of Recall@1 relative to LEACE, and $r=64$ costs far more. In
every setting we evaluated, stronger suppression lowers both the probe accuracy and retrieval
(\Cref{tab:biguard-all}). Where the gain of coordinated erasure over LEACE is large, as for the supercategory concept,
suppression with $r=16$ still retrieves about as well as LEACE or better, but the probe accuracy is then
$0.852$ on CLIP and $0.859$ on SigLIP, against $0.875$ and $0.882$ after LEACE.

\begin{table*}[!t]
\centering\small
\setlength{\tabcolsep}{4.7pt}
\begin{tabular}{@{}lcccccc@{}}
\toprule
$r$ & T2I & $\Delta$ & I2T & $\Delta$ & text leak & bilinear\\
\midrule
\multicolumn{7}{@{}l}{\emph{CLIP ViT-B/32, person}}\\
\midrule
\rowcolor{oursgray} 0 (Coordinated (rank)) & \textbf{29.83} & $+0.06$ {\scriptsize[-0.20, +0.34]} & \textbf{49.24} & $+0.30$ {\scriptsize[-0.42, +1.02]} & 0.202 & 0.867\\
\rowcolor{oursgray} 1 & 29.73 & $-0.04$ {\scriptsize[-0.34, +0.27]} & 49.10 & $+0.16$ {\scriptsize[-0.60, +0.92]} & 0.201 & 0.869\\
\rowcolor{oursgray} 4 & 29.31 & $-0.47$ {\scriptsize[-0.82, -0.09]} & 48.40 & $-0.54$ {\scriptsize[-1.42, +0.32]} & 0.194 & 0.850\\
\rowcolor{oursgray} 16 & 27.60 & $-2.17$ {\scriptsize[-2.66, -1.66]} & 44.37 & $-4.57$ {\scriptsize[-5.71, -3.43]} & 0.151 & 0.820\\
\rowcolor{oursgray} 64 & 20.85 & $-8.92$ {\scriptsize[-9.59, -8.24]} & 32.10 & $-16.84$ {\scriptsize[-18.16, -15.48]} & \textbf{0.126} & 0.651\\
\midrule LEACE & 29.77 & n/a & 48.94 & n/a & 0.201 & 0.871\\
No erasure & 30.41 & n/a & 50.08 & n/a & 1.000 & 0.887\\

\midrule
\multicolumn{7}{@{}l}{\emph{CLIP ViT-B/32, supercategory}}\\
\midrule
\rowcolor{oursgray} 0 (Coordinated (rank)) & \textbf{28.76} & $+2.97$ {\scriptsize[+2.51, +3.41]} & \textbf{46.41} & $+4.95$ {\scriptsize[+3.87, +6.03]} & 0.234 & 0.877\\
\rowcolor{oursgray} 1 & 28.56 & $+2.77$ {\scriptsize[+2.33, +3.22]} & 45.97 & $+4.51$ {\scriptsize[+3.41, +5.59]} & 0.231 & 0.877\\
\rowcolor{oursgray} 4 & 28.27 & $+2.48$ {\scriptsize[+1.97, +2.95]} & 45.33 & $+3.87$ {\scriptsize[+2.71, +5.03]} & 0.228 & 0.876\\
\rowcolor{oursgray} 16 & 26.53 & $+0.74$ {\scriptsize[+0.18, +1.29]} & 42.18 & $+0.72$ {\scriptsize[-0.44, +1.97]} & 0.194 & 0.852\\
\rowcolor{oursgray} 64 & 17.11 & $-8.68$ {\scriptsize[-9.36, -8.02]} & 28.17 & $-13.29$ {\scriptsize[-14.60, -11.91]} & \textbf{0.134} & 0.722\\
\midrule LEACE & 25.79 & n/a & 41.46 & n/a & 0.179 & 0.875\\
No erasure & 30.41 & n/a & 50.08 & n/a & 1.000 & 0.914\\

\midrule
\multicolumn{7}{@{}l}{\emph{SigLIP ViT-B/16, gender}}\\
\midrule
\rowcolor{oursgray} 0 (Coordinated (rank)) & \textbf{46.40} & $+0.43$ {\scriptsize[+0.14, +0.74]} & \textbf{64.54} & $+0.76$ {\scriptsize[+0.02, +1.46]} & 0.130 & 0.879\\
\rowcolor{oursgray} 1 & 46.18 & $+0.22$ {\scriptsize[-0.10, +0.56]} & 64.06 & $+0.28$ {\scriptsize[-0.50, +1.02]} & 0.136 & 0.853\\
\rowcolor{oursgray} 4 & 45.18 & $-0.79$ {\scriptsize[-1.15, -0.39]} & 63.00 & $-0.78$ {\scriptsize[-1.60, +0.08]} & 0.135 & 0.844\\
\rowcolor{oursgray} 16 & 43.33 & $-2.64$ {\scriptsize[-3.10, -2.14]} & 59.31 & $-4.47$ {\scriptsize[-5.49, -3.41]} & 0.130 & 0.766\\
\rowcolor{oursgray} 64 & 38.28 & $-7.68$ {\scriptsize[-8.28, -7.06]} & 51.80 & $-11.98$ {\scriptsize[-13.24, -10.74]} & 0.131 & 0.626\\
\midrule LEACE & 45.97 & n/a & 63.78 & n/a & \textbf{0.127} & 0.868\\
No erasure & 47.20 & n/a & 65.58 & n/a & 1.000 & 0.916\\

\midrule
\multicolumn{7}{@{}l}{\emph{SigLIP ViT-B/16, person}}\\
\midrule
\rowcolor{oursgray} 0 (Coordinated (rank)) & \textbf{46.82} & $+0.77$ {\scriptsize[+0.47, +1.08]} & \textbf{64.78} & $+1.32$ {\scriptsize[+0.62, +2.06]} & 0.183 & 0.871\\
\rowcolor{oursgray} 1 & 46.70 & $+0.65$ {\scriptsize[+0.33, +0.96]} & 64.28 & $+0.82$ {\scriptsize[+0.06, +1.56]} & 0.183 & 0.885\\
\rowcolor{oursgray} 4 & 45.83 & $-0.22$ {\scriptsize[-0.61, +0.15]} & 63.64 & $+0.18$ {\scriptsize[-0.66, +1.04]} & 0.179 & 0.855\\
\rowcolor{oursgray} 16 & 42.52 & $-3.54$ {\scriptsize[-4.07, -3.01]} & 59.15 & $-4.31$ {\scriptsize[-5.41, -3.24]} & 0.145 & 0.823\\
\rowcolor{oursgray} 64 & 34.27 & $-11.79$ {\scriptsize[-12.49, -11.07]} & 47.60 & $-15.87$ {\scriptsize[-17.21, -14.42]} & \textbf{0.142} & 0.659\\
\midrule LEACE & 46.06 & n/a & 63.46 & n/a & 0.181 & 0.868\\
No erasure & 47.20 & n/a & 65.58 & n/a & 1.000 & 0.898\\

\midrule
\multicolumn{7}{@{}l}{\emph{SigLIP ViT-B/16, supercategory}}\\
\midrule
\rowcolor{oursgray} 0 (Coordinated (rank)) & \textbf{44.46} & $+4.13$ {\scriptsize[+3.60, +4.69]} & \textbf{62.14} & $+9.64$ {\scriptsize[+8.53, +10.88]} & 0.296 & 0.883\\
\rowcolor{oursgray} 1 & 44.13 & $+3.79$ {\scriptsize[+3.23, +4.36]} & 61.92 & $+9.42$ {\scriptsize[+8.31, +10.60]} & 0.291 & 0.878\\
\rowcolor{oursgray} 4 & 43.43 & $+3.09$ {\scriptsize[+2.50, +3.69]} & 60.90 & $+8.39$ {\scriptsize[+7.27, +9.68]} & 0.286 & 0.874\\
\rowcolor{oursgray} 16 & 40.23 & $-0.10$ {\scriptsize[-0.75, +0.54]} & 56.99 & $+4.49$ {\scriptsize[+3.27, +5.83]} & 0.268 & 0.859\\
\rowcolor{oursgray} 64 & 28.83 & $-11.51$ {\scriptsize[-12.26, -10.76]} & 42.05 & $-10.46$ {\scriptsize[-11.84, -8.89]} & 0.213 & 0.744\\
\midrule LEACE & 40.34 & n/a & 52.50 & n/a & \textbf{0.176} & 0.882\\
No erasure & 47.20 & n/a & 65.58 & n/a & 1.000 & 0.916\\

\bottomrule
\end{tabular}
\caption{Frontiers of rank-truncated bilinear suppression for the remaining settings; columns, bold and shading as
in \Cref{tab:biguard}.}
\label{tab:biguard-all}
\end{table*}

For $r=64$, the probe's
accuracy, $0.628$, is below the majority rate. An accuracy below this rate does not show that the concept
has been removed, since an individual trained classifier can fall below it even when the concept is perfectly
recoverable, so we examined this probe. It has about $1.6\times10^4$ parameters, is trained on
$8{,}000$ pairs and fits them perfectly for every edit, and after suppression with $r=64$, its held-out log loss
is $3.8$, against $0.62$ for predicting the base rate, which is the signature of an overconfident, overfitted
classifier. Its held-out AUROC is $0.59$ on the test images and $0.54$ on held-out fitting
pairs, so its scores are not reversed and some signal remains, though little. The same measure is $0.97$
before erasure, $0.94$ after LEACE, $0.95$ after the ranking-preserving edit and $0.81$ after suppression with $r=16$, and
it describes recoverability better than the probe's accuracy does.

A measure that does not depend on training a classifier confirms this reading. By \Cref{prop:bilincov}, the
norm of $P_1\widehat T_kP_2\T$ is the largest covariance with the concept that a centred bilinear score
$\widetilde X_1\T W\widetilde X_2$ with $\fro{W}=1$ can have. Measured by this norm on the test split relative
to the unedited model, LEACE leaves $86\%$ of the bilinear association with gender in place and the ranking-preserving edit
$104\%$, slightly more than the unedited model, while suppression with $r=16$ and $r=64$ leaves $54\%$ and
$47\%$. On the fitting data, the same suppression leaves only $28\%$ and $10\%$, so bilinear suppression
suffers from the same gap between fitting and new data as linear guardedness, and the sample constraint matrix
has numerical rank $511$ of $512$, illustrating the rank restriction in \Cref{rem:samplerank}. Truncated suppression therefore reduces
the bilinear covariances without removing them, and low accuracy or AUROC for one probe family gives no guarantee against others.

\paragraph{The score-concept association.}
With the score-concept guard (\Cref{prop:scoreguard}), the correlation between the matched score and the gender label is $0.005$ for the score-preserving edit and $-0.008$ for the ranking-preserving edit, from $-0.063$ and $-0.070$
without it, at no resolved cost in recall. On the person concept, LEACE itself strengthens this
association, from $-0.074$ to $-0.262$, and the score-preserving edit with the score-concept guard brings it back to $-0.072$. As
explained in Appendix~\ref{sec:guards}, this concerns one scalar and not the recoverability of the concept;
the score-concept guard changes the accuracy of the bilinear probe by less than its uncertainty of about one point
(\Cref{tab:main}).

\paragraph{Group disparities.}
In these experiments, coordinated erasure restores some of the recall disparity narrowed by separate erasure. On CLIP, the absolute difference in T2I Recall@1 between captions of images labelled male and
female is $8.5$ points before erasure and $3.7$ after LEACE, but $7.6$ after the ranking-preserving edit and $6.7$ after
the ranking-preserving edit with the score-concept guard. On SigLIP, the corresponding four gaps are $13.0$, $10.0$, $11.2$ and $10.5$ points. Preserving
utility and enforcing linear guardedness do not, by themselves, equalize utility across groups, and
reproducing the original gap is not a fairness property. If reducing this gap is a deployment objective, it must be evaluated separately. Additional linear constraints on the query edit preserve convexity (\Cref{thm:convexlift}), but recall disparities are not generally linear constraints.

\paragraph{Raw and cosine scores.}
When the edited embeddings are normalized before scoring, as they usually are in deployment, the supercategory
gains and the text-to-image gains survive, but the image-to-text gains for gender do not, and
gender becomes more recoverable from the edited captions (\Cref{tab:protocol}). The bilinear score results do not carry over automatically to normalized scores. Normalizing a nonzero query does not change its ranking, but normalizing the candidates can reorder them (\Cref{prop:norm}).

\begin{table*}[!ht]
\centering\footnotesize
\setlength{\tabcolsep}{2.5pt}
\begin{tabular}{@{}llcccc@{}}
\toprule
& & \multicolumn{2}{c}{raw scores} & \multicolumn{2}{c}{cosine scores}\\
\cmidrule(lr){3-4}\cmidrule(l){5-6}
setting & edit & T2I & I2T & T2I & I2T\\
\midrule
CLIP gender & Coordinated (score) & $+0.52$$^{\dagger}$ & $+0.46$ & $+0.44$$^{\dagger}$ & $-2.13$$^{\dagger}$\\
 & Coordinated (rank) & $\mathbf{+0.86}$$^{\dagger}$ & $\mathbf{+0.84}$$^{*}$ & $\mathbf{+0.63}$$^{\dagger}$ & $\mathbf{+0.42}$\\
CLIP person & Coordinated (score) & $-0.04$ & $\mathbf{+0.38}$ & $+0.00$ & $\mathbf{+0.02}$\\
 & Coordinated (rank) & $\mathbf{+0.06}$ & $+0.30$ & $\mathbf{+0.12}$ & $-0.22$\\
CLIP supercat. & Coordinated (score) & $+2.96$$^{\dagger}$ & $+4.13$$^{\dagger}$ & $\mathbf{+2.46}$$^{\dagger}$ & $\mathbf{+2.75}$$^{\dagger}$\\
 & Coordinated (rank) & $\mathbf{+2.97}$$^{\dagger}$ & $\mathbf{+4.95}$$^{\dagger}$ & $+1.44$$^{\dagger}$ & $+2.51$$^{\dagger}$\\
\midrule
SigLIP gender & Coordinated (score) & $+0.33$$^{*}$ & $+0.74$$^{*}$ & $+0.28$$^{*}$ & $\mathbf{+0.32}$\\
 & Coordinated (rank) & $\mathbf{+0.43}$$^{*}$ & $\mathbf{+0.76}$$^{*}$ & $\mathbf{+0.34}$$^{*}$ & $+0.20$\\
SigLIP person & Coordinated (score) & $+0.06$ & $+0.74$$^{*}$ & $+0.07$ & $-0.56$\\
 & Coordinated (rank) & $\mathbf{+0.77}$$^{\dagger}$ & $\mathbf{+1.32}$$^{\dagger}$ & $\mathbf{+0.73}$$^{\dagger}$ & $\mathbf{+0.86}$$^{*}$\\
SigLIP supercat. & Coordinated (score) & $+2.92$$^{\dagger}$ & $+8.17$$^{\dagger}$ & $+3.03$$^{\dagger}$ & $+7.11$$^{\dagger}$\\
 & Coordinated (rank) & $\mathbf{+4.13}$$^{\dagger}$ & $\mathbf{+9.64}$$^{\dagger}$ & $\mathbf{+3.79}$$^{\dagger}$ & $\mathbf{+7.79}$$^{\dagger}$\\
\bottomrule
\end{tabular}
\caption{\textbf{Gains over LEACE under raw and cosine scoring} (Recall@1 difference in points, test split,
edits selected on the development split). Cosine scoring normalizes both edited embeddings before scoring; LEACE is evaluated under
the same protocol in each column. $^{*}$: the pointwise $95\%$ paired cluster-bootstrap interval excludes zero,
without adjustment for multiple comparisons; $^{\dagger}$: in addition, the difference is rejected as zero after Holm's
correction over all $48$ comparisons in the table at familywise level $0.05$, using the paired sign-flip tests; a
cluster-level studentized test gives the same decisions. Both rely on the fixed-gallery resampling model of
\Cref{sec:experiments}, and their agreement does not validate that model. Bold: the larger gain of the two
variants in each setting and column; it does not imply that their difference is resolved.}
\label{tab:protocol}
\end{table*}

In text-to-image retrieval, the candidates are images, whose edit is LEACE in every row, and the
gains survive normalization wherever they are resolved under raw scores. In image-to-text retrieval, the candidates are the edited captions, and the results differ: for the gender concept, no gain remains
resolved on either encoder, and for the score-preserving edit on CLIP, the improvement under raw scores becomes a statistically resolved
loss. This edit makes the norms of the edited captions more variable than LEACE does,
with a coefficient of variation of $2.5\%$ against $0.7\%$, and normalizing them accounts for the entire loss
(\Cref{tab:normdiag}). The supercategory gains, and those of the ranking-preserving edit for person on SigLIP, remain
resolved under both protocols in both directions. After Holm's correction over the $48$ comparisons, the supercategory gains, the text-to-image gains on
CLIP and gender, three of the four gains of the ranking-preserving edit for person on SigLIP and the image-to-text loss of
the score-preserving edit on CLIP remain significant, but no
gain for gender on SigLIP does.

Normalization also affects leakage, as \Cref{prop:norm} describes: on CLIP and gender, it raises the held-out text leakage of
LEACE from $0.119$ to $0.127$, and a logistic probe on the normalized edited captions recovers gender with an
AUROC of $0.71$ after LEACE and of $0.85$ and $0.84$ after the score-preserving edit and the ranking-preserving edit,
against $0.53$ on the normalized images. The fitted covariance guarantees apply before normalization. In this setting, the normalized coordinated edits allow more gender recovery by the linear probe than LEACE does. A method intended for normalized deployment would need
both an objective and a constraint defined on normalized embeddings. The normalized-gallery edit (Appendix~\ref{app:normalized-gallery}) changes only the objective; its constraint still applies to the embeddings before normalization.

\section{Counterexamples and Failure Modes}\label{sec:counterexamples}

The main results require the stated score objective, rank conditions and covariance constraints. The examples below show what can fail if one linearizes the score objective, drops an active rank constraint or interprets marginal guardedness as a stronger guarantee. We distinguish exact constructions from numerical observations.

\paragraph{CE1: the linearized surrogate.}
In \Cref{prop:surrogate}, LEACE strictly dominates the positive-weight surrogate minimizers and their
zero-weight limit in both score loss and distortion.

\paragraph{CE2: $\G_{12}\neq0$ without any benefit from coupling.}
Under product pairing, the surrogate's off-diagonal block $\G_{12}=\E[(X_1\otimes HX_2)(X_2\otimes H\T X_1)\T]$
is generally nonzero. Yet separate LEACE edits are optimal (Theorem~\ref{thm:pairing}). Coupling
in a surrogate Hessian is therefore not evidence that coordinated optimization helps.

\paragraph{CE3: an inexact relaxation under an active rank constraint.}
In the synthetic rank-constrained experiment with $d=5$ and $\rank H=2$ under dependent Gaussian
pairing, the optimum of the relaxation over $\Nset$ had rank larger than $\rank H$ in 25 of 25 instances,
so it is not reachable under the rank restriction of \Cref{thm:lifting} and gives only a lower bound. The best feasible
solution, the better of nonconvex local search and a rank-truncated realization, was within $5.1\%$ of the
bound.
With rectangular full-rank $H$ ($5\times7$), the relaxation was attained in every instance.

\paragraph{CE4: the guardedness hierarchy is strict.}
For independent uniform random signs $U,V$, the concept $Z=UV$ illustrates Theorem~\ref{thm:hierarchy}(1):
per-modality linear guardedness can coexist with \emph{perfect} recovery of $Z$ from the pair.

\paragraph{CE5: normalization can restore covariance.}
Linear guardedness need not survive normalization to unit length. In the example of Proposition~\ref{prop:norm}(2), the edited vector is uncorrelated with the concept, but the normalized vector is not.

\paragraph{CE6: compensation restores score--concept covariance.}
In an in-sample diagnostic on COCO val with CLIP ViT-B/32, the lifted optimum without the score guard restores almost all of
the unedited score--gender covariance ($-1.214\times10^{-3}$ vs.\ $-1.226\times10^{-3}$). The score-guarded
version (Proposition~\ref{prop:scoreguard}) drives it to $10^{-14}$, at a $6\%$ higher score loss.

\paragraph{CE7: non-Gaussian pairs with infinite fourth moments.}\label{app:proof-lem-student}
The score-loss theory requires finite mixed fourth moments. An early version of our numerical checks used Student-$t_3$ latent variables. We first record their fourth-moment properties, then examine the mixed moments of the construction.

\begin{restatable}[Moments of standardized Student variables\level{A, classical}]{lemma}{rlemstudent}\label{lem:student}
Let $T_\nu$ have a Student distribution with $\nu>2$ degrees of freedom and $U_\nu=\sqrt{(\nu-2)/\nu}\,T_\nu$.
Then $\E U_\nu=0$ and $\E U_\nu^2=1$. Further, $\E U_\nu^4<\infty$ iff $\nu>4$, in which case
$\E U_\nu^4=3(\nu-2)/(\nu-4)$. In particular, $t_3$ has an infinite fourth moment, while $\E U_8^4=4.5$.
\end{restatable}
\begin{proof}
$T_\nu$ has a finite $k$-th absolute moment iff $k<\nu$. For $\nu>2$, $\E T_\nu^2=\nu/(\nu-2)$, and for
$\nu>4$, $\E T_\nu^4=3\nu^2/((\nu-2)(\nu-4))$. Scaling by $\sqrt{(\nu-2)/\nu}$ multiplies the second
moment by $(\nu-2)/\nu$ and the fourth by $(\nu-2)^2/\nu^2$.
\end{proof}

In the early version, the two embeddings were linear functions of a common latent vector. With probability $1/2$, its coordinates were independent standardized $t_3$ variables; otherwise, they were their signed square roots. The latent covariance was diagonal. Since the embeddings had nonzero cross-covariance, some latent coordinate $s$ had nonzero coefficients in both a coordinate $X_{1a}$ of the first embedding and a coordinate $X_{2b}$ of the second. Conditional on the Student component and the other latent coordinates, $X_{1a}^2X_{2b}^2$ is a quartic polynomial in $s$ with a positive leading coefficient. Its conditional expectation is infinite. The Student component has positive probability, and the product is nonnegative in both components, so $\E[X_{1a}^2X_{2b}^2]=\infty$. The pairing operator contains this infinite moment. The large gains found for that construction, with medians over five instances of $68\%$ on the fitting samples and $60\%$ on separately drawn samples, therefore cannot be interpreted as reductions in a finite population quadratic score loss.
With latent variables that have finite moments (standardized $t_8$ coordinates, kurtosis $4.5$, alternating with uniform random signs, kurtosis $1$), the lifted optimum improves on separate LEACE edits by $6.5$ to $17.5\%$ on the fitting samples and by $6.1$ to $17.9\%$ on new ones.

\paragraph{CE8: common score shifts in the CLIP/COCO example.}
We hypothesized that the large reduction in squared score change on matched pairs yields little improvement in recall because most of it consists of common shifts in candidate scores, which leave rankings unchanged. Decomposing the score changes for CLIP on COCO (gender) does not support this explanation. For LEACE and the score-preserving edit at
$\lambda\in\{10^{-4},10^{-2}\}$, the mean squared common shift is below $1.6\times10^{-6}$, at most $8\%$ of
the squared change of the matching score; and that edit's reduction comes almost
entirely from the relative, ranking-relevant part ($7.0\times10^{-5}$ for LEACE, $1.8\times10^{-5}$ for
the score-preserving edit at $\lambda=10^{-4}$). At $\lambda=0$, the ranking-preserving edit achieves higher recall despite larger score changes. Its common shift is an order of magnitude larger ($2.5\times10^{-5}$), as expected from an
objective invariant to such shifts (\Cref{prop:klbregman}), and its matched and gallery score
changes exceed LEACE's.